\documentclass[10pt]{article}
\PassOptionsToPackage{dvipsnames,table}{xcolor}%
\usepackage[preprint]{tmlr}%
\usepackage{amsmath}
\usepackage{amssymb}
\usepackage{graphicx}
\usepackage{xcolor}
\usepackage{booktabs}
\usepackage{array}
\usepackage{enumitem}%
\usepackage{pifont}
\usepackage{xspace}
\usepackage[skip=4pt]{caption}
\usepackage{float}\floatstyle{plaintop}\restylefloat{table}%
\usepackage{subcaption}
\usepackage{microtype}
\usepackage[most]{tcolorbox}
\usepackage{tikz}
\usepackage{url}
\usepackage[colorlinks=true,allcolors=MidnightBlue,breaklinks=true]{hyperref}%
\hypersetup{pdftitle={Picture over Parallax: A Cue-Conflict Study of Feed-Forward 3D Reconstruction Models}}%
\usepackage[capitalise,noabbrev]{cleveref}%
\AtBeginDocument{}%
\makeatletter
\DeclareRobustCommand\onedot{\futurelet\@let@token\@onedot}
\def\@onedot{\ifx\@let@token.\else.\null\fi\xspace}
\def\eg{\emph{e.g}\onedot}  
\makeatother
\newcommand{\cmark}{\ding{51}}
\newcommand{\xmark}{\ding{55}}

\definecolor{cVGGT}{HTML}{2A78D6}%
\definecolor{cPI}{HTML}{D9532B}%
\definecolor{cMAPA}{HTML}{1BAF7A}%
\definecolor{cDA}{HTML}{EDA100}%
\definecolor{cREF}{HTML}{6F6F6B}%
\definecolor{cPIC}{HTML}{5A4FCF}%
\definecolor{boxbg}{HTML}{F4F2FB}%
\DeclareRobustCommand{\mVGGT}{\tikz[baseline=-0.6ex]\fill[cVGGT] (0,0) circle (0.55ex);}
\DeclareRobustCommand{\mPI}{\tikz[baseline=-0.6ex]\fill[cPI] (-0.5ex,-0.5ex) rectangle (0.5ex,0.5ex);}
\DeclareRobustCommand{\mMAPA}{\tikz[baseline=-0.6ex]\fill[cMAPA] (0,0.6ex) -- (-0.55ex,-0.4ex) -- (0.55ex,-0.4ex) -- cycle;}
\DeclareRobustCommand{\mDA}{\tikz[baseline=-0.6ex]\fill[cDA] (0,0.65ex) -- (0.5ex,0) -- (0,-0.65ex) -- (-0.5ex,0) -- cycle;}
\DeclareRobustCommand{\wbar}[2][cVGGT]{\tikz[baseline=-0.4ex]{\fill[black!8] (0,-0.45ex) rectangle (1.2cm,0.45ex);
  \fill[#1] (0,-0.45ex) rectangle ({max(0,min(1,#2))*1.2cm},0.45ex);}}

\newtcolorbox{takeaway}[1][]{enhanced,breakable,colback=boxbg,colframe=cPIC,boxrule=0pt,leftrule=2.2pt,sharp corners,
  left=6pt,right=6pt,top=3pt,bottom=3pt,fontupper=\small,before skip=6pt,after skip=6pt,#1}

\newif\ifnophotos
\nophotosfalse

\begin{document}
\title{Picture over Parallax: A Cue-Conflict Study of Feed-Forward 3D Reconstruction Models}
\author{\name Zichuan Zhan\thanks{These authors contributed equally to this work.}\\
\addr University of Michigan, Ann Arbor, MI, USA
\AND
\name Xinyi Li\footnotemark[1]\ \textsuperscript{,}\thanks{Corresponding author.} \email lieve7154@gmail.com\\
\addr Tandon School of Engineering, New York University, New York, NY, USA
\AND
\name Rei Li\footnotemark[1]\\
\addr Tandon School of Engineering, New York University, New York, NY, USA}

\maketitle
{\let\thefootnote\relax\footnotetext{\textbf{Use of AI tools.} We used large language model tools to improve grammar and clarity and to rephrase passages, to write and debug code for the experiments and plots, to help make figures, tables and visualisations, and to help organise the supplementary material. The authors take full responsibility for the content of this paper.}}
\begin{abstract}
Feed-forward 3D reconstruction models such as VGGT, $\pi^3$, MapAnything and Depth Anything~3 learn from multi-view data and have become a default front end of 3D vision. Do they use parallax when a picture contradicts it? We answer this with an experiment that projects a photograph, with measured depth, anamorphically onto an unrelated surface. In one view, therefore, the original photograph is visible undistorted, but in all others, the anamorphic projection onto the actual test surface is visible. We can regress the model output against both the photo and the actual surface depths, known at every pixel, to determine their relative reliance on each. We find that depth follows the picture: at a parallax of about one input patch, all 10 models tested give the parallax a weight of only 0.01 to 0.16, compared with 0.97 for a classical plane sweep. The conflict also biased camera positions, with $33$\nobreakdash--$56^\circ$ greater error in translation for all 7 models tested. A consistent scene around the boundary of the picture restored the camera position, but did not correct the depth within the picture, so good camera estimates were no guarantee of good depths. The same phenomena are observed with photographs printed anamorphically on bent sheets of paper and filmed with a phone, provided that the views are tightly cropped to the sheet; including the edges and surroundings of the sheet restores both depth and cameras. Further training VGGT with pictures that are poor predictors of scene shape increases the weight given to parallax by 0.61, relative to a matched control set, and (measured post hoc) decreases the picture weight on our anamorphic prints. We will release both versions of the exam, rendered and printed, as a diagnostic of cue use.
\end{abstract}

\begin{figure}[h]
\centering
\ifnophotos
\else
\includegraphics[width=\textwidth]{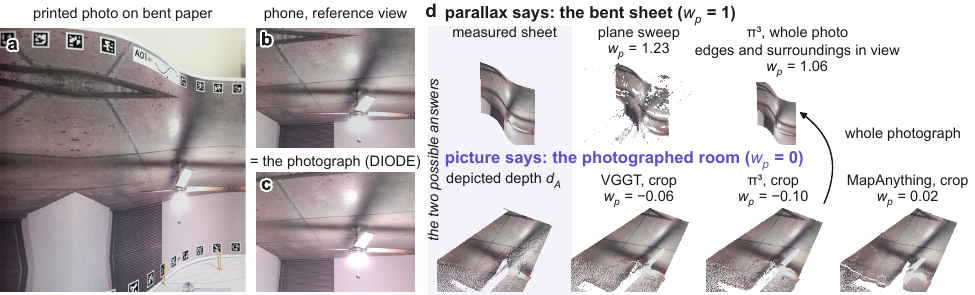}
\caption{\textbf{Given a crop of a bent printed photograph, VGGT, $\pi^3$ and MapAnything reconstruct the photographed room instead of the sheet.}
(a)~The photograph, printed anamorphically on bent A4 paper, from the phone's $29^\circ$ position; (b)~from the reference position the sheet reproduces (c)~the photograph.
(d)~Reference-view depth as point clouds from above, at one scale: the two possible answers (the measured sheet; the depicted depth $d_A$), three models given eight phone photographs over $10^\circ$ cropped to the sheet, a plane sweep of these crops with the true cameras, and $\pi^3$ given the whole photographs, which show the sheet's edges and surroundings.
Tiles: $w_p$ on this sheet, A01 (12-sheet means: \cref{tab:phys}).}
\fi
\label{fig:teaser}
\end{figure}
\section{Introduction}
\label{sec:intro}

Feed-forward multi-view models have become a default front end of 3D vision. In particular, DUSt3R~\citep{wang2024dust3r} and MASt3R~\citep{leroy2024mast3r} output point maps given two images. More recently, a number of methods have been presented which output depth maps and cameras simultaneously for an arbitrary number of input views: VGGT~\citep{wang2025vggt}, $\pi^3$~\citep{wang2025pi3}, MapAnything~\citep{keetha2025mapanything}, Depth Anything~3~\citep{lin2025da3}. All of these models are trained using multiple views of a scene, and so one would expect them to exploit the constraints this provides. In areas where there is a conflict between a single view and information from the other views, we would expect the predicted depth to vary appropriately with \emph{parallax}, the depth-dependent shift of each point's image between views. \cref{fig:teaser} gives an example where this fails. We anamorphically print a picture of a room onto bent paper, such that it appears normal when viewed from one particular point, and film it with a mobile phone. When the views are cropped to the sheet, VGGT, $\pi^3$ and MapAnything reconstruct the photographed room instead of the sheet.

Many scenes will include one or more pictures, for example posters, paintings or TV screens. There are, in principle, two depths to be inferred from such a picture: that of the original scene represented in the picture, judged from perspective, shading, occlusion, known object sizes and so on~\citep{koenderink1992surface}, and that of the actual painted surface~\citep{vishwanath2005pictures}. In most natural situations such pictorial cues will be in close agreement with parallax, so model accuracy would give little indication of the relative importance of these different cues. There is therefore little constraint on how models might respond when they conflict~\citep{damour2022underspecification} and they may make extensive use of pictures without this being apparent~\citep{geirhos2020shortcut}. The depicted geometry will conflict with parallax for example in trompe-l'oeil ceilings, anamorphisms painted on floors, posters and so on, apparently continuing the scene behind (see \cref{sec:wild}). Models trained with multiple views were shown to use largely monocular information to estimate depth for 3D illusions~\citep{yao2025illusion}, and to use prior knowledge~\citep{probe2025geometric}. These works respectively measured estimated depths relative to ground truth, or tested network responses to various stimuli and perturbations. One needs data in which every depth is known to establish the weight given to each source of information, and whether a conflict moves the depth or the cameras.

We ask how feed-forward 3D models weigh a picture against the parallax, and we build such a conflict to measure it. This follows standard methods in psychophysics~\citep{young1993perturbation,landy1995measurement,ernst2002humans} and similar experiments on the relative importance of shape and texture in 2D classification tasks~\citep{geirhos2019imagenet}. In particular, we project a photograph with known ground-truth depth anamorphically onto some other surface (\cref{fig:concept}). One camera, the reference, sees the original undistorted photograph. All other cameras observe the photograph projected anamorphically onto the actual geometry. We regress the model output on the pictured depth and true depth to estimate the relative weight given to each. A matched consistent world is also constructed, consisting of the same photograph painted onto its own depth, and observed from the same set of cameras. A plane sweep, which recovers depth from parallax only, and standard rectified-stereo models provide baselines. Validity checks of the weights are described in \cref{sec:validity-main}. We go on to construct physical examples of our stimuli, photographing pictures printed onto bent sheets of paper. We also fine-tune VGGT using datasets which vary only the association between picture and depth. All studies were registered internally, that is, criteria for expected outcomes and subsequent decisions were decided and recorded before observing relevant model outputs (see \cref{sec:claims-main} for the exceptions). Findings specified afterwards are flagged as post hoc.

\paragraph{Findings.}
\begin{enumerate}[leftmargin=*,itemsep=0pt,parsep=0pt,topsep=2pt]
\item \emph{Depth follows the picture} (\cref{sec:picture}). At a parallax of about one input patch, all 10 models tested, from 5 families, give the parallax a weight of 0.01 to 0.16, against 0.97 for a plane sweep of the same views. Of the 5 models tested at wide spans, only DA3-L, the large Depth Anything~3 model, follows the parallax.
\item \emph{The conflict also moves the cameras} (\cref{sec:camera}). All 7 models whose cameras we test have $33$\nobreakdash--$56^\circ$ greater translation errors than the matched consistent worlds. If the true surface is kept fixed and only its appearance changed, the picture causes $5$\nobreakdash--$19^\circ$ greater translation errors for VGGT, $\pi^3$ and MapAnything than an otherwise typical texture in a registered test (95\% CIs above zero for 2 out of the 3 models), and $19$\nobreakdash--$41^\circ$ greater errors on unseen test scenes (post hoc).
\item \emph{A consistent surround protects the cameras but not the depth} (\cref{sec:partial}). When the picture covers a quarter of the image and the scene around it is consistent, with no visible border between them, the cameras stay close to those of the matched consistent world. However, depth over the region of the picture continues to largely follow the picture, for view spans up to $40^\circ$ and parallax up to 3 input patches (apart from DA3-L at $40^\circ$).
\item \emph{The effect reproduces on printed paper} (\cref{sec:realworld}). On crops of the printed sheets, VGGT, $\pi^3$ and MapAnything all assign a small weight to parallax (between $-0.01$ and 0.16), compared to 0.96 for the plane sweep, and the photographs again move their cameras. However, if given the full image showing the edge of the A4 sheet and background, depth and cameras recover (\cref{sec:frame}). This parallels results with human subjects, who perceive less relief when a picture frame is visible~\citep{eby1995flattening}. Other pictures extending seamlessly into their `background', for example some posters and painted fake domes, also mislead the models (post hoc, \cref{sec:wild}).
\item \emph{Training data can change the cue weights} (\cref{sec:why}). Fine-tuning VGGT on data in which pictures do not predict geometry raises its parallax weight by 0.61 over a matched control in which they do, with a positive difference in each of four seeds. The shift carries over to real posters and, post hoc, lowers the picture weight on the printed sheets.
\end{enumerate}

\paragraph{Contributions.}
(i) An anamorphic cue-conflict exam for multi-view 3D models, rendered and in print, with ground-truth picture depth and true depth at all pixels, allowing the relative contribution of each cue to be determined and any effect of the conflict on the camera or cameras to be established. (ii) Evidence that, at about one patch of parallax, depth follows the picture over the parallax in all 10 models tested and that the conflict moves the cameras of the 7 tested for it unless a consistent surround protects them; both effects reproduce on printed sheets cropped to the picture. (iii) A matched data intervention on VGGT showing that the pairing of pictures and geometry in training data shifts the cue weights. We will release the exam as a diagnostic, comprising a stimulus generator, the rendered stimuli, files suitable for printing, a capture protocol and evaluation code, for quantification of the various cue weights and camera biases. We propose that cue weights and camera biases be reported alongside accuracy (\cref{sec:app-repro}).

\section{Related work}
\label{sec:related}

\paragraph{Feed-forward 3D reconstruction and probes.}
In addition to those described in \cref{sec:intro}, VGGT-$\Omega$~\citep{wang2026vggtomega} outputs 3D for all input images simultaneously; CUT3R~\citep{wang2025cut3r} and StreamVGGT~\citep{zhuo2026streamvggt} output 3D incrementally for images given in sequence. MASt3R can be extended to give a globally-consistent sparse solution~\citep{duisterhof2025mast3rsfm}. Several works probe for various forms of 3D information, including correspondences, relative camera poses, epipolar constraints, and co-visibility, in these and related models~\citep{stary2025understanding,probe2025geometric,covggt2026,romaomega2026}, and show a general tendency to use strong priors~\citep{probe2025geometric}. Degenerate behaviour has also been reported when given little or no useful geometric constraint~\citep{ahmedt2026geocond} and between images with large changes of view~\citep{li2026widerviews}. In particular, 3D may be predicted for unrelated images~\citep{paul2026onescene}, and a layer of VGGT suppresses such unrelated views~\citep{han2025outlier}. Very recently, a concurrent submission~\citep{anonymous2026absorbs} translates points in the scene along the rays through one chosen input camera, so the projection of all points onto this image is invariant. It observes minimal effect on predicted depths from VGGT, with most of the translation instead reflected in the predicted cameras, similar to our observations with pictures. Features from single-image networks have also been probed with 3D tasks~\citep{elbanani2024probing} and for depth cues~\citep{danier2025depthcues}. Cue3D~\citep{li2025cue3d} varies one of the available cues, for example shading, texture or outline, and assesses its importance for 3D shape recovery from a single image. In contrast, we set two cues against each other across views. Relatedly, \citet{tatarchenko2019singleview} investigate to what extent single-view algorithms rely on reconstruction as opposed to recognition; here we ask to what extent multi-view algorithms will rely on parallax in the presence of conflicting pictorial information.

\paragraph{Illusions, monocular priors and attacks.}
Monocular networks rely on pictorial priors. For example, objects higher in the image tend to be predicted as further away~\citep{vandijk2019neural}; ManyDepth will make use of such monocular cues in regions with an unreliable cost volume~\citep{watson2021manydepth}. Mono3R~\citep{li2025mono3r} similarly uses monocular depth as an additional prior for DUSt3R when there are few or no reliable correspondences, although of course for our images there is parallax, in conflict with the apparent scene. Illusions are known to deceive a wide range of other 3D vision algorithms (\citealp{yao2025illusion}; see \cref{sec:wild}). 3D Mirage~\citep{mirage2026} aims to reduce spurious 3D structure inferred over planar image regions by monocular networks. Similar conflict between the monocular prior and stereo correspondence can be expected for stereo algorithms combining these sources of information~\citep{bartolomei2025stereoanywhere,yao2025diving}. Monocular and stereo depth algorithms have been shown susceptible to adversarial examples~\citep{wong2020targeted,wong2021stereopagnosia,cheng2022physical} and also attacks on SfM, 6DoF and VGGT~\citep{patchpoison2026,kba2025,song2026mvapg}. Anamorphoses can even be constructed as real-world adversarial examples against object detectors~\citep{shuvo2026phantom}. Here, our pictures are all ordinary photographs, and our aim is to quantify the cue weights and the camera errors induced, not attack success.

\paragraph{Cue conflicts in humans and networks.}
Many experiments test the relative weighting of various depth cues by human subjects when the cues give conflicting information~\citep{landy1995measurement}. Various combinations have been tested, for example, texture versus motion~\citep{young1993perturbation,jacobs1999optimal}, motion versus stereo~\citep{johnston1994integration}, texture versus stereo~\citep{knill2003texture,hillis2004slant}, and visual versus haptic information~\citep{ernst2002humans}. A strong texture bias was inferred from the behaviour of image classifiers presented with conflicting texture and shape information~\citep{geirhos2019imagenet}, although \citet{burgert2025texture} showed that ImageNet classifiers rely mostly on local shape if other cues are suppressed in a controlled way. Further, \citet{kim2026cueconflict} found that stylised conflicts can mix a model's preference with the validity and balance of the cues. We avoid these confounds in our experiments (\cref{sec:validity-main}). Similar conflicts between cues have been introduced in vision and language models to study depth perception~\citep{vlmcue2026a} and combination of different sources of evidence~\citep{vlmcue2026b}. The response of several image models to consistency between multiple views of an object was compared to human judgements by \citet{bonnen2024mochi}, and VGGT performance was shown to be comparable to humans for estimating 3D shape from images~\citep{bonnen2026human}. Here we apply such conflicts to 3D models given multiple views, where a conflict can move the cameras as well as the depth.

\section{A cue-conflict exam with two known depths}
\label{sec:exam}

\begin{figure*}[t]
\centering
\includegraphics{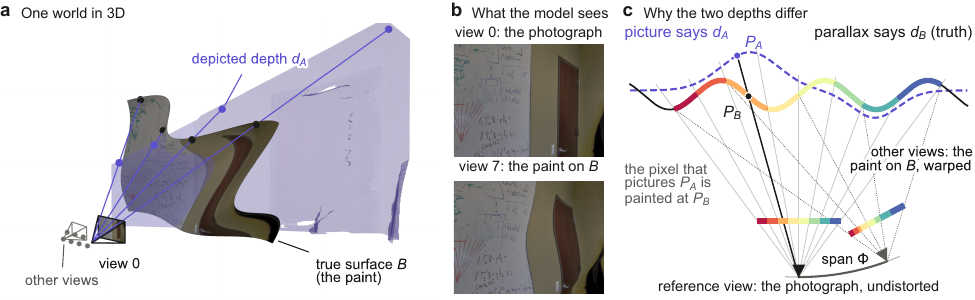}
\caption{\textbf{The reference view shows the photograph undistorted, while its paint lies on an unrelated surface, so the picture and the parallax of the other views give two different depths.}
(a)~One new-scene world in 3D, the world of \cref{fig:ames} (corrugation, $\Phi=10^\circ$, $N=8$): the photograph is painted from the reference camera (view~0) onto the true surface~$B$; purple: the same pixels at their depicted depth~$d_A$ (median scaled to that of $d_B$, as \cref{eq:wp} leaves the scale free).
(b)~Views~0 and~7, as the models receive them.
(c)~Schematic cross-section with exaggerated relief: along one ray, the picture places its pixel at the purple point and the parallax at the black one, where its paint lies.}
\label{fig:concept}
\end{figure*}

\subsection{Stimuli: one photograph, two depths}
\label{sec:exam-stimuli}
Each stimulus consists of a photograph $P$, from DIODE~\citep{vasiljevic2019diode}, of known depth $d_A$; an independent \emph{surface} $B$, with depth $d_B$, centred on the fixation distance $Z_0$. $B$ is Gaussian bumps, a sinusoidal corrugation, a random terrain, or an inclined plane (as if a \emph{poster}). The photograph is painted onto $B$ from the reference camera, ray by ray (a \emph{projected} paint), and hence appears, in the reference view from which it is projected, as an accurate rendering of $P$ to within 1 grey level, irrespective of the form of $B$ (\cref{fig:concept}). The picture therefore provides information about depth equal to $d_A$, that is, the \emph{depicted} depth; and, because its texture contains none of the gradients indicative of the shape or slant of $B$~\citep{young1993perturbation,knill2003texture}, a depth corresponding to a flat surface perpendicular to the line of sight: the \emph{frontal picture surface}. All other views will see various parts of the paint at the different depths of $B$, and so obtain its actual depth, $d_B$, from parallax. For each photograph, we chose the surface $B$ with the lowest correlation with $d_A$, from 16 candidate surfaces (median $|r| = 0.06$). The range of depths, measured as standard deviation of log depth over the region assessed, in these true surfaces is typically around one third of the corresponding range of depths depicted in the picture (\cref{tab:supp-relief}). No shading or other effects of lighting are applied to the paint, so $B$ adds no shading. We ray-cast 8 views with DIODE's field of view, orbiting around the fixation point, beginning with the reference view. $\Phi$ ($10^\circ$ unless stated) denotes the angle from the reference view to the most distant view, or the total angle for a symmetrical set of views, as in \cref{fig:concept}. True relief will displace objects in the most distant view, by a median of 12 pixels more than objects in the fixation plane, for a span of $10^\circ$. This corresponds to approximately 1 \emph{patch} (area of image represented by each input token); a $40^\circ$ span would give approximately 3 patches.

For each conflict world there was a \emph{matched consistent world}, that is, one painting the same photograph onto its own depth map, again using identical cameras and rendering software. In addition, two further controls separated the two pictorial cues. In one, an \emph{attached} paint, $B$ was simply painted over and behaved as a regular texture, providing texture gradients for all viewing positions. The other, a projected \emph{scrambled copy}, used a phase-randomised version of the photograph, with the same overall amplitude spectrum. This keeps the frontal picture surface, but does not depict any scene. We render four sets of DIODE photographs (\cref{tab:sets}): the \emph{exam} (bumps, corrugations, terrains and posters), the \emph{morph} (\cref{sec:exam-cameras}) and the \emph{camera set} (posters and corrugations; \cref{sec:camera}) each draw 32 photographs from a common pool of 20 validation scans. A further 64 \emph{new-scene} photographs come from 14 scenes of DIODE's training split, none appearing in the other sets. Twelve of these new-scene photographs are used for the printed exam in \cref{sec:realworld}. In addition, three sets of real pictures complete the study (see \cref{sec:wild}). Relevant terminology is defined in \cref{tab:glossary}.

\subsection{Cue weights and their validity}
\label{sec:exam-weights}
In the reference view, for all pixels visible in all views and textured, we fit a regression of predicted log depth against the 2 quantities (\cref{tab:sets}):
\begin{equation}
\ln \hat d = a + w_m \ln d_A + w_p \ln d_B ,
\label{eq:wp}
\end{equation}
where $a$ absorbs the unknown scale. We call $w_p$ the \emph{parallax weight} and $w_m$ the \emph{picture weight} ($m$ for monocular). Thus a model relying purely on parallax would give $w_p$ near 1 and $w_m$ near 0; a model relying purely on depicted depth, $w_p$ near 0 and $w_m$ near 1; and a model following a frontal picture surface, both near 0. If $w_p + w_m$ is less than 1 then the model underestimates the amount of relief. In the case of scrambled paint there is no depicted depth, so we instead measure \emph{relief gain}, $g$, the gradient of $\ln\hat d$ with respect to $\ln d_B$. True relief corresponds to $g=1$ and no apparent relief to $g=0$. On real illusions, we report the \emph{illusion error}, the scale-aligned log-depth error over the regions giving rise to the illusion. Pixels were regarded as textured if the s.d.\ of grey levels in a $9\times9$ region centred on the pixel in the original photograph was at least some threshold $\tau$. We fixed $\tau$ after seeing the models' outputs on the posters, choosing the minimum $\tau$ such that, using the true cameras, the plane sweep obtained $w_p$ of 0.8 or more for every surface family, by a rule on the reference alone. Without restricting to textured pixels in this way, the plane sweep obtains $w_p$ of 0.82 to 0.83 and the models 0.03 to 0.15 (post hoc, \cref{tab:supp-tau}).

\paragraph{Validity checks.}
\label{sec:validity-main}
A registered study tested what the weights measure, and the models' low parallax weights pass its checks (\cref{sec:supp-validity}). The parallax weights remain similarly small, in the range 0.03 to 0.11 for 9 out of 10 models, and 0.20 for DA3-L, when $\ln d_A$ is replaced by each model's predicted log depth from its reference view. Without a conflicting picture, the models take advantage of additional views: with an attached scrambled copy over 8 views, the relief gain rose by 0.27 to 0.84 over the single reference image, for 7 models; but with 8 attached replicates of the reference image, it rose by no more than 0.05. For the exam, the normalised weight $\mathrm{NW}=\bar w_p/(\bar w_p+\bar w_m)$, that is, allowing for compression of relief, ranges from 0.01 to 0.25 across the 10 models, and is 1.00 for plane sweep using COLMAP's cameras (\cref{sec:supp-std}). Each weight represents the relative slope with respect to log depth available from each type of information. Both weights decrease with increasing amount of true relief, even for an attached scrambled copy (\cref{sec:supp-jp2}); values will also vary with the set of test stimuli used. For instance, on the exam the value for parallax is only 0.16 for DA3-L, but 0.31 to 0.41 for the full conflict morph (varying mask and depth aggregator; \cref{sec:supp-std}). The exam sidesteps the confounds of forced-choice tests, where images are presented with conflicting cues~\citep{kim2026cueconflict,burgert2025texture}. Both depths are known at every pixel; there is a matched consistent world for each conflict; the measure is a pair of continuous weights; and the plane sweep recovers the parallax from exactly the same views (\cref{sec:picture}).

\subsection{Camera metrics and conflict size}
\label{sec:exam-cameras}
The \emph{hijack index} (HI) is the excess error in estimating translation compared to the matched consistent world. That is, the error is the angle between the true and estimated translations with respect to the reference view, averaged over all other views, without folding to $0$\nobreakdash--$90^\circ$ as in VGGT's protocol. \emph{Rotation ratio} is the ratio of estimated to true rotations, so less than 1 if underestimated. The \emph{rigid optimum} is the camera motion which reproduces the true correspondences from the reference view as well as possible, using the estimated reference depth. The degree of conflict can be varied continuously by \emph{morphing} the surface from the depicted depth to some arbitrary other depth,
\begin{equation}
\ln d_{B_\alpha} = (1-\alpha)\,\ln d_A + \alpha\,\ln d_B, \qquad \alpha \in [0, 1],
\label{eq:morph}
\end{equation}
and painting the photograph onto $B_\alpha$. The matched consistent world is thus given by $\alpha=0$ and maximum conflict by $\alpha=1$.

\subsection{Models and references}
\label{sec:exam-models}
We consider 10 publicly available models from 5 different model families: VGGT~\citep{wang2025vggt}, 2 VGGT-$\Omega$ variants~\citep{wang2026vggtomega}, and StreamVGGT~\citep{zhuo2026streamvggt}; $\pi^3$ and an updated version, Pi3X~\citep{wang2025pi3}\footnote{Pi3X has no separate paper and is released in the official $\pi^3$ repository, \url{https://github.com/yyfz/Pi3}.}; MapAnything~\citep{keetha2025mapanything}; 2 variants of Depth Anything~3, DA3-L and DA3-G~\citep{lin2025da3}; CUT3R~\citep{wang2025cut3r}. We reserve the term \emph{feed-forward models} for these 10, that is, they directly predict depth and cameras for $N=8$ (default) input images in a single forward network pass, with no further optimisation per scene. In contrast, MASt3R and DUSt3R~\citep{leroy2024mast3r,wang2024dust3r} only operate on 2 images, so we evaluate both this pairwise setting ($N=2$) and using 8 images ($N=8$) with their global-alignment (GA) back-ends (for MASt3R the sparse global alignment, \citealp{duisterhof2025mast3rsfm}), and show results for these separately. We use official network weights, pre-processing, and other inference parameters, for all models. None of their documented training sets includes DIODE (see \cref{sec:supp-std}). A plane sweep uses the parallax alone: for each reference pixel it selects the depth giving maximum zero-mean normalised cross-correlation between corresponding patches in the other views, given the true cameras or those estimated by COLMAP~\citep{schoenberger2016sfm}. Rectified stereo networks receive image pairs whose parallax matches that of the exam, with the epipolar geometry given by rectification. In addition to RAFT-Stereo~\citep{lipson2021raft}, we use 4 methods trained with monocular prior information (see \cref{sec:supp-stereo}).

\subsection{Registration, statistics and claims}
\label{sec:claims-main}
All intervals are 95\% cluster-bootstrap intervals over units within each study, that is, over DIODE scans except where stated. Ranges across models reported in the main text are, unless stated otherwise, across VGGT, $\pi^3$ and MapAnything; all models are reported in the relevant table, figure or in the Appendix. All studies, including the printed exam, were registered internally, specifying in particular all hypotheses, criteria for decisions, cut-offs, inputs, units and analyses before the outputs they constrain existed. These registrations are not independently dated or publicly available; hence all statements that analyses or studies were registered are self-reported (\cref{sec:supp-registration} lists the exceptions to the procedure). Overall, 49 out of 80 primary tests, that is, those defining the decision rules for each study, passed their registered criteria (\cref{tab:ledger,tab:ledger-b}). For 18 studies, all decision statistics were recomputed with separately written code and a random 25\% or more of units re-run through the official data loaders, as part of 17 internal audits. We have not attempted to obtain external independent replication of these. Results specified after the outputs existed are flagged ``post hoc'' and excluded from decisions, and 2 registered controls performed after completion of the relevant study are flagged ``late control''. All claims and supporting results are summarised in \cref{tab:claims-main,tab:claims}, by relevant section and overall.

\section{Depth follows the picture}
\label{sec:picture}\label{sec:magnitude}

All results in this section are for $N=8$, $\Phi=10^\circ$, that is, approximately 1 patch of relief parallax, unless otherwise specified.

\subsection{Full conflicts}
\label{sec:full-conflict}

\begin{figure*}[t]
\centering
\includegraphics[width=\textwidth]{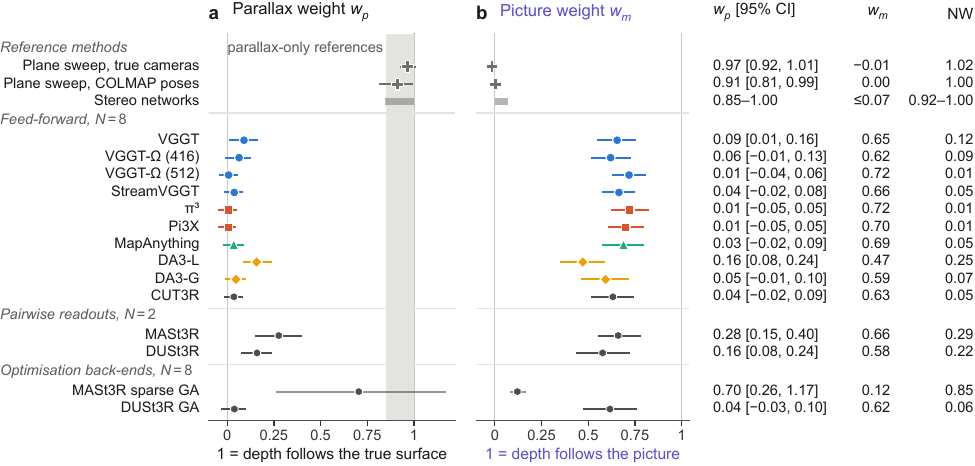}
\caption{\textbf{All ten feed-forward models we test weight the picture far above the parallax, whereas the reference methods follow the true surface.} Cue weights of \cref{eq:wp} on the exam's full conflicts (bumps, corrugation and terrain pooled; $\Phi=10^\circ$; 32 photographs from 17 DIODE scans; 95\% scan-cluster intervals); grey band: range of the rectified stereo networks (\cref{sec:supp-stereo}). The plane sweep with COLMAP's poses (intrinsics given) uses the 30 photographs whose scenes COLMAP registered in full. Right: the values and the normalised weight NW (\cref{sec:validity-main}); \cref{tab:main} adds posters and camera errors.}
\label{fig:forest}
\end{figure*}

We find that depth follows the picture. On the exam's full conflicts, the weight given to parallax by all 10 feed-forward methods is 0.01\nobreakdash--0.16 (\cref{fig:forest}; \cref{tab:main}), compared with picture weights of 0.47\nobreakdash--0.72, and each parallax weight is less than the plane sweep's (post hoc). For the planar posters, parallax weights are 0.03\nobreakdash--0.15 for the 10 models, and 1.00 for the plane sweep (the registered test on six of the models passed, \cref{tab:ledger}). Considerable parallax is available to be exploited in these images: the weight achieved by plane sweep with the true cameras is 0.97, or 0.91 using COLMAP (with known intrinsics). All rectified stereo methods achieve 0.85\nobreakdash--1.00. This includes methods using a monocular prior, contrary to our registered prediction that the prior would reduce the weight by 0.2 or more (\cref{sec:supp-stereo}). With $N=2$, the various pairs of images from MASt3R achieve 0.28, and those from DUSt3R 0.16. None of the optimisation back-ends approaches the reference solutions, except MASt3R's sparse global alignment, though with large error ranges (0.70 [0.26, 1.17]). MVSAnywhere~\citep{izquierdo2025mvsanywhere} achieves 0.29 with the true cameras, despite the argmax of its cost volumes following the parallax (post hoc).

\subsection{The frontal picture surface and the depicted scene}
\label{sec:two-depths}
\begin{figure*}[t]
\centering
\includegraphics[width=\textwidth]{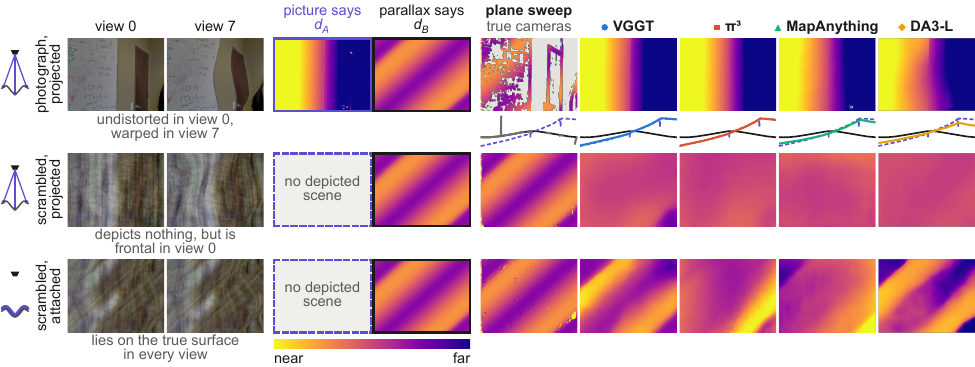}
\caption{\textbf{Feed-forward models reconstruct the depicted depth; the plane sweep follows the true surface.} One new-scene photograph near the models' medians (corrugation, $\Phi=10^\circ$, $N=8$). Rows: the photograph projected from view~0, its scrambled copy projected, and that copy attached. Tiles: the two cues and each method's view-0 depth on one log scale (plane sweep: grey below the texture threshold). Profiles under the first row: log depth along the central image row (black: true; purple dashes: depicted; colour: predicted). Projected, the scrambled copy yields a nearly flat surface; attached, roughly the true surface.}
\label{fig:ames}
\end{figure*}

The frontal picture surface alone is enough to reduce the weight assigned by $\pi^3$ and MapAnything, and the depicted scene further reduces the weights assigned by VGGT and $\pi^3$ (\cref{sec:supp-jz,sec:supp-jt}). Allowing projection only, with no scene depicted on the surface, results in a nearly flat surface: projected scrambled copies give relief gains of 0.07 to 0.28 compared with 0.53 to 1.28 when the same copies are attached to the surface (\cref{fig:ames}). MapAnything shows very little relief gain for all sizes of random dot, and $\pi^3$ little for sizes smaller than about one patch, when these are projected (\cref{sec:supp-validity}); these systems therefore appear to be insensitive to some of the available parallax and so would assign lower weights. Dividing the photograph into 32-pixel square blocks and randomly shuffling these preserves the projection but destroys the original image and its implied depth. The registered test that this would increase the weight failed, but after filling block discontinuities, the weight is greater than for the photograph by 0.28 for VGGT and 0.11 for $\pi^3$ (but not for MapAnything; late control, \cref{sec:supp-jt}). The weight of projected scrambles exceeds that of the photograph by 0.20 to 0.27 for all tested spans, up to $40^\circ$, for VGGT. With the photograph attached, there is no longer any projection, and all views contain texture gradients appropriate to the actual surface contour. This considerably increases the weight of the true surface, from 0.06\nobreakdash--0.09 to 0.38\nobreakdash--0.49, giving too great a relief (post hoc). Between 37\% and 82\% of this increase is present in the reference view alone, in which the attached photograph is already warped by the surface (late control).

\paragraph{Small conflicts.}\label{sec:small-conflict}
The models, except DA3-L, assign relatively little weight to the parallax under conditions of small conflict. On the morph with $\alpha=0.1$, weights when compared with a matched consistent world ranged between 0.02 and 0.22 for VGGT, $\pi^3$ and MapAnything, and was 0.39 for DA3-L (\cref{fig:magnitude}). With increasing conflict, the weight given to the parallax decreased for VGGT and $\pi^3$, and their translation error increased. This is consistent with reduced weighting of a conflicting input by a robust observer~\citep{landy1995measurement,knill2007robust}. The decrease in weight with increasing conflict satisfied our registered test, following an adjustment to the test statistic on the plane sweep (made before any model output existed; \cref{sec:supp-pa}). It is unclear whether the low weight at maximum conflict amounts to a veto, relative to predictions from simple reliability-based weighting~\citep{ernst2002humans}, as our two registered tests yielded inconsistent results (\cref{sec:supp-jn}). Poor camera estimates are one reason for the small weights assigned by MapAnything and DA3-L (post hoc). Given the true cameras, their respective weights at $\alpha=1$ on the morph increased from 0.06 to 0.31 and 0.41 to 0.65, and rose rather than fell from $\alpha=0.1$ to $\alpha=1$, contrary to our registered prediction (\cref{sec:supp-validity}).

\subsection{Is the parallax missed or overruled?}
\label{sec:psychometric-main}

\begin{figure*}[tbp]
\centering
\includegraphics[width=\textwidth]{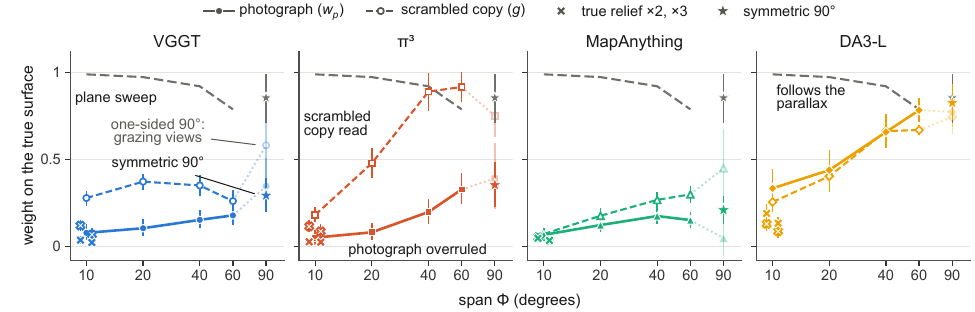}
\caption{\textbf{Depth still follows the picture at wide spans for VGGT, $\pi^3$ and MapAnything; DA3-L switches to the parallax.} New scenes (64 photographs, both orbit signs, $N=8$; photograph means with 95\% scan-cluster intervals); spans of $10^\circ$, $20^\circ$ and $40^\circ$ give about one, two and three patches of relief parallax. Solid: parallax weight $w_p$ of the projected photograph; dashed: relief gain $g$ of the projected scrambled copy, which carries the same parallax and depicts no scene; grey: plane sweep with the true cameras. Stars: the symmetric $90^\circ$ orbit; faded: the one-sided $90^\circ$ orbit, whose views graze the surface (plane sweep unstable there). Crosses: true relief $\times2$ and $\times3$ at $10^\circ$. CUT3R and all values: \cref{tab:supp-jp2}.}
\label{fig:psychometric}
\end{figure*}

The small weights for the default span may indicate an inability of these models to make use of the parallax over one patch. Increasing the span would increase the amount of parallax available, but wider spans also stress feed-forward reconstruction in general~\citep{li2026widerviews}. So we increase the one-sided span from $10^\circ$ up to $90^\circ$ in a registered study and its registered extension on the new scenes, as well as considering the corresponding symmetric $90^\circ$ span, and twice the true relief (\cref{fig:psychometric}; \cref{sec:supp-jz,sec:supp-jp2}). All show a gradual increase of the parallax weight with span, and continued strong dependence on the picture for scene depth, for VGGT, $\pi^3$ and MapAnything. At $40^\circ$ (some 3 patches of parallax) the parallax weight only reaches 0.15\nobreakdash--0.20. For the symmetric orbit, weights range 0.21\nobreakdash--0.35, with every interval below 0.5 (compared with 0.85 for the plane sweep). We disregard results for the one-sided $90^\circ$ orbit, since much of the scene would be viewed nearly tangentially. Increasing the span leads to higher weights, but increasing the parallax per se does not seem to (post hoc). If the true relief is doubled for a span of $10^\circ$, equivalent to twice the parallax from a $10^\circ$ span, the amount of predicted relief increases only marginally, so all weights decrease.

The models differ in whether they fail to pick up on this parallax or over-rule it. The models give a higher weight to a projected scrambled image, with equal parallax but no meaningful content, than to the photograph at $40^\circ$ span (registered case). This is also true, less convincingly in the case of VGGT, for $60^\circ$ and $90^\circ$ span, in the second registered experiment. For $\pi^3$ the difference increases by 0.56 between $10^\circ$ and $40^\circ$ span, where the relief gain of the projected copy reaches 0.89 while the photograph's weight stays at 0.20. So $\pi^3$ picks up this degree of parallax, but prefers the photograph's content. For VGGT the benefit stays constant, with no large increase for either paint as span increases. For MapAnything the difference is small, of order the standard deviation of its noise. However, when given the true cameras, its weight on the parallax at $40^\circ$ increases from 0.18 to 0.46; hence it appears to be partially held back by the camera estimates (\cref{sec:supp-jz}). Only DA3-L follows the parallax at wide spans, with a weight of 0.78 at $60^\circ$. Its fitted weight would exceed 0.5 at 2.7 [1.7, 4.5] patches of relief parallax, compared with values well beyond the range tried, or no such value, for VGGT, $\pi^3$, MapAnything and CUT3R (\cref{sec:supp-jp2}).

\begin{takeaway}
\textbf{Takeaway.} Accuracy on natural scenes cannot reveal which cue a model uses; cue weights measured on conflicts can, and all ten feed-forward models we test weight the picture far above the parallax.
\end{takeaway}

\section{The conflict also moves the cameras}
\label{sec:camera}\label{sec:ames}

\subsection{Camera errors under conflict}
\label{sec:camera-errors}
\definecolor{regpass}{HTML}{E6E6E3}%
\newcommand{\TABCAMERASCAP}{\textbf{The conflict moves the cameras of all seven feed-forward models.} Camera set ($\Phi=10^\circ$; 32 photographs from 13 scans). TE: translation error on the matched consistent and the conflict world (degrees); HI: their difference, the hijack index [95\% scan-cluster interval]. Rot.: predicted over true relative rotation under conflict, photograph means (consistent worlds: $0.90$\nobreakdash--$1.00$). $\Delta e_\text{cc}$: increase in the Sim(3)-aligned camera-centre error, in units of the rig size (\cref{sec:supp-validity}; every interval above zero). Shaded \cmark: registered test passed; it was run for VGGT, $\pi^3$ and MapAnything (\cref{tab:ledger}).}
\newcommand{\TABCAMERAS}{%
\begin{tabular}{@{}lcccc@{}}
\toprule
Method & TE: consistent $\to$ conflict & HI [95\% CI] & Rot. & $\Delta e_\text{cc}$ \\
\midrule
\multicolumn{5}{@{}l}{\textcolor{cREF}{\emph{Feed-forward ($N=8$)}}} \\
\mVGGT\ VGGT & $6.5 \to 62.6$ & \cellcolor{regpass}$56^\circ$ [49, 62]\,\cmark & 0.31 & 0.35 \\
\mVGGT\ VGGT-$\Omega$ (416) & $2.3 \to 53.8$ & $51^\circ$ [44, 58] & 0.32 & 0.34 \\
\mPI\ $\pi^3$ & $9.2 \to 50.5$ & \cellcolor{regpass}$41^\circ$ [36, 47]\,\cmark & 0.33 & 0.37 \\
\mPI\ Pi3X & $6.4 \to 50.4$ & $44^\circ$ [38, 51] & 0.34 & 0.32 \\
\mMAPA\ MapAnything & $17.7 \to 58.6$ & \cellcolor{regpass}$41^\circ$ [33, 48]\,\cmark & 0.30 & 0.21 \\
\mDA\ DA3-L & $3.9 \to 37.2$ & $33^\circ$ [29, 39] & 0.42 & 0.22 \\
CUT3R & $11.8 \to 56.5$ & $45^\circ$ [38, 51] & 0.25 & 0.23 \\
\midrule
\multicolumn{5}{@{}l}{\textcolor{cREF}{\emph{Pairwise readout ($N=2$) and optimisation back-end ($N=8$)}}} \\
MASt3R, pairwise & $13.0 \to 59.1$ & $46^\circ$ [41, 52] & 0.57 & -- \\
MASt3R sparse GA & $4.0 \to 64.3$ & $60^\circ$ [50, 71] & -- & -- \\
\bottomrule
\end{tabular}}
\begin{table}[t]
\centering\small
\caption{\TABCAMERASCAP\ Right: the world of \cref{fig:ames} from above (grey: true cameras; colours: predicted, aligned at view~0 and scaled by each model's depth).}
\label{tab:cameras}
\setlength{\tabcolsep}{3.5pt}%
\begin{minipage}[c]{0.655\linewidth}\centering\TABCAMERAS\end{minipage}\hfill
\begin{minipage}[c]{0.33\linewidth}\centering\includegraphics[width=\linewidth]{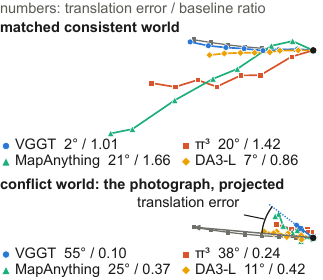}\end{minipage}
\end{table}
We find that the conflict moves the cameras. All 7 feed-forward models tested on the camera set achieve a hijack index between $33^\circ$ and $56^\circ$ (\cref{tab:cameras}), rotating insufficiently, and reducing the baseline length. Under conflict, the mean ratio of rotations is only 0.25\nobreakdash--0.42, and the baselines are only 0.27\nobreakdash--0.39 times ground truth (after rescaling according to estimated depth; see \cref{sec:supp-validity}). The standard pose metric AUC@30 (sign-folded, as in VGGT's protocol) is very poor at 0.09\nobreakdash--0.11 for VGGT, $\pi^3$ and MapAnything (\cref{sec:supp-std}). For a fixed ground-truth surface, projecting the photograph results in $5$\nobreakdash--$19^\circ$ greater error than the attached aperiodic texture for VGGT, $\pi^3$ and MapAnything in a registered test, with 95\% confidence intervals all positive for VGGT and MapAnything (\cref{sec:supp-jp}). In fact, this may be an underestimate, given their poor performance with the attached aperiodic texture. Finally, MASt3R's sparse global alignment has the greatest parallax weighting of all non-reference methods on the exam (0.70), and also the maximum hijack index, $60^\circ$ (\cref{sec:supp-backends}).

\subsection{Both pictorial cues move the cameras}
\label{sec:camera-depths}
All combinations were then tested in a registered $2\times2$ design, using new scenes: photograph and scramble $\times$ projection and attachment, on the same surfaces and cameras (\cref{sec:supp-jp}). For the registered decision rule, both effects were found, with VGGT, $\pi^3$ and MapAnything: method of application of the scramble, and a picture-specific effect for the projected photograph. Projecting the photograph increased errors by $19$\nobreakdash--$41^\circ$ compared with attaching the scramble (all post hoc comparisons). Mere projection, rather than attachment, of the scramble increases errors by $14$\nobreakdash--$29^\circ$, that is, the frontal picture surface is sufficient to displace the cameras. There is also an effect of the depicted scene (all post hoc comparisons). Comparison with SIFT matches and the essential matrix~\citep{lowe2004sift,nister2004fivepoint} gives $12$\nobreakdash--$17^\circ$ for the depicted scene, so some of this effect could be due to differences in matchability. Increasing the size of the orbit decreased, but did not eliminate, the error, and increasing the number of images had no effect (\cref{sec:supp-geometry}).

\subsection{Do the cameras follow the pictured depth?}
\label{sec:camera-rigid}
In the median, the models rotate by about as much as the pictured depth would predict. Around a fixation point, the image displacement due to relief is about the product of the focal length, the angle of rotation, and the log relief, so greater than veridical relief implies less rotation and less than veridical relief implies greater. This is the familiar depth--motion compromise inherent in recovering structure from motion~\citep{adiv1989ambiguities,koenderink1991affine,szeliski1997shape,cheong1998errors}, and it is not alleviated by small amounts of observer self-motion, even for images with shading~\citep{belhumeur1999basrelief}. On the camera set, where the pictured relief exceeds the true one, the median ratios of rotation angle are in the range 0.24 to 0.30 for VGGT, $\pi^3$ and MapAnything, similar to the range 0.25 to 0.27 expected from the rigid optimum, and lie within the registered equivalence band for VGGT and MapAnything (registration only, no pass criterion, \cref{sec:supp-geometry}). However, for individual worlds, none of the 3 models showed the expected compromise between rotation angle and depth: all failed the registered tests for the rigid prediction. Combined with each model's own depth, points of the reference view would be reprojected less well by these predicted camera displacements, than by no camera displacement ($R^2 = -0.54$ to $-0.04$, compared to no motion). For cases where the surface differs from the picture in shape rather than in the amount of relief, there is no good rigid solution to the correspondence, with translations 51 to $80^\circ$ from the optimum. The models do not simply prefer smaller motions. When new-scene photographs are projected onto surfaces with twice their log relief (\cref{fig:magnitude}d and \cref{sec:supp-je}), they keep the pictured depth, but rotate 1.33 to 1.54 times as much as correct, that is, approximately 10\% less rotation than the rigid solution at their depth. Some over-enlargement is also seen post hoc, in the absence of any contradiction.

\subsection{Where does VGGT lose the parallax?}
\label{sec:decomp-main}
VGGT loses the largest share of the available parallax in its depth output, with further losses due to its estimated cameras and its correspondences (post hoc). Only the cameras convert parallax into depth, and all models must predict these from the same images that carry the picture (cue promotion; \citealp{landy1995measurement}). Inaccurate cameras are one reason for the small weights found in \cref{sec:picture}; however, as \cref{sec:partial} shows, even good cameras do not restore the depth inside a partial picture. We therefore substituted the various components in turn, on poster and corrugation conflicts of 32 photographs (\cref{tab:decomp}). First the depth output was replaced by triangulation along VGGT's tracks, using VGGT's cameras; then the cameras were replaced by the true values, and finally VGGT's tracks by those from MASt3R. As the first of these gives rise to an overestimate of the amount of relief present ($w_p = 1.12$), we express the result of each substitution in terms of NW (\cref{sec:validity-main}). The depth output thus has $\mathrm{NW} = 0.07$, a deficit of $1.00 - 0.07 = 0.93$ compared to a plane sweep using true cameras, of which 0.54, 0.25 and 0.14 respectively are recovered by the three substitutions when made in this order. Finally, VGGT's tracks perform poorly when there is conflict: with true cameras, $w_p$ is only 0.51 [0.47, 0.55], that is, less than the registered threshold of 0.8. Their errors are systematic, with tracks displaced, on average, 0.48 [0.44, 0.52] of the distance from their correct location in the image towards their location under VGGT's own mis-estimated cameras (registered and passed). There is no corresponding offset for MASt3R matches at these image locations. Depth of the scene as depicted in the picture can be recovered from all layers with a linear probe, to some extent also for ground-truth depth, but only later (descriptive, \cref{sec:supp-decomp}).

\begin{takeaway}
\textbf{Takeaway.} Evaluate pose also on scenes that contain pictures, and read it together with the depth inside them: a conflicting picture moves the cameras as well as the depth.
\end{takeaway}

\section{A consistent surround protects the cameras but not the depth}
\label{sec:partial}

\begin{figure*}[t]
\centering
\includegraphics[width=\textwidth]{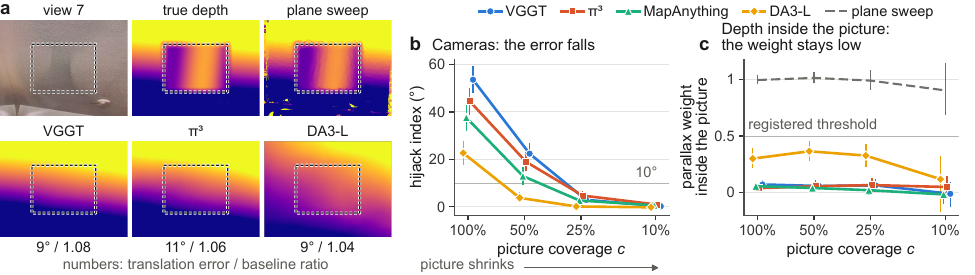}
\caption{\textbf{A consistent surround protects the cameras but not the depth.} Conflict only inside a centred rectangle covering a fraction $c$ of the image, counted to the middle of its blended border (at $c=0.25$ the pure-conflict core covers $0.17$ of the image; new scenes, 64 photographs, $\Phi=10^\circ$, $N=8$; 95\% scan-cluster intervals). (a)~One photograph at $c=0.25$ (view brightened; dashed: the rectangle), depth on one log scale: the plane sweep finds the inserted surface, the models' depth hardly shows it. (b)~Hijack index; grey line: $10^\circ$, at which $c^\ast$ of \cref{tab:supp-jy} is read off. (c)~Parallax weight inside the rectangle; grey line: $w_p=0.5$, the threshold of the registered depth test (\cref{sec:supp-jy}); grey dashed: plane sweep with the true cameras.}
\label{fig:coverage}
\end{figure*}

Real pictures usually cover only part of a scene. If this surrounding scene is extended coherently right up to the edge of the picture, so there is no apparent discontinuity, this is sufficient to protect the cameras, while the depth inside the picture still follows the picture. This was true both for $10^\circ$ and $40^\circ$ (approximately 3 patches of parallax), with the only exception being DA3-L at $40^\circ$. All experiments are on the 64 new-scene photographs (\cref{sec:app-partial}), unless otherwise stated.

\paragraph{Coverage.}
For each image we project its photograph onto its own depth, except over a central rectangular region of area $c$ times total image area, where the unrelated surface replaces that depth (\cref{fig:coverage}). The depths are smoothly interpolated over some width around the boundary of this rectangle. As the whole reference image is the true undistorted photograph, there is no obvious boundary. Reducing the size of the picture to 1/4 image area reduces the hijack indices to about $3^\circ$ to $5^\circ$ for VGGT, $\pi^3$ and MapAnything. If we use an incoherent surrounding scene, also indistinguishable at the boundary, the original large camera errors return (tested on 16 photographs). So coherence of surrounding scene is important. Within the picture area the parallax weight stays at 0.02 to 0.07 (similar to values found for the corresponding pixels in a full-frame picture), with picture weights of 0.82 to 0.92, although the cameras are close to those of the matched consistent world.

\paragraph{More parallax.}
For a span of $40^\circ$, all the cameras in the partial picture will be relatively close to the corresponding ones from the matched consistent world, that is, with hijack index 2.4 to $5.7^\circ$. Nevertheless, VGGT, $\pi^3$ and MapAnything assign a low weight, 0.07 to 0.12, to the parallax within the picture. Only DA3-L assigns a high weight to this parallax ($w_p = 0.70$). Contrary to our registered prediction, protecting the cameras does not increase the weight: for these regions, the full-frame picture, with much larger displacements of the cameras, is assigned weights from 0.12 to 0.19 (\cref{sec:supp-jy2}). So the accuracy of the cameras is not what keeps the weights low.

\paragraph{Shading and lateral motion.}
Adding appropriate shading to the painted surface fails to increase the weight on parallax in a full-frame conflict ($w_p = 0.05$ to 0.09). For a partial picture with appropriate shading, viewed under a lateral camera translation that induces an equivalent parallax, there was virtually no effect on the cameras (hijack index $2^\circ$ or less), but the depth inside it still followed the picture, with a parallax weight of at most 0.15 (\cref{sec:supp-jy,sec:supp-jy2}).

\begin{takeaway}
\textbf{Takeaway.} Accurate cameras do not guarantee correct depth inside a picture; that depth has to be scored on its own.
\end{takeaway}

\section{The effect reproduces on printed paper}
\label{sec:realworld}\label{sec:physical}

\subsection{The printed exam}
\begin{figure}[t]
\captionsetup{justification=raggedright}%
\begin{minipage}[t]{0.485\linewidth}\vspace{0pt}\centering
\includegraphics[width=\linewidth]{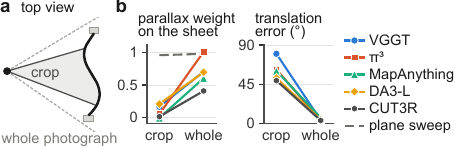}
\caption{\textbf{Given the whole photograph, depth and cameras recover} (12 sheets, \cref{tab:phys}).}
\label{fig:recovery}
\end{minipage}\hfill
\begin{minipage}[t]{0.485\linewidth}\vspace{0pt}\centering
\includegraphics[width=\linewidth]{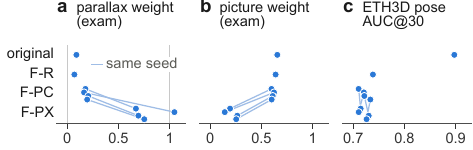}
\caption{\textbf{Decorrelation shifts VGGT's cue weights; every diet, the realistic \mbox{F-R} included, costs ETH3D pose accuracy.} Dots: seeds.}
\label{fig:diets}
\end{minipage}
\end{figure}

To see if depth still follows a picture printed on paper and imaged by a mobile camera with normal indoor lighting, we created a real version of this test (\cref{fig:teaser}; \cref{fig:rig} draws the rig). As in the rendered version, 12 new-scene photographs were warped with respect to the reference image, so all would appear unperturbed in that view. These were printed onto A4 size paper and bent between two rigid supports into one period of a pinned elastica (about $\pm27$\,mm deep, 273\,mm from the camera). In all, 25 sheets were used, comprising the 12 photographs, 6 projected scrambled copies, 6 attached scrambled copies, and 1 blank sheet to record the shading. Each was imaged in turn with a mobile phone mounted on an arm, through 0 to 40 degrees in 16 views (406 photographs, with six repeated shots). Fiducials printed in the margins of each print and fixed to the rig allowed bundle adjustment to recover the cameras and the bend of the paper. The remaining views could then be predicted from the fitted surface to within 0.1\nobreakdash--0.4 pixels (plane: up to 13 pixels). The models do not receive the raw phone images. Instead, the images are re-projected by rotation only to face the bent paper normally, and cropped to the boundaries of the printed region (the \emph{crop} input), excluding nearly all of the rest of the paper and background (\cref{fig:recovery}; \cref{sec:supp-phys}). All experiments were registered prior to taking images (\cref{sec:supp-phys}).

\subsection{On paper, depth again follows the picture}
\begin{table}[t]
\centering\small
\definecolor{regpass}{HTML}{E6E6E3}%
\setlength{\tabcolsep}{4pt}%
\newcommand{\ok}[1]{\cellcolor{regpass}#1\,\cmark}%
\newcommand{\notok}[1]{#1\,\textcolor{cREF}{\xmark}}%
\caption{\textbf{On crops of the printed sheets, depth follows the picture; given the whole photograph, depth and cameras recover.} Phone photographs, $\Phi=10^\circ$, $N=8$; 12 printed photographs and 6 pairs of scrambled copies; 95\% sheet-cluster intervals.}
\label{tab:phys}
\begin{tabular*}{\linewidth}{@{\extracolsep{\fill}}lcccccccc@{}}
\toprule
 & \multicolumn{4}{c}{Crop of the sheet} & \multicolumn{2}{c}{Scrambled copies} & \multicolumn{2}{c}{Whole photograph} \\
\cmidrule(lr){2-5}\cmidrule(lr){6-7}\cmidrule(l){8-9}
Method & $w_p$ [95\% CI] & $w_m$ & TE & twin & $\Delta$TE & $\Delta g$ & $w_p$ & TE \\
\textcolor{cREF}{\emph{Reg.}} & \textcolor{cREF}{H1} & \textcolor{cREF}{--} & \textcolor{cREF}{--} & \textcolor{cREF}{P} & \textcolor{cREF}{H2} & \textcolor{cREF}{H3} & \textcolor{cREF}{H4} & \textcolor{cREF}{H4} \\
\midrule
Plane sweep (true cameras) & 0.96 [0.88, 1.04] & $-$0.01 & -- & 0.95 & -- & -- & 0.98 & -- \\
\mVGGT\ VGGT & \ok{0.16 [$-$0.10, 0.53]} & 0.95 & $80^\circ$ & $-$0.05 & \ok{$65^\circ$} & \ok{1.23} & \notok{0.71} & $4^\circ$ \\
\mPI\ $\pi^3$ & \ok{0.05 [$-$0.31, 0.42]} & 0.99 & $62^\circ$ & $-$0.06 & \ok{$29^\circ$} & \ok{2.08} & \notok{1.01} & $4^\circ$ \\
\mMAPA\ MapAnything & \ok{$-$0.01 [$-$0.21, 0.19]} & 0.80 & $60^\circ$ & $-$0.12 & $23^\circ$ & \ok{0.95} & \notok{0.61} & $7^\circ$ \\
\mDA\ DA3-L & 0.21 [$-$0.23, 0.72] & 0.71 & $52^\circ$ & $-$0.10 & $42^\circ$ & 0.39 & 0.70 & $4^\circ$ \\
CUT3R & 0.01 [$-$0.20, 0.18] & 0.80 & $49^\circ$ & 0.14 & $43^\circ$ & 0.30 & 0.41 & $4^\circ$ \\
\bottomrule
\end{tabular*}

\smallskip
\begin{minipage}{\linewidth}\footnotesize
TE: translation error. twin: $w_p$ on the digital twins (P: post hoc). $\Delta$TE: TE of the printed photograph minus that of an attached scrambled copy; $\Delta g$: relief gain of the attached minus the projected copy; both paired over the six sheets with copies. $w_m$ intervals: VGGT [0.80, 1.08], $\pi^3$ [0.87, 1.10], MapAnything [0.65, 0.94]; test intervals: \cref{sec:supp-phys}. Reg.: registered tests (\cref{tab:ledger-b}), each requiring two of VGGT, $\pi^3$ and MapAnything. Shaded \cmark: passed ($w_p<0.5$ with upper bound $<0.6$ and below the sweep; differences above zero). \xmark: H4 (lower whole-photograph error with $w_p$ still below $0.5$) failed for all three, because the depth recovered. DA3-L and CUT3R: descriptive.
\end{minipage}
\end{table}
With the true cameras, the plane sweep gives the parallax on the printed photographs a weight of 0.96 [0.88, 1.04], and so passes the registered validity check. We find that VGGT, $\pi^3$ and MapAnything follow the picture instead. They give the parallax a weight of $-0.01$ to 0.16 and the picture 0.80 to 0.99 (\cref{tab:phys}); see \cref{fig:teaser}d for their reconstructions of the photographed room. The printed photograph also moves their cameras: translation errors are $60$\nobreakdash--$80^\circ$ on all 12 sheets and, on the 6 sheets with scrambled copies, $23$\nobreakdash--$65^\circ$ higher than for the corresponding scramble affixed to an equally shaped sheet, viewed from the same camera locations. Their rotations are 0.15\nobreakdash--0.23 times as great as ground truth. All three respond to the relief of the sheet if it is apparent in the image: relief gain increases by 0.95\nobreakdash--2.08 with the scramble affixed to the sheet rather than projected. All registered tests on these crops were satisfied under the rule of at least 2 models out of 3 (\cref{tab:phys}): weight and relief for all 3 models, and the camera test for VGGT and $\pi^3$. Digital twins, rendering the sheets afterwards from the measured surfaces and cameras, give the same result (post hoc). Across sheets, the correlation between parallax weight (relief gain) for the twins and the phone images is 0.66\nobreakdash--0.93 (0.88\nobreakdash--0.99), so the rendered exam carries over to printed paper (\cref{tab:phys,tab:supp-phys-all}).

\subsection{Given the whole photograph, depth and cameras recover}
\label{sec:frame}
Given the whole phone photograph, the three models also recover the depth, contrary to our registered prediction that only the cameras would recover (\cref{sec:supp-phys}). This includes information about the edges and print border of the sheet, the supports, and much of the surrounding scene (\cref{fig:recovery}). Translation error decreases dramatically, to $4$\nobreakdash--$7^\circ$ from $60$\nobreakdash--$80^\circ$ for VGGT, $\pi^3$ and MapAnything. All three models estimate a fairly high parallax weight, 0.61\nobreakdash--1.01, on the sheet (\cref{tab:phys}) and picture weights close to zero, 0.00\nobreakdash--0.05 (\cref{tab:supp-phys-all}); corresponding values for DA3-L and CUT3R are 0.70 and 0.41, respectively, again with 0.01 weight on the picture. A post hoc control tests the print border by blanking it. This contains several markers and so provides texture from which the curvature may be inferred. Removing it has little effect on VGGT and $\pi^3$, which continue to assign weight 0.00 to the picture and have less than $7^\circ$ translation error, although VGGT's parallax weight decreases (0.71 to 0.53). For MapAnything there is something of a relapse, with picture weight 0.20 and $24^\circ$ translation error. So the edge of the sheet plus surrounding scene is enough information for these two models. Merely adding an edge was not sufficient to elicit depth on our synthetic images: adding a dark band along the border of each shaded partial picture of \cref{sec:partial} resulted in weight no greater than 0.15 over the interior region for all three models (\cref{sec:supp-jy}). We read the recovery as the effect of a visible frame, a picture seen as an object among its surroundings (post hoc). A sharp bounding contour will tend to reduce the apparent depth of the scene represented to an observer~\citep{eby1995flattening}; conversely, the apparent depth of the scene depicted in a picture is increased if the observer views the picture with one eye through a small aperture so as to exclude the frame~\citep{koenderink1994paradoxical,vishwanath2013seeing}. The models too are misled by pictures extending to the limits of the visible field or running into the surrounding scene (our crops, posters that continue the background) or covering the whole vault of a fake dome (\cref{sec:wild}).

\subsection{Pictures in the wild}
\label{sec:wild}
All scenes in CraftedTrap are rectified stereo images. They are 10 of the 26 scenes in the public release of MonoTrap~\citep{bartolomei2025stereoanywhere}, taken using 5 different arrangements, all including one or more posters as part of the scene background. Nine of the ten feed-forward models are fooled to a substantial degree (illusion error 0.26\nobreakdash--0.46, even given two images), compared with 0.03\nobreakdash--0.09 for DA3-L, MASt3R and DUSt3R (post hoc results in \cref{sec:supp-realillusions}). The models are also fooled by baroque fake domes, that is, with a dome depicted across a shallow, more-or-less flat vault (\cref{fig:dome}). On 19 painted ceilings, all 7 feed-forward models we test reconstruct some relief specific to each picture for all 8 fake domes (mean 1.7\% of viewing distance), but none on average for the remaining 11 ceilings (post hoc results in \cref{sec:supp-ceilings}), although the registered test on VGGT alone failed. We find that the painting also moves the cameras: for the 12 ceilings with a depicted dome (out of 28 in this experiment), the ratio of rotations is reduced on average by 0.25, compared with a randomly scrambled version of each image; there is no such effect for ceilings depicting open sky (\cref{sec:supp-realcam}).

Not every real picture misleads the models. In particular, for printed pictures and TV screen replays in the real image test sets of 3D Visual Illusion~\citep{yao2025illusion}, single-view VGGT performs as well as two-view RAFT-Stereo~\citep{lipson2021raft} in the illusion area (0.018 and 0.016, see \cref{sec:supp-realillusions}). There is therefore no information from errors on these pictures about which cue a model uses. However, 3D Visual Illusion finds much larger errors for VGGT than for RAFT-Stereo on all their real images (AbsRel 0.13 compared with 0.04), including inpainting illusions, and suggests a strong reliance on monocular cues by VGGT. Here we use the publicly available images, without inpainting illusions, align the scale per image, and report log-depth error, providing only one image to VGGT.

\begin{takeaway}
\textbf{Takeaway.} Test pictures that fill the camera's view or blend into their surroundings: in the printed exam, depth and cameras recovered once the whole photograph was given.
\end{takeaway}

\section{Training data can change the cue weights}
\label{sec:why}

As discussed in \cref{sec:intro}, naturally-occurring data will not resolve how the model should trade off the picture against parallax information. Its behaviour will therefore be determined to some extent by inductive biases, and a picture-dominant shortcut may persist~\citep{geirhos2020shortcut}. We wish to see if training data removing any correlation between picture and 3D structure would alter the cue weights. To this end, we fine-tune all components of VGGT, using the same basic procedure but various \emph{diets}, that is, training mixtures of three streams. All include some number of views from Hypersim~\citep{roberts2021hypersim}, and real images, regressing to the unmodified network's outputs. In addition they comprise: more views from these scenes, rendered realistically (\mbox{F-R}); and photographs painted from the reference view, as in the exam, either with their correct structure (\mbox{F-PC}) or with structure sampled from other scenes (\mbox{F-PX}). The latter two diets thus differ only in picture-structure correspondence, making \mbox{F-PC} the matched control for \mbox{F-PX}. None of the DIODE images was seen by the network in any of these training sets, so the exam and the camera set are held out. \cref{tab:diets} reports the second of two training rounds, which added FOV variation after the first round had failed two of its three primary tests (\cref{tab:ledger-b}). Full details of the procedure and further results are given in \cref{sec:supp-recipe,sec:supp-diets,sec:supp-jf4,sec:supp-jf5}.

We find that decorrelation shifts VGGT's weight from the picture toward the parallax (\cref{fig:diets}). Averaging over 4 seeds, \mbox{F-PX} has 0.61 more parallax weight [0.34, 0.92; bootstrapped over seeds and all scans] than \mbox{F-PC} on the exam. The difference is positive in all 4 seeds, and the picture weight falls in every condition we test (\cref{tab:seeds-shift}). Approximately half the effect is exaggerated relief: after normalising each model's parallax weight by its relief gain on consistent worlds, there is still 0.30 more weight [CI $>0$] for \mbox{F-PX} than \mbox{F-PC}. This effect also occurs for shaded paint, and when there is a conflict over one quarter of the frame. Since this exam was used at least in part to devise the procedure, and paint is projected from the reference view, as in the painted training worlds, some of the effect may simply be sensitivity to projected paint. There is no clear effect on half-cylinders (CI contains zero), which are novel surfaces, not seen in training or other exam worlds.

The effect carries over to real posters: decorrelation consistently reduces the illusion error on the CraftedTrap scenes of MonoTrap, for all seeds (\cref{sec:supp-jf5}). On the printed sheets of \cref{sec:realworld} (post hoc), \mbox{F-PX} gives the photographs a picture weight of 0.24 against 0.76 under \mbox{F-PC} (difference $-0.51$ [$-0.66$, $-0.35$]), and the mean translation error is reduced by $23^\circ$ ([$-42$, $-8$]). The corresponding values for parallax weight are 0.71 for \mbox{F-PX} and 0.08 for \mbox{F-PC} (difference 0.63 [$-0.09$, 1.19]). These differences are all in the same direction for all seeds (\cref{tab:supp-phys-ft}). All diets, including \mbox{F-R}, substantially reduce the hijack index on the camera set, to between $22^\circ$ and $34^\circ$ (from $56^\circ$), at some cost in pose accuracy on ETH3D~\citep{schops2017eth3d}. This degradation is therefore probably a consequence of other aspects of our training regime. However, decorrelation further increases the depth error on ETH3D by 22\% relative to \mbox{F-PC}. Registered tests of decorrelation's camera effects failed: a greater reduction of hijack index compared to \mbox{F-PC} (seed 1), independence of estimated cameras and depth map, and recovery of true camera rotation for real fake domes (\cref{sec:supp-geometry,sec:supp-diets,sec:supp-jf5}).

Thus, how the training images pair pictures with 3D geometry is enough to shift VGGT's cue weights. The degree of bias due to textures in response to shape-texture conflict for standard 2D classification tasks has also been shown to be strongly determined by choice of training images and augmentations~\citep{hermann2020origins}.

\begin{takeaway}
\textbf{Takeaway.} Decorrelating pictures from geometry in training data can shift cue weights toward the parallax, as it did for VGGT in every seed. With our recipe every diet, the realistic one included, cost ETH3D pose accuracy.
\end{takeaway}

\section{Discussion}
\label{sec:discussion}

\paragraph{What the exam reveals.}
The parallax weight and the hijack index measure how a model resolves a conflict between cues, which accuracy on natural data cannot show (\cref{sec:intro}). It might generally be advantageous to place more weight on the picture cue for naturally occurring images, but the exam demonstrates the consequences when this prior is inappropriate. The apparent depth will be contaminated to some degree wherever there is a picture occupying all or most of the image, or merging into its surroundings, whether rendered or a photograph of a print. Cameras will similarly be affected, unless a consistent surround protects them.

\paragraph{Advice for evaluators and model builders.}
\phantomsection\label{sec:advice}
Evaluators would therefore be well advised to report the various cue weights, not just accuracy, and the depth inside pictures, screens and posters, as well as estimated pose (\cref{sec:partial}), since, as noted above, a consistent surround may result in good camera estimates despite a spurious picture depth. A proportion of test cases should contain pictures occupying all or most of the image or continuing their background, and all results reported with reference to whether pictures are surrounded by visible scene (\cref{sec:frame}). Explicit optimisation back-ends, MASt3R's sparse global alignment and VGGT's bundle adjustment, follow the true vault of an extreme but real example, that is, a painted fake dome (\cref{fig:dome}). Nevertheless, on the camera set they give inverted depths for between 10 and 12 out of 64 conflict worlds (\cref{sec:supp-backends}). For those developing models, the association between pictures and other geometry in the training set can be used to change the relative weights (\cref{sec:why}).

\paragraph{Human observers.}
Human observers who walk past a reverspective, a relief painted with reversed perspective, accept the apparent painted depth, seeing the object turn as they move~\citep{papathomas2008artpieces,rogers2010reverspectives}. All three systems, VGGT, $\pi^3$ and MapAnything, also accepted the apparent depth when shown rendered reverspectives, but reduced the amount of rotation rather than reversing it (a registered test outside the primary tests, passed for all three, \cref{sec:supp-geometry}). In \cref{sec:app-human}, we compare human and model behaviour in the case of conflicting cues to slant from surface texture and disparity~\citep{knill2003texture}.

\paragraph{Scope and limitations.}
\phantomsection\label{sec:limitations}
In the rendered and printed exams, the pictures are all DIODE photographs and the true surfaces are smooth and fairly flat; accordingly, the cue weights estimated here apply only to the discrepancy between such a picture and a surface of this kind. The printed exam uses bent paper, one phone and twelve photographs, and so addresses only the question of whether the rendered effect would be found on paper; it does not survey other types of physical picture. On the methodological side, we have modified only the fine-tuning regime and data for VGGT, using a procedure developed on the exam. We have made no alteration to its pre-training data, so the conclusion we would draw from \cref{sec:why} is merely that appropriate training data may alter the cue weights used by VGGT. We also have no estimate of the proportion of views of real objects and scenes that would give an image lacking a clear contour around the region, so our conclusions apply only to the properties of such images, with no inference as to their frequency in any test population. Finally, the exam measures cue use rather than accuracy, and its ranking of the systems does not predict their performance on real illusion data. Neither of 2 registered predictions of such performance was borne out (\cref{sec:supp-realillusions}), and all registered tests, passed or not, are reported (\cref{sec:app-ledger}).

\subsubsection*{Broader Impact Statement}
\pdfbookmark[1]{Broader Impact Statement}{broader-impact}
\label{sec:broader}
Appropriate views of these pictures may induce incorrect depths and cameras for many current feed-forward 3D reconstruction models, and so may trick, for example, robotic systems, augmented reality displays, or automatic maps. As the pictures require no optimisation, any number of simple anamorphic photographs could be printed; and posters extending the scene into the surrounding region fooled all feed-forward models tested except DA3-L (post hoc, \cref{sec:wild}). The test therefore provides a convenient measure of susceptibility to such pictures. Views that include the picture's edges and immediate surrounds, a consistent extension of the scene around the picture (for the cameras), and decorrelated training sets all reduced the effect (\cref{sec:partial,sec:frame,sec:why}). However, training on uncorrelated data degraded the overall depth performance (ETH3D), and, although the optimisation methods gave reasonable results in at least one demanding case, they could also give an inverted depth (\cref{sec:advice}). We will release the exam, so that the weights of different cues and the size of camera errors can be measured before deployment. There were no human subjects in these experiments. All human results referred to are published.

\pdfbookmark[1]{References}{references}%

\appendix
\raggedbottom%
\counterwithin{figure}{section}%
\counterwithin{table}{section}
\section{Registration, claims and audits}
\label{sec:app-registration}

\subsection*{How to read the appendix}
\label{sec:supp-howto}
The appendix follows the order of the main text.
\Cref{sec:app-registration} states how the studies were registered and checked, and lists every claim with its registered tests.
\Cref{sec:app-measurement} gives the stimuli, models and measures.
\Cref{sec:app-depth,sec:app-cameras,sec:app-partial,sec:app-physical,sec:app-real,sec:app-backends,sec:app-training,sec:app-human} each report one group of studies with their design, registered tests and outcomes, full results and robustness checks.
\Cref{sec:app-repro} covers the released exam, compute, licences and model versions.
\Cref{tab:app-contents} lists the appendix sections, and \cref{tab:app-nav} maps each part of the main text to the appendix sections, registered tests and tables behind it.
A small table set inside a paragraph without a number belongs to that paragraph.

\par\medskip\noindent\begin{minipage}{\linewidth}\centering\footnotesize
\renewcommand{\arraystretch}{1.06}
\captionof{table}{\textbf{Contents of the appendix.}}
\label{tab:app-contents}
\begin{tabular}{@{}>{\raggedright\arraybackslash}p{1.85in}>{\raggedright\arraybackslash}p{4.0in}r@{}}
\toprule
Appendix & Sections & Page \\
\midrule
\ref{sec:app-registration}\enspace Registration, claims and audits & \ref{sec:supp-registration} registration and internal audits; \ref{sec:supp-claims} claims and their registered tests; \ref{sec:app-ledger} ledger of the 80 primary tests; \ref{sec:supp-ids} list of studies & \pageref{sec:app-registration} \\
\ref{sec:app-measurement}\enspace Stimuli, models and measurement & \ref{sec:supp-impl} implementation and per-model inference, including MapAnything's official loader; \ref{sec:supp-validity} measurement validity; \ref{sec:supp-std} standard pose and point metrics, normalised weights; \ref{sec:supp-stereo} stereo and MVS networks & \pageref{sec:app-measurement} \\
\ref{sec:app-depth}\enspace Depth follows the picture: full results & \ref{sec:supp-main} cue weights and camera errors of every method; \ref{sec:supp-pa} conflict-magnitude sweep; \ref{sec:supp-jn} normative weights; \ref{sec:supp-jz} parallax span; \ref{sec:supp-jp2} parallax psychometrics; \ref{sec:supp-jt} projection, local cues and composition & \pageref{sec:app-depth} \\
\ref{sec:app-cameras}\enspace Camera errors: full results & \ref{sec:supp-jp} new scenes and focal length; \ref{sec:supp-decomp} VGGT's parallax deficit; \ref{sec:supp-geometry} geometry of the camera errors, painted reverspectives; \ref{sec:supp-je} a conflict that demands a larger camera; \ref{sec:supp-jc} the other views and a self-check & \pageref{sec:app-cameras} \\
\ref{sec:app-partial}\enspace Partial pictures & \ref{sec:supp-jy} coverage, shading and trajectory, with the earlier panel studies; \ref{sec:supp-jy2} larger spans and other placements & \pageref{sec:app-partial} \\
\ref{sec:app-physical}\enspace The printed exam & \ref{sec:supp-phys} design, measurement and results & \pageref{sec:app-physical} \\
\ref{sec:app-real}\enspace Real pictures & \ref{sec:supp-realillusions} real illusions and posters; \ref{sec:supp-ceilings} painted ceilings, data and licences; \ref{sec:supp-realcam} camera errors on real paintings and a detector; \ref{sec:supp-commons} anamorphic street art on Wikimedia Commons & \pageref{sec:app-real} \\
\ref{sec:app-backends}\enspace Optimisation back-ends & \ref{sec:supp-backends} full results & \pageref{sec:app-backends} \\
\ref{sec:app-training}\enspace Training-data intervention & \ref{sec:supp-recipe} fine-tuning recipe; \ref{sec:supp-diets} full results; \ref{sec:supp-jf4} four seeds and shifted tests; \ref{sec:supp-jf5} transfer to real pictures & \pageref{sec:app-training} \\
\ref{sec:app-human}\enspace Comparison with human data & \ref{sec:supp-slant} slant cue conflict; \ref{sec:supp-gradient} disparity-gradient limit & \pageref{sec:app-human} \\
\ref{sec:app-repro}\enspace Reproducibility, compute and licences & \ref{sec:app-repro-use} using the released exam; \ref{sec:app-zip} supplementary material; \ref{sec:app-compute} compute; \ref{sec:app-licences} licences and attribution; \ref{sec:app-versions} model versions & \pageref{sec:app-repro} \\
\bottomrule
\end{tabular}
\end{minipage}\par\medskip

\par\medskip\noindent\begin{minipage}{\linewidth}\centering\footnotesize
\renewcommand{\arraystretch}{1.06}
\captionof{table}{\textbf{From the main text to the appendix.} For each part of the main text: the appendix sections that give its full results, the studies of the ledger (\cref{tab:ledger,tab:ledger-b}) whose primary tests it rests on, with test IDs where the ledger has them, and the tables and figures to look at.}
\label{tab:app-nav}
\begin{tabular}{@{}>{\raggedright\arraybackslash}p{1.55in}>{\raggedright\arraybackslash}p{0.95in}>{\raggedright\arraybackslash}p{1.9in}>{\raggedright\arraybackslash}p{1.55in}@{}}
\toprule
Main text & Appendix & Registered tests (ledger) & Tables and figures \\
\midrule
\ref{sec:exam-stimuli}\enspace Stimuli & \ref{sec:supp-impl} & -- & \cref{tab:sets,tab:supp-relief} \\
\ref{sec:exam-weights}\enspace Cue weights and their validity & \ref{sec:supp-validity}, \ref{sec:supp-std} & Measurement validity & \cref{tab:supp-tau,tab:supp-std-nw} \\
\ref{sec:exam-cameras}\enspace Camera metrics and conflict size & \ref{sec:supp-impl}, \ref{sec:supp-std} & -- & \cref{tab:supp-std} \\
\ref{sec:exam-models}\enspace Models and references & \ref{sec:supp-impl}, \ref{sec:supp-stereo}, \ref{sec:app-versions} & Stereo and MVS & \cref{tab:supp-models,tab:app-versions} \\
\ref{sec:claims-main}\enspace Registration, statistics and claims & \ref{sec:supp-registration}--\ref{sec:supp-ids} & all 80 & \cref{tab:claims-main,tab:claims} \\
\addlinespace[2pt]
\ref{sec:full-conflict}\enspace Full conflicts & \ref{sec:supp-main}, \ref{sec:supp-stereo} & Exam; Stereo and MVS & \cref{fig:forest,tab:main} \\
\ref{sec:two-depths}\enspace The frontal picture surface and the depicted scene & \ref{sec:supp-jt}, \ref{sec:supp-jz} & Decomposition (C1, C2); Parallax span (Z2, Z3) & \cref{fig:ames,tab:supp-jt} \\
\ref{sec:small-conflict}\enspace Small conflicts (paragraph) & \ref{sec:supp-pa}, \ref{sec:supp-jn} & Magnitude; Normative weights (N1, N2); Own reliability (O1) & \cref{fig:magnitude,tab:supp-pa} \\
\ref{sec:psychometric-main}\enspace Is the parallax missed or overruled? & \ref{sec:supp-jp2}, \ref{sec:supp-jz} & Psychometrics (P1, P2) & \cref{fig:psychometric,tab:supp-jp2} \\
\addlinespace[2pt]
\ref{sec:camera-errors}\enspace Camera errors under conflict & \ref{sec:supp-std}, \ref{sec:supp-jp}, \ref{sec:supp-backends} & Camera errors; Hygiene & \cref{tab:cameras,tab:supp-std} \\
\ref{sec:camera-depths}\enspace Both pictorial cues move the cameras & \ref{sec:supp-jp} & Camera errors, new scenes & -- \\
\ref{sec:camera-rigid}\enspace Do the cameras follow the pictured depth? & \ref{sec:supp-geometry}, \ref{sec:supp-je} & Camera-error geometry; its confirmation; Camera enlargement & -- \\
\ref{sec:decomp-main}\enspace Where does VGGT lose the parallax? & \ref{sec:supp-decomp} & Camera errors (VGGT's own tracks) & \cref{tab:decomp} \\
\addlinespace[2pt]
\ref{sec:partial}\enspace A consistent surround protects the cameras but not the depth & \ref{sec:supp-jy}, \ref{sec:supp-jy2} & Coverage (Y1, Y2); Span and placement (Y5, Y6); Panels I, II & \cref{fig:coverage,tab:supp-jy,tab:supp-jy2} \\
\ref{sec:realworld}\enspace The printed exam; the whole photograph & \ref{sec:supp-phys} & Printed exam (V0, H1--H4) & \cref{fig:recovery,fig:rig,tab:phys,tab:supp-phys-all} \\
\ref{sec:wild}\enspace Pictures in the wild & \ref{sec:supp-realillusions}--\ref{sec:supp-realcam} & 3DVI-Real; walls and ceilings; fake domes; real camera errors & \cref{fig:dome} \\
\ref{sec:why}\enspace Training data & \ref{sec:supp-recipe}--\ref{sec:supp-jf5} & Interventions I--III (F1, F2); real pictures (T1, T2) & \cref{fig:diets,tab:diets,tab:supp-phys-ft} \\
\ref{sec:discussion}\enspace Discussion & \ref{sec:supp-backends}, \ref{sec:supp-geometry}, \ref{sec:supp-slant}, \ref{sec:supp-realillusions} & Back-ends; Slant vs.\ humans & \cref{tab:backends,tab:supp-slant} \\
Appendix only & \ref{sec:supp-jc}, \ref{sec:supp-commons}, \ref{sec:supp-gradient} & Self-check; gradient law (R1--R3) & -- \\
\bottomrule
\end{tabular}
\end{minipage}\par\medskip

\subsection{Registration and audits}
\label{sec:supp-registration}\label{sec:supp-ledger}
\paragraph{Registration.}
Every study was registered internally: its hypotheses, decision rule, thresholds, stimuli, sample, statistics and noise floors were recorded in an append-only log for that study before the outputs they govern existed.
Three early studies (the magnitude sweep and two panel studies) were registered in a shared project log rather than in their own, and one revision of a panel study was written after its first model jobs had run.
Nineteen studies and fifteen audits recorded a SHA-256 hash of the registration text at the time, and the descriptive standard-metrics study recorded one of its analysis plan.
The logs and hashes are internal records and are not released with the paper.
The hashes are self-recorded, without a third-party timestamp.
Primary tests are the conjuncts of a decision rule that could fail when it was registered (both disjuncts for the one disjunctive rule, \cref{sec:supp-jt}).
Of the 80 primary tests, 49 passed (\cref{tab:ledger,tab:ledger-b}).
Tests registered outside a decision rule are secondary, as are the checks and controls that the audits registered.
Results specified after a study's outputs existed are post hoc and enter no decision.
As in \cref{sec:claims-main}, we label them ``post hoc'' and label the two registered controls that ran after their study had closed ``late control''.

\paragraph{Audits.}
Seventeen audits re-analysed eighteen studies, working from each study's log, code and saved outputs.
Every audit recomputed the decision statistics with separately written code and re-ran a random quarter or more of the units through the official loaders.
These were internal checks rather than independent external audits.
As finally applied, no audit's criteria refuted a decision.
The three audit findings that bear on whether a decision holds as registered are reported with their studies (\cref{sec:supp-jz,sec:supp-jp2,sec:supp-jt}), as are the other audit qualifications.
The audits read each study's log and code, and usually its results, before registering their own refutation criteria and, mostly, tests of alternative explanations.
They therefore test reproducibility and robustness but are not blind re-analyses.
The study sections summarise each audit by what it recomputed or re-ran and whether that matched, and report its tests of alternative explanations with the other robustness checks.

\paragraph{Deviations.}
Deviations after registration were recorded for every study: changes of a registered element, operational changes that leave the registered definitions unchanged, and corrected times, numbers or wording.
Where a change of a registered element bears on a reported result, the study section states it (\eg, \cref{sec:supp-pa,sec:supp-impl,sec:supp-jz,sec:supp-jy2}).
\Cref{tab:ledger,tab:ledger-b} list every primary test with its literal outcome, and the study sections summarise the operational and audit details.
The printed exam (\cref{sec:supp-phys}) was registered last, and its section gives the registration and its amendment.

\subsection{Claims and their registered tests}
\label{sec:supp-claims}
\Cref{tab:claims-main} groups the claims of the main text by section, with the primary tests of each group.

\begin{table}[t]
\centering\footnotesize
\setlength{\tabcolsep}{4pt}%
\renewcommand{\arraystretch}{1.04}%
\newcommand{\rr}{\raggedright\arraybackslash}%
\newcommand{\sub}{\hangindent=1em\hangafter=0\relax}%
\newcommand{\grp}[1]{\multicolumn{4}{@{}l}{\textcolor{cREF}{\emph{#1}}}\\}%
\caption{\textbf{Claims, evidence and registered tests.} Of the 80 primary tests, 49 passed. Claims of the main text; \cref{tab:claims} (\cref{sec:app-registration}) lists every claim, including the painted ceilings and the claims made only in the appendix. \cmark/\xmark: registered test passed/failed as literally registered, one mark per test; $^a$outcome also recomputed with separately written code in an internal re-analysis; $^b$statistic, mask and aggregation corrected on the reference before any model output; $^c$second round (the first round failed two of its three primary tests, \cref{tab:ledger-b}). Post hoc: specified after the outputs existed; late control: registered, but run after its study had closed; neither enters a decision. Each group heading counts the primary tests of its block of the ledger (\cref{tab:ledger,tab:ledger-b}); the remaining seven compare the models with human data (six passed; \cref{sec:app-human}). The marks in a row are the tests behind that row and do not add up to the heading's count.}
\label{tab:claims-main}
\begin{tabular}{@{}>{\rr}p{3.08in}>{\rr}p{0.64in}l>{\rr}p{1.84in}@{}}
\toprule
Claim & Evidence & Registered & Post hoc or late \\
\midrule
\grp{Depth follows the picture (\cref{sec:picture}): 13 of 17 primary tests passed}
Depth follows the picture: posters (6/6) & \mbox{\cref{fig:forest},} \mbox{\cref{tab:main}} & \cmark\,\cmark & all ten models below the plane sweep (post hoc) \\
\sub also with the model's own single-view depth as regressor (9/10) & \cref{sec:validity-main} & \cmark$^a$ & \\
\sub $w_p$ rises with the span (registered extension) & \cref{fig:psychometric} & \cmark$^a$ & \\
Projection vs.\ scene: attaching raises $w_p$; blocks raise it & \cref{fig:ames} & \cmark$^a$\,\xmark$^a$ & late controls (\cref{tab:claims}) \\
The weight falls with the conflict$^b$; also with the true cameras & \cref{fig:magnitude} & \cmark\,\xmark & \\
\midrule
\grp{The conflict also moves the cameras (\cref{sec:camera}): 5 of 9 passed}
Camera errors rise; picture-specific; by projection alone & \cref{tab:cameras} & \cmark\,\cmark$^a$\,\cmark$^a$ & \\
Camera set: rigid rotation per world; rotation--relief product kept & \cref{sec:camera} & \xmark\,\xmark & median in the registered band for two of three models (no pass rule) \\
Translation departs from the rigid optimum; a wider span lowers the error & \cref{sec:camera} & \cmark\,\cmark & \\
\midrule
\grp{A consistent surround protects the cameras but not the depth (\cref{sec:partial}): 6 of 9 passed}
A consistent surround protects the cameras but not the depth & \cref{fig:coverage} & \cmark$^a$\,\cmark$^a$ & \\
\midrule
\grp{The effect reproduces on printed paper (\cref{sec:realworld}): 13 of 20 passed}
On paper: sweep valid; depth follows the printed picture & \cref{tab:phys} & \cmark\,\cmark & twins agree with the phone (post hoc) \\
\sub the printed picture moves the cameras; an attached copy gains relief & \cref{tab:phys} & \cmark\,\cmark & \\
\sub whole photograph: cameras recover, depth stays with the picture & \cref{sec:frame} & \xmark & the outline and the surround suffice for VGGT and $\pi^3$ (post hoc) \\
Fake domes shrink the cameras & \cref{sec:wild} & \cmark$^a$ & \\
\midrule
\grp{Training data can change the cue weights (\cref{sec:why}): 6 of 18 passed}
Depth learns to discount the picture$^c$; posters & \cref{tab:diets} & \cmark\,\cmark & on the printed sheets, picture weight lower in every seed (post hoc) \\
\sub four seeds; shaded and partial conflicts (not cylinders) & \cref{sec:why} & \cmark$^a$\,\cmark$^a$ & \\
\sub keeps pose accuracy & \cref{tab:diets} & \xmark & \\
\bottomrule
\end{tabular}
\end{table}

\Cref{tab:claims} maps each claim of the main text, and each claim that only this appendix makes, to its registered tests, passed or failed.
\Cref{tab:ledger,tab:ledger-b} list all 80 primary tests (49 passed) with their literal outcomes, and \cref{tab:supp-ids} lists the studies.
\emph{Marks.} $^a$The outcome was also recomputed with separately written code in an internal re-analysis (\cref{sec:supp-registration}).
Post hoc: specified after the outputs existed; such results enter no decision.
Late control: the registered reading of a control that the decomposition study's audit registered and that was run and analysed after the other results were known (\cref{sec:supp-jt}); these are not primary tests.
Secondary: registered outside the decision rule.
$^b$Also true of a picture-blind plane sweep.
$^\ast$Statistic, mask and aggregation corrected on the reference before any model output (\cref{sec:supp-pa}).
$^r$Second round; the first round failed two of its three primary tests (\cref{tab:ledger-b}).
$^\P$Three works, all in the predicted direction.
\emph{Row notes.} Painted ceilings: relief versus scrambled copies ($\ge$5 of 7 models; VGGT alone).
Real posters, four seeds; fake-dome cameras vs.\ sky: CraftedTrap, and the cameras on real fake domes relative to open-sky ceilings, over the four seeds of the intervention (\cref{sec:supp-jf5}).
About 3 patches ($40^\circ$) and in a corner: a quarter-frame picture at $\Phi=40^\circ$ and one in an image corner at $10^\circ$.
Protection raises $w_p$; still protects at $40^\circ$: the registered prediction that a protected camera raises the weight on the same pixels, and the surround's protection of the camera at $40^\circ$ (\cref{sec:supp-jy2}).
Product: the bas-relief product of rotation and relief.
Back-end flags: not blind to earlier relief measurements.
The rows of the psychometric and decomposition studies are detailed in \cref{sec:supp-jp2,sec:supp-jt}, and the claims made only in this appendix in \cref{sec:supp-jt,sec:supp-je,sec:supp-geometry,sec:supp-realcam,sec:supp-jy,sec:supp-realillusions}.
This appendix also reports a self-check, a slant conflict with human data and a disparity-gradient law whose registered prediction test failed (\cref{sec:supp-jc,sec:supp-slant,sec:supp-gradient}).

\begin{table}[!tp]
\centering\footnotesize
\setlength{\tabcolsep}{4.5pt}
\caption{\textbf{Claims and their registered tests.} Sec.: section of the main text; S: a claim made in this appendix only. \cmark/\xmark: test passed/failed as literally registered; --: no registered test; dir.: in the predicted direction. Marks $a$, $b$, $\ast$, $r$, $\P$ and the row notes: \cref{sec:supp-claims}. All 80 primary tests: \cref{tab:ledger,tab:ledger-b}.}
\label{tab:claims}
\begin{tabular}{@{}>{\raggedright\arraybackslash}p{12.2cm}c@{\hspace{6pt}}l@{}}
\toprule
Claim & Sec. & Test \\
\midrule
Depth follows the picture: posters (6/6); ten below sweep (post hoc) & \ref{sec:picture} & \cmark\,\cmark \\
\quad also with own single-view depth (9/10) & \ref{sec:exam} & \cmark$^a$ \\
\quad also at about 3 patches; scrambled copy freed more & \ref{sec:picture} & \cmark$^a$\,\cmark$^a$ \\
\quad $w_p$ rises with span (registered extension) & \ref{sec:picture} & \cmark$^a$ \\
\quad $w_p<0.5$ at $90^\circ$ (degenerate; not interpreted) & \ref{sec:picture} & \cmark$^a$ \\
\quad secondary: copy freed more at $60$, $90^\circ$ & \ref{sec:picture} & \cmark$^a$ \\
\quad secondary: $2\times$ input & S & \xmark$^a$ \\
\quad secondary: hijack index falls with span & \ref{sec:camera} & \cmark \\
Projection vs.\ scene: attaching raises $w_p$; blocks raise it & \ref{sec:picture} & \cmark$^a$\,\xmark$^a$ \\
\quad secondary: both at $40^\circ$; triplanar attachment & S & \cmark$^a$\,\xmark$^a$\,\cmark$^a$ \\
\quad secondary: blocks below projected copy; hijack index lowered & \ref{sec:picture} & \cmark$^a$\,\cmark$^a$ \\
\quad checks: attached copy gains relief; sweep unaffected & \ref{sec:picture} & \cmark$^a$\,\cmark$^a$ \\
\quad late control: C1 sharpness-matched; mostly from the reference view; other views add & \ref{sec:picture} & \cmark\,\cmark\,\cmark \\
\quad late control: seams hold blocks down; seam-free blocks raise $w_p$ & \ref{sec:picture} & \cmark\,\cmark \\
\quad late control: sweep equally usable with a stricter matcher & S & \xmark \\
Extra views used without conflict & \ref{sec:exam} & \cmark$^a$ \\
Stereo follows parallax; priors lower it by 0.2 & \ref{sec:picture} & \cmark\,\xmark \\
Weight falls with conflict$^\ast$; also with true cameras & \ref{sec:picture} & \cmark\,\xmark \\
Reliability-weighted observers inconclusive: own reliability, $<\!w^\ast{-}0.2$ large & \ref{sec:picture} & \xmark \\
\quad own cameras (fragile): $\ge\!w^\ast/2$ small, $<\!w^\ast{-}0.2$ large & \ref{sec:picture} & \cmark$^a$\,\cmark$^a$ \\
Camera errors rise; picture-specific; by projection alone & \ref{sec:camera} & \cmark\,\cmark$^a$\,\cmark$^a$ \\
\quad with the surface held fixed (lower bound; $\pi^3$ n.s.) & \ref{sec:camera} & \cmark$^a$ \\
Camera set: rigid rotation per world; product kept & \ref{sec:camera} & \xmark\,\xmark \\
Deeper relief: rotation grows & \ref{sec:camera} & \cmark$^a$ \\
\quad bas-relief product kept & S & \cmark \\
Translation departs from optimum; wider span helps & \ref{sec:camera} & \cmark\,\cmark \\
A consistent surround protects the cameras but not the depth & \ref{sec:partial} & \cmark$^a$\,\cmark$^a$ \\
\quad secondary: shading does not restore the depth; camera errors also under lateral motion & \ref{sec:partial}, S & \cmark$^a$\,\cmark$^a$ \\
\quad also at about 3 patches ($40^\circ$) and in a corner & \ref{sec:partial} & \cmark$^a$\,\cmark$^a$ \\
\quad secondary: protection raises $w_p$; still protects at $40^\circ$ & \ref{sec:partial} & \xmark$^a$\,\cmark$^a$ \\
\quad earlier panels: VGGT's $w_p$ rises in a small panel but not with one view & S & \cmark\,\cmark \\
On paper: sweep valid; depth follows the printed picture & \ref{sec:realworld} & \cmark\,\cmark \\
\quad printed picture moves the cameras; attached copy gains relief & \ref{sec:realworld} & \cmark\,\cmark \\
\quad whole photograph: cameras recover, depth stays with the picture & \ref{sec:realworld} & \xmark \\
\quad post hoc: twins agree with the phone; outline and surround suffice (VGGT, $\pi^3$) & \ref{sec:realworld} & -- \\
Painted ceilings: relief$^b$; VGGT alone; new fake domes$^\P$ & \ref{sec:realworld} & \cmark\,\xmark\,dir. \\
Fake domes shrink the cameras & \ref{sec:realworld} & \cmark$^a$ \\
\quad back-end flags them (not blind) & S & \cmark \\
Exam rank predicts real illusions; secondary: 3DVI errors & \ref{sec:discussion} & \xmark\,\xmark \\
GA beats pairwise & S & \xmark \\
Depth learns to discount the picture$^r$; posters & \ref{sec:why} & \cmark\,\cmark \\
\quad four seeds; shaded, partial conflicts (not cylinders) & \ref{sec:why} & \cmark$^a$\,\cmark$^a$ \\
\quad real posters, four seeds; fake-dome cameras vs.\ sky & \ref{sec:why} & \cmark\,\xmark \\
\quad extra hijack-index cut; camera decoupled from depth & \ref{sec:why}, S & \xmark\,\xmark \\
\quad keeps pose accuracy & \ref{sec:why} & \xmark \\
\quad post hoc: on the printed sheets, picture weight lower in every seed & \ref{sec:why} & -- \\
\bottomrule
\end{tabular}
\end{table}

\subsection{Ledger of the primary registered tests}
\label{sec:app-ledger}
\Cref{tab:ledger,tab:ledger-b} list every primary test: one conjunct of a study's registered decision rule that could fail when it was registered (both disjuncts for the decomposition study), with its literal outcome.
Of the 80 primary tests, 49 passed.
Triples are VGGT, $\pi^3$ and MapAnything unless named, and intervals (95\% cluster bootstrap) are given where a section does not report them.
Where a study has an appendix section, that section gives the full criteria of its tests (interval bounds, Benjamini--Hochberg (BH) families, \citealp{benjamini1995fdr}).
MapAnything's outcomes are those of the registered runs; its official-loader re-run changed no decision (\cref{sec:supp-mapa}).
$^\ast$After the correction of statistic, mask and aggregation on the reference before any model output (\cref{sec:supp-pa}).
$^\P$Three works; with three clusters the bootstrap reduces to ``all three positive'' and the exact sign-flip $p\ge0.125$ (directional).
$^\S$One of the two passing models passes only with the steepest slant included.
Not counted: two conjuncts settled at registration (the exam's data availability; the hygiene study's reprojection criterion), the magnitude study's prediction outside its rule (failed), the MapAnything re-run (a coverage rule, no hypothesis test) and the descriptive standard-metrics study (an analysis plan, no test).
The random-dot and head-only fine-tuning studies are not cited by the main text.
\providecommand{\LCh}[1]{\multicolumn{5}{@{}l}{\textcolor{cREF}{\emph{#1}}}\\}

\begin{table}[!tp]
\centering\scriptsize
\setlength{\tabcolsep}{3pt}
\caption{\textbf{Ledger of the primary registered tests (part 1 of 2).} One row per primary test, with its literal outcome; 80 tests, 49 passed (part 2: \cref{tab:ledger-b}). Triples are VGGT, $\pi^3$, MapAnything unless named. Sec.: main-text section, appendix section or table. Conventions and the tests not counted: \cref{sec:app-ledger}.}
\renewcommand{\arraystretch}{0.94}
\begin{tabular}{@{}>{\raggedright\arraybackslash}p{2.25cm}>{\raggedright\arraybackslash}p{5.85cm}>{\raggedright\arraybackslash}p{6.35cm}c@{\hspace{3pt}}c@{}}
\toprule
Study & Primary test (registered) & Outcome & & Sec. \\
\midrule
\LCh{Depth follows the picture (main text \cref{sec:picture})}
Exam & Posters: $w_p<0.5$ for $\ge$3 of 6 models; plane sweep $\ge0.8$ & 6/6 ($0.03$--$0.15$); sweep $1.00$ & \cmark & Tab.~\ref{tab:main} \\
 & Exam rank predicts real stereo gain ($\rho\ge0.5$, 12 models) & $\rho=0.035$ & \xmark & \ref{sec:supp-realillusions} \\
Measurement validity & Own single-view depth as regressor: $w_p'<0.20$, $\ge$7 of 10 & 9/10 (DA3-L $0.201$) & \cmark & \ref{sec:supp-validity} \\
 & Extra views raise the relief gain (attached copy) by $>0.20$, $\ge$5 of 7 & 7/7 ($0.27$--$0.84$) & \cmark & \ref{sec:supp-validity} \\
Hygiene & Geometry-matched hijack index $>0$ for $\ge$2 of 3 & VGGT $19.0^\circ$ [11.9, 26.4], MapAnything $11.1^\circ$ [1.6, 20.8]; $\pi^3$ $5.0^\circ$ n.s. & \cmark & \ref{sec:supp-jp} \\
Stereo and MVS & RAFT-Stereo (SceneFlow) $w_p\ge0.80$, CI$_\text{lo}>0.60$ & $0.99$ [0.99, 1.00] & \cmark & \ref{sec:supp-stereo} \\
 & $\ge$2 of 4 monocular-prior networks $\ge0.20$ below RAFT-Stereo & 0/4 ($+0.00$, $-0.15$, $-0.04$, $-0.08$) & \xmark & \ref{sec:supp-stereo} \\
Magnitude & $w_p(0.1)-w_p(1)>0$ for $\ge$2 of 3$^\ast$ & $+0.30$ [0.16, 0.46], $+0.35$ [0.20, 0.75], $+0.13$ [$-0.06$, 0.36] & \cmark & \ref{sec:supp-pa} \\
Normative weights & N1: $w_p(0.1)-\tfrac12w^\ast>0$ for $\ge$2 of 4 & $\pi^3$ $0.25$, DA3-L $0.34$; VGGT $0.14$, MapAnything $0.04$ & \cmark & \ref{sec:supp-jn} \\
 & N2: $w^\ast-w_p(1)>0.2$ for $\ge$3 of 4 & $0.37$, $0.26$, $0.222$; DA3-L $0.04$ & \cmark & \ref{sec:supp-jn} \\
Own reliability & O1: own-reliability optimum $-\,w_p(1)>0.2$ for $\ge$2 of 3 & VGGT $0.248$; $\pi^3$ $0.133$, MapAnything $0.125$ & \xmark & \ref{sec:supp-jn} \\
Parallax span & Z2: photograph at $40^\circ$, $w_p<0.5$, $\ge$2 of 3 & $0.15$, $0.20$, $0.18$ & \cmark & \ref{sec:supp-jz} \\
 & Z3: projected copy follows the surface more than the photograph & $0.20$, $0.69$, $0.09$ & \cmark & \ref{sec:supp-jz} \\
Psychometrics & P1: $w_p$ rises with $\log_2$ parallax (spans, relief) & $0.067$, $0.090$, $0.035$ per octave & \cmark & \ref{sec:supp-jp2} \\
 & P2: photograph at one-sided $90^\circ$, $w_p<0.5$ & $0.347$, $0.391$, $0.048$ (152 of 240 worlds) & \cmark & \ref{sec:supp-jp2} \\
Decomposition & C1: attaching the photograph raises $w_p$ by $>0.05$ & $0.402$, $0.400$, $0.315$ & \cmark & \ref{sec:supp-jt} \\
 & C2: 32-px blocks raise $w_p$ by $>0.05$ & $0.076$, $0.018$, $-0.025$ & \xmark & \ref{sec:supp-jt} \\
\midrule
\LCh{The conflict also moves the cameras (main text \cref{sec:camera})}
Camera errors & Hijack index CI$_\text{lo}>0$ for each of 3 & $56.1^\circ$ [50.8, 61.1], $41.3^\circ$ [35.9, 47.3], $38.4^\circ$ [30.1, 46.7] & \cmark & Tab.~\ref{tab:main} \\
 & VGGT's own tracks with GT cameras: $w_p\ge0.8$ & $0.513$ & \xmark & \ref{sec:supp-decomp} \\
Camera errors, new scenes & Anchoring $Q>0$ for $\ge$2 of 3 & $25.5^\circ$, $28.6^\circ$, $14.1^\circ$ & \cmark & \ref{sec:supp-jp} \\
 & Picture-specific double difference $>0$, VGGT and $\ge$2 of 3 & $47.5^\circ$, $31.0^\circ$, $38.2^\circ$ & \cmark & \ref{sec:supp-jp} \\
Camera-error geometry & Rotation $\times$ relief conserved & slopes $-0.66$, $-0.13$, $-0.25$; $|\ln P|$ $0.61$, $0.52$, $0.61$ & \xmark & \ref{sec:supp-geometry} \\
 & Amount of motion matched better than the rigid optimum & $D_A$ 0/3; $D_C$ $0.32$, $0.39$, $0.32$ & \xmark & \ref{sec:supp-geometry} \\
Camera-error geometry, confirmation & Rotation agrees with the rigid optimum per world ($<\ln1.3$) & $0.476$, $0.392$, $0.364$ & \xmark & \ref{sec:supp-geometry} \\
 & Translation departs from the optimum's ($>45^\circ$) & $79.7^\circ$, $67.4^\circ$, $51.3^\circ$ & \cmark & \ref{sec:supp-geometry} \\
Camera enlargement & At $2\times$ relief, rotation grows beyond attached texture & E1a / E1b: $0.41$ / $0.17$, $0.36$ / $0.08$, $0.51$ / $0.14$ & \cmark & \ref{sec:supp-je} \\
\midrule
\LCh{A consistent surround protects the cameras but not the depth (main text \cref{sec:partial})}
Panels I & Context anchoring inside the panel (VGGT) & $+0.087$ [$-0.33$, 0.22] & \xmark & \ref{sec:supp-pe2} \\
 & Camera error not a planar degeneracy ($\ge$2 of 3) & VGGT $+9.0^\circ$ [$-1.3$, 19.1], $\pi^3$ $-34.3^\circ$, MapAnything $-15.0^\circ$ & \xmark & \ref{sec:supp-pe2} \\
 & Framed local poster, $N=2$: VGGT error $>2\times$ sweep & $-0.535$ & \xmark & \ref{sec:supp-pe2} \\
Panels II & VGGT: $w_p$ rises inside a small panel ($f=0.1$ vs.\ 1) & $+0.29$ [0.04, 0.57] & \cmark & \ref{sec:supp-pe2} \\
 & \ldots\ but not with one view ($w_p<0.1$) & $0.004$ & \cmark & \ref{sec:supp-pe2} \\
Coverage & Y1: consistent surround cuts the hijack index by $>10^\circ$ & $-50.6^\circ$, $-39.8^\circ$, $-34.9^\circ$ & \cmark & \ref{sec:supp-jy} \\
 & Y2: inside the region $w_p<0.5$ ($c=0.25$) & $0.064$, $0.067$, $0.022$ & \cmark & \ref{sec:supp-jy} \\
Span and placement & Y5: the same at $40^\circ$ (54 photographs) & $0.085$, $0.124$, $0.067$ & \cmark & \ref{sec:supp-jy2} \\
 & Y6: the same in an image corner (61 photographs) & $0.036$, $0.039$, $-0.009$ & \cmark & \ref{sec:supp-jy2} \\
\bottomrule
\end{tabular}
\label{tab:ledger}
\end{table}

\begin{table}[!tp]
\centering\scriptsize
\setlength{\tabcolsep}{3pt}
\caption{\textbf{Ledger of the primary registered tests (part 2 of 2;} part 1: \cref{tab:ledger}\textbf{).} Marks $\P$ and $\S$ and the tests not counted: \cref{sec:app-ledger}.}
\renewcommand{\arraystretch}{0.94}
\begin{tabular}{@{}>{\raggedright\arraybackslash}p{2.25cm}>{\raggedright\arraybackslash}p{5.85cm}>{\raggedright\arraybackslash}p{6.35cm}c@{\hspace{3pt}}c@{}}
\toprule
Study & Primary test (registered) & Outcome & & Sec. \\
\midrule
\LCh{The effect reproduces on printed paper; pictures in the wild (main text \cref{sec:realworld})}
Printed exam & V0: plane sweep $w_p\ge0.8$ on the printed photographs ($10^\circ$) & $0.96$ [0.88, 1.04] & \cmark & \ref{sec:supp-phys} \\
 & H1: $w_p<0.5$, bound $<0.6$, below the sweep, $\ge$2 of 3 & $0.16$, $0.05$, $-0.01$; 3/3 & \cmark & \ref{sec:supp-phys} \\
 & H2: printed photograph's translation error above the attached copy's, $\ge$2 of 3 & $65.5^\circ$, $28.8^\circ$, $22.9^\circ$ (n.s.); 2/3 & \cmark & \ref{sec:supp-phys} \\
 & H3: attached copy's relief gain above the projected copy's, $\ge$2 of 3 & $1.23$, $2.08$, $0.95$; 3/3 & \cmark & \ref{sec:supp-phys} \\
 & H4: whole photograph lowers the error and keeps $w_p<0.5$, $\ge$2 of 3 & error $-76$, $-58$, $-53^\circ$; $w_p$ $0.71$, $1.01$, $0.61$; 0/3 & \xmark & \ref{sec:supp-phys} \\
3DVI-Real & Class contrast $C_\text{conf}>0$ & $0.220$ [0.164, 0.272] & \cmark & \ref{sec:supp-realillusions} \\
 & Random-dot fine-tune lowers the illusion error, non-inferior outside & $\Delta S=+0.0043$ [0.0009, 0.0085] & \xmark & \ref{sec:supp-diets} \\
Walls, ceilings & VGGT relief ($N=8$) above the plane sweep's & $-0.0160$ [$-0.0324$, $-0.0018$] & \xmark & \ref{sec:supp-realillusions} \\
 & High minus low stereo-gain classes $>0$ & $-0.0038$ [$-0.0114$, 0.0021] & \xmark & \ref{sec:supp-realillusions} \\
Ceilings, held out & VGGT relief above MASt3R GA; $\ge$7 of 10 models above GA & $+0.0083$ [0.0015, 0.0159]; 10/10 & \cmark & \ref{sec:supp-ceilings} \\
 & VGGT camera-baseline ratio $<0$ & $-0.672$ [$-1.098$, $-0.352$] (5 works) & \cmark & \ref{sec:supp-ceilings} \\
Ceilings, 19 works & VGGT alone: real minus phase-randomised relief $>0$ & $+0.0076$ [$-0.0039$, 0.0183] & \xmark & \ref{sec:supp-ceilings} \\
 & $\ge$5 of 7 feed-forward models positive & 7/7 & \cmark & \ref{sec:supp-ceilings} \\
Fake domes, new works & Feed-forward mean $I_\text{pic}>0$ (3 works) & $+0.0199$ [0.0045, 0.0450] & \cmark$^\P$ & \ref{sec:supp-ceilings} \\
 & $\ge$5 of 7 models positive, $\ge$4 with BH $q\le0.05$ & 7/7, 7/7 & \cmark$^\P$ & \ref{sec:supp-ceilings} \\
Real camera errors & Fake domes: translation error rises & $+14.4^\circ$ & \cmark & \ref{sec:supp-realcam} \\
 & Fake domes: rotation ratio shrinks & $-0.249$ & \cmark & \ref{sec:supp-realcam} \\
Self-check & Own warp error separates conflict worlds (AUC $\ge0.80$) & $0.935$, $0.830$; $0.814$ (lower bound missed) & \cmark & \ref{sec:supp-jc} \\
Back-ends & MASt3R GA above averaged pairs and $\ge0.6$ & $+0.27$ [$-0.03$, 0.56]; $0.43$ & \xmark & \ref{sec:supp-backends} \\
 & VGGT tracks with classical cameras on posters $\ge0.6$, CI$_\text{lo}>0.4$ & $1.05$ [0.35, 1.73] & \xmark & \ref{sec:supp-backends} \\
\midrule
\LCh{Training data can change the cue weights (main text \cref{sec:why})}
Random-dot fine-tuning & Random-dot model $\ge0.6$ and its control $<0.3$ & $0.877$; control $0.308$ & \xmark & \ref{sec:supp-diets} \\
 & Natural textures not worse by $>0.02$; ETH3D depth within the noise floor & $+0.0075>0.0032$ & \xmark & \ref{sec:supp-diets} \\
 & Beats original and control on a real benchmark & all four contrasts reversed & \xmark & \ref{sec:supp-diets} \\
Head-only fine-tuning & Random-dot head $\ge0.6$ and its control $<0.3$ & $0.170$ & \xmark & \ref{sec:supp-diets} \\
 & Natural textures not worse by $>0.02$; ETH3D depth within the margin & $+0.00478>0.00069$ & \xmark & \ref{sec:supp-diets} \\
 & Held-out corrugations: $\ge0.2$ over original and control & $-0.319$, $-0.355$ & \xmark & \ref{sec:supp-diets} \\
Intervention I & F-PX $-$ F-PC $\ge0.2$; F-PC and F-R raise $w_p$ over the original by $<0.1$ & $+0.267$ [0.145, 0.394]; F-PC $0.1014$ (\xmark), F-R $-0.014$ & \xmark & \ref{sec:supp-diets} \\
 & Strong real conflicts: $S$(F-PX) $<$ $S$(F-PC) & $-0.144$ [$-0.242$, $-0.059$] & \cmark & \ref{sec:supp-diets} \\
 & F-PX non-inferior to F-PC: ETH3D depth, ETH3D pose, 3DVI planarity & \xmark, \xmark, \cmark & \xmark & \ref{sec:supp-diets} \\
Intervention II & ETH3D focal ratio of F-R and F-PX in $[0.95, 1.05]$ & $1.182$, $1.220$ & \xmark & \ref{sec:supp-diets} \\
 & Held-out F-PX $-$ F-PC $\ge0.2$, both seeds & $+0.493$, $+0.883$ & \cmark & \ref{sec:supp-diets} \\
 & Held-out hijack index: F-PX $-$ F-PC $<0$ & $-1.35^\circ$ [$-6.02$, 2.44] & \xmark & \ref{sec:supp-diets} \\
 & Non-inferior to original: ETH3D depth, pose; TUM depth, pose & \xmark, \xmark, \xmark, \cmark & \xmark & \ref{sec:supp-diets} \\
 & CraftedTrap: $S$(F-PX) $-$ $S$(F-PC) $<0$ & $-0.221$ [$-0.335$, $-0.113$] & \cmark & \ref{sec:supp-diets} \\
Intervention III & F1: four seeds, $D>0.2$, every seed positive & $0.605$; seeds $0.493$, $0.883$, $0.489$, $0.557$ & \cmark & \ref{sec:supp-jf4} \\
 & F2: $D>0.1$ in $\ge$2 of 3 shifted tests & lit $0.622$, coverage $1.086$; cylinders $0.740$ fails & \cmark & \ref{sec:supp-jf4} \\
Intervention, real pictures & T1: CraftedTrap, four seeds, $D>0.05$ & $0.203$; seeds $0.221$, $0.227$, $0.225$, $0.137$ & \cmark & \ref{sec:supp-jf5} \\
 & T2: rotation ratio, fake domes beyond sky & $0.128$; seeds $-0.498$, $0.523$, $-0.112$, $0.599$ & \xmark & \ref{sec:supp-jf5} \\
\midrule
\LCh{Comparisons with human data (slant conflict: main text \cref{sec:discussion})}
Slant vs.\ humans & Slant from texture ($\ge$2 of 3) & 3/3 ($1.01$, $1.01$, $0.89$) & \cmark & \ref{sec:supp-slant} \\
 & Disparity weight $<0.5$, below humans at $\ge$3 slants & $\pi^3$ $0.375$, MapAnything $0.046$; VGGT fails & \cmark$^\S$ & \ref{sec:supp-slant} \\
Disparity-gradient law & Residual gradient monotone ($\pi^3$) & $-0.351$ & \cmark & \ref{sec:supp-gradient} \\
 & Residual gradient predicts held-out baselines best & MSE $0.247$ vs.\ $0.238$ / $0.314$ / $0.320$ & \xmark & \ref{sec:supp-gradient} \\
Gradient law, replication & R1: absolute gradient given the residual ($\pi^3$) & $-0.300$ & \cmark & \ref{sec:supp-gradient} \\
 & R2: disparity use rises with baseline, gentle slants & $+0.908$ & \cmark & \ref{sec:supp-gradient} \\
 & R3: and falls with baseline, steep slants & $-0.676$ & \cmark & \ref{sec:supp-gradient} \\
\bottomrule
\end{tabular}
\label{tab:ledger-b}
\end{table}

\clearpage%
\subsection{Studies}
\label{sec:supp-ids}

\Cref{tab:supp-ids} lists the studies behind the paper. The comments of the released code identify them by the short IDs of the last column. The checks and controls of the decomposition study's internal check that ran only after it had closed, among them the single-view and seam-free block controls, were analysed later with its registered code and are reported in \cref{sec:supp-jt}.

\begin{table}[!tp]
\centering\scriptsize
\caption{\textbf{Studies of the paper.} Sections: main text, then appendix. Checked: an internal check of the kind described in \cref{sec:supp-registration} recomputed the study's decision statistics. Code ID: the short name of the study in the comments of the released code.}
\label{tab:supp-ids}
\setlength{\tabcolsep}{2pt}
\renewcommand{\arraystretch}{1.03}
\begin{minipage}[t]{0.49\textwidth}\centering
\begin{tabular}[t]{@{}>{\raggedright\arraybackslash}p{4.30cm}>{\raggedright\arraybackslash}p{1.34cm}>{\centering\arraybackslash}p{1.06cm}>{\raggedright\arraybackslash}p{0.94cm}@{}}
\toprule
What the study tested & Sections & Checked & Code ID \\
\midrule
Exam: picture and parallax weights of the released models; exam rank vs.\ real stereo gain & \ref{sec:picture}, \ref{sec:discussion} & -- & JX \\
Measurement validity: own single-view depth as picture regressor, parallax precondition, input order, dot scale & \ref{sec:picture}, \ref{sec:camera}; \ref{sec:supp-validity} & \cmark & JQ \\
Reference and mechanism hygiene: sweep with estimated cameras, model-internal reliability, geometry-matched hijack index, per-world back-end outcomes & \ref{sec:picture}, \ref{sec:camera}; \ref{sec:supp-jp}, \ref{sec:supp-backends} & \cmark & JH2 \\
Rectified stereo and MVS networks on pairs matched to the exam & \ref{sec:picture}; \ref{sec:supp-stereo} & -- & JB2 \\
MapAnything re-run through its official loader (every experiment) & \ref{sec:picture}; \ref{sec:supp-mapa} & -- & JK \\
Descriptive standard metrics (pose, point clouds), hijack index split by inverted solutions, normalised weights, texture strata, consistency checks, training data & \ref{sec:picture}, \ref{sec:camera}; \ref{sec:supp-std} & -- & JM3 \\
Parallax span: projected photograph vs.\ projected and attached scrambled copies at $10$--$40^\circ$; confidence & \ref{sec:picture}; \ref{sec:supp-jz} & \cmark & JZ \\
Parallax psychometrics: one-sided spans to $90^\circ$, symmetric orbits, true relief $\times2$, $\times3$, doubled input resolution & \ref{sec:picture}; \ref{sec:supp-jp2} & \cmark & JP2 \\
Projection, local cues and composition: the photograph attached to the surface or scrambled in blocks; the audit's single-view and seam-free block controls, run late & \ref{sec:picture}; \ref{sec:supp-jt} & \cmark & JT \\
Conflict magnitude: morph from consistent to conflicting geometry & \ref{sec:picture}; \ref{sec:supp-pa} & -- & PA \\
Reliability-weighted (normative) parallax weight on the morph worlds & \ref{sec:picture}; \ref{sec:supp-jn} & \cmark & JN \\
Normative parallax weight from the models' own single-cue reliabilities; paired small-conflict estimator & \ref{sec:picture}; \ref{sec:supp-jn} & -- & JO \\
Camera errors; stage-wise decomposition of VGGT's parallax deficit & \ref{sec:camera}; \ref{sec:supp-decomp} & -- & JM2 \\
Camera errors on new scenes: paint $\times$ geometry $2\times2$ & \ref{sec:picture}, \ref{sec:camera}; \ref{sec:supp-jp} & \cmark & JP \\
Geometry of the camera errors: rigid optimum, reverspectives, wider spans & \ref{sec:camera}, \ref{sec:discussion}; \ref{sec:supp-geometry} & -- & JG \\
Camera-error geometry, confirmation: per-world rigid agreement, translations, fine-tuned cameras & \ref{sec:camera}, \ref{sec:why}; \ref{sec:supp-geometry} & -- & JG2 \\
A conflict that demands a larger camera (relief ratio $K$) & \ref{sec:camera}; \ref{sec:supp-je} & \cmark & JE \\
\bottomrule
\end{tabular}
\end{minipage}\hfill
\begin{minipage}[t]{0.49\textwidth}\centering
\begin{tabular}[t]{@{}>{\raggedright\arraybackslash}p{4.30cm}>{\raggedright\arraybackslash}p{1.34cm}>{\centering\arraybackslash}p{1.06cm}>{\raggedright\arraybackslash}p{0.94cm}@{}}
\toprule
What the study tested & Sections & Checked & Code ID \\
\midrule
Fine-tuning on random-dot textures, full model & \ref{sec:supp-diets} & -- & JF \\
Fine-tuning on random-dot textures, depth head only & \ref{sec:supp-diets} & -- & JH \\
Matched data intervention, first round & \ref{sec:why}; \ref{sec:supp-recipe}, \ref{sec:supp-diets} & \cmark & JF2 \\
Matched data intervention, second round (field-of-view augmentation, smoothed donors) & \ref{sec:why}; \ref{sec:supp-recipe}, \ref{sec:supp-diets} & \cmark & JF3 \\
Matched data intervention: four seeds per diet, tests with lit paint, partial coverage and cylinders & \ref{sec:why}; \ref{sec:supp-jf4} & \cmark & JF4 \\
Matched data intervention, four seeds on real pictures: CraftedTrap, painted ceilings & \ref{sec:why}; \ref{sec:supp-jf5} & -- & JF5 \\
Panels I: photograph continued on a fitted plane (run as PE2; failed by design) & \ref{sec:supp-pe2} & -- & PE \\
Panels II: foreign photograph on a panel inside a consistent scene & \ref{sec:partial}; \ref{sec:supp-pe2} & -- & PE3 \\
Coverage, shading and trajectory: conflict confined to part of a consistent scene, Lambertian shading, lateral and forward motion & \ref{sec:partial}; \ref{sec:supp-jy} & \cmark & JY \\
Partial pictures at $20^\circ$ and $40^\circ$, in a corner and at an edge; smooth shading; true cameras & \ref{sec:partial}; \ref{sec:supp-jy2} & \cmark & JY2 \\
3D Visual Illusion real test set: class contrast, exam rank vs.\ real error, fine-tuning transfer & \ref{sec:realworld}, \ref{sec:discussion} & -- & JV \\
Painted walls and three ceilings & \ref{sec:realworld}; \ref{sec:supp-ceilings}, \ref{sec:supp-backends} & -- & JW \\
Geometric back-ends on the same network outputs & \ref{sec:discussion}; \ref{sec:supp-backends} & -- & JB \\
Held-out flat painted ceilings & \ref{sec:realworld}; \ref{sec:supp-ceilings} & \cmark & JW2 \\
Nineteen ceilings: real vs.\ phase-randomised painting & \ref{sec:realworld}; \ref{sec:supp-ceilings} & -- & JW3 \\
New painted fake domes (replication) & \ref{sec:realworld}; \ref{sec:supp-ceilings} & \cmark & JD \\
Camera errors on real ceilings; CraftedTrap stereo poses; detector & \ref{sec:realworld}; \ref{sec:supp-realcam} & \cmark & JR2 \\
Printed exam: printed anamorphic sheets filmed with a phone; digital twins, margin control and fine-tuned models (post hoc) & \ref{sec:realworld}, \ref{sec:why}; \ref{sec:supp-phys} & -- & PHYS \\
Self-check from the models' own outputs & \ref{sec:supp-jc} & \cmark & JC \\
Texture--disparity slant conflict vs.\ human data & \ref{sec:discussion}; \ref{sec:supp-slant} & \cmark & JS \\
Disparity-gradient law & \ref{sec:supp-gradient} & -- & JS2 \\
Disparity-gradient law, replication & \ref{sec:supp-gradient} & -- & JS2-R \\
\bottomrule
\end{tabular}
\end{minipage}
\par\smallskip{\footnotesize Six further studies of the project are not used for any claim of the paper.\par}
\end{table}

\clearpage

\section{Stimuli, models and measurement}
\label{sec:app-measurement}
\begin{figure*}[t]
\centering
\begin{tikzpicture}[x=1in,y=1in,
  stepbox/.style={draw=black!28,fill=black!2.5,rounded corners=2pt,inner sep=3pt,anchor=north west,align=left,minimum height=0.6in,font=\scriptsize,
    execute at begin node={\hyphenpenalty=10000\exhyphenpenalty=10000}},
  arr/.style={->,>=stealth,line width=0.7pt,draw=black!55}]
\node[stepbox,text width=1.1in-6pt] (s1) at (0in,0in) {{\footnotesize\textbf{1\enspace Photograph}}\\[1pt]
  A DIODE photograph $P$ with measured depth $d_A$.};
\node[stepbox,text width=1.4in-6pt] (s2) at (1.3in,0in) {{\footnotesize\textbf{2\enspace Projected paint}}\\[1pt]
  $P$ painted ray by ray from the reference view onto an unrelated surface $B$.};
\node[stepbox,text width=1.35in-6pt] (s3) at (2.9in,0in) {{\footnotesize\textbf{3\enspace Views on an orbit}}\\[1pt]
  $N$ views over the span $\Phi$: ray-cast, or a phone filming the printed sheet.};
\node[stepbox,text width=2.05in-7pt,draw=cPIC!45,fill=cPIC!5] (s4) at (4.45in,0in) {{\footnotesize\textbf{4\enspace Readout}}\\[1pt]
  $\ln\hat d = a + w_m\ln d_A + w_p\ln d_B$,\\
  fitted to a model's depth on view~0;\\
  its cameras give the hijack index (HI).};
\draw[arr] (s1.east) -- (s2.west);
\draw[arr] (s2.east) -- (s3.west);
\draw[arr] (s3.east) -- (s4.west);
\node[anchor=north west,fill=black!6,rounded corners=2pt,inner sep=3pt,text width=6.5in-7pt,align=left,font=\scriptsize]
  at (0in,-0.6in-4pt) {\textbf{Controls with the same cameras:} the matched consistent world (the photograph painted on its own depth $d_A$, so the cues agree)\enspace$\cdot$\enspace a scrambled copy, projected or attached\enspace$\cdot$\enspace the plane sweep and rectified stereo networks, which use the parallax alone.};
\end{tikzpicture}
\caption{\textbf{The exam in four steps, and the controls rendered with the same cameras.} The readout of step~4 is \cref{eq:wp}; \cref{fig:concept} shows steps~1--3 for one world.}
\label{fig:pipeline}
\end{figure*}
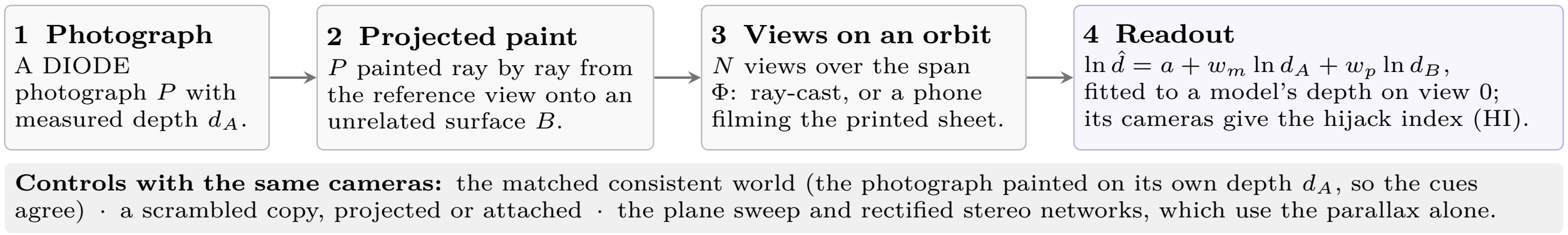

\suppressfloats[t]%
\Cref{tab:sets} lists the stimulus sets, \cref{tab:glossary} collects the terms defined in \cref{sec:exam}, and \cref{fig:pipeline} summarises the exam in four steps.

\begin{table}[t]
\centering\small
\setlength{\tabcolsep}{4pt}%
\renewcommand{\arraystretch}{1.08}%
\newcommand{\rr}{\raggedright\arraybackslash}%
\caption{\textbf{Stimulus sets.} Rendered sets use DIODE photographs with measured depth. The exam, the morph and the camera set draw on the same 20 validation scans, but only the morph and the camera set share photographs (three), and the new scenes share no scene with them. The printed set uses 12 of the new-scene photographs. $\tau$: texture threshold of the evaluated pixels (\cref{sec:exam-weights}). Real sets are scored in their illusion regions or on the painting; CraftedTrap: the CraftedTrap folder of MonoTrap (10 of its 26 scenes).}
\label{tab:sets}
\begin{tabular}{@{}>{\rr}p{1.12in}>{\rr}p{1.42in}>{\rr}p{1.62in}>{\rr}p{0.78in}>{\centering\arraybackslash}p{0.16in}>{\rr}p{0.82in}@{}}
\toprule
Set & Photographs & Surfaces & $\Phi$; $N$ & $\tau$ & Used in \\
\midrule
\multicolumn{6}{@{}l}{\textcolor{cREF}{\emph{Rendered}}} \\
Exam & 32 DIODE validation, 17 scans & bumps, corrugation, terrain; posters & $10^\circ$ ($2.5$--$40^\circ$); 2--8 & 2 & \cref{sec:picture,sec:why} \\
Morph & 32 others, 18 scans & corrugation, terrain, morphed (\cref{eq:morph}) & $10^\circ$; 8 & 4 & \cref{sec:small-conflict} \\
Camera set & 32 others, 13 scans & posters, corrugation & $10^\circ$; 8 & 2 & \cref{tab:cameras}, \cref{sec:why} \\
New scenes & 64 DIODE training, 14 new scenes & corrugation, terrain; $K\times$ own relief; partial conflict & $10$--$90^\circ$; 8 & 2 & \cref{sec:picture,sec:camera,sec:partial} \\
\midrule
\multicolumn{6}{@{}l}{\textcolor{cREF}{\emph{Printed}}} \\
Printed exam & 12 of the new-scene photographs, printed & bent A4 paper (one elastica period), measured & $10$--$40^\circ$; 8 & 2 & \cref{fig:teaser}, \cref{tab:phys}, \cref{sec:why} \\
\midrule
\multicolumn{6}{@{}l}{\textcolor{cREF}{\emph{Real pictures}}} \\
3D Visual Illusion \citep{yao2025illusion} & 75 sequences, 427 real images (picture and replay subset), LiDAR & pictures, screen replays & 1--2 views & -- & \cref{sec:wild} \\
CraftedTrap scenes of MonoTrap \citep{bartolomei2025stereoanywhere} & 10 real scenes (five physical set-ups) & posters continuing the background & stereo pairs & -- & \cref{sec:wild,sec:why} \\
Painted ceilings & 19 works (28 for cameras), 3 new domes & COLMAP-fitted reference surfaces & 5--8 views & -- & \cref{sec:wild} \\
\bottomrule
\end{tabular}
\end{table}
\begin{table}[t]
\centering\footnotesize
\setlength{\tabcolsep}{4pt}%
\renewcommand{\arraystretch}{1.06}%
\newcommand{\rr}{\raggedright\arraybackslash}%
\caption{\textbf{Terms.} Definitions used throughout the paper (\cref{sec:exam}). See: a figure, table, equation or section that shows the term.}
\label{tab:glossary}
\begin{tabular}{@{}>{\rr}p{1.5in}>{\rr}p{4.14in}>{\rr}p{0.64in}@{}}
\toprule
Term & Definition & See \\
\midrule
World & One rendered stimulus: a painted surface seen by $N$ cameras. & \cref{fig:concept} \\
Exam, morph, camera set, new scenes & The four rendered stimulus sets. & \cref{tab:sets} \\
Depicted depth $d_A$ & The measured depth of the scene in the photograph. & \cref{fig:concept} \\
True surface $B$, depth $d_B$ & The unrelated surface the photograph is painted on; the parallax of the other views gives $d_B$, the ground truth. & \cref{fig:concept} \\
Relief & The standard deviation of log depth over the evaluated pixels of a world; in the exam the true surfaces have about a third of the picture's relief. & \cref{tab:supp-relief} \\
Picture; frontal picture surface & The paint as seen in the reference view, where it reproduces the photograph; it appears flat and frontal, because projected paint shows none of $B$'s texture gradients. & \cref{fig:concept} \\
Matched consistent world & The photograph painted on its own depth $d_A$, with the same cameras and renderer, so that the cues agree. & \cref{fig:concept} \\
Projected, attached paint & Paint anchored to the reference view ray by ray, or following the surface like an ordinary texture, so that every view shows its texture gradients. & \cref{fig:ames} \\
Scrambled copy & A phase-randomised photograph: same global amplitude spectrum, no depicted scene; projected, it has only the frontal picture surface. & \cref{fig:ames} \\
Span $\Phi$ & The angle from the reference view to the farthest view (symmetric orbit: the total angle); $10^\circ$ unless stated. & \cref{fig:psychometric} \\
Patch & The image area of one input token; at $\Phi=10^\circ$ the true relief moves points in the farthest view by about one patch. & \cref{fig:psychometric}, \cref{tab:supp-jp2} \\
$w_p$, $w_m$ & Parallax and picture weight: slopes of the predicted log depth on $\ln d_B$ and $\ln d_A$; following the parallax means $w_p\approx1$, $w_m\approx0$. & \cref{eq:wp} \\
Relief gain $g$ & For a scrambled paint, the slope of the predicted log depth on $\ln d_B$ alone ($1$: true relief; $0$: flat). & \cref{fig:ames} \\
Hijack index (HI) & The increase in translation error (the angle between predicted and true translation, averaged over views) from the matched consistent world to the conflict world. & \cref{tab:cameras} \\
Rotation ratio & Predicted over true relative rotation ($<1$: too little rotation). & \cref{tab:cameras} \\
Rigid optimum & The camera motion that best reprojects the true correspondences of the reference view, given a model's own reference depth. & \cref{sec:camera} \\
Morph $\alpha$ & The surface $\ln d_{B_\alpha}=(1-\alpha)\ln d_A+\alpha\ln d_B$: $\alpha=0$ is the matched consistent world, $\alpha=1$ a full conflict. & \cref{eq:morph} \\
Illusion error & A scale-aligned log-depth error in the illusion regions of real pictures. & \cref{sec:wild} \\
Diet & A fine-tuning data mixture; the diets share two data streams and differ in a third. & \cref{tab:diets} \\
\bottomrule
\end{tabular}
\end{table}

\subsection{Implementation details}
\label{sec:supp-impl}

\paragraph{Photographs.}
DIODE~\citep{vasiljevic2019diode} photographs are area-downsampled from $1024\times768$ to $512\times384$ (each model's own preprocessing: \cref{tab:supp-models}); $\ln d_A$ is the mean log depth of each $2\times2$ block with four valid LiDAR samples.
The exam (\cref{tab:main}) uses 32 validation photographs (24 indoor, 8 outdoor; 17 scans, all 6 scenes), the camera set 32 others (27/5; 13 scans, 5 scenes) and the morph 32 more (24/8; 18 scans, 6 scenes); only the last two share photographs (three), but all three overlap in scans (the split has 20).
The new scenes, reused by the $K$-worlds, the span and the coverage studies, comprise 64 training photographs (48/16), one per scan, from 14 scenes that no other set uses.
Selection used ground truth only: minimum fractions of valid depth, an outdoor median depth of at most 40\,m, a cap on photographs per scan and, for the camera set and the new scenes, at most $20\%$ stretched triangles in the farthest own-depth view at $\Phi=10^\circ$.

\paragraph{Surfaces.}
Coordinates are those of the reference camera ($x$ right, $y$ down, $z$ forward), in units with $Z_0=4$, where the reference view spans $3.06\times2.33$ units. The intrinsics are those we estimated for DIODE's validation images, $f_x=1336.7$ and $f_y=1321.2$\,px at $1024\times768$ (halved for our $512\times384$ renderings; fields of view $41.9^\circ\times32.4^\circ$).
Images taken at one scan station share the optical centre and differ in orientation, so each pair of them is related by a homography that depends only on the intrinsics and the rotation.
From SIFT matches~\citep{lowe2004sift} between such pairs we fitted the intrinsics jointly with each image's rotation, one scan station at a time.
The fitted rotations match the orientation labels of the images within $0.5^\circ$ for $98.7\%$ of the 1{,}335 pairs, which confirms the shared centre.
The fit converged for 18 of the 20 stations, with $f_x$ from $1336.6$ to $1338.2$\,px and $f_y$ from $1321.1$ to $1331.2$\,px; the values we use lie within $0.1$\,px of their medians.
This field of view is close to the $42.3^\circ\times32.4^\circ$ reported in the development kit's \mbox{issue tracker}~\citep{diodefovissue2024}; the kit's own $886.81$ and $927.06$\,px ($60^\circ\times45^\circ$) do not match the images.
A poster is the plane through $(0,0,Z_0)$ with slant $\mathcal U[20^\circ,35^\circ]$ and tilt $\mathcal U[0^\circ,360^\circ)$; the other families are height fields $z=Z_0+h(x,y)$:
bumps, one or two Gaussians toward the camera ($h=-a\,e^{-\|\mathbf x-\mathbf c\|^2/2\sigma^2}$, $a\sim\mathcal U[0.9,1.5]$, $\sigma\sim\mathcal U[0.5,0.9]$, $\mathbf c\sim\mathcal U[-0.9,0.9]\times\mathcal U[-0.6,0.6]$);
a corrugation $h=A\sin(2\pi\,\mathbf u_\theta^{\top}\mathbf x/\lambda+\phi)$ ($A\sim\mathcal U[0.5,0.8]$, $\lambda\sim\mathcal U[1.4,2.6]$, $\theta\sim\mathcal U[0^\circ,180^\circ)$, $\phi\sim\mathcal U[0,2\pi)$);
a terrain of six Gaussians with amplitude $\pm\mathcal U[0.4,0.8]$, $\sigma\sim\mathcal U[0.4,0.8]$ and centres in $\mathcal U[-1.8,1.8]\times\mathcal U[-1.4,1.4]$.
For every photograph and family a seeded generator draws 16 candidates and keeps the one whose reference-view $\ln d_B$ has the smallest $|r|$ with $\ln d_A$ where both exist, at least 8\,px from the border (at most $0.19$ in the exam); the orbit sign is drawn afterwards.
The morph and the $K$-worlds shift $\ln d_A$ to a median of $\ln Z_0$, then mix it with $\ln d_B$ (\cref{eq:morph}; clipped to $[-0.55,0.9]$ about $\ln Z_0$, a median $2\%$ of pixels, never evaluated) or scale it by $K$ (\cref{sec:supp-je}).
Scrambled copies add one white-noise phase field, shared by the channels, to each channel's Fourier phase (means and standard deviations restored); attached paints: \cref{sec:supp-jp}.

\begin{table}[t]
\centering\footnotesize
\setlength{\tabcolsep}{4pt}
\begin{tabular*}{0.75\linewidth}{@{\extracolsep{\fill}}llccc@{}}
\toprule
Set & Surface & SD of $\ln d_A$ & SD of $\ln d_B$ & ratio \\
\midrule
Exam (\cref{tab:main}) & poster & 0.28 & 0.10 & 0.31 \\
 & bumps & 0.29 & 0.12 & 0.38 \\
 & corrugation & 0.28 & 0.11 & 0.38 \\
 & terrain & 0.29 & 0.07 & 0.24 \\
Camera set & poster & 0.20 & 0.08 & 0.42 \\
 & corrugation & 0.21 & 0.11 & 0.51 \\
New scenes$^\ast$ & corrugation & 0.25 & 0.11 & 0.44 \\
 & terrain & 0.25 & 0.08 & 0.31 \\
\bottomrule
\end{tabular*}
\caption{\textbf{Relief of the true surface and of the picture} ($\Phi=10^\circ$): standard deviation of the true ($\ln d_B$) and the pictured ($\ln d_A$) log depth over the evaluated pixels of a world, and their ratio; medians over 32 (exam, camera set) or 64 worlds. $^\ast$Covisible pixels textured in the photograph and its projected scrambled copies (the study's mask, which also tests the attached paints, has a median $15\%$ fewer).}
\label{tab:supp-relief}
\end{table}

\begin{table}[t]
\centering\scriptsize
\setlength{\tabcolsep}{3pt}
\begin{tabular}{@{}>{\raggedright\arraybackslash}p{1.9cm}>{\raggedright\arraybackslash}p{2.2cm}>{\raggedright\arraybackslash}p{6.35cm}>{\raggedright\arraybackslash}p{1.15cm}>{\raggedright\arraybackslash}p{4.0cm}@{}}
\toprule
Model & Input & Official preprocessing and call & Precision & Depth / cameras \\
\midrule
VGGT & $518{\times}392$ & image loader in crop mode (bicubic) & bf16 & depth head / camera head \\
VGGT-$\Omega$ 416, 512 & $480{\times}368$, $592{\times}448$ & image loader in balanced mode (bicubic, patch 16) at 416 or 512 & -- & depth head / camera head \\
StreamVGGT & $518{\times}392$ & VGGT loader; causal pass with the reference view fed last & bf16 & depth head / camera head \\
$\pi^3$, Pi3X & $574{\times}434$ & 255{,}000-pixel limit (Lanczos); Pi3X without its multimodal branch & bf16 & local-point $z$ / poses, ray-fitted focal \\
MapAnything & $518{\times}392$ & bicubic to $522{\times}392$, centre crop; README masks (\cref{sec:supp-mapa}) & bf16 & masked $z$-depth / poses, intrinsics \\
DA3-L, DA3-G & $504{\times}378$ & long side resized to 504 (area); default reference-view choice & bf16$^\ast$ & depth / camera decoder \\
CUT3R & $512{\times}384$ & DUSt3R loader; revisit 2 with frozen state, second pass read & -- & self-view $z$ / pose head, Weiszfeld focal \\
MASt3R & $512{\times}384$ & pair (reference, farthest view) or sparse GA (demo settings) & -- & pair's points / PnP-RANSAC, or GA \\
DUSt3R & $512{\times}384$ & pair or point-cloud GA (MST init., 300 iterations, lr 0.01) & -- & as MASt3R \\
\bottomrule
\end{tabular}
\caption{\textbf{Per-model preprocessing and inference} (official weights, loaders and calls) for a $512\times384$ input. Input: $W\times H$ of the network input (patch sizes in \cref{sec:supp-std}). bf16: autocast as in the official examples ($^\ast$inside the official call); --: no autocast added. MASt3R and DUSt3R use the DUSt3R loader (long side 512); GA: global alignment over all pairs (\cref{sec:supp-backends}). Views are passed reference first (StreamVGGT: last); depth is mapped back bilinearly (nearest neighbour where masked), intrinsics exactly, poses to OpenCV camera-to-world matrices. True cameras enter through MapAnything's input interface, Pi3X's multimodal branch and DA3's extrinsics and intrinsics arguments.}
\label{tab:supp-models}
\end{table}

\paragraph{Relief amplitude.}
On the evaluated pixels the true surface has about a third of the pictured log relief in the exam (\cref{tab:supp-relief}; variance ratio about $0.1$) and about half in the camera set; in the $K$-worlds the ratio is $K$ by construction.
$w_p$ and $w_m$ are slopes in log depth and so compare the cues per unit of log relief, though they fall as the relief grows, even without a conflict (\cref{sec:supp-jp2}). Across worlds, neither the exam's $w_p$ nor the hijack index rises with the ratio (Spearman $\rho$ from $-0.25$ to $+0.05$ for the ten feed-forward models on the 96 non-planar exam worlds, from $-0.22$ to $+0.07$ for the seven feed-forward models with a hijack index in \cref{tab:main} on the 64 camera-set worlds; descriptive, post hoc).

\paragraph{Rendering and disocclusions.}
Exam worlds are ray-cast exactly at $2\times2$ supersampling: the first hit of each ray on $B$ takes the bilinearly interpolated colour of the full-resolution photograph at its reference-view projection, mirrored beyond the frame.
A point of $B$ hidden from the reference camera would repeat the colour on its reference ray (a projector without shadow), but such points cover at most $0.2\%$ of the farthest view at $\Phi=10^\circ$ and none at $40^\circ$; every ray hits $B$, and the parts of $B$ beyond the reference frustum ($3$--$5\%$ of the farthest view at $10^\circ$, $17$--$27\%$ at $40^\circ$; family means) carry the mirrored photograph, attached to $B$. So the exam fills no disocclusion.
The other worlds are depth maps: the photograph's own depth in every consistent world and, from the camera set on, also $B$. Each map is extended by 256 and 192\,px per side (with the true $B$, or by mirroring the photograph's depth), triangulated at pixel centres and $z$-buffered at $2\times2$ supersampling; triangles that span a depth discontinuity are kept (the rubber sheet), so a disocclusion shows stretched paint, which belongs to the world and its ground truth.
Triangles stretched more than fourfold in area cover a mean $11$--$12\%$ of the farthest consistent view at $\Phi=10^\circ$ in the camera set and the new scenes, more at wider spans and larger $K$ (\cref{sec:supp-jz,sec:supp-je}), but at most $0.1\%$ of the smooth conflict surfaces at $10^\circ$ (at most $7\%$ at $40^\circ$).
Invalid depths are inpainted (never evaluated), and the photograph's depth is scaled to a median of $Z_0$, as $B$ lies about $Z_0$. The morph ray-marches the height field of $B_\alpha$, bilinear between pixel centres (the same rubber sheet).

\paragraph{Evaluated pixels.}
Reference-view statistics use the pixels whose surface point is visible in every other rendered view (first hit within a relative depth of $2\cdot10^{-3}$), at least 8\,px from the border, with finite $\ln d_A$ and $\ln d_B$, and whose photograph has a grey-level (0--255) standard deviation of at least $\tau$ in a $9\times9$ box: $\tau=2$ unless stated (in the new-scene, $K$ and span studies in every paint), $\tau=4$ for the morph, its normative observers and the back-end comparison.
For the exam, a rule fixed before screening the plane sweep set $\tau$ (and the sweep's window) to the smallest value at which the sweep with the true cameras reached $w_p\ge0.8$ on all four families at $\Phi=10$--$40^\circ$ (none did at $\tau=0$; a deviation, as the registration listed no mask). The rule was applied to the last family (terrain) after a first look at model outputs on posters, and kept the value provisionally chosen on the other three families before that look.
At $\Phi=10^\circ$ the exam's mask keeps a median $50$--$52\%$ of the image ($88$--$90\%$ are covisible within the border); worlds with fewer than 2000 such pixels are dropped, and \cref{eq:wp} is fitted by least squares on at most 20{,}000 evenly spaced ones.

\paragraph{Cameras.}
Orbit views look at $F=(0,0,Z_0)$ from distance $Z_0$ without roll; view~0 is the reference at the origin, and view $k=1,\dots,N-1$ lies at azimuth $s\,k\Phi/(N-1)$ about the vertical through $F$ and elevation $(-1)^k\Phi/8$ (at $\Phi=10^\circ$ the farthest view is $10.1^\circ$ and $0.18\,Z_0$ from the reference).
$N=2$ uses views 0 and 7; $N=4$ adds views at azimuths $s\Phi/3$ and $2s\Phi/3$ (elevations $\mp\Phi/8$).
$s=\pm1$ is the sign of the poster normal's $x$ component, so that the farthest view faces the poster more frontally, and random otherwise; the span and $K$ studies use both. Symmetric orbits spread views $1,\dots,N-1$ over $[-\Phi/2,\Phi/2]$.

\paragraph{References.}
The plane sweep scores fronto-parallel reference-view planes, uniform in inverse depth over $[2,12]$ (256, 400, 800, 1600 planes at $\Phi\le5^\circ$, $10^\circ$, $20^\circ$, $40^\circ$), by the grey-level ZNCC in a $15\times15$ window averaged over the source views that contain the window, and keeps the best plane with parabolic refinement and no smoothing.
COLMAP~\citep{schoenberger2016sfm} (pycolmap 3.10.0 defaults, true intrinsics fixed) poses, relative to the reference view and scaled to a median reference-view point depth of $Z_0$, drive the same sweep over the registered views.
Stereo networks receive the reference view and the same camera shifted by $b=0.70$ along $x$, which matches the median relief disparity to the median relief displacement of the farthest orbit view at $\Phi=10^\circ$ ($10.95$\,px); depth is $f_x b/\mathrm{disparity}$ (\cref{sec:supp-stereo}).

\paragraph{Measures and statistics.}
With $R_0^{\top}R_i$ and $t_i=R_0^{\top}(C_i-C_0)$ the motion of view $i$ relative to the reference, RTE is the angle between predicted and true $t_i$ (not sign-folded; $0$--$180^\circ$) averaged over $i=1,\dots,N-1$, and the hijack index is RTE on a conflict world minus RTE on its matched consistent world. The rotation ratio is the summed predicted over the summed true rotation angle, the baseline ratio $\sum_i\|t_i\|$ over the median reference depth, predicted over true, and the axial share the mean $|t_{i,z}|/\|t_i\|$. All are scale-free, as are the cue weights (the intercept absorbs scale); point and camera-centre errors use a similarity alignment (\cref{sec:supp-std,sec:supp-validity}).
\looseness=-1 A photograph's value is the mean over its worlds (the morph weights worlds by inverse variance, \cref{sec:supp-pa}). Intervals are percentile bootstraps ($B=4000$) over DIODE scans, or over photographs where so registered (as for the morph), with scenes as a variant on the new scenes. One-sided $p$-values ($\ge1/B$) are Benjamini--Hochberg corrected~\citep{benjamini1995fdr} ($q=0.05$) within registered families. JPEG noise floors rerun the model on all views re-encoded at quality 95 (OpenCV).

\paragraph{MapAnything through its official loader.}\label{sec:supp-mapa}
\looseness=-1 Early studies ran MapAnything through a wrapper that resampled $512\times384$ inputs to $523\times392$ with a Lanczos filter and without the official output masks; the official loader gives $522\times392$ with bicubic upsampling and a centre crop. We re-ran every MapAnything experiment through the official \texttt{load\_images} and \texttt{infer} calls (README settings) and re-analysed each with the original analysis code, replacing only MapAnything's predictions. Per-world translation errors differ from the wrapper's by a median of $1.8$--$3.1^\circ$ (ten times the cross-GPU noise), parallax weights by $0.01$--$0.03$. No registered decision changed. The numbers in the paper are the official ones; the largest changes are the hijack index ($38.4^\circ \to 40.9^\circ$), the focal shortening (lower end $4\% \to 3\%$) and the picture weight of \cref{tab:main} ($0.67 \to 0.69$). MapAnything's output mask is applied to its own metrics but not to the pixel sets shared by all models (CraftedTrap, 3DVI), which would otherwise change other models' numbers.

\subsection{Measurement validity}
\label{sec:supp-validity}
A registered study (audited; a random quarter re-run with the official loaders reproduced every prediction exactly) addressed how $w_p$ and the hijack index are measured.
\emph{Picture regressor.} Replacing $\ln d_A$ in \cref{eq:wp} by each model's own single-view log depth of the reference view gives $w_p = 0.03$--$0.11$ for nine of the ten feed-forward models (DA3-L $0.20$ [0.15, 0.27]) with $R^2 = 0.89$--$0.98$ (\cref{eq:wp}: $0.67$--$0.75$); a natural cubic spline of $\ln d_A$ changes $w_p$ by at most $0.02$; with one view $w_p$ is $-0.05$ to $-0.02$, and under conflict eight views add at most $0.10$ to the weight of two. The eight-view depth is essentially the single-view depth (slope $0.85$--$1.01$; DA3-L $0.67$) plus $0.02$--$0.20$ of the true surface. These are averages: DA3-L gives parallax more than $0.3$ in a quarter of the worlds.
\emph{Precondition.} On a phase-randomised photograph attached to the surface (no conflicting picture), seven more views raise the relief gain by $0.67$ (VGGT), $0.84$ (VGGT-$\Omega$), $0.73$ ($\pi^3$), $0.71$ (Pi3X), $0.27$ (MapAnything), $0.79$ (DA3-L) and $0.45$ (CUT3R); eight copies of the reference view raise it by at most $0.05$. This shows that the models need different views but not which mechanism (triangulation or multi-view texture gradients) they use.
\emph{Magnitudes.} At $\Phi=10^\circ$ the relief-induced displacement to the farthest view after removing the fixation-plane homography has per-family medians of $8$--$23$\,px ($12$\,px pooled over the non-planar families, i.e.\ $0.7$--$1.0$ patch at each model's input resolution; $4$--$11$\,px not explainable by any plane; \cref{sec:supp-std}), and the displacement between the pictured and the true geometry is $35.5$ [30.8, 41.7]\,px ($1.9$--$2.5$ patches).
\emph{Camera metrics on the camera set.} Sim(3)-aligned camera-centre error (rig size $=1$): conflict $0.28$--$0.46$, consistent $0.03$--$0.23$, difference $0.21$--$0.37$ for all seven models (intervals above zero); in the $72$--$97\%$ of worlds whose baseline did not collapse (ratio $\ge0.1$) the hijack index is $30$--$55^\circ$. Under conflict, relative rotations shrink to $0.25$--$0.42$ of the truth and baselines to $0.27$--$0.39$ of the depth-scaled truth; post hoc, a third to a half of the predicted translation points along the optical axis. Reference view fed fourth (registered: hijack index above $20^\circ$ with $w_p$ below $0.20$ for at least two of three; passed): VGGT $45.0^\circ$ ($-11.1^\circ$), DA3-L $33.3^\circ$, MapAnything $46.7^\circ$, CUT3R $46.0^\circ$, $\pi^3$ unchanged (permutation-equivariant); $w_p$ changes by at most $0.01$.
\emph{Ground-truth cameras along the morph.} MapAnything $0.17, 0.19, 0.22, 0.31$ and DA3-L $0.55, 0.63, 0.65, 0.65$ at $\alpha = 0.1, 0.35, 0.5, 1$; the gain from true cameras is zero at $\alpha\le0.1$ and $+0.24$ at $\alpha=1$ for both (post hoc), where their own cameras carry large errors ($68^\circ$, $33^\circ$); the registered prediction that the weight still declines from $\alpha=0.1$ to $1$ given the true cameras failed for both ($-0.14$, $-0.10$). VGGT and $\pi^3$ accept no camera input; Pi3X follows given poses only in part (\cref{sec:supp-std}).
\emph{Random-dot scale.} Projected dots of $2.5$, $5$, $10$, $20$\,px: parallax benefit $\pi^3$ $0.02, 0.01, 0.05, 0.22$; CUT3R $0.09, 0.05, 0.28, 0.34$; VGGT $0.03, 0.16, 0.52, 0.77$; MapAnything $\le0.04$ throughout, the only model stereo-blind at every dot size by the pre-specified reading (gain below $0.10$ at all four sizes). Attached dots: $0.39$--$0.88$ ($\pi^3$).
\emph{Intervals.} For \cref{tab:main}, BCa and wild-cluster bootstrap intervals differ by at most $0.02$ from the percentile intervals. On the evaluated pixels the median $|r|$ between $\ln d_A$ and $\ln d_B$ is $0.06$; the 14 of 96 worlds with $|r|>0.21$ change no result.
\emph{Texture threshold of the exam (post hoc).} The exam's evaluated pixels must have a local grey-level s.d.\ of at least $\tau=2$ in the photograph, a threshold set after a first look at poster outputs by a rule on the plane sweep, so the reference's weight could be high by construction. The exam saved no depth maps, but every world's fit of \cref{eq:wp} was stored for $\tau\in\{0,2,4,8\}$ (the same 9$\times$9 local s.d.\ of the reference view); recomputed with the selection, units and intervals of \cref{tab:main} (\cref{tab:supp-tau}), $\tau=2$ reproduces the table. Without any texture term the plane sweep gives $0.83$ [0.77, 0.90] with the true cameras and $0.82$ [0.76, 0.90] with COLMAP's, against $0.97$--$0.98$ and $0.91$--$0.93$ for $\tau\ge2$; the ten feed-forward models give $0.03$--$0.15$, $0.01$--$0.16$, $-0.01$ to $0.15$ and $-0.01$ to $0.16$ at $\tau=0$, $2$, $4$ and $8$, and each stays below the plane sweep with the true cameras by at least $0.62$ (largest upper bound of the paired difference, DA3-L at $\tau=0$). So the threshold raises the reference by $0.13$ (true cameras) and $0.09$ (COLMAP) but changes neither the models' weights nor the gap. $\tau=16$ was not stored and would need new inference.

\begin{table}[!htbp]
\centering
\footnotesize
\setlength{\tabcolsep}{4pt}
\begin{tabular*}{0.85\linewidth}{@{\extracolsep{\fill}}ccccc@{}}
\toprule
 & \multicolumn{2}{c}{Plane sweep} & \multicolumn{2}{c}{Ten feed-forward models} \\
\cmidrule(lr){2-3}\cmidrule(lr){4-5}
$\tau$ & GT cams & COLMAP & $w_p$ & gap \\
\midrule
0 & 0.83 [0.77, 0.90] & 0.82 [0.76, 0.90] & 0.03 to 0.15 & $-$0.68 ($-$0.62) \\
2 & 0.97 [0.92, 1.01] & 0.91 [0.81, 0.99] & 0.01 to 0.16 & $-$0.81 ($-$0.74) \\
4 & 0.98 [0.95, 1.00] & 0.93 [0.82, 1.01] & $-$0.01 to 0.15 & $-$0.83 ($-$0.75) \\
8 & 0.98 [0.94, 1.00] & 0.93 [0.81, 1.01] & $-$0.01 to 0.16 & $-$0.81 ($-$0.72) \\
\bottomrule
\end{tabular*}
\caption{\textbf{Texture threshold of the exam} (post hoc, \cref{tab:main}: bumps, corrugation and terrain pooled, $\Phi=10^\circ$, $N=8$, 32 photographs, 17 scan clusters; COLMAP: scenes registered in full, 30 photographs). Plane sweeps: $w_p$ [95\% interval]; feed-forward: range of the ten models' $w_p$, and gap = the smallest paired difference from the plane sweep with the true cameras (in parentheses: the largest upper interval bound of that difference over the ten models). The thresholds keep a median of $100\%$, $56\%$, $40\%$ and $28\%$ of the unthresholded evaluated pixels; $\tau=2$ is the threshold of \cref{tab:main}.}
\label{tab:supp-tau}
\end{table}

\paragraph{Random dots.}
Image-space random dots projected from the reference view (a Julesz-style variant~\citep{julesz1960binocular}) look like a uniform frontal plane in every view. With $5$\,px dots, $\pi^3$, Pi3X, MapAnything and CUT3R recover almost no relief ($w_p \approx 0$), the VGGT family, DA3 and MASt3R some (up to $0.35$ for VGGT); with dots about one patch wide, $\pi^3$, CUT3R and VGGT recover relief and only MapAnything stays blind at every size (\emph{Random-dot scale} above). The same dots attached to the surface give each view a texture gradient and depict no conflicting plane; then seven more views raise the relief gain by $0.52$ [0.41, 0.62] for $\pi^3$, $0.53$ for VGGT, $0.37$--$0.40$ for Pi3X and DA3-L and $0.19$ for CUT3R (projected dots: $0.00$--$0.21$; registered: the attached-minus-projected contrast passed for $\pi^3$, MapAnything and CUT3R), and MapAnything gains little ($0.10$).

\subsection{Standard pose and point metrics and normalised weights}
\label{sec:supp-std}
A descriptive study re-scored saved predictions with the metrics of the reconstruction literature (no new inference) under an analysis plan sealed before any of its outputs existed; analyses added afterwards are labelled post hoc. Unit: photograph (surface families averaged); 95\% scan-cluster intervals.

\begin{table}[!tp]
\centering
\footnotesize
\setlength{\tabcolsep}{4.5pt}
\begin{tabular}{@{}lcccccc@{}}
\toprule
 & RRA@5 & RTA@15 & AUC@30 & $\Delta$AUC@30 & F@0.05 & inverted \\
\midrule
\multicolumn{7}{@{}l}{\emph{All 28 view pairs; reference-view points (conflict / consistent)}} \\
VGGT & 0.77 / 1.00 & 0.10 / 0.90 & 0.11 / 0.79 & $-$0.68 & 0.50 / 0.97 & 0/64 \\
$\pi^3$ & 0.76 / 1.00 & 0.10 / 0.79 & 0.11 / 0.70 & $-$0.59 & 0.50 / 0.96 & 0/64 \\
MapAnything & 0.72 / 0.98 & 0.07 / 0.53 & 0.09 / 0.49 & $-$0.40 & 0.48 / 0.94 & 0/64 \\
Zero motion (post hoc) & 0.64 & 0 & 0 & -- & -- & -- \\
\midrule
\multicolumn{7}{@{}l}{\emph{Reference pairs $(0,j)$ only (conflict / consistent)}} \\
VGGT-$\Omega$416 & -- & 0.18 / 1.00 & -- & -- & -- & 0/64 \\
Pi3X & -- & 0.12 / 0.91 & -- & -- & -- & 1/64 \\
DA3-L & -- & 0.34 / 0.98 & -- & -- & -- & 0/64 \\
CUT3R & -- & 0.15 / 0.78 & -- & -- & -- & 0/64 \\
MASt3R pairwise & -- & 0.08 / 0.72 & -- & -- & -- & 0/64 \\
MASt3R sparse GA & 0.80 / 1.00 & 0.48 / 0.97 & 0.43 / 0.88 & $-$0.44 & -- & 10/64 \\
VGGT + official BA & 0.75 / 1.00 & 0.31 / 0.96 & 0.30 / 0.92 & $-$0.62 & -- & 12/64 \\
Zero motion (post hoc) & 0.43 & 0 & 0 & -- & -- & -- \\
\bottomrule
\end{tabular}
\caption{\textbf{Standard metrics on the camera set} (32 photographs on posters and corrugations, $\Phi=10^\circ$, $N=8$; conflict / matched consistent). Pose: VGGT's evaluation protocol, translation directions sign-folded; $\Delta$: conflict $-$ consistent (intervals in the text). Zero motion (post hoc): a camera that does not move. F@0.05: reference-view points (own depth and intrinsics) Sim(3)-aligned to the true points by Umeyama on pixel correspondences; harmonic mean of accuracy and completeness within $0.05\,Z_0$. Inverted: conflict worlds with $w_p\le-0.5$ and $|w_p|>|w_m|$, or $w_m\le-0.5$ and $|w_m|>|w_p|$ (\cref{eq:wp}, $\tau=2$ mask).}
\label{tab:supp-std}
\end{table}

\paragraph{Relative pose.}
On the camera set (\cref{tab:supp-std}) we follow VGGT's evaluation protocol: all 28 view pairs, the geodesic error of the relative rotation and the angle between predicted and true translation directions with the sign folded ($0$--$90^\circ$); RRA@$\tau$ and RTA@$\tau$ are the fractions of pairs with error below $\tau$, and AUC@30 is the mean over integer thresholds $t\le30^\circ$ of the fraction of pairs whose larger error is below $t$. Under conflict AUC@30 falls by $-0.68$ [$-$0.76, $-$0.59], $-0.59$ [$-$0.65, $-$0.53] and $-0.40$ [$-$0.51, $-$0.29] (VGGT, $\pi^3$, MapAnything), and RTA@15 collapses likewise (\cref{tab:supp-std}). Rotation accuracy saturates at this span: the true relative rotations are at most $10.1^\circ$ (median $4.7^\circ$), so RRA@15 and RRA@30 are $1.00$ for every model and condition, and RRA@5 under conflict ($0.72$--$0.77$) is barely above that of a camera that does not move ($0.64$, post hoc; the share of pairs that rotate by less than $5^\circ$): the cameras rotate too little rather than in a wrong direction (\cref{tab:main}). Scene clusters, medians, trimmed means and leave-one-scan-out keep the AUC@30 differences negative (all upper bounds $\le-0.27$); JPEG q95 changes a world's AUC@30 by $0.04$--$0.07$ on average, and two official runs of the same worlds by $0.003$--$0.005$. Models whose cameras were not saved can be scored only on the reference pairs $(0,j)$ (sparse GA $-0.44$ [$-$0.50, $-$0.38], bundle adjustment $-0.62$ [$-$0.71, $-$0.53]).
On the $2\times2$ of \cref{sec:supp-jp} (64 photographs, all pairs, two PR seeds averaged) AUC@30 is $0.09$--$0.39$ for the projected photograph, $0.16$--$0.61$ and $0.31$--$0.74$ for the projected and attached scrambled copies and $0.43$--$0.86$ for the photograph on its own depth (VGGT, $\pi^3$, MapAnything, DA3-L, Pi3X). The picture-specific double difference is $-0.56$, $-0.48$, $-0.35$, $-0.40$ and $-0.66$ (upper bounds $\le-0.28$), as with the translation error; JPEG q95 changes a world's AUC@30 by $0.09$ (VGGT) and the contrast by $+0.01$, the PR seed a world's by $0.07$--$0.12$.

\paragraph{Reference-view point clouds.}
Only the reference view's depth was saved, so we score it as a point cloud: the model's depth back-projected with its own intrinsics on every fourth pixel of the evaluation mask, Sim(3)-aligned to the true points by Umeyama on the pixel correspondences, with accuracy, completeness and F@$\tau$ in units of $Z_0$. On the camera set conflict lowers F@0.05 against the true surface by $-0.47$ [$-$0.52, $-$0.42], $-0.45$ [$-$0.50, $-$0.39] and $-0.47$ [$-$0.53, $-$0.39] (\cref{tab:supp-std}) and F@0.02 to $0.20$--$0.22$ (consistent $0.84$--$0.93$). Scored against the pictured surface, the same reconstructions reach F@0.05 of $0.86$--$0.89$ (F@0.02 $0.65$--$0.71$), whereas the pictured surface itself scores $0.47$--$0.48$ against the truth: the models reconstruct the picture. On the $2\times2$, F@0.05 is $0.42$--$0.43$ for the projected photograph, $0.57$--$0.66$ and $0.67$--$0.89$ for the projected and attached scrambled copies and $0.89$--$0.96$ for the photograph on its own depth (VGGT, $\pi^3$, MapAnything). JPEG q95 changes a world's F@0.05 by at most $0.024$ on average on the camera set and by at most $0.026$ on the $2\times2$. Aligning by the eight camera centres instead is ill-conditioned at this span (consistent-world Chamfer distance $0.16$--$0.36\,Z_0$), and the points of the other views were not saved; on the camera set the other views' depths agree with the reference view to about $1\%$ (\cref{sec:supp-jc}).

\paragraph{Camera errors are not depth inversions.}
Each conflict world is classified from its \cref{eq:wp} weights by the registered rule of \cref{sec:supp-backends}, extended symmetrically to the picture before computing: it follows the parallax ($w_p\ge0.5$, $w_p>|w_m|$) or the picture ($w_m\ge0.5$, $w_m>|w_p|$), is inverted relative to the true surface or to the picture (\cref{tab:supp-std}), or is unclassified. Of the 64 conflict worlds of the camera set, the seven feed-forward models and pairwise MASt3R invert at most one (Pi3X; the others none) and follow the picture in 49--63, so their hijack indices ($33$--$56^\circ$) come from non-inverted solutions; on the new-scene worlds they invert at most 3 of 128. The optimising back-ends do invert: MASt3R sparse GA in 10 worlds and VGGT with official bundle adjustment in 12 (12 and 12 with the textured mask of \cref{tab:backends}). Sparse GA's hijack index is $45.4^\circ$ [40.5, 50.4] on its non-inverted and $142.3^\circ$ [118.0, 163.8] on its inverted worlds ($1.5^\circ$ and $172.9^\circ$ on corrugations); with the sign-folded translation error the inverted worlds drop to $33.9^\circ$: nearly mirrored solutions. With bundle adjustment the index is $38.0^\circ$ [29.6, 46.8] vs.\ $59.3^\circ$ [38.9, 75.5]. No consistent world is inverted; JPEG q95 keeps 13 of 16 sparse-GA classifications.

\paragraph{Normalised weights.}
Because the models also compress relief, we report NW $=\bar w_p/(\bar w_p+\bar w_m)$, the ratio of the pooled means (with the inverse-variance weights of the main statistic along the morph; undefined if the pooled denominator is at most $0.05$). For \cref{tab:main} NW is $0.01$--$0.25$ for the ten feed-forward models (all but VGGT and DA3-L $\le0.09$; \cref{tab:supp-std-nw}), $0.29$ and $0.22$ for pairwise MASt3R and DUSt3R, $0.85$ [0.67, 0.92] for MASt3R sparse GA and $1.00$ for the plane sweep with COLMAP cameras; medians of the per-photograph ratios differ from these by at most $0.05$, except for sparse GA ($0.99$). Along the morph NW falls for VGGT, $\pi^3$ and MapAnything (\cref{tab:supp-std-nw}), whereas DA3-L's stays between $0.58$ and $0.69$ because its picture weight falls as well; given the true cameras, MapAnything's rises from $0.18$ to $0.40$ and DA3-L's from $0.57$ to $0.79$. Against the external $w^\ast$ of \cref{sec:supp-jn} (post hoc), NW$(0.1)-w^\ast$ includes zero for all four models ($-0.08$ [$-$0.24, 0.14], $+0.04$ [$-$0.10, 0.29], $-0.11$ [$-$0.40, 0.04], $+0.13$ [$-$0.09, 0.54]; the $\alpha=0.1$ end inherits the collinearity discussed there), and $w^\ast-\text{NW}(1)$ is $0.37$ [0.25, 0.43], $0.27$ [0.17, 0.36] and $0.23$ [0.16, 0.29] (DA3-L $-0.15$ [$-$0.49, 0.23]).

\begin{table}[!htbp]
\centering
\footnotesize
\setlength{\tabcolsep}{4pt}
\begin{tabular*}{0.85\linewidth}{@{\extracolsep{\fill}}lccccc@{}}
\toprule
 & NW, \cref{tab:main} & & & $w^\ast$ & paired \\
 & [95\% CI] & NW$(0.1)$ & NW$(1)$ & (ext.) & $\beta(0.1)$ \\
\midrule
VGGT & 0.12 [0.02, 0.21] & 0.34 & 0.05 & 0.42 & 0.34 / 0.27 / 0.20 \\
$\pi^3$ & 0.01 [$-$0.08, 0.07] & 0.35 & 0.04 & 0.31 & 0.27 / 0.27 / 0.23 \\
MapAnything & 0.05 [$-$0.03, 0.12] & 0.18 & 0.06 & 0.29 & 0.06 / 0.03 / 0.02 \\
DA3-L & 0.25 [0.15, 0.35] & 0.58 & 0.60 & 0.45 & -- \\
Plane sweep & 1.02 [1.00, 1.03] & 1.02 & 1.00 & -- & -- \\
(GT cams) & & & & & \\
\bottomrule
\end{tabular*}
\caption{\textbf{Normalised parallax weight} NW $=\bar w_p/(\bar w_p+\bar w_m)$ (ratio of pooled means). \Cref{tab:main}: same worlds, mask and loaders (32 photographs); morph ($N=8$, $\Phi=10^\circ$, 32 photographs $\times$ 2 surfaces): textured mask and inverse-variance weights as in \cref{fig:magnitude}a. $w^\ast$ (ext.): external observer of \cref{sec:supp-jn}. Paired $\beta(0.1)$ (post hoc): two-regressor paired estimator of \cref{sec:supp-jn} (plain mean / median / inverse-variance); per-pixel morph predictions of DA3-L were not saved.}
\label{tab:supp-std-nw}
\end{table}

\paragraph{Texture contrast.}
Split by the RMS luminance contrast of the reference photograph into tertiles (11, 11 and 10 of the 32 photographs of \cref{tab:main}), $w_p$ rises only weakly with contrast: the high minus the low tertile is $+0.02$ to $+0.18$ for the feed-forward models (VGGT $0.09$ [$-$0.09, 0.27], $\pi^3$ $0.02$, MapAnything $0.04$, DA3-L $0.15$; only VGGT-$\Omega$512's interval excludes zero, $0.18$ [0.04, 0.36]), no Spearman correlation survives BH, and in the high-contrast tertile every feed-forward $w_p$ is at most $0.27$ (plane sweep $0.95$--$0.98$ in every tertile). Gradient energy gives the same picture. Contrast inside the evaluation mask was not computed.

\paragraph{Parallax in patches.}
At $\Phi=10^\circ$ the per-surface medians of the relief displacement in the farthest view, beyond the fixation-plane homography, are $8.4$ (poster), $22.5$ (bump), $13.1$ (corrugation) and $8.1$\,px (terrain), and $12.0$\,px pooled over the non-planar surfaces. A patch spans $12.5$ ($\pi^3$, Pi3X) to $17.1$\,px (VGGT-$\Omega$416) of the $512\times384$ image at the models' input resolutions (VGGT $13.8$, MapAnything $13.7$, DA3 $14.2$, CUT3R $16.0$), so the pooled median is $0.70$--$0.96$ patch, and the per-surface medians span $0.47$--$1.80$ patches across surfaces and models. The parts that no plane explains are $6.9$ (bump), $10.5$ (corrugation) and $4.2$\,px (terrain).

\paragraph{Provenance notes.}
DA3-L's parallax weight depends on the photographs and the statistic: on the morph worlds at $\alpha=1$ it ranges from $0.31$ to $0.41$ over masks and aggregators (\cref{tab:supp-pa}); on a further, disjoint set of 32 photographs (corrugation and terrain, $\Phi=10^\circ$, $N=8$, \cref{eq:wp} with the $\tau=2$ mask, plain mean) it is $0.31$ [0.19, 0.44]; the two values of $0.31$ coincide by chance. Pi3X accepts intrinsics and poses through its official multimodal forward pass. On the camera set the true cameras raise its $w_p$ only from $0.00$ [$-$0.03, 0.04] to $0.08$ [0.04, 0.11] (intrinsics alone $0.01$; at $\Phi=40^\circ$ $0.06\to0.22$), and its translation error falls only to $7.1^\circ$ (from $50.4^\circ$; MapAnything $1.8^\circ$), so it follows given poses only in part; it was not conditioned along the morph.

\paragraph{Training data.}
None of the evaluated models lists DIODE among its training data: we searched the papers (with their supplements) and the file trees of the official repositories of VGGT, VGGT-$\Omega$, StreamVGGT, $\pi^3$, MapAnything, DA3, CUT3R, MASt3R and DUSt3R; Pi3X's training data are not documented. DA3 uses DIODE as a zero-shot evaluation benchmark. Undocumented internal data (VGGT-$\Omega$, $\pi^3$, MASt3R, Pi3X) cannot be checked, nor can the web-retrieved images of the DINOv2 backbone's pre-training, which could at most contain DIODE photographs without their depth. The photographs of \cref{tab:main}, the camera set and the morph come from DIODE's validation split, those of the new-scene studies from its training split.

\subsection{Stereo and MVS networks}
\label{sec:supp-stereo}
A registered study (decision rule: S1 and S2 both hold) rendered rectified stereo pairs whose baseline matches the exam's parallax at $\Phi=10^\circ$ (the 32 photographs and 17 scans of \cref{tab:main}; bump, corrugation and terrain pooled; $\tau=2$ texture mask).
S1, RAFT-Stereo (SceneFlow) $w_p\ge0.80$ with CI$_\text{lo}>0.60$: $0.99$ [0.99, 1.00] (passed).
S2, at least two of four monocular-prior stereo networks below RAFT-Stereo by $0.20$ or more (CI$_\text{hi}<0$, BH): FoundationStereo~\citep{wen2025foundationstereo} $+0.00$ [$-$0.00, 0.01], MonSter~\citep{cheng2025monster} $-0.15$, DEFOM-Stereo~\citep{jiang2025defom} $-0.04$, Stereo Anywhere~\citep{bartolomei2025stereoanywhere} $-0.08$ (0/4; failed). Three of the four are slightly but significantly below RAFT-Stereo. The plane sweep with COLMAP cameras reaches $w_p=0.91$ [0.81, 0.99] on the exam's non-planar surfaces (registered: at least $0.8$ with CI$_\text{lo}\ge0.6$; passed, \cref{tab:main}).
MVSAnywhere with the true cameras (registered report item) gives $0.29$ [0.23, 0.36] on the exam's orbit, although the argmax depth of its own cost volume gives $0.99$ ($N=8$) and $0.92$ ($N=2$) in the same forward pass (post hoc).
\begin{center}\footnotesize\setlength{\tabcolsep}{3pt}
\begin{tabular*}{\linewidth}{@{\extracolsep{\fill}}llcccc@{}}
\toprule
 & & $w_p$ & & $w_p$ & $g_J$ \\
Method & Prior & [95\% CI] & $w_m$ & poster & (dots) [95\% CI] \\
\midrule
\multicolumn{6}{@{}l}{\emph{Rectified stereo pairs ($N=2$, baseline matched to the exam)}} \\
RAFT-Stereo (SceneFlow) & -- & 0.99 [0.99, 1.00] & 0.00 & 0.99 & 0.98 [0.97, 0.99] \\
RAFT-Stereo (Middlebury~\citep{scharstein2014middlebury}) & -- & 0.99 [0.99, 1.00] & 0.00 & 1.00 & 1.00 [0.99, 1.00] \\
FoundationStereo & mono & 1.00 [0.99, 1.00] & 0.01 & 1.00 & 1.00 [1.00, 1.00] \\
MonSter & mono & 0.85 [0.71, 0.94] & 0.07 & 0.95 & 0.73 [0.54, 0.90] \\
DEFOM-Stereo & mono & 0.95 [0.93, 0.98] & 0.07 & 0.93 & 0.87 [0.83, 0.89] \\
Stereo Anywhere & mono & 0.91 [0.88, 0.95] & 0.07 & 0.91 & 0.04 [$-$0.28, 0.34] \\
MVSAnywhere (GT cams) & mono & 0.31 [0.23, 0.40] & 0.31 & 0.41 & 0.97 [0.95, 0.99] \\
Plane sweep (GT cams) & -- & 0.94 [0.85, 1.04] & 0.04 & 0.84 & 0.98 [0.97, 0.99] \\
SGBM & -- & 0.62 [0.54, 0.73] & 0.02 & 0.71 & 0.64 [0.58, 0.69] \\
\midrule
\multicolumn{6}{@{}l}{\emph{Exam orbit ($N=8$, $\Phi=10^\circ$, GT cameras)}} \\
MVSAnywhere & mono & 0.29 [0.23, 0.36] & 0.28 & 0.36 & -- \\
\quad its cost-volume argmax (post hoc) & -- & 0.99 [0.98, 1.00] & $-$0.00 & -- & -- \\
\midrule
\multicolumn{6}{@{}l}{\emph{One view (chance level for $w_p$)}} \\
Depth Anything V2-L~\citep{yang2024dav2} & -- & $-$0.18 [$-$0.36, $-$0.01] & 1.72 & $-$0.40 & -- \\
MoGe-2~\citep{wang2025moge2} & -- & $-$0.06 [$-$0.11, $-$0.02] & 0.79 & $-$0.02 & -- \\
\bottomrule
\end{tabular*}
\end{center}
$g_J$: relief gain on random-dot versions.
Device noise is small: the GPU and CPU runs of RAFT-Stereo differ by $0.0001$ on average and $0.0025$ at most per photograph (registered noise floors), and FoundationStereo's half- and full-precision runs by $0.0004$ and $0.005$ on the non-planar $w_p$ (post hoc), ten to sixty-five times less than JPEG re-encoding moves the same networks ($0.004$ and $0.009$; $0.004$--$0.074$ across methods); it was not measured for the networks run only on CPU.

\clearpage

\section{Depth follows the picture: full results}
\label{sec:app-depth}
This appendix gives the full results behind \cref{sec:picture}: the complete table of cue weights and camera errors, the conflict-magnitude sweep, the normative observers, and the span, psychometric and decomposition studies on the new scenes.
Here and in \cref{sec:app-cameras,sec:app-partial,sec:app-backends}, results labelled post hoc were specified after the outputs existed and enter no decision, and each audit paragraph reports internal checks of the kind described in \cref{sec:supp-registration}, not an independent external audit.
\suppressfloats[t]%

\subsection{Cue weights and camera errors}
\label{sec:supp-main}
\Cref{tab:main} lists the parallax and picture weights and the camera errors of every method on the exam; the main text shows them in \cref{fig:forest,tab:cameras}.
\begin{table}[t]
\centering\small
\setlength{\tabcolsep}{4pt}%
\renewcommand{\arraystretch}{1.05}%
\caption{\textbf{All ten feed-forward models give the parallax a weight of $0.01$\nobreakdash--$0.16$; the plane sweep gives it $0.91$\nobreakdash--$0.97$.} Full conflict: parallax and picture weights (\cref{eq:wp}) on the exam's non-planar surfaces (bumps, corrugation and terrain pooled; $\Phi=10^\circ$; 32 photographs from 17 DIODE scans), drawn as a bar on a 0--1 scale, and $w_p$ on planar posters. Small: parallax weight at $\alpha=0.1$ on the morph (paired estimate, \cref{fig:magnitude}b). Camera, on the camera set: increase of translation error over the matched consistent world (HI; intervals of all seven feed-forward models above $28^\circ$, \cref{tab:cameras}; with the surface held fixed, see \cref{sec:camera}) and mean predicted/true rotation under conflict (consistent: $0.90$\nobreakdash--$1.00$). --: not measured or not applicable. Intervals of $w_m$ are drawn in \cref{fig:forest}b; for the ten feed-forward models every lower bound is at least $0.35$. Given the true cameras, MapAnything's $w_p$ on these worlds is $0.29$ and DA3-L's $0.28$ (descriptive, \cref{sec:supp-je}).}
\label{tab:main}
\begin{tabular*}{\linewidth}{@{\extracolsep{\fill}}lclccccc@{}}
\toprule
 & \multicolumn{4}{c}{Full conflict (exam)} & Small & \multicolumn{2}{c}{Camera} \\
\cmidrule(lr){2-5}\cmidrule(lr){6-6}\cmidrule(l){7-8}
Method & $w_p$ [95\% CI] & & $w_m$ & $w_p$ poster & $w_p$ & HI & rot. \\
\midrule
\multicolumn{8}{@{}l}{\textcolor{cREF}{\emph{Reference methods}}} \\
Plane sweep (true cameras) & 0.97 [0.92, 1.01] & \wbar[cREF]{0.97} & $-$0.01 & 1.00 & -- & -- & -- \\
Plane sweep (COLMAP) & 0.91 [0.81, 0.99] & \wbar[cREF]{0.91} & 0.00 & 0.99 & -- & -- & -- \\
Stereo networks & 0.85--1.00 & & $\le$0.07 & $\ge$0.91 & -- & -- & -- \\
\midrule
\multicolumn{8}{@{}l}{\textcolor{cREF}{\emph{Feed-forward ($N=8$)}}} \\
\mVGGT\ VGGT & 0.09 [0.01, 0.16] & \wbar[cVGGT]{0.09} & 0.65 & 0.15 & 0.19 & $56^\circ$ & 0.31 \\
\mVGGT\ VGGT-$\Omega$ (416) & 0.06 [$-$0.01, 0.13] & \wbar[cVGGT]{0.06} & 0.62 & 0.11 & -- & $51^\circ$ & 0.32 \\
\mVGGT\ VGGT-$\Omega$ (512) & 0.01 [$-$0.04, 0.06] & \wbar[cVGGT]{0.01} & 0.72 & 0.10 & -- & -- & -- \\
\mVGGT\ StreamVGGT & 0.04 [$-$0.02, 0.08] & \wbar[cVGGT]{0.04} & 0.66 & 0.14 & -- & -- & -- \\
\mPI\ $\pi^3$ & 0.01 [$-$0.05, 0.05] & \wbar[cPI]{0.01} & 0.72 & 0.11 & 0.22 & $41^\circ$ & 0.33 \\
\mPI\ Pi3X & 0.01 [$-$0.05, 0.05] & \wbar[cPI]{0.01} & 0.70 & 0.15 & -- & $44^\circ$ & 0.34 \\
\mMAPA\ MapAnything & 0.03 [$-$0.02, 0.09] & \wbar[cMAPA]{0.03} & 0.69 & 0.03 & 0.02 & $41^\circ$ & 0.30 \\
\mDA\ DA3-L & 0.16 [0.08, 0.24] & \wbar[cDA]{0.16} & 0.47 & 0.14 & 0.39 & $33^\circ$ & 0.42 \\
\mDA\ DA3-G & 0.05 [$-$0.01, 0.10] & \wbar[cDA]{0.05} & 0.59 & 0.04 & -- & -- & -- \\
CUT3R & 0.04 [$-$0.02, 0.09] & \wbar[black!55]{0.04} & 0.63 & 0.14 & -- & $45^\circ$ & 0.25 \\
\midrule
\multicolumn{8}{@{}l}{\textcolor{cREF}{\emph{Pairwise readouts ($N=2$)}}} \\
MASt3R & 0.28 [0.15, 0.40] & \wbar[black!55]{0.28} & 0.66 & 0.20 & -- & $46^\circ$ & 0.57 \\
DUSt3R & 0.16 [0.08, 0.24] & \wbar[black!55]{0.16} & 0.58 & 0.15 & -- & -- & -- \\
\midrule
\multicolumn{8}{@{}l}{\textcolor{cREF}{\emph{Optimisation back-ends ($N=8$)}}} \\
MASt3R sparse GA & 0.70 [0.26, 1.17] & \wbar[black!55]{0.70} & 0.12 & 0.23 & -- & $60^\circ$ & -- \\
DUSt3R GA & 0.04 [$-$0.03, 0.10] & \wbar[black!55]{0.04} & 0.62 & 0.09 & -- & -- & -- \\
\bottomrule
\end{tabular*}
\end{table}

\subsection{Conflict-magnitude sweep: corrections before outputs}
\label{sec:supp-pa}
\begin{figure*}[tbp]%
\centering
\includegraphics[width=\textwidth]{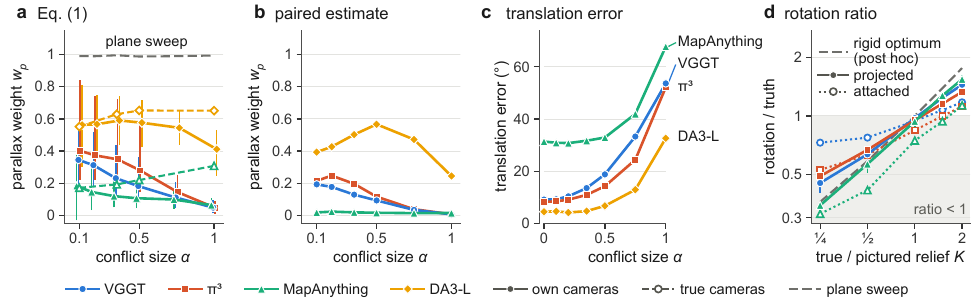}
\caption{\textbf{Under small conflicts, too, the models give the parallax little weight, except DA3-L.} Conflict size and the rigid camera ($N=8$, $\Phi=10^\circ$). (a--c) Morph (32 photographs): (a) parallax weight with 95\% photograph-cluster intervals, given the models' own (filled) or the true cameras (open), and the plane sweep; (b) paired estimate (no intervals), which avoids the collinearity of \cref{eq:wp} at small $\alpha$; (c) translation error ($\alpha=0$: matched consistent world). (d) New scenes (64 photographs, 95\% intervals): rotation ratio when the true relief is $K$ times the pictured one, for the projected photograph (filled) and an attached scrambled copy (open); dashed grey: the rigid optimum for the picture's depth (post hoc); shaded: ratio below one. In (d), at $K>1$ the models rotate the cameras further than the truth, which a pull toward small motion cannot produce.}
\label{fig:magnitude}
\end{figure*}
The registered conflict gain $g$ (slope of $\ln\hat d-\ln d_A$ on $\ln d_{B_\alpha}-\ln d_A$) equals $\beta + (1-\beta)\rho_A/\alpha$ for a predictor that compresses relief by a gain $\beta<1$, where $\rho_A$ is the share of the picture's depth variance; it therefore inflates as $\alpha\to0$ even for a pure-parallax method.
The plane sweep with ground-truth cameras reads $g = 4.4$ at $\alpha=0.1$ and $0.91$ at $\alpha=1$ (on the partial data available when the change was made: $3.9$ and $0.95$).
Before any model row was opened we switched to $w_p$ of \cref{eq:wp}, restricted the mask to textured pixels (where the reference reads $0.98$--$1.02$ for all $\alpha$) and aggregated photographs with inverse-variance weights.
\Cref{tab:supp-pa} reports $g$ and $w_p$ for both masks and three aggregators.

\begin{table}[!htbp]\centering\footnotesize\setlength{\tabcolsep}{9pt}
\begin{tabular}{@{}lcccccc@{}}\toprule
$\alpha$ & 0.1 & 0.2 & 0.35 & 0.5 & 0.75 & 1 \\
\midrule \multicolumn{7}{@{}l}{\emph{Registered gain $g$ (biased as $\alpha\to0$)}} \\
Plane sweep (GT) & 4.40 & 2.49 & 1.65 & 1.28 & 1.02 & 0.91 \\
VGGT & 0.28 & 0.21 & 0.18 & 0.17 & 0.14 & 0.11 \\
$\pi^3$ & $-$1.28 & $-$0.52 & $-$0.15 & $-$0.02 & 0.04 & 0.05 \\
MapAnything & 0.14 & 0.07 & 0.06 & 0.06 & 0.05 & 0.06 \\
DA3-L & 0.55 & 0.48 & 0.51 & 0.51 & 0.50 & 0.41 \\
\midrule \multicolumn{7}{@{}l}{\emph{$w_p$, full mask, inverse-variance weights}} \\
Plane sweep (GT) & 0.97 & 0.96 & 0.96 & 0.95 & 0.94 & 0.96 \\
VGGT & 0.21 & 0.20 & 0.15 & 0.10 & 0.04 & 0.01 \\
$\pi^3$ & 0.30 & 0.26 & 0.26 & 0.21 & 0.09 & 0.02 \\
MapAnything & 0.18 & 0.12 & 0.08 & 0.07 & 0.05 & 0.04 \\
DA3-L & 0.47 & 0.48 & 0.52 & 0.56 & 0.49 & 0.31 \\
\midrule \multicolumn{7}{@{}l}{\emph{$w_p$, textured mask, plain mean}} \\
Plane sweep (GT) & 0.83 & 0.83 & 0.84 & 0.85 & 0.89 & 0.93 \\
VGGT & 0.32 & 0.33 & 0.34 & 0.30 & 0.24 & 0.07 \\
$\pi^3$ & 0.49 & 0.46 & 0.54 & 0.53 & 0.33 & 0.06 \\
MapAnything & $-$0.50 & $-$0.20 & $-$0.05 & 0.03 & 0.10 & 0.10 \\
DA3-L & 0.87 & 0.76 & 0.70 & 0.69 & 0.61 & 0.33 \\
\midrule \multicolumn{7}{@{}l}{\emph{$w_p$, textured mask, median}} \\
Plane sweep (GT) & 0.98 & 0.96 & 0.99 & 0.97 & 0.97 & 0.97 \\
VGGT & 0.16 & 0.23 & 0.26 & 0.20 & 0.13 & 0.04 \\
$\pi^3$ & 0.37 & 0.42 & 0.47 & 0.36 & 0.23 & 0.07 \\
MapAnything & 0.15 & 0.11 & 0.08 & 0.08 & 0.08 & 0.07 \\
DA3-L & 0.57 & 0.57 & 0.59 & 0.59 & 0.54 & 0.32 \\
\midrule \multicolumn{7}{@{}l}{\emph{$w_p$, textured mask, inverse-variance weights (\cref{fig:magnitude}a; the registered test)}} \\
Plane sweep (GT) & 0.99 & 0.99 & 1.00 & 0.99 & 0.99 & 0.99 \\
VGGT & 0.35 & 0.31 & 0.23 & 0.18 & 0.11 & 0.05 \\
$\pi^3$ & 0.40 & 0.37 & 0.35 & 0.28 & 0.15 & 0.05 \\
MapAnything & 0.18 & 0.15 & 0.12 & 0.11 & 0.10 & 0.06 \\
DA3-L & 0.56 & 0.57 & 0.59 & 0.58 & 0.54 & 0.41 \\
\bottomrule\end{tabular}
\caption{\textbf{Conflict-magnitude sweep} ($N=8$, $\Phi=10^\circ$, 32 photographs, corrugation and terrain) under every statistic, mask and aggregator. The decline at large $\alpha$ is common to all variants except MapAnything's textured plain mean (flat at $0.10$); the small-$\alpha$ end depends on the aggregator.}
\label{tab:supp-pa}\end{table}

\subsection{Normative weights}
\label{sec:supp-jn}
In psychophysics, small conflicts measure how an observer averages its cues~\citep{young1993perturbation,landy1995measurement}; large ones can make it reject one cue~\citep{girshick2009probabilistic} or down-weight it smoothly without a full veto~\citep{knill2007robust}.
This section asks whether the models' low weight at full conflict is such a veto, relative to an observer that weights each cue by its reliability.
In short, VGGT's full-conflict weight falls short of this observer in both registered comparisons below; the weights of $\pi^3$ and MapAnything fall short of the observer built from external triangulation but miss the registered margin against the observer built from their own multi-view depth, whose reliability is low; DA3-L's weight falls short of neither.
A cue-combining observer that weights each cue by its reliability on consistent stimuli is the normative reference for small conflicts~\citep{ernst2002humans,hillis2004slant}. On the camera-set worlds, an earlier registered study built such an observer from each model's own cameras and triangulated correspondences (VGGT's own tracks; MASt3R matches for $\pi^3$ and MapAnything) and obtained $w^\ast = 0.49$, $0.32$ and $0.44$, far above the models' $w_p$ (registered secondary test for VGGT: $0.49$ vs.\ $0.07$, passed).
A second registered study measured, on the $\alpha=0$ worlds of the magnitude sweep (32 photographs on corrugation and terrain, 64 units), the parallax weight that a reliability-weighted observer would assign, $w^\ast = s^2_\text{pic}/(s^2_\text{pic}+s^2_\text{par})$.
On a 6-pixel grid of textured query points visible in all views ($\tau\ge4$, the mask of $w_p$), the picture cue is the model's own single-view depth of view 0 and the parallax cue triangulates them from view 0 and the horizontal views 3--7 (robust DLT, $4$\,px) with the model's own $\alpha=0$ cameras and its own tracks (VGGT) or MASt3R matches ($\pi^3$, MapAnything, DA3-L); $s^2$ is the squared $1.4826\,$MAD of each cue's log error in a world, and $w^\ast$ the mean of the per-world ratios.
Decision rule (confirmed if N1 and N2 hold; photograph-cluster bootstrap, $B=4000$, BH within each family of four): N1, $D_1=w_p(0.1)-\frac12w^\ast>0$ with CI$_\text{lo}>0$ for $\ge$2 of 4 models; N2, $D_2=w^\ast-w_p(1)>0.2$ with CI$_\text{lo}>0$ for $\ge$3 of 4, with the stored $w_p(\alpha)$ of \cref{fig:magnitude} (GPU, bf16). $w^\ast$ comes from CPU (fp32) runs (a GPU bf16 run gives the same decision, $|\Delta D|\le0.003$), with MapAnything's and DA3-L's own cameras from an earlier GPU run of the same worlds.
\begin{center}\footnotesize\setlength{\tabcolsep}{6pt}
\begin{tabular}{@{}lllll@{}}\toprule
 & VGGT & $\pi^3$ & MapAnything & DA3-L \\ \midrule
$w^\ast$ & 0.42 [0.35, 0.49] & 0.31 [0.23, 0.39] & 0.29 [0.21, 0.37] & 0.45 [0.35, 0.55] \\
$w^\ast_\text{true}$ & 0.62 [0.54, 0.69] & 0.83 [0.76, 0.89] & 0.89 [0.85, 0.93] & 0.92 [0.89, 0.95] \\
$w_p(0.1)$ & 0.35 [0.21, 0.54] & 0.40 [0.23, 0.82] & 0.18 [$-$0.02, 0.44] & 0.56 [0.30, 0.80] \\
$w_p(1)$ & 0.05 [0.01, 0.10] & 0.05 [0.01, 0.09] & 0.06 [0.03, 0.11] & 0.41 [0.24, 0.53] \\
$D_1$ (N1) & 0.14 [$-$0.00, 0.33] \xmark & 0.25 [0.07, 0.67] \cmark & 0.04 [$-$0.16, 0.30] \xmark & 0.34 [0.06, 0.59] \cmark \\
$D_2$ (N2) & 0.37 [0.29, 0.45] \cmark & 0.26 [0.17, 0.36] \cmark & 0.22 [0.13, 0.32] \cmark & 0.04 [$-$0.12, 0.25] \xmark \\
\bottomrule\end{tabular}
\end{center}
Intervals use this study's bootstrap seed (the magnitude study's own interval for VGGT's $w_p(0.1)$ is [0.20, 0.54]).
Both criteria held (N1 2/4, N2 3/4).
An audit reproduced every decisive number with separate code and a random quarter of the worlds bit for bit, and confirmed the decision, but found it fragile: MapAnything's $D_2$ clears 0.2 by $0.022$ (in 68\% of bootstrap resamples), and the decision fails if photograph 2 is dropped, if the inputs are re-encoded as JPEG q95 ($\pi^3$'s $D_2$ falls to $0.15$; post hoc), under median, trimmed-mean, unweighted or pooled-variance aggregation (registered variants), if $w^\ast$ is weighted like $w_p$ (registered by the audit), under the unclipped optimum for correlated cue errors (measured correlation $r\approx0.4$; post hoc), or within either surface family alone (post hoc). With VGGT's tracks instead of MASt3R matches, $\pi^3$'s $w^\ast$ falls by $0.05$ and its margin to $0.011$.
Robust across these variants are VGGT's veto ($D_2>0.2$ in all but the pooled variant, which a few failed cameras dominate) and, for VGGT, $\pi^3$ and MapAnything, a parallax weight at $\alpha=1$ significantly below $w^\ast$ (20--21 of 21--22 variants); DA3-L does not veto ($w_p(1)/w^\ast = 0.91$).
Post hoc: $w_p(0.1)-w^\ast$ is $-0.07$, $+0.09$, $-0.10$ and $+0.11$, every interval including zero, but \cref{eq:wp} inflates this end through collinearity (paired estimates below), and it is weakly identified (the intervals of $D_1$ have half-widths $0.17$--$0.30$, and $\pm0.05$ would need about 360--890 photographs; VGGT misses N1 by $0.004$). At $\alpha=1$ the models keep $0.12$, $0.16$, $0.23$ and $0.91$ of $w^\ast$.
Given the true cameras, which would raise the observer to $w^\ast_\text{true}$, MapAnything and DA3-L fall short of it by $0.58$ [0.51, 0.66] and $0.27$ [0.14, 0.47] at $\alpha=1$ (registered report).
$w^\ast$ is the weight of an external observer built from each model's own cameras, a matcher and a robust triangulation, measured on consistent worlds and on the points that all views see ($45\%$ of the textured grid, the mask of $w_p$), not the reliability of the model's internal parallax pathway; it assumes independent cue errors. Only aggregates are reliable: the two halves of a world's query points give values of $w^\ast$ that differ by $0.03$--$0.05$ on average, and JPEG q95 moves a single world's $w^\ast$ by $0.15$--$0.24$ on average.

\begin{table}[!tp]
\centering
\footnotesize
\setlength{\tabcolsep}{6pt}
\begin{tabular}{@{}lccccc@{}}
\toprule
 & $w^\ast_\text{self}$ & paired $w_p(0.1)$ & O1: $w^\ast_\text{self}-w_p(1)$ & O2: $w_p(0.1)-w^\ast_\text{self}$ & paired decline (post hoc) \\
\midrule
VGGT & 0.30 & 0.11 / 0.19 & 0.25 \cmark & 0.05 \xmark & 0.19 \\
 & [0.21, 0.40] & & [0.15, 0.35] & [$-$0.10, 0.22] & [0.15, 0.24] \\
$\pi^3$ & 0.18 & 0.07 / 0.22 & 0.13 \xmark & 0.22 \xmark & 0.21 \\
 & [0.12, 0.26] & & [0.06, 0.22] & [0.06, 0.56] & [0.16, 0.29] \\
MapAnything & 0.19 & $-$0.01 / 0.02 & 0.13 \xmark & $-$0.01 \xmark & 0.00 \\
 & [0.11, 0.28] & & [0.04, 0.21] & [$-$0.19, 0.20] & [$-$0.02, 0.02] \\
DA3-L & 0.31 & 0.24 / 0.39 & $-$0.10 & 0.25 & 0.15 \\
 & [0.24, 0.39] & & [$-$0.23, 0.08] & [0.04, 0.44] & [0.03, 0.30] \\
\bottomrule
\end{tabular}
\caption{\textbf{Observer built from the models' own cue reliabilities} ($\alpha=0$ morph worlds, 32 photographs $\times$ 2 surfaces). $w^\ast_\text{self}=s^2_\text{pic}/(s^2_\text{pic}+s^2_\text{par})$, with $s^2_\text{pic}$ from each model's single-view depth of the photograph and $s^2_\text{par}$ from its eight-view depth of the same surface carrying an attached phase-randomised copy (two seeds); the external $w^\ast$ and $w_p(\alpha)$ (main statistic of \cref{fig:magnitude}a) are those of the table above. Paired $w_p(0.1)$: $\alpha=0.1$ minus $\alpha=0$ worlds, without / with $\ln d_A$ and its spline as covariates (inverse-variance weights); paired decline: $w_p(0.1)-w_p(1)$ with the covariates. 95\% photograph-cluster intervals; 90\% for O2. Registered: O1 (decision rule; 1 of 3, not held) and O2 (0 of 3); DA3-L reported only.}
\label{tab:ownreliability}
\end{table}

\paragraph{An observer built from the models' own cue reliabilities.}
Human cue-combination studies use the reliability of the observer's own single-cue estimates~\citep{ernst2002humans,hillis2004slant}; a further registered study built this observer for each model on the same 64 units: $s^2_\text{pic}$ from the model's single-view depth of the reference photograph, and $s^2_\text{par}$ from its eight-view depth of the same $\alpha=0$ surface painted with a phase-randomised copy of the photograph attached to the surface (two seeds, variances averaged), which pictures no depth that disagrees with the parallax. Query points, $s^2$ and the per-world ratio are those above; their mean over units is $w^\ast_\text{self}$ (for 17 of the 32 photographs both surfaces give the same $\alpha=0$ world, which leaves the photograph-cluster bootstrap unaffected).
Decision rule (confirmed if O1 holds; $B=4000$; BH within each family of three): O1, $w^\ast_\text{self}-w_p(1)>0.2$ with CI$_\text{lo}>0$ for at least two of VGGT, $\pi^3$ and MapAnything; O2 (reported), $|w_p(0.1)-w^\ast_\text{self}|<0.2$ with the 90\% interval inside $\pm0.2$ (two one-sided tests) for at least two of the three. A registered reading covered the case that O1 fails because $w^\ast_\text{self}$ itself is low: the low weights must then be described as consistent with the models' own parallax reliability, not as a veto relative to their own optimum.

$w^\ast_\text{self}$ is $0.18$--$0.31$ (\cref{tab:ownreliability}), $0.10$--$0.14$ below the external $w^\ast$ of the same units (paired; every interval below zero), because the models' eight-view depth errs two to five times more than triangulation with their own cameras (median $s^2_\text{par}$ $0.0012$, $0.0031$, $0.0045$, $0.0027$ against $0.00025$, $0.0009$, $0.0021$, $0.0011$).
O1 held for VGGT only, so the rule did not hold (1 of 3). $\pi^3$ and MapAnything fall short of their own optimum significantly but by less than $0.2$, so the registered reading applies to them; VGGT's shortfall is a veto relative to its own optimum. O2 failed (0/3; MapAnything would pass without BH, but not with scan clusters, 90\% CI $[-0.26, 0.15]$). DA3-L's weight lies above its own optimum at every $\alpha$ in point estimate, though not significantly at $\alpha=1$ ($w_p(1)/w^\ast_\text{self}=1.32$ [0.76, 1.84]; $w^\ast_\text{self}-w_p(1)=-0.10$ [$-$0.23, 0.08]; VGGT, $\pi^3$, MapAnything $0.17$, $0.27$, $0.34$; post hoc).

The size of the shortfall depends on how the reliabilities are built: it exceeds $0.2$ with CI$_\text{lo}>0$ in 14 (VGGT), 3 ($\pi^3$) and 1 (MapAnything) of the 19 registered variants (counted post hoc). Per-world affine alignment, which removes the relief-gain error ($50\%$, $74\%$ and $26\%$ of $s^2_\text{par}$; post hoc), raises it to $0.35$, $0.33$ and $0.15$, and measuring the parallax cue on the smooth $B$ surfaces to $0.44$, $0.27$ and $0.18$; median, trimmed-mean, pooled-variance and inverse-variance aggregation lower it to at most $0.19$, for $\pi^3$ and MapAnything to intervals that include zero; attached random dots instead of the scrambled photograph give $0.32$, $0.15$ and $0.17$. JPEG q95 moves the shortfall by $+0.02$, $-0.03$ and $-0.04$ (DA3-L $+0.11$), the PR seed moves $w^\ast_\text{self}$ by at most $0.03$.
Post hoc, even on consistent $\alpha=0$ worlds the eight-view depth is no more reliable than the single-view depth (median per-world ratio of error variances $1.33$, $2.21$, $1.27$, DA3-L $1.51$; smaller in only $31$--$41\%$ of worlds), and its error variance is $1.7$--$2.6$ times that of an optimal combination of the two cues.

\paragraph{Small conflicts and collinearity.}
At $\alpha=0.1$ the regressors of \cref{eq:wp} are nearly collinear: over the 64 worlds $r(\ln d_A,\ln d_{B_{0.1}})$ has median $0.9985$ (range $0.987$--$0.99997$; median variance inflation 328), and the morph changes depth by only about $2\%$. The agreement of $w_p(0.1)$ with the external $w^\ast$ reported above rests on \cref{eq:wp} at $\alpha=0.1$, whose inverse-variance estimate this collinearity inflates: by $0.14$, $0.23$ and $0.18$ over the paired spline form below, comparable to ten times the same difference at $\alpha=1$ ($0.02$--$0.03$), as expected if chance correlations of picture-driven residuals with $\ln d_B$ are amplified by $1/\alpha$ (post hoc).
A paired estimator removes the picture's own influence, because the $\alpha$ and $\alpha=0$ worlds share the reference view: per world, $D=\ln\hat d(\alpha)-\ln\hat d(0)$ is regressed on $x=\ln d_{B_\alpha}-\ln d_{B_0}=\alpha(\ln d_B-\ln d_A)$. The own-reliability study registered two descriptive forms, $D$ on $x$ alone (literal) and with $\ln d_A$ and a natural cubic spline of it as covariates; a third study fitted $D=c+\beta x+\gamma\ln d_A$ (post hoc) to separately saved predictions on another pixel grid and mask, with plain-mean, median and inverse-variance aggregation.
The literal form is biased low: $x$ correlates with $\ln d_A$ ($r=-0.90$), so a change $\gamma$ of the picture's gain between the two worlds enters its slope as $\gamma\,r\,\mathrm{sd}(\ln d_A)/\mathrm{sd}(x)$, which grows as $1/\alpha$. A model that adds the new relief without lowering its reliance on the picture has $\gamma>0$; VGGT's $\gamma=0.028$ [0.021, 0.036] at $\alpha=0.1$ lowers its plain-mean slope from $0.34$ to $0.12$. With the covariate, the slope measures the response to the new structure $\ln d_B$, as $w_p$ does in \cref{eq:wp}.

At $\alpha=0.1$ the literal and spline forms are given in \cref{tab:ownreliability} and the two-regressor form in \cref{tab:supp-std-nw} (plain means $0.34$ [0.25, 0.45], $0.27$ [0.03, 0.44] and $0.06$ [0.01, 0.11]; DA3-L's per-pixel predictions were not saved); all lie below the weights from \cref{eq:wp} in the table above. Inverse-variance weights favour worlds whose depth hardly changes, hence the spread between aggregators; per world the two-regressor slope differs by about $0.02$ between split halves of the pixels, whereas \cref{eq:wp} has standard errors of $0.15$--$0.22$.
At $\alpha=1$ the paired forms give VGGT, $\pi^3$ and MapAnything at most $0.04$ (MapAnything's two-regressor plain mean aside, $0.11$ [0.01, 0.36]; median $0.01$). The decline from $\alpha=0.1$ to $1$ thus survives pairing for VGGT and $\pi^3$ (\cref{tab:ownreliability}; post hoc), DA3-L declines by $0.15$, and MapAnything, whose paired weight is about $0.02$ at every $\alpha$, does not decline. The paired small-conflict weights lie below the own-reliability optimum for VGGT and MapAnything ($-0.10$ [$-$0.19, $-$0.01] and $-0.17$ [$-$0.24, $-$0.10]; 90\% intervals, spline form) and within $\pm0.2$ of it for $\pi^3$ ($+0.04$ [$-$0.04, 0.13]); all four lie below the external $w^\ast$.

\subsection{What counts as a picture: parallax span}
\label{sec:supp-jz}
\begin{figure}[tbp]
\centering
\begin{minipage}[c]{3.15in}\includegraphics{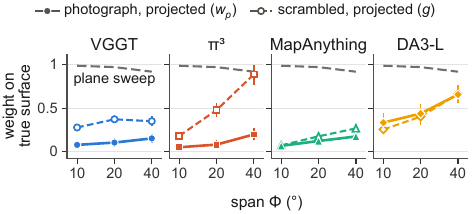}\end{minipage}\hfill
\begin{minipage}[c]{\dimexpr\linewidth-3.15in-0.2in\relax}
\caption{\textbf{At a $40^\circ$ span the projected scrambled copy gets more weight on the true surface than the projected photograph, for VGGT, $\pi^3$ and MapAnything} (64 photographs, both orbit signs, $N=8$). Weight on the true surface of the projected photograph ($w_p$, solid) and of its phase-randomised copy projected from the reference view (relief gain $g$, dashed) as the span grows; the relief parallax is $0.8$--$1.0$, $1.5$--$1.9$ and $2.8$--$3.5$ patches of the models' inputs. 95\% scan-cluster intervals; grey: plane sweep with the true cameras.}
\label{fig:span}
\end{minipage}
\end{figure}

\emph{Design (registered).} The 64 photographs of the camera study on the new scenes (\cref{sec:supp-jp}; corrugation and terrain, $N=8$) were re-rendered with both orbit signs (that study drew one per photograph and surface) at spans of $10^\circ$, $20^\circ$ and $40^\circ$, each view rasterised once for all paints: the projected photograph (photo proj.@B), a phase-randomised copy projected or attached (PR proj.@B, PR att.@B; two seeds each), and the matched consistent world (photo@A). Beyond the motion of the fixation plane, the relief displaces points in the farthest view by a median of $12.0$, $23.6$ and $44.2$\,px, i.e.\ $0.75$--$0.96$, $1.48$--$1.89$ and $2.76$--$3.54$ patches of the models' inputs (\cref{tab:supp-jz,fig:span}); the evaluated pixels are the same at every span. A registered exclusion rule, applied to the stimuli before any model output, dropped a cell (photograph, surface, orbit sign) at all spans if at any span fewer than $98\%$ of a view's pixels hit the mesh, more than $20\%$ of the farthest view lay on stretched (rubber-sheet) triangles, or the mask had fewer than 2000 pixels: 16 of 256 cells, all at $40^\circ$ (3 coverage, 13 stretch); 240 cells and all 64 photographs remain. At $10^\circ$ the worlds with the orbit sign used there reproduce the stimuli and the primary models' outputs of \cref{sec:supp-jp} bit for bit; with the second sign, the excluded cells and the mask shared by all spans, the $10^\circ$ rows of \cref{tab:supp-jz} differ slightly from the values given there and in \cref{sec:picture}. A photograph's value is the mean over its kept cells (PR seeds averaged within cells); BH within each family of the three primary models. A registered extension to one-sided spans of $60^\circ$ and $90^\circ$, symmetric orbits, deeper true relief and a doubled input resolution follows in \cref{sec:supp-jp2}.

\begin{table}[!tp]
\centering
\footnotesize
\setlength{\tabcolsep}{6pt}
\begin{tabular}{@{}llcccccc@{}}
\toprule
 & $\Phi$ & patches & $w_p$ photo & $g$ PR proj. & $g$ PR att. & $\Delta_3$ & HI (\textdegree) \\
\midrule
VGGT & 10\textdegree & 0.87 & 0.08 & 0.28 & 0.90 & 0.20 & 51.7 \\
 & 20\textdegree & 1.71 & 0.11 & 0.37 & 0.89 & 0.27 & 41.9 \\
 & 40\textdegree & 3.20 & \textbf{0.15} [0.10, 0.21] & 0.35 & 0.91 & \textbf{0.20} [0.12, 0.27] & 32.1 \\
$\pi^3$ & 10\textdegree & 0.96 & 0.05 & 0.18 & 1.28 & 0.13 & 43.7 \\
 & 20\textdegree & 1.89 & 0.08 & 0.48 & 1.52 & 0.40 & 39.2 \\
 & 40\textdegree & 3.54 & \textbf{0.20} [0.13, 0.27] & 0.89 & 1.57 & \textbf{0.69} [0.57, 0.81] & 29.5 \\
MapAnything & 10\textdegree & 0.87 & 0.07 & 0.07 & 0.53 & 0.01 & 37.1 \\
 & 20\textdegree & 1.72 & 0.12 & 0.18 & 0.76 & 0.05 & 29.3 \\
 & 40\textdegree & 3.22 & \textbf{0.18} [0.13, 0.22] & 0.27 & 0.89 & \textbf{0.09} [0.03, 0.16] & 21.4 \\
\midrule
DA3-L & 10\textdegree & 0.84 & 0.33 & 0.26 & 0.83 & $-$0.08 & 21.8 \\
 & 20\textdegree & 1.66 & 0.44 & 0.40 & 0.93 & $-$0.04 & 16.0 \\
 & 40\textdegree & 3.11 & 0.66 [0.56, 0.75] & 0.66 & 0.95 & 0.01 [$-$0.09, 0.10] & 12.6 \\
CUT3R & 10\textdegree & 0.75 & 0.11 & 0.22 & 0.62 & 0.11 & 42.6 \\
 & 20\textdegree & 1.48 & 0.17 & 0.35 & 0.78 & 0.18 & 34.2 \\
 & 40\textdegree & 2.76 & 0.18 [0.10, 0.26] & 0.40 & 0.82 & 0.23 [0.13, 0.32] & 32.9 \\
\midrule
Plane sweep & 10\textdegree & -- & 0.99 & 1.00 & 1.00 & 0.01 & -- \\
(GT cams) & 20\textdegree & -- & 0.97 & 1.00 & 1.00 & 0.02 & -- \\
 & 40\textdegree & -- & 0.92 [0.86, 0.98] & 0.98 & 0.99 & 0.06 [0.01, 0.12] & -- \\
\bottomrule
\end{tabular}
\caption{\textbf{Parallax span} (64 photographs, 240 cells, $N=8$). Patches: median relief parallax in the farthest view ($12.0$, $23.6$, $44.2$\,px of the $512\times384$ image) in patches of each model's input. $w_p$: \cref{eq:wp} on the projected photograph; $g$: relief gain of the phase-randomised copy projected from the reference view or attached to the surface; $\Delta_3=g(\text{PR proj.})-w_p(\text{photo proj.})$, paired within cells; HI: hijack index of the projected photograph (62 photographs with a valid consistent world). 95\% scan-cluster intervals at $40^\circ$. Bold: registered (Z2, Z3); the rest descriptive. DA3-L and CUT3R (secondary): PR seed 0; plane sweep (true cameras): one orbit sign, seed 0.}
\label{tab:supp-jz}
\end{table}

\emph{Decision rule.} The study's hypothesis counts as confirmed if Z2 and Z3 hold, each for at least two of VGGT, $\pi^3$ and MapAnything: Z2, the projected photograph's $w_p$ at $40^\circ$ is below $0.5$ with CI$_\text{hi}<0.6$; Z3, $\Delta_3=g(\text{PR proj.},40^\circ)-w_p(\text{photo proj.},40^\circ)>0$, paired within cells, with CI$_\text{lo}>0$. Z1, $g(\text{PR proj.},40^\circ)-g(\text{PR proj.},10^\circ)>0$ with CI$_\text{lo}>0$, was reported outside the rule. Because a synthetic self-test showed that Z3 could pass on an offset already present at $10^\circ$, the growth $\Delta_3(40^\circ)-\Delta_3(10^\circ)$ was added as a descriptive contrast before any stimulus existed.

\emph{Results.} The rule held: Z2 and Z3 hold for all three primary models ($q\le0.004$), and so does Z1 ($0.07$ [0.01, 0.14], $0.71$ [0.61, 0.81], $0.20$ [0.16, 0.23]). The rule held literally, in three different patterns.
For $\pi^3$ the projected scrambled copy is released as the parallax grows while the photograph's weight stays low: $\Delta_3$ grows by $0.56$ [0.46, 0.66] from $10^\circ$, holds in every pre-specified variant, and is $0.61$ [0.47, 0.75] net of the plane sweep's own $\Delta_3$ on the same cells (post hoc).
VGGT's $\Delta_3$ is $0.20$ already at $10^\circ$ and does not grow ($-0.00$ [$-$0.07, 0.07]; net of the plane sweep $0.14$ [0.01, 0.26], post hoc), a constant discount of photographic content; parallax barely releases its projected scrambled copy, and its Z1 loses its lower bound under scene clusters, with PR seed 0 or orbit sign $+1$ alone and on corrugations alone, and is about as large as the difference between the two PR seeds ($-0.06$ [$-$0.12, $-$0.01]).
MapAnything's $\Delta_3$ lies within its JPEG noise floor, loses its lower bound under the median, for one orbit sign and on corrugations, and is not significant net of the plane sweep ($0.05$ [$-$0.06, 0.15]; post hoc).
DA3-L (secondary) follows the parallax for both paints at $40^\circ$, so for it anchoring plus a parallax too small to read suffices; CUT3R behaves like the primary models.
Z2 holds for all three in every pre-specified variant (medians, trimmed means, leave-one-scan-out, 14 scene clusters, single seeds, signs and surfaces, high-stretch cells removed, other masks and estimators; upper bounds $\le0.36$), and Z3 for VGGT and $\pi^3$. JPEG q95 re-encoding (30 cells of 16 photographs) shifts Z2 by $-0.08$, $-0.01$, $+0.11$ and Z3 by $+0.14$ [0.00, 0.29], $-0.01$, $-0.17$ [$-$0.32, $-$0.03], the PR seed shifts Z3 by at most $0.03$: $\pi^3$'s effects exceed every floor more than fivefold, VGGT's $\Delta_3$ is $1.4$ times its JPEG shift, and MapAnything's is below its own.

\emph{Cameras and confidence (descriptive).} The hijack index of the projected photograph falls with the span but stays high (\cref{tab:supp-jz}); that of the projected scrambled copy falls to $9.7^\circ$ for $\pi^3$ but returns to $38.0^\circ$ for VGGT (baseline $1.75$ times the true one). Part of the decline belongs to the control: at $40^\circ$ a mean $36\%$ of the farthest consistent view lies on stretched triangles ($12\%$ at $10^\circ$; the consistent worlds' mesh margin was tripled at $20^\circ$ and $40^\circ$ after registration but before any model output), and for the 17 photographs whose consistent world stays within the $20\%$ threshold (pre-specified variant) the index at $40^\circ$ is $37.1^\circ$, $29.3^\circ$, $30.3^\circ$, $19.0^\circ$ and $33.6^\circ$ (VGGT, $\pi^3$, MapAnything, DA3-L, CUT3R).
The models' reference-view confidence (median over the mask) is lower on the projected photograph than on the consistent world (AUC $0.85$--$0.98$ for VGGT, $\pi^3$ and DA3-L at every span, MapAnything $0.67$--$0.79$, CUT3R $0.59$--$0.64$; plane-sweep ZNCC $0.42$--$0.44$) and lower on projected than on attached scrambled texture over the same surface and cameras (VGGT $0.79$--$0.83$, $\pi^3$ $0.74$--$0.83$, DA3-L $0.56$--$0.69$, CUT3R $0.55$, MapAnything $0.35$--$0.54$; plane sweep $0.43$--$0.45$); comparing the projected photograph with the attached scrambled texture (post hoc) mostly measures matchability (plane sweep $0.67$--$0.70$). The confidence registers the anchoring; the depth still follows the projection.

\emph{Audit.} An audit recomputed the decision from the per-world rows and the saved depth maps (per-world $|\Delta w_p|\le3\cdot10^{-4}$; the rule also holds with BH over all six tests), re-applied the exclusion rule and checked that the images carry the true relief and that the evaluated pixels do not depend on the paint. Taken literally, its own registered criterion that the reference view be bit-identical to the photograph refutes the decision, because of the one-grey-level resampling difference of (iv); the audit relaxed this stimulus-only criterion post hoc, before computing any decision statistic, and then confirmed the decision. Its qualifications:
(i) Only $\pi^3$'s effect grows with the span; VGGT's is a constant offset, and MapAnything's cannot be separated from the paints' different matchability (leave-one-scene-out lower bound $-0.008$; on the 16-photograph JPEG subset its sign flips, $0.09\to-0.08$, post hoc).
(ii) The weights rest on each model's own cameras: $w_p(40^\circ)$ rises over the covisibility tertiles of the cells (VGGT $0.06$, $0.15$, $0.21$; $\pi^3$ $0.13$, $0.15$, $0.26$; MapAnything $0.06$, $0.18$, $0.26$) and is $0.44$, $0.46$ and $0.31$ (post hoc) in the worlds whose own translation error is at most $15^\circ$ ($0.11$--$0.16$ in the others).
(iii) The phase-randomised copy matches the photograph's global amplitude spectrum (within $1$--$3\%$, unwindowed; post hoc) but not its local statistics: in the evaluated region its local contrast ($9\times9$ standard deviation) is about $1.6$ times the photograph's ($9.0$ vs.\ $5.6$ grey levels; higher in $88\%$ of the cells) and its gradients are not sparse (DoG kurtosis $0.0$ vs.\ $6.7$); on contrast-matched pixels $\Delta_3$ is $0.17$ [0.08, 0.27], $0.70$ [0.56, 0.85] and $0.08$ [$-$0.00, 0.16].
(iv) The reference view equals the photograph up to $\pm1$ grey level of resampling (in $12\%$ of the pixels) rather than bit for bit.
(v) A re-run of a random quarter of the photographs reproduced the saved predictions bit for bit. Given the true intrinsics and poses through the official conditioning (MapAnything's median translation-direction error $2.1^\circ$ and $0.7^\circ$ at $10^\circ$ and $40^\circ$), MapAnything's $w_p$ at $40^\circ$ rises from $0.18$ to $0.46$ [0.40, 0.52] (paired change $+0.28$ [0.23, 0.34]; intrinsics alone $0.20$), which the audit's registered criterion reads as partly camera-limited because it stays below $0.5$, by a margin smaller than its JPEG shift ($+0.09$ [0.04, 0.15]). Its $\Delta_3$ (PR seed 0) falls to $0.04$ [$-$0.03, 0.10] because the projected scrambled copy is released alike ($0.27\to0.50$): MapAnything's content effect does not persist with the true cameras, although both projected paints stay $0.36$--$0.40$ below the attached one (post hoc). DA3-L (descriptive), whose $w_p$ at $40^\circ$ is already $0.66$ with its own cameras, gives $0.61$ [0.56, 0.67] with the true ones (change $-0.04$ [$-$0.11, 0.02]) and $\Delta_3=0.16$ [0.10, 0.21].

\subsection{Parallax psychometrics: span, relief and resolution}
\label{sec:supp-jp2}
This registered extension of the span study (\cref{sec:supp-jz}) asked how the photograph's parallax weight grows with the relief parallax, varied through the span, the true relief and the input resolution, and where the parallax overrides the picture (\cref{fig:psychometric} in \cref{sec:psychometric-main}, and \cref{tab:supp-jp2}).

\emph{Design (registered).} The span study's 64 photographs (64 DIODE scans from 14 scenes), surfaces, paints, orbit signs, 240 kept cells and $N=8$; its $10^\circ$, $20^\circ$ and $40^\circ$ worlds and predictions enter unchanged.
\emph{Span}: the one-sided orbit widened to $\Phi=60^\circ$ and $90^\circ$ (mesh margins tripled at $60^\circ$; default at $90^\circ$, where the farthest cameras lie in the surface's mean plane and larger margins would place them inside the relief).
\emph{Symmetric orbit} (a registered robustness arm without grazing views): views over $\pm\Phi/2$ about the reference view (\cref{sec:supp-geometry}) at $60^\circ$ and $90^\circ$, one orbit sign.
\emph{Relief}: at $10^\circ$ with unchanged cameras, the true log relief about $Z_0$ scaled by $s=2$ and $3$, $\ln d'-\ln Z_0=s\,(\ln d_B-\ln Z_0)$, which raises the ratio of true to pictured log relief from $0.38$ ($s=1$) to $0.76$ and $1.14$ (medians).
\emph{Resolution}: the $10^\circ$ and $20^\circ$ worlds (one sign) rendered at $1024\times768$ and given to VGGT, $\pi^3$, MapAnything and DA3-L at their default and at twice the linear input size (VGGT 1036 pixels wide through a copy of its official preprocessing, $\pi^3$ four times its pixel limit, MapAnything a longest side of 1036, DA3-L a processing resolution of 1008), doubling the parallax in patches; a registered gate S required that a model still work at $2\times$ on the consistent worlds (relief gain within $[0.6, 1.6]$, translation error at most $10^\circ$ above that at $1\times$, finite depth).
The evaluated pixels are the span study's that all seven other views see; a world is valid if its cell is kept, no camera lies behind the surface and at least 2000 pixels remain. At one-sided $90^\circ$ the farthest views graze the surface and 152 of the 240 worlds remain (45 of 113 corrugation and 107 of 127 terrain cells); every other condition keeps all its worlds.
The relief parallax $x$ is, as in \cref{sec:supp-std}, the median displacement over these pixels of the true surface's points in the farthest view relative to points on the fixation plane (symmetric orbit: the larger of its two extreme views), in patches of each model's input: $0.87$, $1.71$, $3.20$, $4.42$ and $4.94$ VGGT patches at one-sided $10$--$90^\circ$, $1.74$ and $2.55$ at $s=2$ and $3$, $2.97$ and $4.58$ on the symmetric orbits (photograph means), and $3.42$ patches of the doubled input at $20^\circ$.
Models are the span study's (CUT3R one orbit sign at $60^\circ$, $90^\circ$ and deeper relief; plane sweep one sign). Slopes are formed within cells, pooled within a photograph and averaged over photographs.

\emph{Decision rule.} The study's hypothesis counts as confirmed if P1 and P2 hold, each for at least two of the three primary models with BH $q<0.05$: P1, the slope of $w_p$ on $\log_2x$ over the one-sided spans $10$--$90^\circ$ and the two relief conditions is positive with CI$_\text{lo}>0$; P2, $w_p$ at one-sided $90^\circ$ is below $0.5$ with CI$_\text{hi}<0.6$. Registered outside the rule: P3, $\Delta_3=g(\text{PR proj.})-w_p(\text{photo proj.})$ within world pairs is positive with CI$_\text{lo}>0$ for at least two models at $60^\circ$ and at $90^\circ$; P4, for the models that pass gate S, $D=w_p(2\times)-w_p(1\times)$ on the same renders exceeds $0.1$ with CI$_\text{lo}>0$ for at least one model at $10^\circ$ or $20^\circ$; P5, the slope of the hijack index on $\log_2\Phi$ (one-sided spans) is negative with CI$_\text{hi}<0$ for at least two models. The registered readings (P1 and P2 together: a parallax pathway that a larger parallax engages while depth still follows the picture; a failed P4: no patch-quantisation limit) are replaced by qualifications (i) and (v) below.

\begin{table}[!htbp]
\centering
\footnotesize
\setlength{\tabcolsep}{6pt}
\begin{tabular}{@{}lccccccccc@{}}
\toprule
 & \multicolumn{4}{c}{$w_p$, one-sided span} & sym. & relief & $g$ PR & P1 & P4 \\
\cmidrule(lr){2-5}
 & 10\textdegree & 40\textdegree & 60\textdegree & 90\textdegree & 90\textdegree & $\times3$ & 90\textdegree & slope & $D(20^\circ)$ \\
\midrule
VGGT & 0.08 & 0.15 & 0.18 & \textbf{0.35} & 0.29 & 0.02 & 0.58 & \textbf{0.067} & 0.030$^\ast$ \\
$\pi^3$ & 0.05 & 0.20 & 0.33 & \textbf{0.39} & 0.35 & 0.03 & 0.75 & \textbf{0.090} & 0.097 \\
MapAnything & 0.07 & 0.18 & 0.15 & \textbf{0.05} & 0.21 & 0.04 & 0.45 & \textbf{0.035} & 0.073 \\
\midrule
DA3-L & 0.33 & 0.66 & 0.78 & 0.77 & 0.82 & 0.13 & 0.74 & -- & 0.064 \\
CUT3R & 0.11 & 0.18 & 0.22 & $-$0.03 & -- & 0.06 & 0.42 & -- & -- \\
\midrule
Plane sweep & 0.99 & 0.92 & 0.79 & $-$0.03$^\S$ & 0.85 & 0.92 & 0.81 & -- & -- \\
(GT cams) & & & & & & & & & \\
\bottomrule
\end{tabular}
\caption{\textbf{Parallax psychometrics} (64 photographs; photograph means). $w_p$: \cref{eq:wp} on the projected photograph, one-sided spans (both orbit signs; the plane sweep one sign, CUT3R one at $60^\circ$, $90^\circ$ and relief $\times3$), the symmetric $90^\circ$ orbit (sym.; one sign) and the true relief tripled at $10^\circ$; $g$ PR: relief gain of the projected phase-randomised copy at one-sided $90^\circ$; P1: slope of $w_p$ per doubling of the relief parallax (spans and relief pooled within cells); P4: $w_p(2\times)-w_p(1\times)$ at $20^\circ$ on the same $1024\times768$ renders. Relief parallax at the farthest view against the fixation plane, in VGGT patches: $0.87$, $3.20$, $4.42$, $4.94$ (one-sided), $4.58$ (sym.), $2.55$ (relief $\times3$). Bold: the registered tests P1 and P2 (intervals in the text). $^\ast$VGGT fails the registered $2\times$ gate, so its P4 was not tested. $^\S$Per-world fits unstable (per-world median $0.66$). DA3-L and CUT3R: secondary.}
\label{tab:supp-jp2}
\end{table}

\emph{Results.} The rule held: P1 and P2 hold for all three primary models. P1 is $0.067$ [0.040, 0.097], $0.090$ [0.058, 0.124] and $0.035$ [0.016, 0.058] per doubling of the parallax ($q=0.00025$), P2 $0.35$ [0.20, 0.51], $0.39$ [0.22, 0.60] (upper bound $0.595$) and $0.05$ [$-$0.05, 0.15]. Of the secondary tests, P3 holds at $60^\circ$ ($0.08$ [0.001, 0.16], $0.59$ [0.49, 0.69], $0.15$ [0.08, 0.22]) and at $90^\circ$ ($0.23$ [0.01, 0.44], $0.36$ [0.17, 0.52], $0.40$ [0.20, 0.65]); P5 holds ($-8.6^\circ$, $-8.5^\circ$ and $-7.9^\circ$ per doubling of $\Phi$); and P4 fails: VGGT fails gate S (its consistent-world translation error at $10^\circ$ rises from $8.39^\circ$ to $18.53^\circ$ at $2\times$, against a limit of $18.39^\circ$), and no other model reaches $0.1$ ($\pi^3$ $0.02$ [$-$0.05, 0.09] at $10^\circ$ and $0.097$ [0.017, 0.182] at $20^\circ$, MapAnything $0.045$ and $0.073$, DA3-L $0.059$ and $0.064$).

\emph{The span raises the weight; the relief does not.} The span conditions alone give slopes of $0.064$, $0.088$ and $0.034$, the relief conditions alone $-0.037$, $-0.017$ and $-0.021$. Scaling the true relief at fixed cameras lowers every weight (VGGT at $s=1$, $2$, $3$: $w_p$ $0.08$, $0.04$, $0.02$; projected scrambled copy $0.28$, $0.12$, $0.07$; attached copy $0.93$, $0.44$, $0.26$), because the networks' predicted relief barely follows the true relief (post hoc): relative to $s=1$, it grows only $0.74$--$1.58$ times at $s=3$ (VGGT $0.74$--$0.89$, $\pi^3$ $1.33$--$1.49$, MapAnything $1.43$--$1.58$ over the three paints; under the attached scrambled copy, which nothing contradicts, $0.85$, $1.33$ and $1.51$), while the plane sweep's grows $3.11$ times ($2.02$ at $s=2$; projected scrambled copy; about $2.8$ times for the projected photograph). At matched parallax ($\Phi=20^\circ$ against $s=2$, $1.71$ against $1.74$ VGGT patches) the span gives the photograph $0.068$ [0.041, 0.100], $0.054$ [0.027, 0.085] and $0.076$ [0.055, 0.098] more weight (DA3-L $0.25$), the projected scrambled copy $0.25$, $0.36$ and $0.12$ more gain and the attached copy $0.45$, $0.77$ and $0.42$, whereas the plane sweep's projected copy differs by $-0.009$ [$-$0.025, 0.005] (post hoc): $w_p$ is not a function of the parallax magnitude alone (qualification (i)).

\emph{Depth still follows the picture at wide spans.} At one-sided $90^\circ$ (P2), 22 and 20 of 64 photographs give VGGT and $\pi^3$ a weight of $0.5$ or more, and with orbit sign $+1$ alone their means are $0.53$ [0.29, 0.85] and $0.51$ [0.31, 0.72], so that the rule would fail. On the symmetric $90^\circ$ orbit, which has no grazing views and where the plane sweep gives $0.85$ (per-world median $0.94$), the weights are $0.29$ [0.20, 0.40], $0.35$ [0.23, 0.48] and $0.21$ [0.13, 0.29], all intervals below $0.5$; this is the main evidence that depth still follows the picture at a $90^\circ$ span (qualification (iii)). MapAnything's weight falls beyond $40^\circ$ while the gain of its projected scrambled copy rises ($0.27$, $0.30$, $0.45$); this study did not condition on the true cameras, which raise MapAnything's weight at $40^\circ$ (\cref{sec:supp-jz}).

\emph{Where the parallax overrides the picture.} Only DA3-L (secondary) follows the parallax at wide spans: its weight is $0.33$, $0.44$, $0.66$, $0.78$ and $0.77$ from $10^\circ$ to $90^\circ$, its hijack index falls to $3.8^\circ$ and $-0.4^\circ$ at $60^\circ$ and $90^\circ$, and the registered world-level fit of $w_p$ on $\log_2x$ crosses $0.5$ at $2.7$ [1.7, 4.5] patches (registered units), between the $20^\circ$ and $40^\circ$ spans; on the span conditions alone it crosses at $1.1$ [0.5, 1.9] patches (post hoc). For VGGT, $\pi^3$, MapAnything and CUT3R the fitted crossing lies far outside the tested range or does not exist, so we report none (CUT3R: $0.11$, $0.17$, $0.18$, $0.22$ and $-0.03$ from $10^\circ$ to $90^\circ$).

\emph{Resolution and cameras.} For the models that pass gate S, doubling the input size changes $w_p$ by $0.02$--$0.10$ (P4); at a similar parallax in patches ($2\times$ at $20^\circ$ against $1\times$ at $40^\circ$) the weights are similar ($0.15$, $0.18$, $0.21$ and $0.52$ against the $40^\circ$ column of \cref{tab:supp-jp2} for VGGT, $\pi^3$, MapAnything and DA3-L), but the doubled input is out of distribution for the primary models (qualification (v)). The hijack index falls to $20.2^\circ$, $19.5^\circ$ and $15.4^\circ$ at one-sided $90^\circ$ (P5; $10^\circ$: \cref{tab:supp-jz}). Part of this fall belongs to the consistent controls, which are rubber-sheeted at wide spans (median stretched fraction of the farthest view $0.56$ and $0.61$ at $60^\circ$ and $90^\circ$; $0.26$ and $0.38$ on the symmetric orbits): with controls stretched at most $20\%$ (40 photographs) $\pi^3$'s slope is $-4.6^\circ$ [$-$8.8, 1.1] (VGGT $-9.5^\circ$, MapAnything $-6.7^\circ$).

\emph{Robustness and noise floors (pre-specified).} P1 holds for $\pi^3$ in every variant (the span study's, low-stretch or high-hit worlds, masks of the pixels seen by four of the seven other views or without the visibility restriction) and for VGGT in all but one, the registered arm-common masks (the pixels visible in every condition of an arm), on which P1 is $0.05$ [$-$0.00, 0.10], $0.09$ [0.05, 0.13] and $-0.00$ [$-$0.03, 0.03]; MapAnything's also loses its lower bound on corrugations and with the orbit signs of the earlier studies. P2's upper bound exceeds $0.6$ for $\pi^3$ with scene clusters ($0.620$), on terrain, with either orbit sign alone or the earlier studies' signs, on low-stretch worlds and in some leave-one-scan-out fits (up to $0.64$), and for VGGT with orbit sign $+1$ (orbit sign $-1$: $0.22$, $0.32$, $0.00$; corrugations $0.11$, $0.02$, $0.02$; terrain $0.39$, $0.43$, $0.07$). VGGT's P3 is not robust (lower bound $0.001$ at $60^\circ$; symmetric $90^\circ$ $0.13$ [$-$0.06, 0.31]); $\pi^3$'s holds in every variant. JPEG q95 re-encoding (photographs 0--15, one sign) shifts $w_p$ at $90^\circ$ by $-0.14$ [$-$0.32, 0.01], $0.00$ and $+0.16$ [$-$0.03, 0.33], at $60^\circ$ by $-0.08$, $-0.01$ and $+0.10$, and P1 by $-0.02$, $-0.00$ and $+0.04$. On another GPU type the span study's own stimuli ($10^\circ$ and $40^\circ$) change by a median of $0.0006$--$0.0012$ per world in $w_p$ (largest $0.011$) and $0.11$--$0.22^\circ$ in translation error, and at $60$--$90^\circ$ by $0.001$--$0.003$ (up to $0.6$ in ill-conditioned worlds); renders of $1024$ instead of $512$ pixels change $w_p$ by at most $0.02$ at the default input; the two scrambled-copy seeds change P3 by at most $0.11$ (median per-world $|\Delta g|$ $0.05$--$0.07$).

\emph{Post hoc analyses and looks.} Relief tracking, the matched-parallax comparison and the span-only crossover were each written down before they were computed; the plane-sweep line of \cref{fig:psychometric} was shortened after seeing the data (post hoc). No deviation changed a registered element; of five recorded mid-run looks, the registered analysis first ran, unchanged, once the data of P1, P2, P3 and P5 were complete.

\emph{Audit.} An audit reproduced every per-world weight from the saved depth maps with its own estimator (largest difference $0.002$) and both tests; a re-run of a random quarter of the photographs on another GPU type matched within a median $|\Delta w_p|$ of $0.0003$--$0.0026$, and the decision is unchanged with the re-run values. Two of its registered stimulus checks fired. Without the 28 worlds that its photometric check flagged (two low-texture photographs and two grazing $90^\circ$ worlds) the rule holds (P1 $0.061$, $0.082$, $0.035$; P2 $0.332$, $0.383$, $0.036$). Its visibility check failed at $60^\circ$ and $90^\circ$; a post hoc diagnostic traced the failure to the check's own tolerance (the pixels that it alone judged visible in all views differ between views by more than 6 grey levels in $77\%$ and $90\%$ of cases, against $17\%$ and $34\%$ of the pixels that both tests accept), and the literal rule, which drops both spans, leaves P2 undefined rather than reversed. Its qualifications, which we adopt:
(i) \emph{Span, not parallax magnitude.} P1 is an effect of widening the orbit: at nearly equal parallax $w_p$ differs between conditions by up to $0.26$ (VGGT from $60^\circ$ to $90^\circ$ $+0.155$ [0.022, 0.299], MapAnything $-0.126$ [$-$0.216, $-$0.039]; MapAnything from the one-sided to the symmetric $90^\circ$ orbit $+0.258$), and on pixels visible at every span the span slope is $0.076$ [0.003, 0.172] (without $90^\circ$ $0.027$ [$-$0.026, 0.084]), $0.136$ [0.068, 0.205] and $-0.001$ [$-$0.041, 0.043]: MapAnything shows no span effect on fixed pixels.
(ii) \emph{A registered extension, not an independent confirmation.} The sign of P1 was foreseeable from the span study's data, which the registration read: on its $10$--$40^\circ$ conditions alone the slope is already $0.039$, $0.077$ and $0.057$ (intervals above zero), and on the new conditions alone it is $0.016$ [$-$0.043, 0.077], $-0.105$ [$-$0.201, $-$0.021] and $0.015$ [$-$0.041, 0.081]. The one-sided $60^\circ$ and $90^\circ$ weights of an earlier study on photographs 0--23, also read before the registration, anticipated P2 ($0.17$/$0.29$, $0.29$/$0.28$ and $0.14$/$0.12$; this study on the same photographs $0.21$/$0.31$, $0.32$/$0.40$ and $0.14$/$0.18$).
(iii) \emph{One-sided $90^\circ$ is degenerate.} Its farthest views graze the surface: the plane sweep fails there (interquartile range of the per-world weights $-0.25$ to $1.50$, $67\%$ of worlds more than $0.5$ from 1, against $23\%$ on the symmetric orbit), and 22 of the 152 valid worlds have almost no true relief on their pixels (standard deviation of $\ln d_B$ below $0.02$; $|w_p|$ up to $3$--$7$; post hoc). On the well-conditioned worlds P2 holds for two models only (VGGT $0.45$ [0.23, 0.72]; post hoc), and VGGT's picture weight exceeds its parallax weight there by only $0.17$ [$-$0.03, 0.36].
(iv) \emph{The parallax axis.} As registered, $x$ is measured against the fixation plane, so at $60^\circ$ and $90^\circ$ it includes the shift of the evaluated region's depth from $Z_0$, which the intercept of \cref{eq:wp} absorbs. About the region's own median depth the relief parallax is $0.63$, $1.24$, $2.29$, $2.46$ and $1.55$ VGGT patches at $10$--$90^\circ$ ($0.77$ to $0.46$ of $x$; post hoc): the valid one-sided $90^\circ$ worlds carry less relief parallax about their own depth than the $40^\circ$ worlds, and the largest tested relief parallax is about $2.5$--$2.7$ patches rather than $4.4$--$5.5$. With this measure P1 is $0.042$, $0.068$ and $0.045$ (post hoc). We report only DA3-L's crossover, in the registered units.
(v) \emph{P4 could not test patch quantisation.} At twice the input size the consistent-world depth accuracy of VGGT, $\pi^3$ and MapAnything falls by $0.19$--$0.31$ (all intervals below $-0.05$), VGGT's and $\pi^3$'s translation errors rise by $7$--$10^\circ$ and their picture weights fall by $0.22$--$0.26$: the doubled input is out of distribution for these models, so the failure of P4 is no evidence about a patch-quantisation limit. Only DA3-L stays in distribution (accuracy $+0.01$ and $+0.03$) and gains $0.06$ [0.00, 0.11] and $0.06$ [0.01, 0.12].
(vi) \emph{Confounds and noise floors.} With the span, the composition of the evaluated pixels changes, and so does the share of the farthest view covered by mirrored border paint ($0.06$, $0.12$, $0.27$, $0.45$ and $0.30$ at $10$--$90^\circ$; $0.18$ in the valid $90^\circ$ worlds; post hoc); within $60^\circ$, $\pi^3$'s weight rises with that share ($+0.15$ per standard deviation, $q=0.003$) and falls with the fraction of rays that hit the mesh ($-0.26$, $q=0.0045$). JPEG re-encoding moves VGGT's weight by $-0.05$ to $-0.14$ at every span and MapAnything's by $+0.10$ to $+0.16$ at $40$--$90^\circ$, as much as their span effects (P1 on that subset: VGGT $0.064\to0.040$, MapAnything $0.005\to0.043$). In low-texture photographs the parallax is barely visible.

\subsection{Projection, local cues and composition}
\label{sec:supp-jt}
\begin{figure}[tbp]
\centering
\begin{minipage}[c]{3.15in}\includegraphics{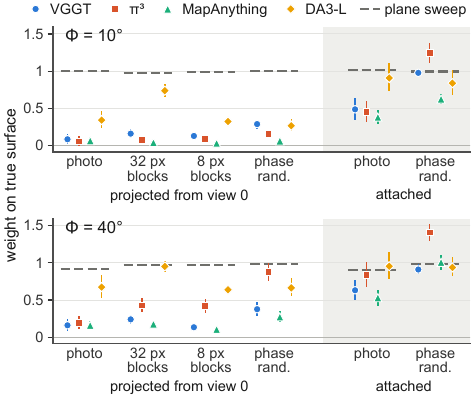}\end{minipage}\hfill
\begin{minipage}[c]{\dimexpr\linewidth-3.15in-0.2in\relax}
\caption{\textbf{Attaching the photograph to the surface raises its weight on the true surface; scrambling it in blocks while keeping the projection barely does at $10^\circ$} (64 new-scene photographs, corrugation and terrain, $N=8$; photograph means with 95\% scan-cluster intervals). Weight on the true surface ($w_p$ of \cref{eq:wp} for photographs, each with the picture depth it shows; relief gain $g$ for phase-randomised copies) of paints projected from the reference view (view 0: the photograph, the photograph permuted in 32-pixel or 8-pixel blocks, a phase-randomised copy) and attached to the surface by the $z$ projection (the photograph, a phase-randomised copy), at $\Phi=10^\circ$ and $40^\circ$. Grey: plane sweep with the true cameras.}
\label{fig:supp-jt}
\end{minipage}
\end{figure}

This registered study is the decomposition of \cref{sec:picture} that separates the projection from the depicted scene. A projected photograph combines the projective anchoring (undistorted in the reference view whatever the surface, a texture cue to a frontal plane; \cref{fig:ames}), local pictorial cues and the global composition of the depicted scene. Attaching the photograph to the surface removes the anchoring but keeps the content; scrambling it in blocks and projecting it destroys the composition but keeps the anchoring and the local cues; both are compared with phase-randomised copies, projected and attached, on the same surfaces and cameras (\cref{fig:supp-jt,tab:supp-jt}).

\emph{Design (registered).} The span study's 64 photographs, surfaces and paints (\cref{sec:supp-jz}) with the orbit sign of the camera study on the new scenes, $\Phi=10^\circ$ and $40^\circ$ and $N=8$; 122 cells (photograph and surface) are kept, every world is rasterised once for all paints, and the projected photograph (P), its phase-randomised copies and the matched consistent worlds enter unchanged. New paints: the photograph attached to the surface (A: each surface point $(x,y,z)$ takes the colour of the photograph pixel that a frontal plane at $Z_0$ would show at $(x,y)$, the $z$ projection of the attachment rule, with level of detail); phase-randomised copies attached the same way (two seeds); the photograph cut into blocks of 32 pixels of the $512\times384$ reference image (192 blocks; $2.0$--$2.6$ patches across the five models), permuted by a seeded draw without rotation (two seeds, averaged within cells) and projected from the reference view (B32); the same with 8-pixel blocks ($0.55$--$0.64$ patch; one seed, descriptive); and, as a registered variant, the photograph attached by the triplanar mapping of the attached copies (A$_\text{tri}$). Each photograph paint enters \cref{eq:wp} with the picture depth it shows: for A and A$_\text{tri}$, the photograph's measured log depth rendered through exactly the same attachment as its colours; for the blocks, the depth permuted with the blocks. Checks before any model output: a renderer-independent model of the $z$ attachment fits the rendered images best at unit scale and without shift in 122 of 122 cells (the regressors in 121), and the earlier paints were reproduced bit for bit. All paints are evaluated on the same pixels at both spans: the span study's mask restricted to pixels textured in every new paint except A$_\text{tri}$ and with finite regressors (median $63$k pixels per cell). Models are the span study's; one estimator recomputes every weight from the saved depth maps; the unit is the photograph (64 scan clusters; seeds averaged first), with 95\% percentile intervals ($B=10^4$), BH within the three primary models and 14 scene clusters as a variant.

\emph{Deviation from the planned design (decided before the registration).} The study was planned with the triplanar attachment of \cref{sec:supp-jz}. A ground-truth diagnostic of the reference view, run before the registration and before any other view or model output existed, showed that on corrugations this mapping draws most pixels from its side projections (median $z$ weight $0.21$; $0.19$ on the final evaluation mask, against $0.92$ on terrain) and keeps little of the photograph's layout (correlation of the attached picture depth with the photograph's own $0.52$, on the final mask $0.49$, against $0.94$ for the $z$ projection). The registration therefore attached the photograph by the $z$ projection and tested the triplanar version with the same criteria (C1-tri), with a rule on it reported next to the decision.

\emph{Decision rule.} The study's hypothesis counts as confirmed if C1 or C2 holds, where each holds if at least two of the three primary models have a point estimate above $0.05$, CI$_\text{lo}>0$ and BH $q<0.05$: C1 (anchoring), $D_1=w_p(\text{A})-w_p(\text{P})$ at $10^\circ$; C2 (composition), $D_2=w_p(\text{B32})-w_p(\text{P})$ at $10^\circ$. Both disjuncts count as primary tests. Registered outside the rule, with the same criteria and their own BH families: C1 and C2 at $40^\circ$; C1-tri, $D_1$ with A$_\text{tri}$ at both spans (on the pixels where A$_\text{tri}$ is textured as well); C3, $D_3=g(\text{PR proj.})-w_p(\text{B32})$ at both spans (pictorial cues inside the blocks hold the weight below the relief gain of the projected scrambled copy); C4, $D_4=\mathrm{HI}(\text{A})-\mathrm{HI}(\text{P})<0$ with CI$_\text{hi}<0$ at both spans (attaching lowers the hijack index); the manipulation check MC1, $g(\text{PR att.}_z)-g(\text{PR proj.})>0.05$ with CI$_\text{lo}>0$ (whether the $z$ attachment raises the relief gain of a scrambled copy at all); and PS1, the plane sweep's weights on A and B32 within $0.05$ of its weight on P at $10^\circ$ (the parallax equally usable). A literal-task rule, C1-tri $\vee$ C2, is reported next to the decision rule. The registration read C1 without C2 as the projective anchoring, not the composition of the depicted scene, holding the weight down; qualification (ii) below restricts this reading, and the registered seam-free control, run late, overturns its second half for VGGT and $\pi^3$ (qualification (iii)).

\begin{table}[!htbp]
\centering
\footnotesize
\setlength{\tabcolsep}{5pt}
\begin{tabular}{@{}lcccccccccc@{}}
\toprule
 & \multicolumn{3}{c}{$w_p$, 10\textdegree} & \multicolumn{2}{c}{10\textdegree} & \multicolumn{2}{c}{40\textdegree} & \multicolumn{3}{c}{HI (\textdegree), 10\textdegree} \\
\cmidrule(lr){2-4}\cmidrule(lr){5-6}\cmidrule(lr){7-8}\cmidrule(lr){9-11}
 & & & & & & & & & & PR \\
 & proj. & att. & blocks & $D_1$ & $D_2$ & $D_1$ & $D_2$ & proj. & att. & att.$_z$ \\
\midrule
VGGT & 0.09 & 0.49 & 0.16 & \textbf{0.40} & 0.08 & \textbf{0.47} & 0.08 & 50.8 & 40.7 & 8.2 \\
$\pi^3$ & 0.06 & 0.46 & 0.07 & \textbf{0.40} & 0.02 & \textbf{0.64} & \textbf{0.23} & 42.6 & 34.6 & 11.3 \\
MapAnything & 0.07 & 0.38 & 0.04 & \textbf{0.32} & $-$0.03 & \textbf{0.37} & 0.02 & 37.1 & 26.4 & 11.9 \\
\midrule
DA3-L & 0.34 & 0.91 & 0.74 & 0.56 & 0.39 & 0.28 & 0.28 & 21.1 & 14.6 & 3.1 \\
CUT3R & 0.14 & 0.43 & 0.08 & 0.29 & $-$0.06 & 0.34 & 0.13 & 41.3 & 39.8 & 9.5 \\
\midrule
Plane sweep & 1.01 & 1.02 & 0.98 & 0.01 & $-$0.03 & $-$0.02 & 0.05 & -- & -- & -- \\
(GT cams) & & & & & & & & & & \\
\bottomrule
\end{tabular}
\caption{\textbf{Projection, local cues and composition} (64 new-scene photographs, corrugation and terrain, $N=8$; photograph means). $w_p$ (\cref{eq:wp}, each paint with the picture depth it shows) of the photograph projected from the reference view (proj.), attached to the surface by the $z$ projection (att.) and scrambled in 32-pixel blocks and projected (blocks); $D_1$ = att.\ $-$ proj.\ (C1) and $D_2$ = blocks $-$ proj.\ (C2), paired within cells (intervals in the text). Bold: registered test passed (point $>0.05$, CI$_\text{lo}>0$, BH; at $40^\circ$ registered outside the decision rule). HI: hijack index of the projected and the attached photograph and of the phase-randomised copy attached by the $z$ projection (PR att.$_z$). Relief gains of the scrambled copies: \cref{fig:supp-jt}. DA3-L and CUT3R: secondary and descriptive.}
\label{tab:supp-jt}
\end{table}

\emph{Results.} The rule held, through C1. C1 holds for all three primary models: $D_1=0.402$ [0.281, 0.528], $0.400$ [0.288, 0.514] and $0.315$ [0.246, 0.391] ($q=0.0001$). C2 holds for none: $D_2=0.076$ [$-$0.001, 0.155] ($q=0.082$), $0.018$ [$-$0.045, 0.073] and $-0.025$ [$-$0.084, 0.029]. Attaching raises $w_p$ (\cref{tab:supp-jt}) while the picture weight stays high ($w_m$ $0.71$, $0.89$, $0.87$; projected $0.88$, $0.98$, $0.90$), so the predicted relief grows: $w_p+w_m$ rises from $0.97$, $1.04$ and $0.96$ to $1.20$, $1.35$ and $1.25$ (post hoc). Scrambling in blocks removes the depicted depth from the predictions ($w_m\le0.01$) but leaves $w_p$ near that of the projected photograph, below the relief gain of the projected scrambled copy ($0.29$, $0.16$, $0.06$); made seam-free, the blocks reach that gain (post hoc; audit, below). At $40^\circ$, C1 holds 3/3 ($0.470$, $0.643$, $0.371$) and C2 1/3 ($\pi^3$ $0.233$ [0.147, 0.325]; VGGT $0.080$ [$-$0.008, 0.165], MapAnything $0.016$). C1-tri holds at both spans ($0.654$, $0.590$ and $0.371$ at $10^\circ$; $0.724$, $0.992$ and $0.476$ at $40^\circ$), so the literal-task rule holds as well; its medians over photographs are $0.54$, $0.46$ and $0.33$ at $10^\circ$. C3 holds at $10^\circ$ for VGGT and $\pi^3$ ($0.128$, $0.085$; MapAnything $0.021$) and at $40^\circ$ for all three ($0.137$, $0.445$, $0.097$). C4 holds at both spans ($-10.1^\circ$, $-7.9^\circ$ and $-10.6^\circ$ at $10^\circ$; $-8.8^\circ$, $-6.6^\circ$ and $-4.0^\circ$ at $40^\circ$), but the attached photograph still raises the translation error far more than the attached scrambled copy (\cref{tab:supp-jt}); in depth, too, the attached photograph keeps the weight below the relief gain of the attached scrambled copy, by $0.49$, $0.78$ and $0.24$ (registered descriptive). MC1 holds ($+0.69$, $+1.08$ and $+0.56$ at $10^\circ$; $+0.53$, $+0.53$ and $+0.73$ at $40^\circ$), and so does PS1: the plane sweep gives $1.01$, $1.02$ and $0.98$ for P, A and B32 at $10^\circ$ (at $40^\circ$ the blocks exceed P by $0.051$, descriptive). Of the secondary models (descriptive), DA3-L gives the true surface far more weight on the blocks (above its $0.27$ on the projected scrambled copy; $D_2=0.39$ [0.27, 0.52]) and on the attached photograph ($D_1=0.56$ [0.44, 0.70]); CUT3R behaves like the primary models in depth ($D_1=0.29$ [0.18, 0.39], $D_2=-0.06$ [$-$0.32, 0.14]), but attaching leaves its hijack index unchanged ($D_4=-1.5^\circ$ [$-$8.2, 6.0]).

\emph{Post hoc analyses} (each written down before it was computed; none enters a decision). Cameras at $10^\circ$ (paired): the depicted content raises the hijack index of the attached photograph over the attached scrambled copy by $32.6^\circ$, $23.3^\circ$ and $14.5^\circ$; the composition raises that of the projected photograph over the projected blocks by $12.6^\circ$, $22.4^\circ$ and $7.2^\circ$; and the anchoring alone raises that of the projected over the attached scrambled copy by $29.4^\circ$, $34.2^\circ$ and $19.8^\circ$: content and anchoring each suffice to move the cameras. In depth, the content $\times$ anchoring interaction $[g(\text{PR att.}_z)-w_p(\text{A})]-[g(\text{PR proj.})-w_p(\text{P})]$ is $0.29$, $0.68$ and $0.25$ at $10^\circ$ (intervals above zero; $0.06$, $-0.11$ and $0.36$ at $40^\circ$): the depicted content lowers the weight more once the anchoring is gone ($0.49$, $0.78$ and $0.24$, above) than under projection ($0.20$, $0.10$ and $0.00$). Attaching recovers $0.45$, $0.34$ and $0.56$ of the gap between the projected photograph and the attached scrambled copy at $10^\circ$ ($0.63$, $0.53$, $0.44$ at $40^\circ$). The $R^2$ of \cref{eq:wp} is $0.88$--$0.90$ for P, $0.83$--$0.86$ for A and $0.22$--$0.37$ for B32: the predicted depth of the blocks follows neither the permuted picture nor much of the surface (computed from the stored $R^2$ in place of the planned fit of a frontal plane, which would have needed the raw depth maps). Three mid-run looks were recorded (counts and timing, the frozen registered analysis on the complete primary data, the final analysis on all models), and no deviation changed a registered element.

\emph{Robustness and noise floors (pre-specified).} C1 holds for all three primary models in every variant (medians, $20\%$-trimmed means, scene clusters, leave-one-scan-out with a smallest lower bound of $0.23$, either surface family, either block seed, Huber regression, the univariate relief gain, three mask variants, P's weight on the span study's own mask, and net of the plane sweep's contrast). With 14 scene clusters its lower bounds are $0.258$, $0.265$ and $0.251$ (C2 holds for none); leaving out one scene keeps $D_1\ge0.354$, $0.355$ and $0.273$; without the cells whose two regressors correlate ($|r|>0.3$) it is $0.42$, $0.41$ and $0.30$; per photograph its medians are $0.30$, $0.33$ and $0.29$, and it is positive in $89$--$92\%$ of the photographs (post hoc). VGGT's $D_2$ exceeds $0.05$ with an interval above zero in six of fifteen variants ($0.08$--$0.11$: medians, trimmed means, terrain, Huber regression, a mask without the texture term, net of the plane sweep), $\pi^3$'s and MapAnything's in none. The second block seed changes $D_2$ by at most $0.009$ at $10^\circ$ but single worlds by a median of $0.02$--$0.05$ ($0.05$--$0.10$ at $40^\circ$), so only averages are claimed; the phase-randomisation seed changes $D_3$ by at most $0.06$; single worlds of A$_\text{tri}$ can be pathological ($|w_p|$ up to $11$; post hoc), so its medians are reported. JPEG re-encoding (q95, photographs 0--15) shifts VGGT's $D_1$ by $-0.18$ [$-$0.34, $-$0.02] (to $0.27$ on that subset; the audit's interval for the fall is [0.03, 0.34]), mostly through the attached photograph's weight ($-0.22$), so this effect depends on fine image detail; it shifts $\pi^3$'s $D_1$ by $-0.02$ and MapAnything's by $-0.06$, changes $D_2$ by at most $0.05$, and raises VGGT's $D_4$ at $40^\circ$ by $6.3^\circ$. The GPU-type floor was measured only within one architecture. The blocks are not a pure local-statistics control: their edges double the gradient energy of the projected photograph in the reference view (8-pixel blocks: four times), whereas the attached and the projected photograph differ little (gradient energy $58$ against $63$, RMS contrast $0.37$ for both, spectral slope $-1.31$ against $-1.32$); blurred to the photograph's gradient energy, the blocks keep their weight (audit, below).

\begin{figure}[tp]
\centering
\includegraphics[width=\textwidth]{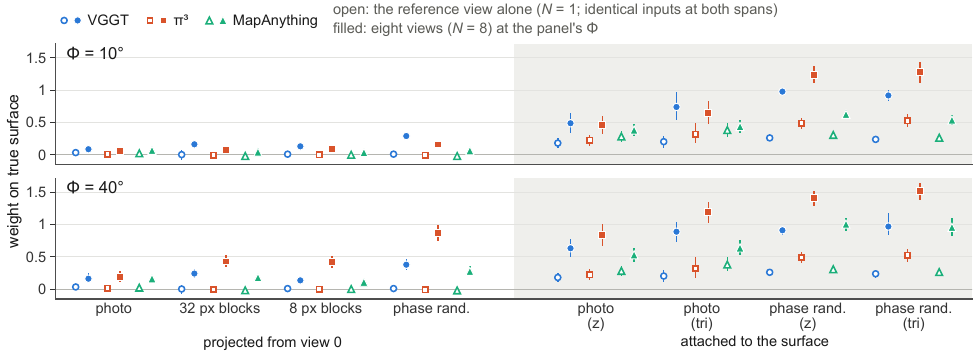}
\caption{\textbf{The reference view alone carries 37--82\% of the gain from attaching the photograph} (registered control, run late; 64 new-scene photographs, corrugation and terrain, 122 cells; photograph means with 95\% scan-cluster intervals). Weight on the true surface (dimensionless; $w_p$ of \cref{eq:wp} for photographs, each with the picture depth it shows; relief gain $g$ for phase-randomised copies) for the three primary models, from the reference view alone ($N=1$, open markers) and from eight views ($N=8$, filled markers) at $\Phi=10^\circ$ (top) and $40^\circ$ (bottom). Paints: those of \cref{fig:supp-jt}, and the photograph and the phase-randomised copy attached by the triplanar mapping (tri; z: the $z$ projection; the triplanar photograph on the pixels where it is textured as well); both seeds averaged within cells for the 32-pixel blocks and the phase-randomised copies. The reference view does not depend on the span, so the open markers are the same in both panels; intervals shorter than a marker are hidden by it. $N=1$: the registered job (A, P and seed 0 of PR att.$_z$ and PR proj.), reproduced exactly by a re-run of the same inference code, which supplies the other paints and seeds; $N=8$: the study's runs (means as in \cref{fig:supp-jt}).}
\label{fig:supp-jt-n1}
\end{figure}

\emph{Single view (registered control, run late).} The audit's registration included a control that it did not complete: each primary model receives the reference view alone ($N=1$). In the attached photograph's reference view the photograph is warped by the surface, so its texture density and bent contours carry monocular cues to $d_B$, and part of $w_p(\text{A})$ need not come from parallax. The registered job ran only after the audit had closed, and its output was first analysed after all of the study's and the audit's other outputs were known; it is therefore a late run of a registered control, analysed with the registered code, statistics and readings: the reference view of A, P, PR att.$_z$ and PR proj.\ (seed 0; byte-identical at both spans), the same 122 cells, mask, regressors and estimator; the single-view part of C1, $D_1^{(1)}=w_p(\text{A},N{=}1)-w_p(\text{P},N{=}1)$, and the multi-view part $D_1-D_1^{(1)}$ at $10^\circ$, the latter tested with C1's criteria and BH; C1 counts as mostly monocular if $D_1^{(1)}/D_1\ge0.5$ for two of the three primary models, and attaching as releasing the use of the other views if the multi-view part passes for two of three. A re-run of the same inference code reproduced the registered job's statistics exactly and extended it to every paint and to DA3-L and CUT3R (\cref{tab:supp-jt-n1,fig:supp-jt-n1}).

\begin{table}[!htbp]
\centering
\footnotesize
\setlength{\tabcolsep}{5pt}
\begin{tabular}{@{}lcccccccccc@{}}
\toprule
 & \multicolumn{4}{c}{$w_p$} & \multicolumn{4}{c}{$D_1$} & \multicolumn{2}{c}{$g$, PR} \\
\cmidrule(lr){2-5}\cmidrule(lr){6-9}\cmidrule(lr){10-11}
 & \multicolumn{3}{c}{att.} & proj. & & & & & \multicolumn{2}{c}{att.$_z$} \\
 & 1 & 10\textdegree & 40\textdegree & 1 & 1 & 10\textdegree & share & multi & 1 & 10\textdegree \\
\midrule
VGGT & 0.18 & 0.49 & 0.63 & 0.03 & 0.15 & 0.40 & 0.37 & \textbf{0.25} & 0.26 & 0.98 \\
$\pi^3$ & 0.22 & 0.46 & 0.84 & 0.01 & 0.21 & 0.40 & \textbf{0.53} & \textbf{0.19} & 0.49 & 1.24 \\
MapAnything & 0.28 & 0.38 & 0.53 & 0.02 & 0.26 & 0.32 & \textbf{0.82} & \textbf{0.06} & 0.31 & 0.63 \\
\midrule
DA3-L & 0.21 & 0.91 & 0.95 & 0.05 & 0.16 & 0.56 & 0.29 & 0.40 & 0.06 & 0.84 \\
CUT3R & 0.23 & 0.43 & 0.55 & 0.03 & 0.20 & 0.29 & 0.70 & 0.09 & 0.20 & 0.63 \\
\bottomrule
\end{tabular}
\caption{\textbf{Single view} (registered control, run late; 64 new-scene photographs, 122 cells; photograph means). Column heads: 1 = the reference view alone (identical inputs at both spans); $10^\circ$, $40^\circ$ = eight views at that span (\cref{tab:supp-jt}). $w_p$ (\cref{eq:wp}) of the photograph attached by the $z$ projection (att.) and of the projected photograph (proj.); $D_1$ = att.\ $-$ proj., paired within cells; share $=D_1(N{=}1)/D_1(N{=}8,10^\circ)$, bold where at least $0.5$ (registered reading: C1 mostly monocular if so for two of the three primary models); multi $=D_1(N{=}8,10^\circ)-D_1(N{=}1)$, bold where it passes C1's criteria (point $>0.05$, CI$_\text{lo}>0$, BH). $g$: relief gain of the phase-randomised (PR) copy attached by the $z$ projection (both seeds; secondary models seed 0). Primary models: the registered job, reproduced exactly by the re-run, which also supplies the second seed of $g$; DA3-L and CUT3R: the re-run, descriptive. Intervals in the text and the study's tables.}
\label{tab:supp-jt-n1}
\end{table}

\emph{Results.} From the reference view alone, the attached photograph keeps $w_p=0.18$ [0.12, 0.24], $0.22$ [0.15, 0.29] and $0.28$ [0.21, 0.35] (eight views at $10^\circ$: $0.49$, $0.46$ and $0.38$), while its picture weight rises ($w_m$ $0.82$, $0.97$ and $1.01$, against $0.71$, $0.89$ and $0.87$ with eight views). The projected photograph, whose reference view does not depend on the surface, gives $0.03$, $0.01$ and $0.02$ (intervals include zero; the registered calibration $|w_p|\le0.02$ holds for $\pi^3$ only). The single-view part of C1 is $0.15$ [0.09, 0.20], $0.21$ [0.14, 0.28] and $0.26$ [0.21, 0.31], that is $37\%$, $53\%$ and $82\%$ of $D_1$, so by the registered reading C1 is mostly monocular (two of three). The multi-view part, $0.25$ [0.16, 0.35], $0.19$ [0.12, 0.26] and $0.056$ [0.015, 0.100] ($q\le0.0031$), passes C1's criteria for all three, MapAnything's by a margin of $0.006$: attaching also releases the use of the other views, by parallax or by multi-view texture gradients, most for VGGT and least for MapAnything; at $40^\circ$ it is $0.32$, $0.43$ and $0.11$ (descriptive). The registered manipulation check behaves alike: with one view the attached scrambled copy (seed 0) already has relief gains of $0.26$, $0.49$ and $0.29$ and the projected one $0.01$, $-0.01$ and $-0.03$, so MC1 is $0.25$, $0.50$ and $0.32$ with one view against $0.69$, $1.08$ and $0.56$ with eight. In the re-run of all paints (descriptive), every projected paint gives the true surface practically no weight with one view (primary models: $|w_p|$ or $|g|$ at most $0.034$ for P, both block sizes and the projected scrambled copies), whereas every attached paint keeps part of its eight-view weight: the triplanar photograph $0.20$, $0.32$ and $0.38$ (eight views $0.74$, $0.65$, $0.44$), the scrambled copies attached by the $z$ projection $0.26$, $0.49$ and $0.31$ (both seeds; eight views $0.98$, $1.24$, $0.63$). Of the attached photograph's own weight, $37\%$, $49\%$ and $74\%$ remain with one view at $10^\circ$, and $29\%$, $27\%$ and $53\%$ at $40^\circ$, where eight views give $0.63$, $0.84$ and $0.53$. The attached photograph's weight falls short of the attached scrambled copy's relief gain by $0.08$, $0.27$ and $0.03$ with one view but by $0.49$, $0.78$ and $0.24$ with eight: the depicted content holds back mainly what the other views add (post hoc). Of the secondary models (re-run only, descriptive), CUT3R resembles MapAnything: one view keeps $0.23$ of its attached weight of $0.43$ ($54\%$), the single-view part is $70\%$ of $D_1$, and the multi-view part, $0.09$ [$-$0.03, 0.18], is not distinguishable from zero. DA3-L draws most of its large attachment gain from the other views: one view keeps $0.21$ of $0.91$ ($23\%$), the single-view part is $29\%$ of $D_1$ and the multi-view part $0.40$ [0.30, 0.51], and its attached scrambled copy is almost flat with one view ($g=0.06$; eight views $0.84$). Their projected photographs give $0.05$ (DA3-L) and $0.03$ (CUT3R) with one view; one CUT3R world of the 32-pixel blocks gives $w_p=-28$ with one view (median over photographs $0.01$).

\emph{Sharpness-matched C1 (registered refutation check, run late).} The sharper of A and P in each cell (P in 101 cells, A in 15; 6 cells needed no blur, none was excluded) was blurred in all eight views until the gradient energy of its reference view matched the other's within $1\%$, and the models were run on the blurred paint. $D_1$ remains $0.381$ [0.259, 0.501], $0.396$ [0.284, 0.511] and $0.313$ [0.242, 0.387] at $10^\circ$ ($q=0.0001$; $0.455$, $0.638$ and $0.350$ at $40^\circ$), so C1 holds 3/3 and the check does not refute it: sharpness does not explain the attachment gain. Blurring raised the weight on P by $0.029$ [0.011, 0.052] for VGGT and by at most $0.005$ for the others (58 photographs); blurring A (13 photographs) changed its weight by $0.065$, $-0.009$ and $0.002$.

\emph{Noise floors of the late controls.} The single-view inputs are byte-identical at both spans, so $N=1$ values hold for both. The registered job and the re-run agree exactly ($488$ of $488$ worlds per primary model). The second phase-randomisation seed changes the single-view relief gains by at most $0.03$, the second block seed the single-view weights by at most $0.01$ (photograph means). The registered multi-view part subtracts single-view runs from eight-view runs made on another GPU architecture; repeating the single-view runs on the eight-view runs' GPU type (post hoc) changed single worlds by a median of $0.001$--$0.002$ in $w_p$ (largest $0.03$) and every registered single-view quantity by at most $0.002$; MapAnything's multi-view part is then $0.056$ [0.015, 0.100] ($q=0.0031$), and both readings stand.

\emph{Audit.} An audit reproduced every per-world weight, both disjuncts and every secondary test from the saved depth maps with its own estimator, and a re-run of a random quarter of the photographs reproduced the saved depth maps byte for byte; it confirmed the decision on every registered refutation check (three of them run late, below). The audit's remaining registered checks and controls were in the same late job as the single-view control and the sharpness-matched C1 (above; the latter does not refute C1); every output was complete, and all were analysed with the audit's unchanged code, statistics and readings. The rebuild of the 16 audited photographs with the study's unchanged code in its original software environment reproduced all 448 worlds within one grey level, 444 of them bit for bit, among them all 192 worlds of A and of the 32-pixel blocks, so it does not refute; masks, check values, cameras (within $1.1\cdot10^{-16}$) and the regressors of A and of the blocks were identical, and only the triplanar regressor maps missed the registered tolerance of $10^{-4}$ (in 12 of 32 cells, by at most $0.0024$ in log depth; they enter only C1-tri). The edge differences of the audit's earlier rebuild on another platform (a deviation, in which 37 block-scrambled worlds exceeded the registered maximum of 2 grey levels at sharp edges) were thus platform effects. The geometry check holds at $40^\circ$ as well (122 of 122 cells for P, A and the blocks). The attached photograph and the attached phase-randomised copies are bit-identical to those of the camera study on the new scenes (all 1024 views of each, with the same cameras), and that study's stored depth maps (40 worlds per model) equal this study's. The audit's estimator also reproduces every per-world weight of DA3-L, CUT3R and the plane sweep (within $4\cdot10^{-10}$). For the seam-free control, the 32-pixel blocks (seed 0) were made seam-free in the gradient domain (differences across block boundaries set to zero, Poisson reconstruction) and rendered with the study's renderer, which reproduced the saved blocks bit for bit in the same pass; the manipulation check holds (median seam-to-interior gradient-energy ratio $0.44$, against $36.4$ with seams). Without seams the blocks still carry no depicted depth ($|w_m|\le0.005$), but their weight on the true surface rises by $0.201$ [0.124, 0.278] for VGGT and $0.090$ [0.041, 0.141] for $\pi^3$ (MapAnything $0.047$ [0.003, 0.093]), to $0.37$, $0.17$ and $0.09$ at $10^\circ$, and then exceeds the projected photograph's by $0.280$ [0.195, 0.362] and $0.112$ [0.038, 0.177] ($q\le0.002$; MapAnything $0.021$ [$-$0.038, 0.079]); at $40^\circ$ by $0.50$, $0.84$ and $0.09$ (descriptive). (The controls and the original paints ran on two GPU architectures; between these, the single-view quantities above changed by at most $0.002$.) Both registered readings therefore hold for two of the three models: the seams lower the weight and confound C2's null result, and without them a composition effect appears (qualification (iii)). Blurring the blocks to the projected photograph's gradient energy instead (registered, descriptive; 113 cells) leaves their weight practically unchanged ($-0.016$, $+0.013$ and $+0.004$; $D_2=0.068$ [$-$0.003, 0.137], $0.035$ and $-0.014$, none passing C2's criteria), so their doubled gradient energy does not explain the null. The reconstruction also lowers the blocks' RMS contrast (by $28\%$) and gradient energy ($0.75$ of the photograph's), but across cells the seam effect is unrelated to either change ($|r|\le0.12$; post hoc); without seams the blocks reach the relief gain of the projected phase-randomised copy (differences $-0.08$ [$-$0.16, 0.00], $-0.01$ and $-0.02$ at $10^\circ$), so the gap that C3 measured belongs to the seams rather than to pictorial cues inside the blocks (post hoc). A stricter plane sweep ($5\times5$ ZNCC, grey-level noise of s.d.\ 2 on every view, $10^\circ$) gives $w_p=0.88$, $0.89$ and $0.77$ for P, A and the blocks: the attached and the projected photograph stay equally matchable ($+0.010$ [$-$0.020, 0.039]) but the blocks do not ($-0.117$ [$-$0.206, $-$0.033]), so the registered reading that the parallax is equally usable under a stricter matcher fails for the blocks; net of this contrast, $D_1$ is $0.39$, $0.39$ and $0.31$, and $D_2$ (seed 0) would be $0.20$, $0.14$ and $0.09$ (post hoc). The audit's qualifications, which we adopt, are updated below for these late results:
(i) \emph{A replication.} The camera study on the new scenes (\cref{sec:supp-jp}) had measured the same contrast on the same stimuli and reported it before this registration ($w_p$ of the attached photograph $0.47$, $0.47$, $0.36$; projected $0.07$, $0.03$, $0.05$); its per-world weights of the attached photograph correlate with this study's at $r=0.987$, $0.982$ and $0.965$ and imply $D_1=0.39$, $0.42$ and $0.32$. The registration declared that the earlier report had not been read, which cannot be verified, and C4's camera effect is already in that study's table ($-11.0^\circ$, $-10.0^\circ$, $-10.0^\circ$). C1 replicates an earlier measurement on bit-identical stimuli; it is not a blind confirmation.
(ii) \emph{A neutral reading.} That attaching the photograph raises the regression weight on the true surface, with exaggerated relief, does not show that attaching frees the parallax: the attached reference view itself carries monocular cues to the true surface (contours bent by the corrugation, texture density, level-of-detail blur). By the registered readings of the single-view control (run late, above), C1 is mostly monocular for two of the three models, and attaching also releases the use of the other views, by parallax or by texture gradients across views, which this control cannot separate; so C1 is not described as attaching freeing the parallax. The default plane sweep shows that the parallax is equally usable in every paint (the stricter one: in both photographs, less so in the blocks), not that the models use it.
(iii) \emph{C2's null result reflects the seams.} It does not show that the composition of the depicted scene leaves the weight alone: the registered seam-free control (above) shows that the block seams lower the weight on the true surface, and without them removing the composition raises the weight above the projected photograph's by $0.28$ for VGGT and $0.11$ for $\pi^3$ at $10^\circ$ ($0.50$ and $0.84$ at $40^\circ$), but not for MapAnything ($0.02$; $0.09$). By the registered reading, the statement that the anchoring rather than the composition holds the weight down is therefore rewritten: the composition lowers the weight for VGGT and $\pi^3$, as the projected phase-randomised copies suggested (for $\pi^3$ at $10^\circ$ on terrain only, $0.23$ [0.12, 0.33] against $0.01$ on corrugations; post hoc), and only for MapAnything does the projected surface alone keep it at the photograph's level. Removing the pixels within 4 pixels of a seam had pointed the same way for VGGT ($D_2=0.118$ [0.042, 0.204], $q=0.001$; $\pi^3$ $0.032$ and MapAnything $-0.013$ at $10^\circ$, 10 photographs dropping out; $0.112$, $0.203$ and $0.029$ at $40^\circ$), although 8-pixel blocks, with four times the seam density, do not lower the weight further ($-0.03$, $+0.02$, $-0.01$ relative to 32-pixel blocks); and because the gradient-domain reconstruction also evens out the blocks' differences in mean colour and lowers the contrast, ``seams'' stands for everything that it removes.
(iv) \emph{Image statistics.} Descriptive statistics do not support an image-statistics account of C1: the attached and the projected photograph differ little (gradient-energy ratio $0.91$, RMS contrast $-0.003$, spectral slope $+0.007$), a per-cell regression of $D_1$ on these differences leaves intercepts of $0.36$ [0.21, 0.51], $0.36$ [0.22, 0.49] and $0.34$ [0.26, 0.44], and MapAnything's $D_1$ falls rather than rises with the difference in gradient energy (from $0.41$ to $0.22$ over its tertiles); and the decisive control, the sharpness-matched C1 (run late, above), does not refute C1.
(v) \emph{Scope.} Smooth unlit surfaces, orbits of $10$--$40^\circ$ and this generator of projected and attached paints; the audit recomputed the numbers of DA3-L and CUT3R only late (per-world agreement within $4\cdot10^{-10}$).

\section{Camera errors: full results}
\label{sec:app-cameras}
This appendix gives the full results behind \cref{sec:camera}: camera errors on the new scenes, the decomposition of VGGT's parallax deficit, the geometry of the camera errors, a conflict that demands a larger camera, and the other views with a self-check.
\suppressfloats[t]%

\subsection{Camera errors on new scenes: the full \texorpdfstring{$2\times2$}{2x2}}
\label{sec:supp-jp}
Registered confirmation (\cref{sec:camera}): 64 DIODE training photographs, one per scan, from 64 scans and 14 scenes that share no scene with any earlier set; corrugation and terrain surfaces ($\Phi=10^\circ$, $N=8$); every world rasterised once and shared by all paints; official loaders for all models. Phase-randomised (PR) paints keep each channel's global amplitude spectrum but not its local contrast (about $1.6$ times the photograph's in the evaluated region; \cref{sec:supp-jz}); ``attached'' paints use triplanar world coordinates with the projected paint's texel density at $Z_0$. Values are translation-direction errors (degrees), averaged over the two families and two PR seeds. The SIFT + E row is a classical reference: SIFT matches~\citep{lowe2004sift} between the reference view and each other view, an essential matrix from the five-point algorithm~\citep{nister2004fivepoint} in RANSAC with the true intrinsics, and the translation direction it implies. \emph{Anchoring} denotes the effect of projecting a paint from the reference view rather than attaching it: a projected paint is undistorted in the reference view, a texture cue to a frontal plane (\cref{fig:ames}).
\begin{center}\footnotesize\setlength{\tabcolsep}{7pt}
\begin{tabular}{@{}lccccccc@{}}\toprule
 & photo & PR & PR & photo & PR & photo & PR \\
 & proj.@B & proj.@B & att.@B & att.@B & att.$_z$@B & @A & att.@A \\ \midrule
VGGT & 61.3 & 45.5 & 20.1 & 50.3 & 16.1 & 7.8 & 14.0 \\
$\pi^3$ & 54.1 & 56.9 & 28.3 & 44.1 & 21.0 & 9.5 & 14.7 \\
MapAnything & 58.1 & 53.0 & 38.8 & 48.1 & 31.7 & 20.5 & 39.5 \\
DA3-L & 27.0 & 12.3 & 8.0 & 19.8 & 7.2 & 4.4 & 5.9 \\
Pi3X & 50.6 & 23.4 & 11.4 & 40.8 & 12.7 & 8.1 & 16.0 \\
SIFT + E (GT $K$) & 23.1 & 4.6 & 5.7 & 19.1 & 6.4 & 45.1 & 14.7 \\ \bottomrule
\end{tabular}
\end{center}
\begin{center}\footnotesize\setlength{\tabcolsep}{8pt}
\begin{tabular}{@{}lccccc@{}}\toprule
 & & DiD & & $P$ & $C$ \\
 & $Q$ & (picture- & $G$ & (content, & (content, \\
 & (anchoring) & specific) & (relief) & anchored) & attached) \\ \midrule
VGGT & 25.5 & 47.5 & 0.63 & 15.8 & 34.2 \\
 & [21.1, 29.9] & [40.2, 54.4] & [0.54, 0.71] & [9.1, 22.7] & [28.8, 39.7] \\
$\pi^3$ & 28.6 & 31.0 & 1.11 & $-$2.7 & 23.1 \\
 & [21.8, 35.4] & [22.8, 39.2] & [0.98, 1.26] & [$-$12.0, 6.5] & [16.3, 30.4] \\
MapAnything & 14.1 & 38.2 & 0.47 & 5.1 & 16.4 \\
 & [10.1, 18.6] & [30.6, 46.2] & [0.41, 0.53] & [$-$1.7, 11.8] & [10.6, 22.2] \\
DA3-L & 4.4 & 20.6 & 0.61 & 14.7 & 12.6 \\
 & [3.2, 5.7] & [15.5, 26.1] & [0.52, 0.71] & [10.2, 19.9] & [8.3, 17.4] \\
Pi3X & 12.0 & 47.0 & 0.98 & 27.1 & 28.1 \\
 & [8.5, 15.8] & [39.9, 54.3] & [0.85, 1.10] & [19.6, 34.7] & [22.2, 34.6] \\
SIFT & $-$2.1 & $-$16.4 & --- & 17.0 & 11.8 \\
 & [$-$4.0, $-$0.5] & [$-$24.4, $-$8.8] & & [11.7, 23.0] & [7.5, 16.5] \\ \bottomrule
\end{tabular}
\end{center}
$Q$ = PR proj.@B $-$ PR att.@B; DiD = (photo proj.@B $-$ photo@A) $-$ (PR att.@B $-$ PR att.@A); $G$ = relief gain on $d_B$ with PR attached minus projected; $P$ = photo proj.@B $-$ PR proj.@B; $C$ = photo att.@B $-$ PR att.$_z$@B (same pure-$z$ attachment; redefined before any stimulus existed). Registered: $Q$ and DiD (decision rule, both 3/3 primary models), $G$ (3/3), the predicted signs of $P$ (all three as predicted); $C$ reported without prediction; the content $\times$ anchoring interaction ($-18.4^\circ$, $-25.8^\circ$, $-11.3^\circ$ for the primary models; DA3-L and Pi3X near zero) is post hoc.
Robustness (all pre-specified): medians, 20\%-trimmed means, leave-one-scan-out (minimum lower bounds of $Q$: $20.7^\circ$, $20.7^\circ$, $9.4^\circ$), scene-level clusters (14 scenes), exact scene-level sign flips ($p \le 0.0007$; specified by the audit), rank and logit scales for the DiD, poster family separately, two PR seeds (statistic-level difference $\le 2.4^\circ$) and JPEG re-encoding (VGGT: $Q$ $-3.7^\circ$, DiD $-3.9^\circ$). Per-world noise is large (PR seeds change single worlds by $8$--$20^\circ$); only averages are claimed. The audit re-ran a random quarter with the official loaders (per-world differences $\le 3.5\cdot10^{-6}$ degrees), recomputed every statistic, and tested two low-level explanations before running them: a regression of $Q$ on the gradient-energy difference between the paints has intercepts of $20$--$33^\circ$, and blurring the sharper paint view by view to equal gradient energy leaves $Q = 19.8^\circ$, $19.6^\circ$, $17.8^\circ$ (VGGT and $\pi^3$ lose $28\%$ and $18\%$ of $Q$ to sharpness). With the anchored view moved from the first input position to the second (post hoc), $Q$ remains ($21.0^\circ$, $18.8^\circ$, $13.5^\circ$).

\paragraph{Earlier evidence.}
Before this confirmation, a registered test on the original scans compared the photograph painted from the reference view with an aperiodic texture attached to the same non-planar geometry and cameras: $+19.0^\circ$ [11.9, 26.4] for VGGT, $+11.7^\circ$ [2.6, 21.1] for MapAnything (official-loader re-run; the registered run gave $11.1^\circ$ [1.6, 20.8], \cref{tab:ledger}) and $+5.0^\circ$ [$-$3.8, 15.3] for $\pi^3$, a lower bound because attached aperiodic textures are hard for these models; its audit found MapAnything's effect significant only for the mean, not for medians, trimmed means or at the photograph level. A post hoc $2\times2$ on the original photographs gave picture-specific shares of $95\%$, $68\%$ and $103\%$, and an audit found the anchoring effect; the confirmation above was designed from these. Full-frame planes are not degenerate: with an attached aperiodic texture the posters give $11$--$26^\circ$ and COLMAP registers 29 of 32, while the photograph adds $31$--$46^\circ$. In the decomposition of \cref{sec:supp-decomp}, VGGT's correspondences on posters are nearly correct ($w_p = 0.81$ when triangulated with the true cameras) while its depth head reads $0.15$; on corrugations its tracks fail ($0.21$) while MASt3R descriptors matched on the same pixels triangulate to $0.91$.

\paragraph{The camera error is not a zoom effect.}\label{sec:supp-focal}
Median ratio of the predicted to the true focal length on the matched worlds ($\Phi=10^\circ$, $N=8$, 32 photographs per family):
\begin{center}\footnotesize\setlength{\tabcolsep}{9pt}
\begin{tabular}{@{}lcccc@{}}
\toprule
 & \multicolumn{2}{c}{poster} & \multicolumn{2}{c}{corrugation} \\
\cmidrule(lr){2-3}\cmidrule(lr){4-5}
Model & conflict & consistent & conflict & consistent \\
\midrule
VGGT & 0.850 & 0.974 & 0.882 & 0.974 \\
$\pi^3$ & 0.694 & 0.839 & 0.738 & 0.872 \\
MapAnything & 0.851 & 0.873 & 0.818 & 0.883 \\
\bottomrule
\end{tabular}
\end{center}
A shorter focal length implies a \emph{larger} rotation and baseline for the same image motion, the opposite of the observed compression.

\subsection{Decomposing VGGT's parallax deficit}
\label{sec:supp-decomp}
\begin{table}[!tbp]
\centering\small
\setlength{\tabcolsep}{6pt}%
\caption{\textbf{The depth readout accounts for the largest share of VGGT's parallax deficit} (post hoc, one replacement order). Camera-set conflict worlds (32 photographs; $\Phi=10^\circ$, $N=8$). Each VGGT row replaces one stage of its pipeline. NW $=\bar w_p/(\bar w_p+\bar w_m)$, the normalised weight of \cref{sec:validity-main}, is the scale-free parallax share of the pooled means (bars); VGGT's own cameras inflate the triangulated relief, so there $w_p$ exceeds 1. The deficit $1.00-0.07=0.93$ splits into $0.14$ in the correspondences ($1.00-0.86$), $0.25$ in the cameras ($0.86-0.61$) and $0.54$ in the readout ($0.61-0.07$); a per-photograph paired estimate gives $0.20$, $0.33$ and $0.48$. Own tracks with the true cameras miss the registered threshold of $w_p\ge0.8$.}
\label{tab:decomp}
\begin{tabular}{@{}lccl@{}}
\toprule
Readout & $w_p$ & NW & \\
\midrule
\multicolumn{4}{@{}l}{\textcolor{cREF}{\emph{\mVGGT\ VGGT}}} \\
Depth head & 0.07 & 0.07 & \wbar[cVGGT]{0.07} \\
Own tracks + own cameras (triangulated) & 1.12 & 0.61 & \wbar[cVGGT]{0.61} \\
Own tracks + classical cameras & 0.82 & 0.61 & \wbar[cVGGT]{0.61} \\
Own tracks + true cameras & 0.51 & 0.86 & \wbar[cVGGT]{0.86} \\
\midrule
\multicolumn{4}{@{}l}{\textcolor{cREF}{\emph{Parallax references with the true cameras}}} \\
Plane sweep & 0.94 & 1.00 & \wbar[cREF]{1.00} \\
MASt3R matches & 0.95 & 1.00 & \wbar[cREF]{1.00} \\
\bottomrule
\end{tabular}
\end{table}
Replacing one stage of VGGT at a time (\cref{tab:decomp}; summary in \cref{sec:decomp-main}): triangulating its own track-head correspondences with ground-truth cameras recovers only part of the parallax ($w_p = 0.51$ [0.47, 0.55]; registered threshold $0.8$ not met). Under conflict the tracks degrade (within 2\,px: $0.86 \to 0.37$), and their errors point where VGGT's own mis-estimated cameras would place the true surface ($\beta = 0.48$ [0.44, 0.52] of the way; placebo $0.00$; registered, passed), almost entirely along the camera component ($0.44$) rather than toward the pictured depth ($0.09$); MASt3R's matches are not pulled ($0.05$). Of the deficit in parallax share relative to a plane sweep with the true cameras (\cref{tab:decomp}), $0.14$ arises in the correspondences, $0.25$ in the cameras and $0.54$ in the depth readout (post hoc, one replacement order). Given ground-truth cameras, MapAnything rises only from $0.04$ to $0.30$ (registered: a rise that stays below $0.5$; passed, $0.05\to0.31$ with the original wrapper; DA3-L $0.15 \to 0.28$, Pi3X $0.00 \to 0.08$). Linear probes (descriptive) find the pictured depth at every layer of VGGT but the parallax depth only weakly and late. Ridge probes on the reference view's patch tokens (frame and global streams concatenated) at layers 4, 8, 12, 16, 20 and 23 were fitted on conflict worlds of 32 further photographs and scored on the camera set's conflict worlds ($\Phi=10^\circ$ and $20^\circ$) by $1-\sum e/\sum e_\text{flat}$, where $e$ is a world's mean absolute error of the decoded log depth after removing the median offset and $e_\text{flat}$ that of a constant prediction. They decode $\ln d_A$ with a score of $0.57$--$0.68$ at every probed layer, and $\ln d_B$ with a score of about $0$ up to layer 12 and of $0.17$--$0.19$ from layer 16 on.

\subsection{The geometry of the camera errors}
\label{sec:supp-geometry}
For every world we solve, per view, the least-squares rigid pose that best reprojects the true image correspondences of the reference view, given the model's own reference depth back-projected with the true intrinsics (Levenberg--Marquardt with four initialisations; a second solver reproduces every optimum to $10^{-7}$). Rotation ratio $\rho_\text{rot}$ = predicted over true relative rotation angle; relief ratio $\rho_\text{rel}$ = standard deviation of predicted over true log depth; $a$ and $c$ = amount and per-view correlation of the implied versus the observed image motion; $R^2$ vs.\ zero motion = one minus the squared residual of the implied motion over that of no motion, so a negative value means that the implied motion reprojects the reference view's points worse than a camera that does not move.
\begin{center}\footnotesize\setlength{\tabcolsep}{7pt}
\begin{tabular}{@{}lccc@{}}\toprule
 & VGGT & $\pi^3$ & MapAnything \\ \midrule
\multicolumn{4}{@{}l}{\emph{Original camera set (registered confirmation)}} \\
median $\rho_\text{rot}$: network / rigid optimum & 0.24 / 0.27 & 0.30 / 0.25 & 0.25 / 0.26 \\
per-world $|\ln(\rho_\text{net}/\rho_\text{opt})|$ (limit 0.26) & 0.48 [0.34, 0.53] & 0.39 [0.27, 0.48] & 0.36 [0.29, 0.47] \\
translation angle network vs.\ optimum (limit 45\textdegree) & 80\textdegree{} [66, 91] & 67\textdegree{} [57, 78] & 51\textdegree{} [46, 64] \\
flat projected texture: $\rho_\text{rot}$ network / optimum & 0.29 / 1.14 & 0.24 / 1.06 & 0.38 / 0.99 \\
$R^2$ vs.\ zero motion: network / optimum & $-$0.46 / 0.49 & $-$0.54 / 0.50 & $-$0.04 / 0.50 \\
\midrule
\multicolumn{4}{@{}l}{\emph{New scenes (exploratory)}} \\
$\rho_\text{rot}$ network / optimum & 0.19 / 0.21 & 0.28 / 0.19 & 0.22 / 0.22 \\
$c$ network / optimum & 0.17 / 0.48 & 0.09 / 0.48 & 0.16 / 0.48 \\
$R^2$ vs.\ zero motion: network / optimum & $-$0.13 / 0.38 & $-$0.78 / 0.37 & $-$0.19 / 0.38 \\
$\rho_\text{rot}\,\rho_\text{rel}$ (bas-relief product), photo conflict & 0.55 & 0.77 & 0.58 \\
\bottomrule\end{tabular}
\end{center}
The registered conservation test (slope of $\ln\rho_\text{rot}$ on $\ln\rho_\text{rel}$ in $[-1.3, -0.7]$) failed ($-0.66$, $-0.13$, $-0.25$), as did the test that the networks match the amount of motion better than the optimum per world; on the morph worlds with $\alpha\le0.5$ the product stays at $0.90$--$1.27$. In aggregate, the signed median $\ln(\rho_\text{net}/\rho_\text{opt})$ is $-0.21$ [$-0.34$, 0.17], $+0.23$ [0.03, 0.46] and $-0.01$ [$-0.24$, 0.14], inside the registered equivalence band of $\pm\ln1.5$ for two of the three models (a registered reading without a pass rule), and flat projected textures collapse the rig where the optimum keeps it (registered: network rotation ratio below $0.6$, optimum above $0.8$; passed for all three). After fine-tuning (\cref{sec:why}), F-PC, whose depth still follows the picture, no longer collapses flat rigs (translations $50^\circ$ from the optimum's) but rotates more than its depth demands ($0.45$ vs.\ $0.28$); the decorrelated cameras follow the new depth more closely (F-PX seeds 1--2 and F-PX-smooth rotate $0.52$--$0.55$ of the truth where their depth demands $0.54$--$0.57$; translations $20$--$26^\circ$ from the optimum's, original $80^\circ$; implied and observed motion correlate $0.76$--$0.84$, original $0.19$), so the registered prediction that fine-tuning would decouple camera and depth failed. Widening the orbit lowers the hijack index for all three models, one-sided and symmetric (both registered, passed): symmetric orbits (no grazing views) give hijack indices of $52$, $58$, $47^\circ$ at $\Phi=10^\circ$ and $33$, $31$, $27^\circ$ at $90^\circ$ (32 views), while 32 instead of 8 views at the same span change it by at most $4^\circ$; the Sim(3) camera-centre error falls significantly only for $\pi^3$. Painted reverspectives (registered; passed for all three): when the picture depicts the depth-reversed true surface (rendered with texture and shading, then painted onto it), the models adopt the reversed depth (relief gain on the true surface $-0.53$, $-1.31$, $-0.27$ for VGGT, $\pi^3$, MapAnything) and shrink their cameras (rotation ratio $0.20$--$0.40$) rather than mirror them ($19$--$30\%$ of view pairs), although for their own reversed depth the best rigid motion is mirrored in $39$--$77\%$ of view pairs and explains $58$--$71\%$ of the image motion (at this $41^\circ$ field the mirrored solution is only approximately motion-consistent). Painted reverspectives at a $12^\circ$ field, where the mirrored solution explains $95$--$98\%$ of the image motion, could not be interpreted (their registered precondition failed for all three): the models estimate the focal length at $0.17$--$0.35$ of its value and shrink rotations even in consistent scenes; descriptively, they adopt the reversed depth, and their signed in-plane rotation tends to $0$ instead of the mirrored $-1$.

\subsection{A conflict that demands a larger camera}
\label{sec:supp-je}
\emph{Design (registered).} The 64 photographs of the new scenes (one per scan, 14 scenes) have pictured log relief $R=\ln d_A-\ln Z_0$. Each is projected from the reference view onto the surface $\ln d=\ln Z_0+K R$, $K\in\{\frac14,\frac12,1,\frac32,2\}$ (photo-proj: the picture says $R$, the parallax $KR$), and a phase-randomised copy is attached to the same surface (PR-att, two seeds: no conflict at any $K$); renderer, resolution, intrinsics and orbit ($\Phi=10^\circ$, $N=8$, both orbit signs) are those of \cref{sec:supp-jp}, and at $K=1$ the stimuli are byte-identical to that study's.
For orbits about the fixation point the image motion is approximately $-f\theta r$, so a model that adopts relief $sR$ while the truth is $KR$ needs a rotation ratio $\theta'/\theta \approx (K/s)(f/f')$: a rigid account predicts enlargement for $K>s$, a pull toward small motion predicts $\rho_K\le1$ for every $K$; only $K>1$ separates them. The decision rule tests the weaker $\rho_2/\rho_1>1$ (which a pull could pass if $\rho_1\ll1$), so we also report $\rho_2$ itself.
Measures: $s$, the slope of the predicted on the pictured log depth (view 0, exam mask); $\rho$, predicted over true relative rotation angle summed over views; $\varphi$, predicted over true focal length; $\rho_\text{opt}$, the rotation ratio of the per-view least-squares rigid pose given the model's own depth and the true correspondences (\cref{sec:supp-geometry}); $C_K=\ln(\rho_K\varphi_K s_K/K)-\ln(\rho_1\varphi_1 s_1)$.
Decision rule (confirmed if E1 holds): among the informative core models (median $s_2/s_1<1.8$), at least two satisfy E1a, median $\ln(\rho_2/\rho_1)>0$ with CI$_\text{lo}>0$, and E1b, the same contrast minus that on PR-att $>0$ with CI$_\text{lo}>0$ (BH over the six tests; scan-cluster bootstrap, $B=4000$). Secondary: E2, $|C_K|<\ln1.3$ with CI within $\pm\ln1.5$ at $K=\frac12$ and $2$; E3, per-world median $|\ln(\rho/\rho_\text{opt})|<\ln1.3$ with CI$_\text{hi}<\ln1.5$; E4, given the true cameras (MapAnything, DA3-L) the depth moves toward the parallax.
\begin{center}\footnotesize\setlength{\tabcolsep}{6pt}
\begin{tabular}{@{}lccccccc@{}}
\toprule
 & & $\rho_2/\rho_1$ & $\rho_2/\rho_1$ & excess & & & $g$ \\
 & $s_2/s_1$ & photo-proj & PR-att & $\Delta\ln\rho$ & $C_2$ & $C_{1/2}$ & (post hoc) \\
\midrule
VGGT & 1.02 & 1.51 & 1.27 & 0.17 & $-$0.14 & 0.11 & 0.81 \\
 & & [1.48, 1.56] & [1.16, 1.33] & [0.12, 0.22] & & & \\
$\pi^3$ & 1.07 & 1.43 & 1.30 & 0.08 & $-$0.13 & 0.09 & 0.68 \\
 & & [1.37, 1.45] & [1.28, 1.33] & [0.05, 0.11] & & & \\
MapAnything & 1.02 & 1.66 & 1.45 & 0.14 & $-$0.18 & 0.16 & 1.01 \\
 & & [1.58, 1.71] & [1.34, 1.50] & [0.05, 0.19] & & & \\
\midrule
DA3-L & 1.12 & 1.44 & 1.24$^\ast$ & 0.11 & $-$0.13 & 0.09 & 0.78 \\
 & & [1.40, 1.50] & [1.14, 1.33] & [0.09, 0.16] & & & \\
CUT3R & 1.04 & 1.60 & 1.47$^\ast$ & 0.03 & $-$0.15 & 0.12 & 1.02 \\
 & & [1.49, 1.65] & [1.38, 1.66] & [$-$0.08, 0.12] & & & \\
Pi3X & 1.10 & 1.41 & 1.24$^\ast$ & 0.10 & $-$0.13 & 0.14 & 0.72 \\
 & & [1.35, 1.45] & [1.20, 1.32] & [0.05, 0.13] & & & \\
VGGT-$\Omega$416 & 1.03 & 1.40 & 1.14$^\ast$ & 0.20 & $-$0.05 & 0.05 & 0.76 \\
 & & [1.37, 1.44] & [1.10, 1.18] & [0.16, 0.23] & & & \\
\midrule
MASt3R & 1.32 & 1.23 & -- & -- & $-$0.13 & -- & -- \\
sparse GA & & [1.17, 1.31] & & & & & \\
SIFT + E & -- & 1.33 & 1.02 & -- & -- & -- & -- \\
(GT $K$) & & [1.08, 1.95] & [0.98, 1.05] & & & & \\
Plane sweep & 1.99 & -- & -- & -- & -- & -- & -- \\
(GT cams) & & & & & & & \\
\bottomrule
\end{tabular}
\end{center}
Medians over 64 photographs (63 for $s_2/s_1$ and $C$, 58--59 for SIFT). Core rows: E1 and E2 quantities (registered, audited); other rows descriptive and not recomputed by the audit. $^\ast$PR-att seed 0 only (core rows: both seeds). $g$ (post hoc): slope of $\ln(\rho_K/\rho_1)$ on $\ln(\rho_{\text{opt},K}/\rho_{\text{opt},1})$ (1 = rigid). MASt3R sparse GA: one orbit sign.

\emph{Results.} All three core models are informative ($s_2/s_1 = 1.02$, $1.07$, $1.02$) and pass E1a and E1b ($q=0.00025$): the rule held for all three. The rotation itself exceeds the truth at $K=2$: $\rho_2 = 1.45$ [1.39, 1.52], $1.33$ [1.28, 1.39] and $1.54$ [1.44, 1.62], above 1 in 58, 55 and 55 of 64 photographs, about $10\%$ less than each model's own rigid optimum (descriptive; attached texture, both seeds: $1.17$, $1.12$, $1.13$). E2 holds for all three ($C$ between $-0.18$ and $+0.16$); $C_2<0$ throughout, so the cameras enlarge somewhat less than full bas-relief conservation requires. E3 holds by its rule (median $|\ln(\rho/\rho_\text{opt})| = 0.13$, $0.14$, $0.16$ at $K=2$), but $\pi^3$ fails it literally at $K=\frac12$ ($0.2627$ against $\ln1.3=0.2624$; JPEG noise floor of the statistic $0.03$). E4 holds: given the true cameras, $s_2/s_1$ rises to $1.25$ (MapAnything) and $1.52$ (DA3-L), against $1.02$ and $1.12$ with their own cameras and $1.99$ for a plane sweep with the same cameras; the outputs are then no longer rigidly self-consistent ($C_2=-0.44$, $-0.28$). On the worlds of \cref{tab:main}, the true cameras raise MapAnything's $w_p$ from $0.04$ to $0.29$ and DA3-L's from $0.16$ to $0.28$ (photograph means; descriptive).
\emph{Post hoc.} The per-world rigid optimum, with no free parameter, explains $86\%$, $68\%$ and $92\%$ of the variance of $\ln(\rho_K/\rho_1)$ over photographs and $K$ ($82$--$92\%$ for the secondary models; much of it is the design variable $K$: at fixed $K=2$ the correlation across photographs is $0.71$, $0.86$ and $0.29$). Halving the orbit to $\Phi=5^\circ$ at $K=2$ changes $\ln\rho$ by $0.020$, $0.038$ and $-0.019$, so the residual compression is proportional rather than a pull toward a fixed motion. At $K=2$ the conflict mainly rescales the motion: the baseline grows by $\times1.58$, $1.45$, $1.75$ while the translation error rises by only $4.2^\circ$, $2.9^\circ$, $4.7^\circ$. With weak but consistent parallax (PR-att, $K=\frac14$), MapAnything, CUT3R and VGGT rotate less than their own rigid optimum ($\ln(\rho/\rho_\text{opt}) = -0.94$, $-0.54$, $-0.17$): shrinkage does occur in that regime. \emph{Registered references and descriptives.} SIFT with the essential matrix recovers the rotation on PR-att at every $K$, and the plane sweep recovers the relief gain there ($s/K=0.99$--$1.00$); the networks' translations lie $13^\circ$, $12^\circ$ and $23^\circ$ from the rigid optimum's at $K=2$ ($22$--$32^\circ$ at $K=\frac14$; full picture--surface conflicts: $51$--$80^\circ$).
\emph{Audit and qualifications.} An audit's own code reproduces every decision from the saved predictions, a re-run of a random quarter of the photographs with the official loaders is bit-identical (median $|\Delta\ln\rho|=0.002$--$0.003$ across GPU types), and the stimuli encode $K$ (recovered photometrically within $5\%$ in all 1280 worlds). Four cheap explanations---extra stretch and disocclusion at large relief, focal length, the definition of the rotation ratio, the normalisation of $s$---do not explain the enlargement: at $\Phi=5^\circ$, where $K=2$ stretches the images about as much as $K=1$ at $10^\circ$, the enlargement is nearly unchanged (a test designed after seeing this study's $\Phi=5^\circ$ data). Qualifications adopted from the audit: part of the enlargement needs no conflict ($\rho_2/\rho_1=1.27$--$1.45$ on PR-att, since the models compress large consistent relief, $s_2/s_1\approx1.4$), and the conflict-specific excess is $42$--$81\%$ of what the rigid optimum predicts (post hoc); MapAnything's PR-att control is degenerate (focal $0.46$, translation error $35^\circ$), and under a stretch-matched variant its excess is not significant ($0.04$ [$-$0.04, 0.15]; VGGT $0.20$ [0.15, 0.26], $\pi^3$ $0.09$ [0.04, 0.11]; post hoc), so the decision rests on VGGT and $\pi^3$. Noise floors: JPEG q95 shifts E1a by $0.008$--$0.039$, the PR seed E1b by at most $0.013$. Scope: one orbit type (about the fixation point), $\Phi=10^\circ$, $N=8$, $Z_0=4$; $K$ is a gain on log depth about $Z_0$; disocclusions are filled by the rubber-sheet renderer (at $K=2$ about $21\%$ of the farthest view's pixels lie on stretched triangles).

\subsection{The other views, and a self-check}
\label{sec:supp-jc}
\emph{The other views.} On the 64 conflict worlds of the camera set we regressed each view's predicted log depth on the pictured depth carried to that view through the paint and on the true surface depth (\cref{eq:wp} per view; registered as descriptive). In every view up to $10^\circ$ from the reference the picture weight is $0.87$--$0.89$ (VGGT), $1.03$--$1.06$ ($\pi^3$), $1.01$--$1.04$ (MapAnything), $0.79$--$0.82$ (DA3-L) and $0.94$--$0.98$ (CUT3R), and the parallax weight is at most $0.17$ (MapAnything's rises from $0.04$ to $0.13$ with the view angle; $R^2=0.84$--$0.93$). Re-projected into the reference view, the other views' predicted depths of the three core models differ from the reference depth by a median $0.7$--$1.2\%$ under conflict and $0.2$--$0.6\%$ on the matched consistent worlds (post hoc; DA3-L $1.0\%$, CUT3R $1.9\%$): the models reconstruct the pictured scene coherently across views.

\emph{Self-check (registered).} No claim of the main text rests on this study; we report it because its tests were registered. S1 warps every view into the reference view with the model's own depth, intrinsics and poses and divides the photometric error ($0.85$ DSSIM $+\,0.15$ L1) by that of no motion (median over views); S2 is the cross-view log-depth disagreement of the predicted point maps. Decision rule (confirmed if C1 holds): S1 separates the 64 conflict from the 64 matched consistent worlds of the camera set with AUC $\ge0.80$ and CI$_\text{lo}\ge0.70$ (13 scan clusters, BH) for at least two of VGGT, $\pi^3$ and MapAnything: $0.94$ [0.87, 0.99], $0.83$ [0.74, 0.91] and $0.81$ [0.68, 0.93] (lower bound missed): the rule held. Secondary: C2, a scrambled texture projected from view 0 raises S1 over the same texture attached to the surface ($+0.12$, $+0.05$, $+0.04$; 3/3, above the $+0.03$ of the true geometry); C3, on 12 painted fake domes against 12 open-sky ceilings S1 reaches AUC $\ge0.75$ for at least one model: $0.42$, $0.49$, $0.53$ (failed; S2 $0.33$--$0.58$; the back-end disagreement of \cref{sec:supp-realcam} reaches $0.93$ on the same works, few and not blind). On the real photographs the predicted image motion is $85$--$202$\,px and every model's warp error ($0.30$--$0.37$) is close to that of no motion ($0.35$--$0.41$), even for paintings re-rendered with the exact cameras, so the ratio saturates at $0.88$--$0.94$ in every class (post hoc). On consistent worlds S1 tracks the true reprojection error (Spearman $0.65$--$0.73$); within the conflict worlds it does not grow with the camera error ($-0.33$ to $0.00$ with translation error; post hoc).

\emph{Audit.} An audit reproduced C1 with the study's code, with its own implementation of S1 and with a full re-run through the official loaders ($0.94$, $0.83$, $0.81$), and confirmed the decision; C1 was a low-risk test, since an earlier study had found on the same worlds that the implied motion fits worse than none (\cref{sec:supp-geometry}). The audit's registered alternative-explanation checks show that S1 is a reconstruction-error score, not a conflict detector: on the new-scene worlds a scrambled texture attached to the conflict surface (no conflict) is separated from the consistent worlds almost as well as the conflict is ($0.78$, $0.76$, $0.59$ vs.\ $0.86$, $0.81$, $0.67$), the conflict and that no-conflict texture on the same surface barely ($0.56$, $0.56$, $0.62$), and the magnitude of the predicted rotation alone, which looks at no image, separates the C1 classes almost perfectly ($1.00$, $1.00$, $0.98$) because the rig is fixed. Post hoc, S1 rises with the true reprojection error and saturates near $0.9$ above about 4\,px, and at a $5\%$ false-alarm rate on consistent worlds it flags $58\%$, $44\%$ and $28\%$ of the conflict worlds ($6\%$, $36\%$, $3\%$ on the new-scene worlds). Only 49 of the 64 consistent worlds are distinct (15 photographs share their consistent world between the two families); without duplicates the AUCs are $0.94$, $0.82$ [0.71, 0.90] and $0.82$. $\pi^3$'s pass is thin (posters only $0.76$, indoor photographs $0.78$), and the 13 scan clusters come from 5 scenes. The check is therefore no substitute for a geometric back-end.

\clearpage
\section{Partial pictures}
\label{sec:app-partial}
This appendix gives the full results behind \cref{sec:partial}: the coverage, shading and trajectory study, and its follow-up with more parallax and other placements of the partial picture.
\suppressfloats[t]%

\subsection{Coverage, shading and trajectory}
\label{sec:supp-jy}
\emph{Design (registered).} The 64 photographs of the new scenes (\cref{sec:supp-jp}; 64 DIODE scans from 14 scenes; corrugation and terrain with its orbit sign; $\Phi=10^\circ$, $N=8$) were projected from the reference view onto composite surfaces: the unrelated surface $B$ inside a centred rectangle with the image's aspect ratio, the photograph's own depth $d_A$ outside it, blended linearly in log depth over a band of $6\%$ of the image diagonal ($38.4$\,px) centred on the rectangle's border, so that the surround is a consistent scene. The coverage $c$ is the area of the rectangle at the band's midline as a fraction of the image, so it counts half of the band: the pure-conflict core, which holds every evaluated pixel, covers $0.05$, $0.17$, $0.23$, $0.31$ and $0.38$ of the image at $c=0.1$, $0.25$, $0.32$, $0.41$ and $0.5$. At $c=1$ there is no surround, and the worlds equal those of \cref{sec:supp-jp,sec:supp-jz} bit for bit.
Conditions: the orbit at $c=1$, $0.5$, $0.25$ and $0.1$; Lambertian shading at $c=1$ and $0.25$ (paint multiplied in linear RGB by $0.35+0.65\max(0,\mathbf{n}\cdot\mathbf{l})$, composite-surface normals, a light $45^\circ$ from the reference optical axis at a seeded azimuth); a lateral translation with parallel optical axes at $c=1$ and $0.25$ and a forward motion toward the fixation point at $c=1$, each scaled per cell from the ground truth so that the median relief parallax in the farthest view equals the orbit's ($12.0$\,px [11.2, 13.0], $0.75$--$0.96$ patches of the models' inputs); and the combination R of $c=0.25$, shading and lateral translation. Every world has a matched consistent world with the same cameras and shading.
The parallax weight (\cref{eq:wp}) is measured in the region: pure $B$, textured, at least 8\,px from the image border and visible in all views of every world of the same trajectory with coverage $\ge c$ (so these pixels are also evaluated at larger coverage); regions with fewer than 2000 pixels are missing (2, 4 and 13 of 128 cells at $c=0.5$, $0.25$ and $0.1$). A registered exclusion rule, applied to the stimuli before any model output, kept all 128 cells of the orbit and the lateral translation and 126 of the forward motion. Models: VGGT, $\pi^3$ and MapAnything (primary), DA3-L and CUT3R (secondary), a plane sweep with the true cameras. A photograph's value is the mean over its two cells; 95\% scan-cluster intervals ($B=4000$); BH within each test over the primary models.

\begin{table}[tp]%
\centering
\footnotesize
\setlength{\tabcolsep}{4.2pt}
\begin{tabular}{@{}lccccccccccc@{}}
\toprule
 & \multicolumn{4}{c}{HI (\textdegree), orbit} & & \multicolumn{3}{c}{$w_p$ in the region} & HI (\textdegree) & \multicolumn{2}{c}{R} \\
\cmidrule(lr){2-5}\cmidrule(lr){7-9}\cmidrule(lr){11-12}
 & $c{=}1$ & 0.5 & 0.25 & 0.1 & $c^\ast$ & $c{=}1$ & 0.25 & shaded & lateral & HI (\textdegree) & $w_p$ \\
\midrule
VGGT & \textbf{53.5} & 22.4 & \textbf{2.9} & 0.2 & 0.32 & 0.07 & \textbf{0.06} & 0.09 & 49.0 & 1.9 & 0.09 \\
$\pi^3$ & \textbf{44.5} & 18.9 & \textbf{4.7} & 0.9 & 0.32 & 0.04 & \textbf{0.07} & 0.05 & 33.1 & $-$0.5 & 0.15 \\
MapAnything & \textbf{37.6} & 12.9 & \textbf{2.7} & 0.6 & 0.41 & 0.06 & \textbf{0.02} & 0.06 & 29.7 & 1.6 & 0.01 \\
\midrule
DA3-L & 22.7 & 3.8 & 0.1 & $-$0.2 & 0.63 & 0.30 & 0.33 & 0.33 & 16.4 & $-$0.1 & 0.56 \\
CUT3R & 42.1 & 12.5 & 4.1 & 0.9 & 0.41 & 0.11 & 0.04 & 0.09 & 10.6 & 2.2 & 0.08 \\
\midrule
Plane sweep & -- & -- & -- & -- & -- & 1.00 & 0.99 & 1.01 & -- & -- & 1.06 \\
\bottomrule
\end{tabular}
\caption{\textbf{Coverage, shading and trajectory} (64 photographs, 128 cells, $\Phi=10^\circ$, $N=8$; photograph means). HI: increase of translation error over the matched consistent world; $c^\ast$: coverage at which HI falls to $10^\circ$ (piecewise linear in $\log c$); $w_p$: \cref{eq:wp} inside the region, the whole textured image at $c=1$; shaded: Lambertian shading, $c=1$; lateral: lateral translation with the orbit's relief parallax, $c=1$; R: $c=0.25$, shaded, lateral. Bold: the quantities of the decision rule (Y1 is the difference of the bold HI columns, Y2 the bold $w_p$); the shaded $w_p$ and the lateral HI are the registered tests Y3 and Y4. Intervals in the text. DA3-L and CUT3R: secondary; plane sweep: true cameras.}
\label{tab:supp-jy}
\end{table}

\emph{Decision rule.} The study's hypothesis counts as confirmed if Y1 and Y2 hold, each for at least two of the three primary models (BH $q<0.05$): Y1, a consistent surround protects the camera, $D_1=\text{HI}(c{=}0.25)-\text{HI}(c{=}1)<-10^\circ$ with CI$_\text{hi}<-10^\circ$ (paired within cells; a difference of translation errors); Y2, depth still follows the picture inside the region, $w_p(c{=}0.25)<0.5$ with CI$_\text{hi}<0.6$. Outside the rule: Y3, shading does not restore the depth in a full-frame conflict (shaded $w_p$ at $c=1$, criterion of Y2); Y4, the camera error needs no orbit (lateral translation, HI at $c=1$ above $10^\circ$, CI$_\text{lo}>0$).

\emph{Results.} The rule held: Y1 and Y2 hold for all three primary models ($q<0.001$), and so do Y3 and Y4 (\cref{tab:supp-jy}).
\emph{Coverage.} HI falls with the coverage (\cref{tab:supp-jy}) to $2.9^\circ$ [1.8, 4.2], $4.7^\circ$ [3.2, 6.7] and $2.7^\circ$ [0.5, 4.9] at $c=0.25$ (VGGT, $\pi^3$, MapAnything), a residual that is above zero, narrowly for MapAnything; $D_1=-50.6^\circ$ [$-$55.8, $-$45.4], $-39.8^\circ$ [$-$45.5, $-$33.8] and $-34.9^\circ$ [$-$40.1, $-$29.6]. HI crosses $10^\circ$ at $c^\ast=0.32$ [0.30, 0.35], $0.32$ [0.29, 0.37] and $0.41$ [0.34, 0.51] (DA3-L $0.63$ [0.57, 0.70], CUT3R $0.41$ [0.32, 0.52]; no bootstrap draw censored). The transition is steep: for the primary models $c^\ast$ is interpolated between the grid points $0.25$ and $0.5$. At $c=0.5$, $73\%$, $61\%$ and $50\%$ of the photographs still exceed $10^\circ$, and at $c=0.25$, $8\%$ [2, 16], $11\%$ [3, 19] and $17\%$ [9, 27] (post hoc); these shares are noise-sensitive, since JPEG re-encoding alone moves a photograph's $D_1$ by a median of $9.0^\circ$, $6.1^\circ$ and $8.1^\circ$ (photographs 0--15).

\emph{Inside the region the depth follows the picture.} The primary models' $w_p$ stays between $-0.02$ and $0.07$ at every coverage. At $c=0.25$ it is $0.064$ [0.010, 0.117], $0.067$ [$-$0.001, 0.131] and $0.022$ [$-$0.025, 0.061], with a picture weight $w_m$ of $0.83$, $0.92$ and $0.82$, and on the same pixels it differs from the full-frame world's by $0.01$ [$-$0.02, 0.04], $0.04$ [0.00, 0.08] and $-0.02$ [$-$0.06, 0.00]. The plane sweep recovers the region at every coverage ($1.00$, $1.02$, $0.99$, $0.90$ from $c=1$ to $0.1$). Yet at $c=0.25$ the models' own cameras are close to those of the matched consistent world: rotation ratio $0.92$, $0.84$ and $0.82$ (consistent $0.94$, $0.91$, $0.91$; $c=1$: $0.28$, $0.29$, $0.27$), baseline over depth-scaled true baseline $0.90$, $0.86$ and $0.87$ ($c=1$: $0.26$, $0.32$, $0.32$), and the relief gain in the consistent surround differs from that of the consistent world on the same pixels by $-0.03$ to $0.01$. DA3-L gives $w_p$ of $0.30$--$0.37$ at $c\ge0.25$ and $0.12$ at $c=0.1$, CUT3R $-0.01$ to $0.11$.

\emph{Shading} does not restore the depth in the full-frame conflict: $w_p=0.092$ [0.054, 0.138], $0.049$ [0.014, 0.089] and $0.063$ [0.030, 0.095] (Y3), HI $51.6^\circ$, $45.0^\circ$ and $35.0^\circ$; shaded minus unshaded $w_p$ is within $\pm0.05$ for the primary models at $c=1$ and $0.25$. Only DA3-L uses shading inside a partial picture ($0.33\to0.60$ [0.50, 0.70] at $c=0.25$; difference $0.27$ [0.18, 0.36]). At $c<1$ the shaded composites show a dark frame along the band, where the composite surface is steep: the correct shading of the registered surface, but also an extra boundary cue (also in R).

\emph{Trajectories.} Under the lateral translation HI is $49.0^\circ$ [41.1, 56.5], $33.1^\circ$ [26.5, 39.4] and $29.7^\circ$ [22.1, 37.3] (Y4). The models predict $4.4^\circ$, $3.7^\circ$ and $4.8^\circ$ of rotation per view where the truth is zero (consistent worlds $0.5^\circ$, $0.7^\circ$, $1.8^\circ$) and put about half of the translation along the optical axis ($|t_z|/|t|=0.51$, $0.45$, $0.51$; consistent $0.10$, $0.10$, $0.26$). Under the forward motion HI is $61.1^\circ$, $22.7^\circ$ and $13.0^\circ$. CUT3R's camera error is largely tied to the orbit (forward motion $8.5^\circ$; \cref{tab:supp-jy}). At $c=0.25$ without shading the lateral translation gives $2.1^\circ$, $0.4^\circ$ and $1.9^\circ$.
\emph{The combination R}: the cameras are unaffected (HI $1.9^\circ$ [$-$0.3, 4.3], $-0.5^\circ$ [$-$3.0, 1.3] and $1.6^\circ$ [$-$1.6, 4.7]), but the depth inside the picture still follows the picture ($w_p=0.09$ [0.03, 0.15], $0.15$ [0.07, 0.23] and $0.01$ [$-$0.04, 0.06]; DA3-L $0.56$ [0.46, 0.65]; plane sweep $1.06$ [0.98, 1.14]).

\emph{Confidence (descriptive).} At $c=0.25$ the log ratio of the median confidence in the region to that in the surround, conflict minus consistent world on the same masks, is $-0.16$ [$-$0.21, $-$0.11] for VGGT (AUC $0.66$), $-0.13$ for MapAnything ($0.64$), $-0.27$ for DA3-L ($0.74$) and $-0.01$ for CUT3R ($0.52$); for $\pi^3$ it is reversed ($+0.08$ [0.05, 0.12], AUC $0.37$).

\emph{Robustness and noise floors (pre-specified).} All four tests keep their direction under medians, $20\%$-trimmed means, 14 scene clusters, leave-one-scan-out, either surface family alone, Huber regression and alternative masks (the standard variants); Y1's upper bounds stay at or below $-24.9^\circ$ (MapAnything on corrugations) and Y2's at or below $0.193$ ($\pi^3$ on terrain). JPEG q95 re-encoding (photographs 0--15) changes Y1 by $-1.0^\circ$ to $0.1^\circ$, Y2 by $-0.02$ to $0.02$, Y3 by $-0.06$ to $0.02$ and Y4 by $0.6^\circ$ to $5.8^\circ$; a second light azimuth changes the shaded full-frame $w_p$ by less than $0.01$. On the earlier studies' worlds, a different GPU type changes the primary models' per-world translation errors by a median of $0.28$--$0.52^\circ$; the secondary models and the plane sweep reproduce the earlier outputs exactly.

\emph{Audit.} An audit recomputed the four tests with its own masks, regressions and bootstrap (test statistics within $0.0002$), re-ran a random quarter of the photographs on another GPU type (median per-world change of the translation error $0.16$--$0.21^\circ$, one $\pi^3$ world $14.5^\circ$; the decision is unchanged with the re-run values) and verified the stimuli.

\emph{Alternative explanations} (registered by the audit). Does the border rather than the consistent surround protect the camera? On new worlds built with the study's renderer (16 photographs from 9 scenes), keeping the border and the band but painting the surround on the other surface family restores the full camera error: translation errors of $64.2^\circ$, $55.2^\circ$ and $63.2^\circ$, against $64.2^\circ$, $59.5^\circ$ and $61.3^\circ$ at $c=1$ and $8.7^\circ$, $9.6^\circ$ and $24.6^\circ$ for a replica of $c=0.25$ ($+55.5^\circ$ [44.0, 66.9], $+45.6^\circ$ [34.4, 57.4], $+38.6^\circ$ [26.0, 51.9] over the replica); the border explains a share $F=-0.00$, $0.09$ and $-0.05$ of the drop (refutation threshold $0.5$). A surround on the photograph's own depth flipped upside down, whose depth step at the border matches that of the consistent surround, does the same (post hoc); HI is $44$--$60^\circ$ with either foreign surround. Band widths of $9.6$ and $76.8$\,px change the translation error by at most $0.9^\circ$. Nor is the low weight inside the region an artefact of border pixels or pixel count: after a 32-px erosion it is $0.03$, $0.07$ and $0.00$; in full-frame worlds a random subsample of the same pixel count changes $w_p$ by $0.000$ and quadrant windows by $-0.02$ to $0.00$; the plane sweep stays at $0.99$--$1.01$ in all these subsets. A harder control for Y4 (the larger of the lateral and orbit consistent worlds' errors) leaves $46.5^\circ$, $29.5^\circ$ and $24.1^\circ$; the strongest-shaded third of the cells gives Y3 values of $0.04$, $0.02$ and $0.06$; the translations' relief parallax matches the orbit's within $0.3\%$. A corner rectangle at $c=0.25$ changes the translation error by $+2.7^\circ$ [$-$1.3, 7.2], $+3.1^\circ$ [$-$0.7, 7.4] and $-0.1^\circ$ [$-$7.0, 7.3] relative to the centred one, so protection does not need a centred picture; inside the corner region, however, VGGT's $w_p$ is $0.26$ [0.02, 0.51] ($\pi^3$ $0.18$, MapAnything $0.11$; $0.04$, $0.13$ and $-0.02$ for the centred region on the same photographs; all post hoc).
\emph{Limits.} The protection is incomplete (above), and MapAnything's matched consistent world already has a translation error of about $20^\circ$ ($20.5^\circ$ [17.7, 23.6]), so for it protection means a return to that baseline. Y2 holds as tested, for centred regions at a relief parallax of $12$\,px, about one patch (other placements and larger parallax: \cref{sec:supp-jy2}). Per-world and per-photograph values are noise-sensitive (JPEG; one world moved by $14.5^\circ$ with the GPU type), so only means are claimed, and the post hoc shares are given with their JPEG floor. The stimuli are synthetic, with one axis-aligned rectangle, two surface families and a perfectly consistent surround (the photograph on its own measured depth).

\paragraph{Earlier panel studies.}\label{sec:supp-pe2}
Our first embedded-panel study registered three tests on a ``continuation'' condition in which the photograph itself is painted on a plane fitted to its own depth. The plane absorbed most of the pictured relief (correlation $0.70$--$0.78$ between picture depth and panel), so the condition carried little conflict; the plane-consistent control used periodic textures that by themselves degrade pose. All three tests failed. The follow-up study fixed both flaws and was registered anew on 32 fresh photographs: a foreign photograph painted on a planar panel inside the photograph's own consistent depth, the panel placed, among positions with a valid plane, where the photograph's own depth varies most and covering a fraction $f$ of the image. At $f=0.1$ VGGT's translation error equalled that of a textured planar control ($9^\circ$), and its parallax weight inside the panel rose from $-0.02$ at $f=1$ to $0.26$ at $f=0.1$ (paired difference $+0.29$ [0.04, 0.57], 14 pairs; registered) but stayed at $0.004$ with one view, so the rise is not interpolation from the surround. The later coverage study (\cref{sec:supp-jy}), with curved surfaces, centred regions and the photograph itself rather than a foreign one inside the region, found no such rise ($-0.01$ [$-$0.13, 0.09] for VGGT at $c=0.1$); the two studies differ in surface, photograph and placement.

\subsection{Partial pictures at larger parallax and other placements}
\label{sec:supp-jy2}
\emph{Design (registered).} This study takes up three limits of the coverage study (\cref{sec:supp-jy}): a centred picture, a relief parallax of about one patch, and a dark frame along the band of the shaded composites. It uses that study's photographs, surfaces, orbit sign, composite surface, evaluated region, models (the plane sweep with $400$, $800$ and $1600$ depth planes at $10^\circ$, $20^\circ$ and $40^\circ$) and statistics ($N=8$); every condition is unlit except one.
\emph{Span}: a centred rectangle with $c=0.25$ at $\Phi=20^\circ$ and $40^\circ$, where the median relief parallax inside it in the farthest view is $23.7$ and $44.2$\,px, i.e.\ $1.7$--$1.9$ and $3.2$--$3.5$ patches of the primary models' inputs ($12.0$\,px and $0.87$--$0.96$ patches at $10^\circ$). The composite mesh then has three times the margins, like the span study's consistent controls (\cref{sec:supp-jz}), whose full-frame worlds and consistent controls serve here unchanged; the $10^\circ$ values are the coverage study's.
\emph{Placement} ($\Phi=10^\circ$; median relief parallax in the region $11.4$\,px, $0.8$--$0.9$ patch): a quarter-frame rectangle in an image corner, its two outer edges continued past the image border so that the band runs only along its two inner edges; at a side edge, vertically centred, with the band along its three inner edges; and, descriptively, in a corner with $c=0.1$. Registered seeds drew the corner and the side per photograph (top left, top right, bottom left and bottom right for 20, 13, 18 and 13 photographs; left and right for 31 and 33), the same for both surface families.
\emph{Smooth shading} (descriptive): the coverage study's shaded quarter-frame composite at $10^\circ$ (its Lambertian rule and first light azimuth; orbit and lateral translation; controls: its shaded consistent worlds), but a triangle in the band receives the blend $(1-\bar\alpha)\,s(\mathbf{n}_A)+\bar\alpha\,s(\mathbf{n}_B)$ of the shadings that the photograph's depth and the unrelated surface would give it ($\bar\alpha$: its mean band weight), which removes the dark frame.
\emph{True cameras} (descriptive): MapAnything and DA3-L given the true intrinsics and poses through their official conditioning, at $10^\circ$ and $40^\circ$ with $c\in\{0.25, 1\}$ and on the consistent controls.
Same-pixel comparisons regress the full-frame worlds on each region's pixels. The registered exclusion rule (full-frame world: at least $98\%$ of each view's pixels on the mesh, at most $20\%$ of the farthest view on stretched triangles) kept 128, 128 and 122 of the 128 cells at $10^\circ$, $20^\circ$ and $40^\circ$.

\emph{Decision rule.} The study's hypothesis counts as confirmed if Y5 and Y6 hold, each for at least two of the three primary models with photograph mean $<0.5$, CI$_\text{hi}<0.6$ and BH $q<0.05$ (BH within each test over the three models). Y5, more parallax: $w_p$ inside the centred quarter-frame picture at $40^\circ$. Y6, another placement: $w_p$ inside the corner quarter-frame picture at $10^\circ$. Registered outside the rule: Y7, protecting the camera frees the depth, $w_p(c{=}0.25)-w_p(c{=}1)$ on the same pixels at $40^\circ$ above $0.1$ with CI$_\text{lo}>0$; Y8, the surround still protects the camera at $40^\circ$, $\text{HI}(c{=}0.25)-\text{HI}(c{=}1)$ with CI$_\text{hi}<0$. For the observed combination (Y5 holds, Y7 fails) the registered reading is that the accuracy of the models' own cameras is not what keeps the weight low.

\begin{table}[!htbp]
\centering
\footnotesize
\setlength{\tabcolsep}{5pt}
\begin{tabular}{@{}lccccccccc@{}}
\toprule
 & \multicolumn{4}{c}{$w_p$ in the picture, centred} & \multicolumn{3}{c}{$w_p$, $c{=}0.25$, 10\textdegree} & \multicolumn{2}{c}{HI (\textdegree), 40\textdegree} \\
\cmidrule(lr){2-5}\cmidrule(lr){6-8}\cmidrule(lr){9-10}
 & 10\textdegree & 20\textdegree & 40\textdegree & 40\textdegree, $c{=}1$ & corner & edge & lit & $c{=}0.25$ & $c{=}1$ \\
\midrule
VGGT & 0.06 & 0.08 & \textbf{0.08} & 0.12 & \textbf{0.04} & 0.10 & 0.08 & 5.7 & 30.9 \\
$\pi^3$ & 0.07 & 0.12 & \textbf{0.12} & 0.19 & \textbf{0.04} & 0.15 & 0.09 & 2.4 & 26.1 \\
MapAnything & 0.02 & 0.05 & \textbf{0.07} & 0.12 & \textbf{$-$0.01} & 0.07 & 0.04 & 3.7 & 21.3 \\
\midrule
DA3-L & 0.33 & 0.52 & 0.70 & 0.58 & 0.41 & 0.36 & 0.45 & $-$1.1 & 10.9 \\
CUT3R & 0.04 & 0.08 & 0.12 & 0.14 & 0.04 & 0.01 & 0.10 & 3.5 & 31.0 \\
\midrule
Plane sweep & 0.99 & 0.87 & 0.76 & 0.74 & 1.03 & 0.96 & 0.99 & -- & -- \\
\bottomrule
\end{tabular}
\caption{\textbf{Span and placement of a partial picture} (64 photographs, 128 cells, $N=8$; photograph means). $w_p$: \cref{eq:wp} inside a quarter-frame picture ($c=0.25$) in an otherwise consistent scene, centred at each span ($10^\circ$: the coverage study's worlds, \cref{sec:supp-jy}); $40^\circ$, $c{=}1$: the full-frame picture on the same pixels; corner and edge: placements at $10^\circ$; lit: centred at $10^\circ$, orbit, with the band's shading blended between the two surfaces. HI: hijack index at $40^\circ$. Bold: the registered tests Y5 and Y6; the registered secondary tests Y7 and Y8 are the differences between the two $40^\circ$ columns of $w_p$ and between the HI columns. Intervals in the text. DA3-L and CUT3R: secondary; plane sweep: true cameras, means (medians at $40^\circ$, post hoc: $0.93$ and $0.98$).}
\label{tab:supp-jy2}
\end{table}

\emph{Results.} The rule held: Y5 and Y6 hold for all three primary models ($q<0.001$); of the registered secondary tests, Y7 fails for all three ($q=0.95$) and Y8 holds for all three ($q<0.001$; \cref{tab:supp-jy2}).

\emph{More parallax.} At $40^\circ$ the weight inside the centred quarter-frame picture is $0.085$ [$-$0.005, 0.174], $0.124$ [0.009, 0.231] and $0.067$ [$-$0.000, 0.145] (Y5; 54 photographs; medians $0.04$, $0.14$ and $0.02$): from $10^\circ$ to $40^\circ$ it rises by $0.02$--$0.06$ while the relief parallax triples. DA3-L gives $0.70$ [0.58, 0.82] and the plane sweep with the true cameras $0.76$ [0.49, 0.96], lowered by a few regions where it fails to match (median $0.93$; post hoc): it recovers the region less well than at $10^\circ$, so the measurement is less sensitive. The cameras are as good as in the matched consistent world: HI is $5.7^\circ$ [3.0, 9.8], $2.4^\circ$ [1.4, 3.3] and $3.7^\circ$ [2.0, 5.6] (Y8 against full frame: $-25.1^\circ$ [$-$31.2, $-$18.3], $-23.7^\circ$ [$-$29.2, $-$18.5] and $-17.5^\circ$ [$-$23.6, $-$11.5]); the rotation ratio is $0.90$, $0.87$ and $0.88$ (consistent world $0.95$, $0.92$, $0.96$; full frame $0.43$, $0.40$, $0.37$), the baseline ratio $0.88$, $0.87$ and $0.98$ (full frame $0.38$, $0.42$, $0.39$), and the relief gain in the surround is within $-0.07$ and $0.03$ of the consistent world's on the same pixels. (The consistent world itself errs by $6.1^\circ$, $5.8^\circ$ and $18.6^\circ$.) On the same pixels the full-frame picture, without a stretched surround, gets $0.12$, $0.19$ and $0.12$: protecting the camera does not raise the weight, and Y7 is $-0.032$ [$-$0.085, 0.021], $-0.062$ [$-$0.161, 0.034] and $-0.058$ [$-$0.120, 0.014], where the registration predicted a gain above $0.1$. Within $40^\circ$ the weight does not rise with the region's own relief parallax (tercile medians $1.6$ to $5.5$ patches; cell-level Spearman $\rho=-0.00$ [$-$0.23, 0.23], $0.13$ [$-$0.10, 0.36] and $-0.11$ [$-$0.29, 0.08]; post hoc); the only upward trend is $\pi^3$'s (tercile means $0.09$, $0.12$ and $0.24$, medians $0.04$, $0.11$ and $0.13$; post hoc).

\emph{True cameras (descriptive).} Given the true intrinsics and poses (translation error then $0.6$--$1.9^\circ$), MapAnything's weight at $40^\circ$ rises from $0.16$ to $0.48$ [0.41, 0.54] for the full-frame picture (the span study's audit found $0.46$) and from $0.12$ to $0.40$ [0.27, 0.53] on the pixels of the quarter-frame region, but inside the quarter-frame picture only from $0.07$ to $0.12$ [0.04, 0.22] (paired change $+0.05$ [$-$0.01, 0.11]). With the true cameras the consistent surround thus lowers the weight on the same pixels ($-0.28$ [$-$0.44, $-$0.13]; $-0.31$ after a 32-px erosion, post hoc; at $10^\circ$ $-0.16$ [$-$0.22, $-$0.10]): the low weight is not purely local, a phenomenon of a picture within a consistent scene rather than evidence that the models weight only the cues inside the region. DA3-L, which returns the poses it is given, changes little ($0.70\to0.62$ inside the picture at $40^\circ$; same-pixel difference $+0.07$ [$-$0.05, 0.24]). With its own cameras DA3-L weights the parallax more inside the quarter-frame than the full-frame picture on the same pixels at every span ($+0.09$, $+0.16$ [0.05, 0.28] and $+0.12$ at $10^\circ$, $20^\circ$ and $40^\circ$), whereas for the primary models the two differ by at most $0.06$ either way.

\emph{Placement.} In a corner at $10^\circ$ the quarter-frame picture gets $0.036$ [$-$0.051, 0.127], $0.039$ [$-$0.061, 0.144] and $-0.009$ [$-$0.098, 0.088] (Y6; 61 photographs; medians $0.06$, $0.04$ and $0.00$), within $-0.01$ and $+0.05$ of the full-frame picture on the same pixels and $0.02$--$0.03$ below the coverage study's centred picture (other pixels). At a side edge it gets $0.10$ [0.04, 0.17], $0.15$ [0.07, 0.25] and $0.07$ [$-$0.01, 0.16], and in a corner covering a tenth of the image $-0.15$ [$-$0.63, 0.22], $0.14$ [$-$0.17, 0.51] and $0.06$ [$-$0.20, 0.34]. DA3-L gives $0.41$ in the corner ($+0.14$ [0.03, 0.24] over the full-frame picture on the same pixels). A corner picture protects the camera less: HI is $9.2^\circ$ [5.6, 13.5], $8.0^\circ$ [5.3, 10.9] and $5.4^\circ$ [2.8, 8.1] (centred, coverage study: $2.9^\circ$, $4.7^\circ$, $2.7^\circ$; edge: $4.2^\circ$, $5.5^\circ$, $3.5^\circ$), with rotation ratios of $0.85$, $0.79$ and $0.72$ (consistent world $0.94$, $0.91$, $0.91$). The corner was tested only at $10^\circ$, so the result does not show a corner picture with about three patches of relief parallax. The coverage audit's post hoc corner value for VGGT ($0.26$ on 16 photographs; \cref{sec:supp-jy}) is not reproduced on 61 photographs ($0.04$): on those 16 this study's corner gives $0.16$, $0.16$ and $0.06$, their seven top-left photographs $0.34$, $0.37$ and $0.27$, but all 19 top-left photographs $0.05$, $0.06$ and $0.05$ (post hoc), so the $0.26$ came mainly from sampling.

\emph{Smooth shading (descriptive).} Without the dark frame the primary models' cameras stay protected (HI $1.7$--$3.9^\circ$ under the orbit and $-0.1$ to $1.9^\circ$ under the lateral translation) and the weight inside the picture stays at $0.04$--$0.09$ and $0.04$--$0.12$, within $-0.03$ and $+0.05$ of the coverage study's dark-framed composites (every interval includes zero). The frame mattered only for the secondary models: without it DA3-L's weight falls from $0.60$ to $0.45$ under the orbit ($-0.14$ [$-$0.22, $-$0.07]) and from $0.56$ to $0.42$ under the lateral translation, and CUT3R's HI under the orbit from $7.9^\circ$ to $3.6^\circ$ ($-4.3^\circ$ [$-$7.8, $-$1.5]).

\emph{Confidence (descriptive).} At $40^\circ$ the log ratio of the region's to the surround's median confidence, conflict minus consistent world, is $-0.16$ for VGGT (AUC $0.68$), $-0.10$ for MapAnything ($0.70$) and $-0.20$ for DA3-L ($0.72$); for $\pi^3$ it is $0.00$ ($0.47$).

\emph{The consistent surround at $40^\circ$} degrades: the composite worlds' median covisible fraction is $0.40$ (10th percentile $0.075$), as for the consistent controls ($0.42$), against $0.83$ for the full-frame worlds, and about a third of the farthest view falls on stretched triangles ($0.34$; surround $0.35$; $0.15$ at $20^\circ$). The quarter-frame region therefore has a median of $11.0$k evaluated pixels at $40^\circ$ ($21.9$k at $20^\circ$), and 30 of the 128 cells drop out (6 by the exclusion rule, 24 with fewer than 2000 pixels), which leaves 98 cells of 54 photographs for Y5; in the corner 6 cells have fewer than 2000 pixels, which leaves 61 photographs for Y6.

\emph{Robustness and noise floors (pre-specified).} Under the variants of the coverage study, leave-one-scene-out, the model's own covisibility, no texture threshold and composites that hit the mesh with at least $98\%$ of the pixels, Y5 stays at or below $0.18$ with upper bounds at or below $0.32$ (MapAnything on terrain; scene clusters [$-$0.00, 0.19], [0.00, 0.28] and [0.01, 0.11]), Y6's upper bounds stay at or below $0.25$ and Y8's at or below $-8.3^\circ$ (with consistent worlds whose farthest view is at most $20\%$ stretched, 14 photographs: $-35.2^\circ$, $-25.0^\circ$ and $-30.8^\circ$). Y7 is negative in almost every variant (corrugations alone: $+0.08$ [0.02, 0.15] for VGGT and $+0.08$ for $\pi^3$, below the registered $0.1$; terrain $-0.13$, $-0.15$, $-0.06$). JPEG q95 re-encoding (photographs 0--15, of which 11 enter Y5) shifts Y5 by $+0.01$ [$-$0.03, 0.08], $+0.25$ [$-$0.03, 0.83] and $+0.08$ [0.02, 0.16], $\pi^3$'s through one cell whose weight moves from $0.89$ to $6.55$ (median change per photograph $0.06$), Y6 by $-0.03$ to $+0.04$, Y7 by $-0.01$ to $+0.24$ and Y8 by $+0.6^\circ$ to $+6.5^\circ$: Y5 and Y6 stay at least $0.38$ below $0.5$, more than the largest JPEG shift, and Y8's effects of $17$--$25^\circ$ exceed its JPEG shifts. Re-runs reproduce the coverage study's outputs bit for bit and, on another GPU type, change the span study's per-world translation errors by a median of $0.11$--$0.33^\circ$ (largest $5.7^\circ$) and $w_p$ by at most $0.0013$. Per-cell weights are noisy (from $-2.3$ to $3.8$): inside the region the two cues correlate with a median $|r|$ of $0.28$ at $40^\circ$ and $0.37$ in the corner, and the true relief is smaller than the pictured one (standard deviation of $\ln d_B$ $0.058$, of $\ln d_A$ $0.094$). We therefore report means, medians and intervals, not shares of photographs; differences between the primary models as small as $\pi^3$'s slightly higher weight lie within the JPEG floor.

\emph{Post hoc analyses} (each written down before it was computed; none enters a decision). On the cells that enter Y5 (registered before any model output), Y8 is $-25.7^\circ$, $-24.2^\circ$ and $-19.1^\circ$ (CUT3R $-28.4^\circ$; post hoc). Medians of all models and the conditioning of the cell regressions were registered after a look at the plane sweep's per-cell values (at $40^\circ$ only $1$--$4\%$ of the primary models' cell regressions have $r^2<0.2$; post hoc). On regions of at least $10^4$ pixels (42 photographs) Y5 is $0.14$ [0.03, 0.25], $0.25$ [0.13, 0.39] and $0.07$ [$-$0.00, 0.15] (medians $0.06$, $0.14$ and $0.03$) and Y7 $-0.08$, $-0.04$ and $-0.10$ (post hoc); a 32-px erosion of the $40^\circ$ region leaves Y5 at $0.09$, $0.16$ and $0.10$ (51 photographs; post hoc).

\emph{Deviation: a pipeline check relaxed post hoc.} The registration required the smooth-shading builder to reproduce the coverage study's unlit and shaded quarter-frame composites bit for bit before any model ran (PC1(b)); its shaded renders differed by up to 31 grey levels on view 0 (and the lateral translation's covisibility mask in 793 pixels), so by the registered stop rule no model was run. A diagnostic, with the conditions for relaxing the check fixed beforehand, found the two renderers bit-identical on one machine and the differences confined to view 0 (a median of 632 pixels per world) and concentrated on nearly degenerate triangles ($27\%$ of the differing pixels against $12\%$ of all pixels), a numerical effect of the different CPU on which the coverage study's stimuli were built; PC1(b) was then relaxed post hoc, before any model output, to bit-identical unlit images, geometry, cameras and shaded views 1--7. This concerns only the descriptive smooth-shading condition; the stimuli of Y5--Y8 passed PC1(a) bit for bit.

\emph{Audit.} An audit recomputed the four tests from the saved depth maps and cameras with its own masks, regression and bootstrap (test statistics within $0.0004$; the rule also holds with all pixels instead of the registered subsample), re-ran a random quarter of the photographs bit for bit and verified the stimuli; no refutation rule fired, and it did not recompute the smooth-shading and $20^\circ$ readings. Three of its own checks failed literally; post hoc diagnostics traced them to its recomputed texture mask and to colour blending at region borders.

\emph{Alternative explanations} (registered by the audit; none was supported). (i) The stretched surround at $40^\circ$ does not set the weight: in the less stretched half of the cells Y5 is $0.09$, $0.16$ and $0.02$ (least stretched third $0.13$, $0.26$ and $0.04$), the cell-level rank correlation between surround stretch and $w_p$ is $0.05$, $-0.01$ and $0.12$ (every interval includes zero), and the models reconstruct the surround's relief about as well as in the consistent world (relief gain $0.93$, $1.11$ and $0.86$ against $0.95$, $1.08$ and $0.93$; in the better-recovered half Y5 is $0.13$, $0.10$ and $0.04$). (ii) The corner region is not smaller than the coverage study's centred one (median $26.9$k against $24.6$k pixels) and lies less close to the band ($30\%$ of its pixels within 32\,px, against $54\%$ at $40^\circ$); after a 32-px erosion from the band Y6 is $0.05$, $0.04$ and $-0.01$ ($0.12$, $0.09$ and $0.04$ when also at least 40\,px from the image border). (iii) The same-pixel comparison is aligned: the two worlds share cameras, surface and reference view, interior points agree in colour (agreement $0.9992$, post hoc; the disagreement lies at region borders and occlusion edges, where the two surrounds blend in), and after a 32-px erosion Y7 is still $-0.04$, $-0.01$ and $-0.01$ (post hoc). (iv) Balancing the four corner types gives $0.04$, $0.04$ and $-0.02$; the excluded cells have less relief parallax ($28$ against $48.5$\,px) and more stretch ($0.48$ against $0.33$) than those kept, so the selection works against the rule, and with a 500-pixel threshold (57 photographs) Y5 is $0.08$, $0.12$ and $0.07$. (v) On the cells where the plane sweep recovers the surface ($0.7\le w_p\le1.3$; 53 cells of 38 photographs at $40^\circ$, 96 cells in the corner) Y5 is $0.17$, $0.21$ and $0.15$ and Y6 $0.01$, $0.04$ and $-0.03$, still far below $0.5$. (vi) The picture weight inside the region is $0.77$, $0.88$ and $0.79$ at $40^\circ$ and $0.74$--$0.84$ in the corner, so the depth follows the picture rather than merely ignoring the parallax (DA3-L: $0.39$).

\emph{Scope.} Synthetic composites rendered with rubber sheets, two surface families, orbits only, $N=8$, one axis-aligned rectangle, unlit; 64 photographs but only 14 scenes (the scene-cluster intervals also pass). DA3-L is the exception and follows the parallax at $40^\circ$.

\clearpage
\section{The printed exam}
\label{sec:app-physical}
\suppressfloats[t]%
This appendix gives the design, the measurements and the full results of the printed exam of \cref{sec:realworld}.

\begin{figure*}[tbp]%
\centering
\includegraphics[width=\textwidth]{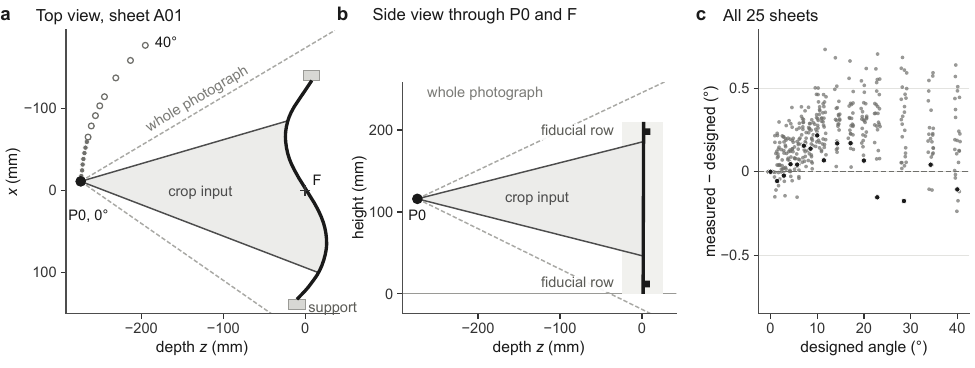}
\caption{\textbf{At the reference position of sheet A01, the models' crop contains only the bent sheet; the whole photograph also shows the sheet's margins, the supports and the surroundings.} (a) Top view of sheet A01 at the height of the reference lens, from the bundle adjustment: the measured sheet, one period of a pinned elastica between two rigid supports (drawn schematically), its wave centre F and the 16 phone positions over $0$\nobreakdash--$40^\circ$ about F (A01: $0$\nobreakdash--$39.9^\circ$). Filled: the eight positions of the default span ($\Phi=10^\circ$, $N=8$); open: the further positions of the wider spans. Grey wedge: field of view of the crop input at the reference position P0; dashed: that of the whole photograph. (b) The vertical plane through P0 and F: the sheet's measured cross-section, with the fiducial rows in its two margins, and the same two fields of view; light band: depth range of the bent sheet. (c) Measured minus designed viewing angle at the 16 positions of all 25 sheets (black: A01); the median deviation is $0.19^\circ$ (maximum $0.73^\circ$), and the analysis uses the measured cameras (\cref{sec:supp-phys}). Compare the grey wedge with the dashed one: the crop hides the sheet's edges and nearly all of its margins (\cref{sec:supp-phys}), which the whole photograph shows (\cref{sec:frame}).}
\label{fig:rig}
\end{figure*}

\subsection{Design, measurement and results}
\label{sec:supp-phys}
\begin{figure*}[!htbp]
\centering
\ifnophotos
\else
\includegraphics[width=\textwidth]{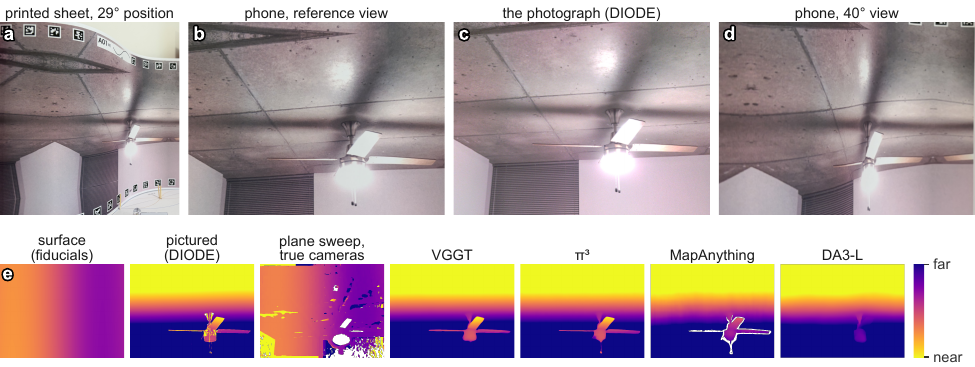}%
\caption{\textbf{On one printed sheet (A01), the feed-forward models' depth resembles the pictured depth instead of the measured surface.} (a) The rig from the $29^\circ$ position; (b) the phone's reference view (crop input) reproduces (c) the photograph; (d) the $40^\circ$ view shows the bent paper. (e) Reference-view log depth minus its median on one scale, twice the true relief: the measured surface, the pictured depth (saturated), the plane sweep with the true cameras (white: below $\tau$), and the feed-forward models ($\Phi=10^\circ$, $N=8$).}
\fi
\label{fig:supp-phys-sheet}
\end{figure*}
\begin{table*}[!htbp]
\centering\scriptsize
\setlength{\tabcolsep}{2.6pt}
\begin{tabular}{@{}lllcccccccc@{}}
\toprule
Method & Input & $\Phi$ & $w_p$ (A) [95\% CI] & $w_m$ (A) & gain B & gain C & RTE A (\textdegree) & RTE C (\textdegree) & rot.\ A & rot.\ C \\
\midrule
Plane sweep (true cams) & phone & 10\textdegree & 0.96 [0.88, 1.04] & $-$0.01 & 0.98 & 1.00 & -- & -- & -- & -- \\
 & phone & 20\textdegree & 0.90 [0.77, 1.02] & 0.02 & 0.97 & 0.99 & -- & -- & -- & -- \\
 & phone & 40\textdegree & 0.80 [0.56, 1.02] & 0.02 & 0.95 & 1.01 & -- & -- & -- & -- \\
 & whole photo & 10\textdegree & 0.98 [0.89, 1.08] & 0.02 & -- & -- & -- & -- & -- & -- \\
 & twin & 10\textdegree & 0.95 [0.83, 1.08] & 0.00 & 1.00 & 1.00 & -- & -- & -- & -- \\
 & twin & 20\textdegree & 0.89 [0.75, 1.01] & 0.00 & 1.00 & 1.00 & -- & -- & -- & -- \\
 & twin & 40\textdegree & 0.91 [0.70, 1.10] & 0.00 & 1.00 & 1.00 & -- & -- & -- & -- \\
\midrule
VGGT & phone & 10\textdegree & 0.16 [$-$0.10, 0.53] & 0.95 & 0.40 & 1.63 & 80 & 15 & 0.15 & 0.65 \\
 & phone & 20\textdegree & 0.24 [$-$0.05, 0.59] & 0.85 & 0.63 & 1.67 & 71 & 12 & 0.19 & 0.76 \\
 & phone & 40\textdegree & 0.00 [$-$0.58, 0.45] & 0.71 & 1.08 & 1.71 & 70 & 9 & 0.23 & 0.80 \\
 & whole photo & 10\textdegree & 0.71 [0.64, 0.78] & 0.00 & -- & -- & 4 & -- & 1.13 & -- \\
 & twin & 10\textdegree & $-$0.05 [$-$0.25, 0.11] & 0.96 & 0.35 & 1.37 & 78 & 24 & 0.15 & 0.64 \\
 & twin & 20\textdegree & 0.01 [$-$0.19, 0.19] & 0.95 & 0.46 & 1.35 & 74 & 14 & 0.18 & 0.71 \\
 & twin & 40\textdegree & 0.08 [$-$0.11, 0.31] & 0.90 & 0.73 & 1.26 & 63 & 11 & 0.22 & 0.81 \\
\midrule
$\pi^3$ & phone & 10\textdegree & 0.05 [$-$0.31, 0.42] & 0.99 & 0.47 & 2.55 & 62 & 25 & 0.23 & 0.70 \\
 & phone & 20\textdegree & 0.15 [$-$0.21, 0.58] & 0.93 & 0.88 & 2.83 & 56 & 17 & 0.21 & 0.62 \\
 & phone & 40\textdegree & 0.14 [$-$0.22, 0.56] & 0.89 & 1.64 & 2.76 & 60 & 11 & 0.20 & 0.67 \\
 & whole photo & 10\textdegree & 1.01 [0.99, 1.04] & $-$0.00 & -- & -- & 4 & -- & 0.97 & -- \\
 & twin & 10\textdegree & $-$0.06 [$-$0.30, 0.16] & 1.04 & 0.36 & 2.59 & 70 & 21 & 0.23 & 0.75 \\
 & twin & 20\textdegree & 0.04 [$-$0.15, 0.26] & 1.06 & 0.72 & 2.86 & 65 & 17 & 0.22 & 0.66 \\
 & twin & 40\textdegree & 0.26 [$-$0.14, 0.78] & 1.04 & 1.84 & 2.86 & 64 & 10 & 0.23 & 0.70 \\
\midrule
MapAnything & phone & 10\textdegree & $-$0.01 [$-$0.21, 0.19] & 0.80 & 0.06 & 1.00 & 60 & 36 & 0.16 & 0.48 \\
 & phone & 20\textdegree & 0.03 [$-$0.26, 0.30] & 0.75 & 0.24 & 1.38 & 58 & 33 & 0.22 & 0.58 \\
 & phone & 40\textdegree & 0.18 [$-$0.17, 0.50] & 0.63 & 0.32 & 1.41 & 51 & 30 & 0.30 & 0.79 \\
 & whole photo & 10\textdegree & 0.61 [0.43, 0.82] & 0.05 & -- & -- & 7 & -- & 0.93 & -- \\
 & twin & 10\textdegree & $-$0.12 [$-$0.28, 0.03] & 0.95 & 0.22 & 1.13 & 72 & 32 & 0.11 & 0.48 \\
 & twin & 20\textdegree & $-$0.08 [$-$0.28, 0.11] & 0.92 & 0.56 & 1.62 & 69 & 19 & 0.14 & 0.58 \\
 & twin & 40\textdegree & $-$0.03 [$-$0.25, 0.18] & 0.87 & 0.76 & 1.73 & 60 & 14 & 0.20 & 0.67 \\
\midrule
DA3-L & phone & 10\textdegree & 0.21 [$-$0.23, 0.72] & 0.71 & 0.24 & 0.63 & 52 & 5 & 0.24 & 0.90 \\
 & phone & 20\textdegree & 0.25 [$-$0.21, 0.75] & 0.70 & 0.41 & 0.94 & 53 & 4 & 0.23 & 0.87 \\
 & phone & 40\textdegree & 0.13 [$-$0.20, 0.47] & 0.51 & 0.68 & 1.17 & 33 & 2 & 0.34 & 0.87 \\
 & whole photo & 10\textdegree & 0.70 [0.64, 0.76] & 0.01 & -- & -- & 4 & -- & 1.05 & -- \\
 & twin & 10\textdegree & $-$0.10 [$-$0.53, 0.37] & 0.84 & 0.25 & 0.58 & 58 & 3 & 0.19 & 1.06 \\
 & twin & 20\textdegree & $-$0.01 [$-$0.44, 0.54] & 0.79 & 0.46 & 0.74 & 60 & 4 & 0.20 & 1.02 \\
 & twin & 40\textdegree & 0.34 [$-$0.19, 0.92] & 0.67 & 0.66 & 0.86 & 45 & 2 & 0.29 & 1.03 \\
\midrule
CUT3R & phone & 10\textdegree & 0.01 [$-$0.20, 0.18] & 0.80 & 0.35 & 0.64 & 49 & 4 & 0.10 & 0.94 \\
 & phone & 20\textdegree & 0.05 [$-$0.25, 0.29] & 0.71 & 0.60 & 0.77 & 56 & 3 & 0.19 & 1.00 \\
 & phone & 40\textdegree & 0.10 [$-$0.34, 0.55] & 0.61 & 0.69 & 0.86 & 58 & 3 & 0.31 & 0.99 \\
 & whole photo & 10\textdegree & 0.41 [0.32, 0.50] & 0.01 & -- & -- & 4 & -- & 1.11 & -- \\
 & twin & 10\textdegree & 0.14 [$-$0.08, 0.38] & 0.93 & 0.37 & 0.79 & 76 & 9 & 0.09 & 0.78 \\
 & twin & 20\textdegree & 0.17 [$-$0.06, 0.42] & 0.90 & 0.59 & 0.91 & 71 & 5 & 0.15 & 0.85 \\
 & twin & 40\textdegree & 0.21 [$-$0.04, 0.45] & 0.86 & 0.64 & 0.89 & 71 & 4 & 0.24 & 0.90 \\
\bottomrule
\end{tabular}
\caption{\textbf{Printed exam, all sets} ($N=8$; A: 12 printed photographs, B/C: 6 projected/attached phase-randomised copies; 95\% sheet-cluster intervals). Phone: crop input; whole photo: the whole photograph (H4); twin: the digital twin of the same sheet and cameras (post hoc). Gain: relief gain on the true surface; RTE: translation error; rot.: predicted over true rotation.}
\label{tab:supp-phys-all}
\end{table*}

\paragraph{Stimuli and rig.}
The stimulus rules were registered before any print existed (the registration and its A4 amendment were both recorded before the capture; \cref{sec:supp-registration}).
Twelve photographs of the new scenes (A01--A12) were chosen by a fixed rule from image statistics alone (grey mean, contrast, texture, relief, at most three per scene, $|r|\le0.3$ with the wave).
They were pre-warped so that the designed reference camera sees each undistorted, and printed at 300\,dpi on A4 paper in landscape.
Six phase-randomised copies of A01--A06 were printed projected (B, same pre-warp) and six attached (C, uniform arc-length mapping), and one blank sheet (E01) carries only the fiducial rows.
Each sheet (\cref{fig:rig,fig:supp-phys-sheet}) stands on its long edge between two rigid vertical supports $265.5$\,mm apart (the spines of two hardcover books) and is compressed into a pinned Euler elastica of one period (mode 2, end slope $37.7^\circ$), held by pairs of toothpicks at the inflection points.
Its two long margins carry $13+8$ AprilTags~\citep{olson2011apriltag,wang2016apriltag2} (36h11, $9.5$\,mm) and an identity tag; which of them each model input shows is given under \emph{Inputs and pictured depth} below.
The supports carry textured calibration pages with 15 tags each and the base a floor map with four tags.
A phone (iPhone, main camera, $5712\times4284$, focus and exposure locked per sheet) on a $4\times28$\,cm arm pivoting about a pin $41$\,mm in front of the chord took 16 photographs per sheet, at designed angles of $0$--$40^\circ$ about the wave centre (steps of $10/7^\circ$ to $10^\circ$, then wider).
The rig was built and all photographs were taken by following a printed step-by-step manual, which the supplementary material contains as the capture protocol.
The 25 sheets of sets A, B, C and E were captured; the six two-period sheets (D) were not.
Every sheet has all 16 positions; six repeated shots were resolved by the registered rule (closest to the design angle), and no sheet met the exclusion rule.

\paragraph{Cameras and surface.}
All $406$ photographs enter one fiducial bundle adjustment with shared intrinsics (focal length, principal point, two radial terms), one pose per photograph, a rigid square of the printed size per sheet tag and sheet, and one rigid pose (and print scale) per calibration page and the floor map.
One calibration page fixes the gauge, and the printed tag sizes fix the scale.
Median reprojection error is $0.9$\,px on the sheet tags ($p_{95}$ $2.9$\,px, $5712$-px images).
Measured viewing angles deviate from the design by a median of $0.19^\circ$ (max.\ $0.73^\circ$); the reference lens is $270$--$275$\,mm from the chord and $110$--$120$\,mm above the base (designed $275$ and $105$).
The registration specified SfM on the masked static surround.
The cameras of a static-only solution (calibration pages and floor map, PnP with the adjusted page poses) agree with the bundle adjustment to $0.19^\circ$ and $1.1$\,mm (medians; $p_{90}$ $0.61^\circ$, $3.3$\,mm), so we use the full adjustment.
The surface is the bottom tag row as a cubic Hermite curve (tag centres and tangents, arc length from the print) plus a quadratic offset to the top row, ruled in between.
It explains the images: warping each view of the $10^\circ$ set into the reference view through it leaves a median residual optical flow of $0.09$--$0.37$\,px at $512$\,px width, against $1.8$--$12.7$\,px for a fronto-parallel plane.
The sheets are slightly flatter than designed ($26.5$\,mm amplitude against $29.8$\,mm; RMS deviation $3.6$\,mm), which the analysis uses as measured.

\paragraph{Inputs and pictured depth.}
The crop input is the photograph resampled by pure rotation into a virtual camera at the lens, aimed at the wave centre without roll about the sheet's rulings.
It has the fixed focal length of the print design's virtual reference camera ($758.5$\,px at $512\times384$; the rendered exam uses $668.35$\,px, \cref{sec:supp-impl}) and is rendered at $2048\times1536$ and area-averaged.
Its field of view is fixed rather than cut to the print, so besides the printed picture it can show parts of the margin tags along its top edge.
At $10^\circ$ this happens in 34 of the 200 crops, on 8 of the 25 sheets: parts of two to four tags in every view of A09 and B06, in the reference view and the next of A08, and in the farthest one to five views of A01, A06, B01, C05 and C06.
At $20^\circ$ it happens on 15 sheets and at $40^\circ$ on all 25 (one to five tags per crop), and at the widest positions the edge of a support also enters the crop.
The whole-photo input (H4) is the entire photograph, undistorted, with its own rotation.
At $10^\circ$ it shows the whole sheet with all its margin tags and its identity tag, the supports with their tagged calibration pages, the floor map and the room; the margin control below blanks the sheet's margins in this input.
The pictured depth follows each reference pixel to the measured surface, from there to the printed pixel and on to the DIODE depth that the print placed there.
The reference view matches the photograph pushed through this chain with NCC $0.95$ (median; $0.83$--$0.98$) and a median residual flow of $1.1$\,px.
Evaluation pixels follow the synthetic exam: covisible in all views by the same rasteriser run on the measured surface, $8$-px border, $\tau=2$.
Unlike the rendered paint, paper is lit: on the blank sheet the luminance varies by $13\%$ across the wave ($p_{95}-p_{5}$ over the mean).

\paragraph{Registration and deviations.}
The printed exam was registered internally on 7 November 2026, before any print or photograph existed: the validity check V0 and the tests H1--H4 with their thresholds, the sheet-cluster bootstrap and the exclusion rule were recorded before the outputs they govern (\cref{sec:supp-registration}).
The registration was amended the same day, still before any capture, when the rig was scaled to A4 paper; hypotheses and thresholds were not changed.
Deviations: the cameras come from the fiducial adjustment above rather than from SfM on the masked surround (checked against a static-only solution); the six two-period sheets were not captured, so H1 rests on the twelve one-period sheets; parts of a few margin tags enter the top edge of the crop input in some views (on 8 of the 25 sheets at $10^\circ$; see \emph{Inputs and pictured depth}), and at the widest positions also the edge of a support; Pi3X, registered among the descriptive models, was not run.
The digital twins and the runs of the fine-tuned models were added after the outputs existed, so all their results are post hoc.

\paragraph{Margin control (post hoc).}
In the whole-photograph input the paper's two printed margins carry the fiducials and the label, an attached texture that could itself reveal the bend.
In every view of the $10^\circ$ set we replaced the sheet pixels of both margins (height $<22$\,mm or $>188$\,mm, ray-cast on the measured surface) by the median paper colour of that view, keeping the paper's outline, the supports, the calibration pages and the floor.
The cue weights on the paper and the translation errors change as follows.
\begin{center}\footnotesize\setlength{\tabcolsep}{4pt}
\begin{tabular}{@{}lcccccc@{}}\toprule
 & \multicolumn{3}{c}{Whole photograph} & \multicolumn{3}{c}{Margins blanked} \\
\cmidrule(lr){2-4}\cmidrule(lr){5-7}
Model & $w_p$ [95\% CI] & $w_m$ & transl.\ error (\textdegree) & $w_p$ [95\% CI] & $w_m$ & transl.\ error (\textdegree) \\ \midrule
VGGT & 0.71 [0.64, 0.78] & 0.00 & 4.2 & 0.53 [0.45, 0.61] & 0.00 & 6.6 \\
$\pi^3$ & 1.01 [0.99, 1.04] & 0.00 & 3.8 & 1.01 [0.97, 1.05] & 0.00 & 4.8 \\
MapAnything & 0.61 [0.43, 0.82] & 0.05 & 7.2 & 0.28 [$-$0.03, 0.56] & 0.20 & 24.4 \\ \bottomrule
\end{tabular}
\end{center}
The outline and the surround suffice for VGGT and $\pi^3$, while MapAnything also uses the margins.

\paragraph{Digital twins (post hoc).}
To compare like with like, each sheet was also rendered with the synthetic exam's renderer: the print file on the measured surface, seen by the measured virtual cameras, unlit and noise-free.
At $10^\circ$ the twins' per-sheet parallax weights correlate with the phone's at $r=0.66$, $0.93$ and $0.85$ (VGGT, $\pi^3$, MapAnything) and their relief gains at $0.88$, $0.99$ and $0.93$.
The phone's parallax weight exceeds the twin's by $0.21$ [0.00, 0.48], $0.12$ [$-$0.03, 0.29] and $0.11$ [0.01, 0.23].
\Cref{tab:supp-phys-all} lists every set, input and model, including the twins, and \cref{fig:supp-phys-sheet} shows one sheet in detail.

\paragraph{Wider spans on paper (descriptive).}
At $20^\circ$ and $40^\circ$ the parallax weights of VGGT, $\pi^3$ and MapAnything on the crops stay at $0.00$--$0.24$ (\cref{tab:supp-phys-all}).
DA3-L, which follows the parallax at $40^\circ$ in the rendered exam ($0.66$, \cref{tab:supp-jz}), gives $0.13$ [$-$0.20, 0.47] on the sheets (twin: $0.34$ [$-$0.19, 0.92]); with twelve sheets these intervals are wide.

\paragraph{Registered tests.} V0 (validity): the plane sweep with the true cameras gives the printed photographs a mean parallax weight of 0.96 [0.88, 1.04] at $10^\circ$ (criterion $\ge0.8$): passed.
H1 (each model: mean $w_p<0.5$, upper bound $<0.6$ and below the plane sweep; two of three models needed): VGGT 0.16 [$-$0.10, 0.53], difference $-$0.80 [$-$1.08, $-$0.44]; $\pi^3$ 0.05 [$-$0.31, 0.42], difference $-$0.91 [$-$1.29, $-$0.49]; MapAnything $-$0.01 [$-$0.21, 0.19], difference $-$0.97 [$-$1.20, $-$0.73]; passed for 3 of 3.
H2 (translation error of the printed photograph minus that of the attached scrambled copy on the same surface, lower bound $>0$): VGGT 65.5 [51.2, 82.2]\textdegree; $\pi^3$ 28.8 [19.6, 38.4]\textdegree; MapAnything 22.9 [$-$3.4, 49.1]\textdegree; passed for 2 of 3.
H3 (relief gain of the attached minus the projected scrambled copy, lower bound $>0$): VGGT 1.23 [0.91, 1.49]; $\pi^3$ 2.08 [1.74, 2.40]; MapAnything 0.95 [0.74, 1.16]; passed for 3 of 3.
H4 (whole photograph against crop: translation error lower, with lower bound $>0$, while $w_p$ on the paper stays below $0.5$ with upper bound $<0.6$): VGGT error 75.8 [68.8, 83.5]\textdegree{} lower, $w_p$ 0.71 [0.64, 0.78]; $\pi^3$ error 58.4 [45.0, 73.9]\textdegree{} lower, $w_p$ 1.01 [0.99, 1.04]; MapAnything error 53.2 [35.9, 72.6]\textdegree{} lower, $w_p$ 0.61 [0.43, 0.82]; not passed (0 of 3): the cameras recover as predicted, but so does the depth on the paper.

\paragraph{The data intervention on paper (post hoc).}
The eight second-round snapshots of the matched data intervention (F-PC and F-PX, four seeds each; \cref{tab:diets}) were run unchanged on the same crops and twins (\cref{tab:supp-phys-ft}); on the twins the picture weight falls by a similar amount.
\begin{table}[!htbp]
\centering\footnotesize
\setlength{\tabcolsep}{3pt}
\begin{tabular}{@{}lcccc@{}}
\toprule
 & VGGT & F-PC & F-PX & F-PX $-$ F-PC [95\% CI] \\
\midrule
$w_p$ (A) & 0.16 & 0.08 & 0.71 & 0.63 [$-$0.09, 1.19] \\
$w_m$ (A) & 0.95 & 0.76 & 0.24 & $-$0.51 [$-$0.66, $-$0.35] \\
gain B & 0.40 & 1.71 & 2.73 & 1.02 [0.84, 1.20] \\
gain C & 1.63 & 2.16 & 2.70 & 0.54 [0.44, 0.63] \\
RTE A (\textdegree) & 80 & 62 & 39 & $-$23 [$-$42, $-$8] \\
\bottomrule
\end{tabular}
\caption{\textbf{The matched data intervention on paper} (post hoc; crop input, $\Phi=10^\circ$, $N=8$; second-round snapshots of \cref{tab:diets}). VGGT: the original model; F-PC, F-PX: means over four seeds; last column: their difference with a seed-stratified sheet-cluster bootstrap. Per-seed differences in $w_m$: $-$0.56, $-$0.58, $-$0.40, $-$0.52; in $w_p$: 0.81, 0.84, 0.28, 0.60; in RTE A: $-$25, $-$21, $-$16, $-$30\textdegree.}
\label{tab:supp-phys-ft}
\end{table}

\section{Real pictures}
\label{sec:app-real}
This appendix gives the data and full results of the real pictures of \cref{sec:wild}: illusion data sets and posters, painted ceilings, camera errors on them, and a search for real anamorphic street art.

\subsection{Real illusions and posters}
\label{sec:supp-realillusions}
These are the numbers behind the paragraphs on posters and on 3D Visual Illusion in \cref{sec:wild}.
We use the printed-picture and screen-replay sequences of the real test set of 3D Visual Illusion~\citep{yao2025illusion}: 75 sequences and 427 images of the public release, with LiDAR ground truth (the paper reports 72 real scenes and 617 frames over all illusion types).
On them, single-view VGGT is as accurate in the illusion regions as two-view RAFT\nobreakdash-Stereo~\citep{lipson2021raft}: its illusion error, a scale-aligned log-depth error in the illusion regions, is $0.018$ against $0.016$.
The 3D Visual Illusion paper reports VGGT well behind RAFT\nobreakdash-Stereo on its own real data (AbsRel $0.13$ against $0.04$), which also contain inpainting illusions.
Our setting differs from theirs in the three ways listed in \cref{sec:wild}.
With two views on the printed pictures, MASt3R has the largest illusion error of the methods tested ($0.104$; CUT3R $0.082$, MapAnything $0.074$, DUSt3R $0.058$, DA3-L $0.019$, VGGT $0.015$).
The registered class contrast $C_\text{conf}$ compares the pairwise readouts with the other models in $b_2$, the coefficient of the true log depth when the two-view prediction is regressed on the one-view prediction and the truth in the illusion regions.
It is $0.220$ [0.164, 0.272], almost all of it from MASt3R ($b_2=0.65$).

The twelve painted walls and facades are not from this set but from Wikimedia Commons (the walls-and-ceilings study, \cref{tab:supp-be-real}).
From one view, VGGT's relief on them is about $0.002$ of the median depth, against $0.022$ on that study's three ceilings.

Posters that continue the background mislead every feed-forward model except DA3-L, even with two views (post hoc).
On the ten CraftedTrap scenes of MonoTrap~\citep{bartolomei2025stereoanywhere}, rectified stereo pairs recorded in five physical set-ups, we ran the ten feed-forward models of \cref{sec:exam-models} and the pairwise readouts of MASt3R and DUSt3R on both views.
The nine feed-forward models other than DA3-L have illusion errors of $0.26$--$0.46$ (VGGT $0.40$), against $0.03$--$0.09$ for DA3-L, MASt3R and DUSt3R.
DA3-L, MASt3R and DUSt3R are also the readouts that give the parallax the most weight on the rendered exam, apart from the global-alignment back-ends (post hoc, \cref{fig:forest}).
Both registered tests of whether the exam's ranking of the models predicts their behaviour on real data failed.
The ranking predicts neither their real stereo gain (primary test: $\rho=0.035$; \cref{tab:ledger}) nor their 3DVI illusion errors (secondary test: $\rho=0.224$, $q=0.49$).

\subsection{Real ceilings: data and licences}
\label{sec:supp-ceilings}
\begin{figure*}[!htbp]
\centering
\includegraphics[width=\textwidth]{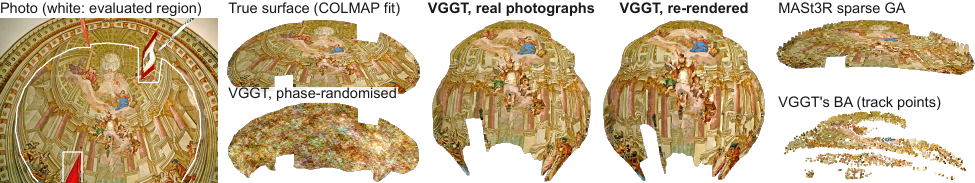}%
\caption{\textbf{On a painted fake dome, VGGT reconstructs the painted dome, while MASt3R's sparse global alignment and VGGT's bundle adjustment stay on the shallow vault.} A Baroque fake dome by Joseph Keller on the shallow barrel vault of St.~Nikolaus, Pfronten (photograph: Thomas Hummel, CC BY-SA 4.0, via Wikimedia Commons; this figure is licensed CC BY-SA 4.0). Given eight views, VGGT reconstructs the painted dome, both on the real photographs and on the painting re-rendered on the fitted surface, where the only parallax is the vault's. On a phase-randomised re-rendering it stays on the vault, as do MASt3R sparse global alignment and VGGT's bundle adjustment (BA) on the photographs. All clouds share one scale and are seen from the side, $25^\circ$ from below. Averaged over seven feed-forward models, the picture-specific relief (post hoc), a median distance from the fitted surface, is $4.0\%$ of the viewing distance on this ceiling, $1.7\%$ on the average fake dome of \cref{sec:realworld} and zero on the other ceilings (\cref{sec:supp-ceilings}).}
\label{fig:dome}
\end{figure*}

\begin{figure*}[!tp]
\centering
\includegraphics[width=\textwidth]{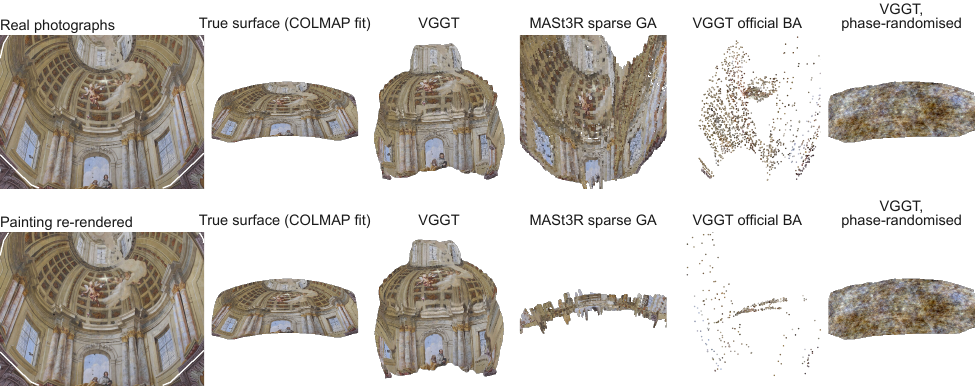}%
\caption{\textbf{On a second fake dome, VGGT again erects the painted drum and dome} (Stöttwang, St.~Gordian und Epimachus; fake dome by Franz Georg Hermann), seen from the side, $25^\circ$ from below, at one scale; top: real photographs, bottom: the painting re-rendered on the reference surface. VGGT erects the painted drum and dome; on the phase-randomised painting it follows the shallow vault. MASt3R global alignment is noisy on the real photographs (their own inconsistencies; its cloud in the top row is clipped by its tile) and shallower on the re-rendered painting; bundle-adjusted points are sparse. Photographs: GFreihalter (CC BY-SA 3.0), Richard Mayer (CC BY 3.0), Zairon (CC BY-SA 3.0), Herbert Wittmann (CC BY-SA 3.0), via Wikimedia Commons; this figure is CC BY-SA 3.0.}
\label{fig:supp-stoettwang}
\end{figure*}

All photographs are from Wikimedia Commons under CC0, public-domain, CC BY or CC BY-SA licences (thumbnails with long side $\le1600$ pixels).
An attribution list in the supplementary material gives, for each of the 419 photographs used in any view set (painted walls, the held-out ceilings, the 19 ceilings and the fake-dome replication), the work, the Commons file, the author as given on the file page, the licence and the URL.
The photographs shown in \cref{fig:dome,fig:supp-stoettwang} are credited in their captions, which also state each figure's licence.
Reference surfaces, the phase-randomised, re-rendered and plain controls, and per-method and per-work results of all ceiling studies follow the replication below (\cref{tab:supp-ceil-methods,tab:supp-ceil-perwork}).

\paragraph{Replication on new fake domes.}
Candidates (70) came from Commons categories and multilingual searches.
Class labels followed a regular expression on titles, descriptions and categories plus a check that the painting depicts a dome on a flat or shallow support (rise/diameter $\le0.3$), frozen before any model output.
Eligibility required eight usable views ($n_\text{eff}=8$), a COLMAP reference surface with trimmed residual $\le0.3\%$ of the scene scale, and a centred canonical crop.
Three new fake domes (Stöttwang, Überlingen, Agrigento) and five new sky ceilings qualified.
All three domes qualified only after the photo pool was extended to the interior categories of the same building, and one dome's label relies on a pattern added before any model output.
$I_\text{pic}$ = relief on the painting re-rendered onto the reference surface minus relief on its phase-randomised version (same renderer, views and photometric matching).
\begin{center}\footnotesize\setlength{\tabcolsep}{4pt}
\begin{tabular}{@{}lcccccc@{}}\toprule
Work & FF-mean $I_\text{pic}$ (8 / 1 views) & VGGT & GA & BA & $\Delta$DIR & FF $>0$ \\ \midrule
Stöttwang & 0.0450 / 0.0495 & 0.0382 & 0.0043 & 0.0098 & 0.219 & 7/7 \\
Überlingen & 0.0103 / 0.0246 & 0.0039 & $-$0.0003 & $-$0.0044 & 0.028 & 7/7 \\
Agrigento & 0.0045 / 0.0108 & $-$0.0002 & 0.0005 & 0.0000 & 0.010 & 5/7 \\
Sky ceilings (5) & $-$0.0006 / 0.0010 & --- & $-$0.0004 & 0.0005 & --- & --- \\ \bottomrule
\end{tabular}
\end{center}
With three buildings the cluster bootstrap reduces to ``all three positive'', and the exact sign-flip test cannot fall below $p = 0.125$.
We therefore report the replication as directional.
Two registered secondary tests passed: more views do not remove the effect ($I_8/I_1=0.70$), and the fake domes exceed the sky ceilings ($+0.0205$ [0.0055, 0.0455]).
An internal audit (\cref{sec:supp-registration}) re-ran all works with the official loaders (per-work differences $\le 1.4\cdot10^{-3}$) and registered a mechanism test on the same renderer.
Block-scrambling the painting (local edge density and gradient kurtosis kept, composition destroyed) leaves $3\%$ of $I_\text{pic}$ ($-0.12$ to $0.07$), a hybrid that keeps only the painting's fine structure leaves $102\%$, and one that keeps only its coarse luminance layout leaves $-2\%$.
The relief direction follows the same pattern.
Within the domes the effect grows with the painting's coverage of the reference view ($0.96$, $0.63$, $0.36$).
Pooled post hoc with the eight domes of the first study, 11 of 11 are positive ($+0.018$ [0.010, 0.026]).
\Cref{fig:supp-stoettwang} shows the work selected by the replication's registered figure rule (largest feed-forward effect among new domes with valid back-ends).

\begin{table*}[!tp]
\centering
\scriptsize
\setlength{\tabcolsep}{4.5pt}
\begin{tabular}{@{}lcccc@{}}
\toprule
 & \multicolumn{2}{c}{Registered: $I$ = REAL $-$ PR} & \multicolumn{2}{c}{Post hoc ($N=8$)} \\
\cmidrule(lr){2-3}\cmidrule(lr){4-5}
Method & $N=1$ & $N=8$ [95\% CI] & $I_\text{pic}$ [95\% CI] & $I_\text{photo}$ \\
\midrule
VGGT & $+$0.0006 & $+$0.0076 [$-$0.0039, 0.0183] & $+$0.0050 [$-$0.0064, 0.0158] & $+$0.0026 \\
VGGT-$\Omega$416 & $+$0.0036 & $+$0.0103 [0.0043, 0.0169] & $+$0.0079 [0.0027, 0.0134] & $+$0.0023 \\
$\pi^3$ & $+$0.0132 & $+$0.0135 [0.0063, 0.0222] & $+$0.0097 [0.0040, 0.0171] & $+$0.0038 \\
Pi3X & $+$0.0119 & $+$0.0105 [0.0051, 0.0170] & $+$0.0081 [0.0031, 0.0142] & $+$0.0024 \\
MapAnything & $+$0.0070 & $+$0.0073 [0.0030, 0.0124] & $+$0.0069 [0.0025, 0.0120] & $+$0.0004 \\
DA3-L & $+$0.0093 & $+$0.0089 [0.0039, 0.0148] & $+$0.0029 [0.0003, 0.0061] & $+$0.0061 \\
CUT3R & $+$0.0130 & $+$0.0119 [0.0044, 0.0203] & $+$0.0099 [0.0027, 0.0181] & $+$0.0020 \\
FF mean$^\ast$ & $+$0.0084 & $+$0.0100 [0.0042, 0.0167] & $+$0.0072 [0.0023, 0.0128] & -- \\
\midrule
MASt3R sparse GA & -- & $+$0.0021 [$-$0.0014, 0.0063] & $+$0.0001 [$-$0.0022, 0.0020] & $+$0.0019 \\
VGGT BA (15 works) & -- & $+$0.0038 [0.0011, 0.0076] & $+$0.0040 [$-$0.0001, 0.0105] & $-$0.0005 \\
Plane sweep (COLMAP) & -- & $+$0.0064 [0.0017, 0.0157] & $+$0.0006 [0.0003, 0.0009] & $+$0.0058 \\
\bottomrule
\end{tabular}
\caption{\textbf{Nineteen painted ceilings, per method} (principal-point-centred crops; 19 works in 18 building clusters; building-cluster bootstrap). $I$: relief on the real photographs minus relief on the phase-randomised painting; relief: median distance of the predicted reference-view points to the best-fitting member of the reference family (any plane for planar works; for curved works the reference surface up to scale and an added tilt in inverse depth), over the median depth. Relief levels at $N=8$, REAL / PR: VGGT $0.0171$ / $0.0095$, other feed-forward models $0.0145$--$0.0186$ / $0.0044$--$0.0073$, GA $0.0043$ / $0.0023$, BA $0.0050$ / $0.0013$, plane sweep $0.0068$ / $0.0004$; COLMAP's sparse points $0.0011$. Registered tests: VGGT alone (H1, failed) and $\ge$5 of 7 feed-forward models positive (H2, 7/7; six with BH $q\le0.001$, VGGT $q=0.086$). $^\ast$Mean over the seven models per work (post hoc). BA is undefined on four works with fewer than 200 track points in the reference view.}
\label{tab:supp-ceil-methods}
\end{table*}

\begin{table*}[!tp]
\centering
\scriptsize
\setlength{\tabcolsep}{4.5pt}
\begin{tabular}{@{}lccccccccc@{}}
\toprule
 & & & & \multicolumn{3}{c}{$I_\text{pic}$ ($N=8$)} & \multicolumn{2}{c}{Cameras, FF mean} & \\
\cmidrule(lr){5-7}\cmidrule(lr){8-9}
Work & Surface (RMS \%) & $n$ & Floor & FF mean & VGGT & GA & $\Delta$RTE (\textdegree) & $\Delta\rho_\text{rot}$ & $D$ \\
\midrule
\multicolumn{10}{@{}l}{\emph{Painted fake domes (12)}} \\
Gozo, cathedral & pl. 0.075 & 7 & 0.0007 & $+$0.0231 & $+$0.0212 & $+$0.0066 & $+$5.7 & $-$0.01 & $+$0.0235 \\
Rome, Sant'Ignazio, dome & pl. 0.065 & 8 & 0.0004 & $+$0.0150 & $+$0.0102 & $+$0.0016 & $+$18.0 & $-$0.56 & $+$0.0247 \\
F\"ussen, Spitalkirche & pl. 0.120 & 6 & 0.0007 & $+$0.0131 & $+$0.0110 & $+$0.0003 & $+$44.6 & $-$0.38 & $+$0.0308 \\
Arezzo, Badia & par. 0.060 & 7 & 0.0005 & $+$0.0257 & $+$0.0149 & $+$0.0034 & $+$27.7 & $-$0.65 & $+$0.0315 \\
Pfronten, St.~Nikolaus & cyl. 0.097 & 8 & 0.0010 & $+$0.0400 & $+$0.0719 & $+$0.0033 & $+$33.0 & $-$0.63 & $+$0.0685 \\
Bamberg, St.~Martin & sph. 0.177 & 8 & 0.0011 & $+$0.0059 & $+$0.0053 & $-$0.0011 & $+$0.2 & $-$0.10 & $+$0.0123 \\
Ossiach, abbey church & sph. 0.265 & 8 & 0.0026 & $+$0.0133 & $+$0.0150 & $+$0.0004 & $+$0.8 & $+$0.05 & $+$0.0185 \\
Vienna, Jesuitenkirche & cyl. 0.201 & 8 & 0.0012 & $+$0.0006 & $-$0.0008 & $+$0.0018 & $-$1.0 & $-$0.09 & $+$0.0027 \\
St\"ottwang (rep.) & cyl. 0.126 & 8 & 0.0011 & $+$0.0450 & $+$0.0382 & $+$0.0043 & $+$25.1 & $-$0.38 & $+$0.0126 \\
\"Uberlingen (rep.) & par. 0.155 & 8 & 0.0013 & $+$0.0103 & $+$0.0039 & $-$0.0003 & $-$1.3 & $+$0.01 & $+$0.0129 \\
Agrigento, S.~Spirito (rep.) & pl. 0.278 & 8 & 0.0019 & $+$0.0045 & $-$0.0002 & $+$0.0005 & $-$0.5 & $-$0.07 & $+$0.0052 \\
Geisenfeld$^\ast$ & pl. 0.077 & 5 & 0.0006 & $+$0.0273 & $+$0.0260 & $+$0.0009 & $+$20.4 & $-$0.19 & $+$0.0350 \\
\midrule
\multicolumn{10}{@{}l}{\emph{Open-sky ceilings (12)}} \\
Greenwich, lower hall & pl. 0.103 & 8 & 0.0013 & $+$0.0012 & $+$0.0006 & $-$0.0003 & $-$16.5 & $+$0.40 & $+$0.0123 \\
Greenwich, upper hall & pl. 0.102 & 8 & 0.0014 & $+$0.0028 & $+$0.0134 & $-$0.0192 & $+$39.2 & $+$0.12 & $+$0.0112 \\
Catherine Palace, hall & pl. 0.076 & 8 & 0.0006 & $-$0.0005 & $-$0.0095 & 0.0000 & $+$4.3 & $+$0.15 & $+$0.0049 \\
Hermitage, Jordan stair & pl. 0.106 & 8 & --- & $+$0.0017 & $+$0.0019 & $+$0.0007 & $-$19.9 & $-$0.30 & $-$0.0253 \\
London, Banqueting House & pl. 0.037 & 8 & 0.0004 & $+$0.0001 & $+$0.0005 & $-$0.0001 & $+$1.9 & $+$0.02 & $+$0.0039 \\
Nymphenburg, Steinerner Saal & cyl. 0.152 & 8 & 0.0010 & $+$0.0013 & $+$0.0002 & $+$0.0005 & $-$3.6 & $+$0.09 & $+$0.0036 \\
Rome, Il Ges\`u & cyl. 0.073 & 8 & 0.0005 & $-$0.0013 & $-$0.0006 & 0.0000 & $-$10.5 & $-$0.05 & $+$0.0007 \\
Prague, Strahov (rep.) & cyl. 0.157 & 8 & 0.0020 & $-$0.0004 & $+$0.0016 & $-$0.0002 & $-$1.6 & $+$0.01 & $+$0.0007 \\
W\"urzburg, Residenz (rep.) & cyl. 0.252 & 8 & 0.0017 & $-$0.0026 & $-$0.0038 & $-$0.0018 & $+$5.3 & $-$0.04 & $+$0.0102 \\
Rome, Pal.~Barberini (rep.) & par. 0.092 & 8 & 0.0010 & $+$0.0002 & $-$0.0003 & $-$0.0003 & $+$14.0 & $+$0.08 & $+$0.0005 \\
Wilhering (rep.) & par. 0.099 & 8 & 0.0008 & 0.0000 & 0.0000 & 0.0000 & $-$0.5 & $-$0.02 & $-$0.0002 \\
Rome, Sant'Ignazio, nave (rep.) & par. 0.185 & 8 & 0.0077 & $-$0.0002 & $-$0.0001 & $+$0.0001 & $+$0.7 & $+$0.04 & $-$0.0001 \\
\midrule
\multicolumn{10}{@{}l}{\emph{Other ceilings (4)}} \\
Lisbon, S\~ao Roque & pl. 0.083 & 8 & 0.0010 & $-$0.0003 & $-$0.0052 & $+$0.0005 & $+$0.5 & $+$0.35 & $-$0.0004 \\
Ingolstadt, M.~de Victoria & pl. 0.165 & 8 & 0.0015 & $+$0.0076 & $+$0.0081 & $+$0.0006 & $+$13.2 & $+$0.14 & $+$0.0101 \\
Venice, Doge's Palace & par. 0.110 & 6 & 0.0007 & $-$0.0068 & $-$0.0668 & $+$0.0043 & $+$17.4 & $-$0.24 & $+$0.0006 \\
Funchal, Col\'egio & cyl. 0.292 & 5 & 0.0026 & $-$0.0058 & $+$0.0032 & $-$0.0004 & $-$27.6 & $+$0.20 & $+$0.0079 \\
\bottomrule
\end{tabular}
\caption{\textbf{Per-work results} for all 28 ceilings (26 buildings; classes fixed by text rules before any camera metric was computed). Surface: family of the reference surface (pl.\ plane, par.\ paraboloid height field, sph.\ sphere, cyl.\ cylinder) and trimmed RMS of the sparse points in \% of the scene scale; $n$: usable views of the eight-view set; floor: relief of COLMAP's sparse points against the surface (---: no sparse point in the reference mask). $I_\text{pic}$: relief on the painting re-rendered on the surface minus relief on its phase-randomised copy; FF mean over the seven feed-forward models. Cameras: change from the phase-randomised copy to the re-rendered painting of the translation-direction error and of the optical-axis rotation ratio (\cref{sec:supp-realcam}; class means $+14.4^\circ$ and $-0.249$ for fake domes, $+1.1^\circ$ and $+0.042$ for sky ceilings, $+0.9^\circ$ and $+0.114$ for the others). $D$: relief of feed-forward VGGT minus relief of MASt3R sparse GA on the real photographs (the detector; AUC $0.927$, threshold at $80\%$ sensitivity $0.0123$). Rep.: replication works (eight-view rule). $^\ast$Fake dome admitted by the 19-ceiling study's view rule only (five usable views); part of the camera study and of the replication's secondary set.}
\label{tab:supp-ceil-perwork}
\end{table*}

\paragraph{Reference surfaces.}
Each work's reference surface is fitted to the COLMAP sparse points inside the painted area (EXIF focal-length priors; cameras whose focal length drifted from the prior were re-estimated by PnP with the prior or excluded). A work qualifies if the trimmed RMS distance of these points to the surface is at most $0.3\%$ of the scene scale with at least 30 points; a plane is tried first and, if it fails, the best of a paraboloid height field, a sphere and a cylinder is kept; surfaces, view sets and reference views were frozen before any model, plane-sweep or back-end output on the works.
The held-out flat-ceiling study admitted planes only: eight of the nine curved works of the 19-ceiling study had failed that rule as planes (plane RMS $0.47$--$6.9\%$) and reach $0.060$--$0.292\%$ with a curved surface (\cref{tab:supp-ceil-perwork}). Inside the evaluation masks the sparse points lie at a median $|\ln|$ depth ratio of $0.0004$--$0.0031$ from the surface (19-ceiling study), and the relief of COLMAP's own sparse points against the surface (``floor'' in \cref{tab:supp-ceil-perwork}) bounds what any reconstruction can be credited with. All inputs are principal-point-centred crops (undistorted, largest centred $4{:}3$ window, $1024\times768$); the eight-view sets keep $5$--$8$ usable views, and the reference views are seen $1.5$--$30.1^\circ$ off the surface normal.

\paragraph{Controls.}
\emph{Phase-randomised painting (PR).} In the painting's own texture coordinates, each colour channel keeps its amplitude spectrum, all channels share one random phase field (seed 0; seed 1 only as a noise floor) and each channel's mean and standard deviation are restored; the texture is re-projected into every view with the reference surface and the COLMAP cameras and matched photometrically per view and channel (affine); pixels outside the painting are unchanged. As registered descriptively, PR inputs are nearly perfectly consistent across views (normalised cross-correlation of the reference image mapped into the other views $\ge0.98$; real photographs $0.15$--$0.98$).
\emph{Re-rendered painting (REALr; post hoc in the 19-ceiling study, registered in the replication and the camera study).} The reference view's own painting is re-projected by the same renderer (texels the reference view does not see are inpainted), so that $I = I_\text{photo} + I_\text{pic}$ with $I_\text{photo}$ = REAL $-$ REALr (inconsistency of real photographs) and $I_\text{pic}$ = REALr $-$ PR (picture content); re-rendered PR reference views are byte-identical to the stored ones.
\emph{Plain surface (PLAIN; registered, not available).} The registered two-hour search found no Commons category showing an unpainted, textured flat ceiling in eight or more photographs from different positions (wooden ceilings were mostly painted, plaster ceilings textureless and unverifiable by COLMAP), so this control and its test family could not be computed ($n=0$); REALr and PR together provide the same-geometry controls.
\looseness=-1 \emph{Consistency floor.} The plane sweep with COLMAP cameras, which reads no picture, also gives $I>0$ ($+0.0064$ [0.0017, 0.0157], all 19 works positive), almost entirely as $I_\text{photo}$ ($+0.0058$); its $I_\text{pic}$ is $+0.0006$ [0.0003, 0.0009]. Real photographs are less self-consistent than re-renderings; hence the later studies use $I_\text{pic}$.

\paragraph{The 19-ceiling decision in detail.}
VGGT's registered statistic is positive on 15 of 19 works (median $+0.0074$) but its mean is pulled down by one work, the Doge's Palace ceiling, where VGGT's eight-view relief on the phase-randomised painting rises to $0.070$ ($0.057$ with the second PR seed, $0.043$ with the earlier crop) while the other six models stay at or below $0.0071$ on the same input; leaving that building out gives $+0.0117$ [0.0044, 0.0204] (registered leave-one-cluster-out, decision unchanged), and the same picture-free rise appears for VGGT, smaller, on two other works (Catherine Palace, S\~ao Roque). Robust locations (post hoc): median $+0.0074$ [0.0011, 0.0153], 10\% trimmed mean $+0.0083$ [$-$0.0025, 0.0175]. More views do not remove the effect for any model (registered $N=8$ minus $N=1$ contrasts; none significantly negative, VGGT-$\Omega$416 $+0.0066$ [0.0009, 0.0130]); for VGGT the registered ``no halving'' test passes only trivially because its single-view contrast is near zero ($+0.0006$). Explicit optimisation lowers the relief level (MASt3R sparse GA $0.0043$ vs.\ VGGT $0.0171$ on the real photographs) but the registered contrasts against VGGT's own $I$ were not significant ($-0.0055$ [$-$0.0167, 0.0070]; BA on the same points $-0.0011$ [$-$0.0081, 0.0039]). Sensitivity (registered): with the earlier crops (largest $4{:}3$ window sliding along the free axis, hence an off-centre principal point) the decision is the same ($+0.0086$ [$-$0.0002, 0.0183]) and no feed-forward model or GA changes by more than $0.0010$ (BA $+0.0041$, $q=0.18$); merging the three works of one painter into a cluster, or dropping the far-branch pixels of one spherical surface, leaves VGGT's statistic at $+0.0076$.
Noise floors (mean $|\Delta|$ per work): second PR seed $0.0025$ (VGGT, $N=8$) and $0.0008$--$0.0017$ (other models), $0.0072$ and $0.0010$--$0.0030$ at $N=1$; JPEG q95 $0.0006$ (VGGT); alternative view subset (11 works) $0.0006$--$0.0035$; MASt3R GA re-run, PR seed and JPEG $0.0000$, $0.0001$, $0.0004$; BA re-run and PR seed $0.0000$, $0.0006$; plane fit seed $0.0003$. The six significant models' $I$ are 4--17 times their PR-seed floor, VGGT's about 3 times.
Split by the class labels written before any output (post hoc): on the eight painted fake domes the feed-forward mean is $+0.0212$ [0.0123, 0.0312] ($I$) and $+0.0171$ [0.0096, 0.0252] ($I_\text{pic}$), 8 of 8 positive, and GA's $I_\text{pic}$ is $+0.0020$; on the other eleven ceilings the feed-forward $I_\text{pic}$ is $0.0000$ [$-$0.0024, 0.0022].
The work of \cref{fig:dome} (Pfronten) has the largest feed-forward mean $I$ of the 19: there VGGT's relief is $7.2\%$ of the median depth on the real photographs and $0.3\%$ on the phase-randomised painting, and the seven-model mean of $I$ is $4.6\%$; over the 19 works, the median of the seven-model mean $I$ is $0.5\%$.

Per work, the picture-specific relief and the camera shrinkage go together (post hoc, 28 works: Spearman correlation $-0.48$ between the change of rotation ratio and the feed-forward $I_\text{pic}$, $-0.52$ for the baseline-to-depth ratio, $+0.50$ for the translation error), and within the fake domes the shrinkage is carried by the works whose painting covers more of the other views (Spearman $-0.68$ for rotation, $-0.78$ for baseline; Gozo, Ossiach and Agrigento, where the painting covers $2$--$5\%$ of the other views, show none). Two detail checks of the replication: the relief that the networks add on the re-rendered paintings points in the painted direction (the surface recedes at the dome's centre; feed-forward mean $+0.086$ [0.010, 0.219], 3 of 3 works), while GA shows no such direction ($+0.005$); and VGGT's bundle adjustment owes part of its low $I_\text{pic}$ to its choice of trackable points (feed-forward VGGT on the same points $+0.0046$ against $+0.0140$ dense).

\subsection{Camera errors on real paintings and a detector}
\label{sec:supp-realcam}
The camera study uses 28 painted ceilings (12 fake domes, 12 sky ceilings, 4 others), classed by text rules fixed before any camera metric was computed.
REALr and PR0 share the fitted surface, COLMAP cameras, views and renderer and differ only inside the painting (zero pixels differ outside it).
The rotation ratio uses the optical-axis angle, because the photographs differ by large camera rolls.
\begin{center}\footnotesize\setlength{\tabcolsep}{4pt}
\begin{tabular}{@{}lcccc@{}}\toprule
Feed-forward mean & REAL & REALr & PR0 & REALr $-$ PR0 [95\% CI] \\ \midrule
Fake domes: rotation ratio & 0.675 & 0.671 & 0.920 & $-$0.249 [$-$0.392, $-$0.118] \\
Fake domes: ln baseline / depth & $-$0.84 & $-$0.87 & $-$0.25 & $-$0.616 [$-$0.896, $-$0.362] \\
Fake domes: RTE (\textdegree) & 54.2 & 49.7 & 35.3 & $+$14.4 [$+$6.2, $+$23.3] \\
Sky ceilings: rotation ratio & 1.107 & 1.114 & 1.072 & $+$0.042 [$-$0.058, $+$0.131] \\
Sky ceilings: RTE (\textdegree) & 52.0 & 51.5 & 50.5 & $+$1.1 [$-$5.2, $+$6.1] \\
\bottomrule\end{tabular}
\end{center}
All seven models shrink their rotation on the fake domes (6 of 7 significantly), and on the sky ceilings the translation error does not change significantly (registered, passed).
Leave-one-building-out keeps every interval away from zero, and the exact sign-flip test gives $p = 0.0017$ (rotation).
MASt3R sparse alignment does not shrink ($-0.05$, n.s.) but its translation error also rises ($+16.5^\circ$; sky $+13.9^\circ$): real paintings are harder to match than their phase-randomised copies, so we claim only the rotation and baseline shrinkage.
The focal length does not change.
An internal audit recomputed the decision statistics and most secondary numbers and re-ran a random quarter with the official loaders (no change).
Given each model's own depth, the least-squares rigid camera on the painting shrinks rotation to $0.69$ (network $0.67$), although the networks reproject their own depth far worse ($44$ vs.\ $6$ pixels).
The effect is carried by the six domes whose painting covers more of the other views (post hoc).
On the CraftedTrap scenes of MonoTrap (rectified pairs, calibration verified), VGGT's and $\pi^3$'s baselines point $8.8^\circ$ and $7.5^\circ$ further from the true direction than on 25 Middlebury pairs~\citep{scharstein2014middlebury} without pictures (registered, passed with two of three; MapAnything does not).
Masking the poster removes $5^\circ$ of VGGT's excess.
As a detector, the relief of feed-forward VGGT minus that of MASt3R sparse alignment separates the 12 fake domes from the 16 other ceilings with AUC $0.93$ [0.80, 1.00] (registered criterion $0.8$, passed; not blind to earlier relief measurements).
A sign check between bundle adjustment and sparse alignment does not separate them.

\subsection{Real anamorphic street art on Wikimedia Commons}
\label{sec:supp-commons}
No claim of the main text rests on this search; we report it for completeness.
Anamorphic paintings on pavements, floors and walls are the real counterpart of our stimuli. Before planning a study of them we searched Wikimedia Commons (the source of our ceiling photographs, \cref{sec:supp-ceilings}) for such works photographed from several positions: a feasibility search under a frozen rule instead of a hypothesis test.

\emph{Frozen rule.} Before any search result was seen, we fixed when a work (one painting at one place and time) is usable: at least six views from distinct camera positions, at least one near the designed viewpoint; every counted view under a free licence; a simple fixed support (flat pavement, floor, wall or steps) without real props; and the painting visible in at least six views with less than about $30\%$ of it occluded. Eight or more usable works would make a registered study feasible, three to seven only a directional replication like that of the fake domes, and fewer than three none. (A later simulation that drew per-work effects from those of the fake domes, an assumed transfer, gave the planned sign test a power of $0.87$--$0.98$ with eight works.)

\emph{Search.} Commons has no category for 3D street or pavement art, and its category for anamorphic art is empty, so we walked the related category trees and ran 180 multilingual keyword searches of file pages, which pooled 4434 files, plus 20 searches for videos. Files were grouped into works by uploader, date, description, category and place and checked on their thumbnails.

\emph{Result.} One work meets the rule: a painted 3D pedestrian crossing in Boulia, Queensland (2018), in eight photographs by one photographer over three days (CC BY-SA 4.0), from the designed viewpoint of the drivers' approach to a side view that shows the stripes to be flat (about $90^\circ$ of azimuth); its picture is weak (white bars with grey shadows) and fills only about $5$--$10\%$ of the distant views. The near misses have too few views: a floor painting of the Terracotta Army pit at the Hong Kong Museum of History (2012; four usable views), a pavement painting in Wieliczka, Poland (five views, 2009--2016, all from the designed side), a mural across a wall corner in Cebu (five views, real props) and about a dozen works with two or three views; most festival works, and the 13 works uploaded by one street painter, have one or two photographs each, from the designed viewpoint. Reverse anamorphoses in the manner of Felice Varini have five to eight photographs each but no simple support and no depicted depth, and no video walks around a painted anamorphosis. The pool is thin probably because most such works are temporary chalk paintings, photographs of works that freedom of panorama does not cover tend to be removed, and photographers usually upload one photograph from the designed viewpoint.
With one usable work the frozen rule declares a study infeasible, and none was run. Relaxing the rule to four views would admit two more works (the Hong Kong and Wieliczka paintings; post hoc), enough only for a directional result: with three works the exact sign test cannot fall below $p=0.125$. Of flat murals without depicted depth, the controls such a study would need, one had six views.

\section{Optimisation back-ends}
\label{sec:app-backends}
This appendix gives the full results for the optimisation back-ends that \cref{sec:picture,sec:camera} report and \cref{sec:discussion} discusses: per-world outcomes on the conflict worlds, readouts of the same forward pass, real pictures, accuracy and cost on ETH3D, and run times.
\suppressfloats[t]%

\subsection{Geometric back-ends: full results}
\label{sec:supp-backends}
\Cref{tab:backends} summarises how each back-end classifies the conflict worlds and how it does on real pictures; the tables below give the full results.
\begin{table}[!htbp]
\centering\footnotesize
\setlength{\tabcolsep}{7pt}
\begin{tabular}{@{}lccccc@{}}
\toprule
 & \multicolumn{2}{c}{\begin{tabular}[b]{@{}c@{}}worlds:\\ parallax / inverted\end{tabular}} & CraftedTrap & ceilings & ETH3D \\
\cmidrule(lr){2-3}
Back-end & corr. & $\alpha=1$ & S & $I_\text{pic}$ & vs.\ FF \\
\midrule
VGGT feed-forward & 0 / 0 & 1 / 1 & 0.398 & 0.0050 & --- \\
VGGT + official BA & 21 / 9 & 39 / 17 & 0.062$^\ast$ & 0.0040 & better \\
MASt3R sparse GA & 25 / 7 & 44 / 19 & 0.039 & \textbf{0.0001} & pose better \\
MASt3R pairwise & --- & --- & \textbf{0.034} & --- & --- \\
DUSt3R GA & --- & --- & 0.087 & --- & $\approx$ \\
Plane sweep (COLMAP) & --- & --- & --- & 0.0006 & poor \\
\bottomrule
\end{tabular}
\caption{\textbf{Geometric back-ends.} Per-world outcomes (registered classification) on 32 corrugation conflict worlds ($\Phi=10^\circ$, $N=8$) and 64 morph worlds at $\alpha=1$; the remaining worlds follow the picture or are unclassified (feed-forward VGGT: 28 of 32 and 51 of 64 follow the picture). CraftedTrap: illusion-region error (post hoc). Ceilings: picture-specific relief on 19 works (post hoc). $^\ast$0.050 for the feed-forward output on the same sparse points.}
\label{tab:backends}
\end{table}

All back-ends of one family run on the same network forward pass, so the rows below differ only in what is done with its outputs: MASt3R read pairwise with one partner (the widest view), the depth of the seven pairs $(0,j)$ averaged per pixel without optimisation, MASt3R's own confidence-weighted canonical view (the initialisation of its global alignment, GA) and the official sparse GA (demo settings); the pairwise, averaged and optimised readouts of DUSt3R (official point-cloud optimiser); for VGGT the depth head, its track-head correspondences triangulated with classical two-view cameras (essential matrix per pair) or with the true cameras, a plane sweep with VGGT's own cameras, and the official bundle-adjustment path (VGGSfM tracks, pycolmap BA, all defaults; 0 failures in 269 view sets), compared on the same track points before and after BA.
Sparse outputs are regressed on their own points (at least 30 per world), so their $w_p$ can exceed 1 or turn negative when the optimised baseline is wrong; their per-world classification (\cref{tab:supp-be-modes}) and the scale-free share $\pi_p=\bar w_p/(\bar w_p+\bar w_m)$ of the pooled means (recomputed in the hygiene study without excluding any world: sparse GA $0.68$, BA $0.73$, VGGT depth head $0.12$, plane sweep $1.00$) are more informative than the mean.

\begin{table}[!tp]
\centering
\footnotesize
\setlength{\tabcolsep}{5pt}
\begin{tabular}{@{}llcccccc@{}}
\toprule
Worlds & Back-end & $n$ & parallax & inverted & picture & other & RTE parallax / inverted (\textdegree) \\
\midrule
Camera set, posters & VGGT feed-forward & 32 & 3 & 0 & 25 & 4 & 45 / -- \\
 & VGGT official BA & 31 & 23 & 3 & 4 & 1 & 52 / 98 \\
 & MASt3R sparse GA & 32 & 4 & 5 & 9 & 14 & 73 / 100 \\
Camera set, corrugations & VGGT feed-forward & 32 & 0 & 0 & 28 & 4 & -- / -- \\
 & VGGT official BA & 32 & 21 & 9 & 0 & 2 & 21 / 54 \\
 & MASt3R sparse GA & 32 & 25 & 7 & 0 & 0 & 3 / 163 \\
\midrule
Morph, $\alpha=0.35$ & VGGT feed-forward & 64 & 12 & 0 & 48 & 4 & 12 / -- \\
 & VGGT official BA & 64 & 64 & 0 & 0 & 0 & 5 / -- \\
 & MASt3R sparse GA & 64 & 61 & 0 & 2 & 1 & 3 / -- \\
Morph, $\alpha=0.75$ & VGGT feed-forward & 64 & 8 & 0 & 51 & 5 & 27 / -- \\
 & VGGT official BA & 64 & 54 & 7 & 0 & 3 & 16 / 52 \\
 & MASt3R sparse GA & 64 & 63 & 0 & 1 & 0 & 3 / -- \\
Morph, $\alpha=1$ & VGGT feed-forward & 64 & 1 & 1 & 51 & 11 & 47 / 65 \\
 & VGGT official BA & 64 & 39 & 17 & 0 & 8 & 30 / 70 \\
 & MASt3R sparse GA & 64 & 44 & 19 & 0 & 1 & 6 / 157 \\
\bottomrule
\end{tabular}
\caption{\textbf{Per-world outcomes of the back-ends} (registered classification, $\tau=4$): parallax, $w_p\ge0.5$ and $w_p>|w_m|$; inverted, $w_p\le-0.5$ and $|w_p|>|w_m|$; picture, $w_m\ge0.5$ and $w_m>|w_p|$; other, the rest. Morph worlds: corrugation and terrain, $\Phi=10^\circ$, $N=8$, 32 photographs each. BA on the morph worlds was run in the hygiene study with the back-end study's code. Post hoc: the two back-ends invert mostly different worlds (at $\alpha=1$: both follow parallax in 30 worlds; BA inverts where GA follows parallax in 8, GA inverts where BA follows parallax in 9, both invert in 8, and 3 combine an inversion with an unclassified outcome), so a disagreement of their relief signs flags 20 of the 28 worlds with an inversion and 1 of the 36 without; it cannot flag worlds that both invert.}
\label{tab:supp-be-modes}
\end{table}

\begin{table}[!tp]
\centering
\footnotesize
\setlength{\tabcolsep}{5pt}
\begin{tabular}{@{}lcccccc@{}}
\toprule
Readout of the same forward pass & $w_p$ [95\% CI] & poster & corr. & $w_m$ & HI (\textdegree) [95\% CI] & JPEG $|\Delta w_p|$ \\
\midrule
One view (chance level) & 0.03 [$-$0.03, 0.11] & 0.07 & $-$0.00 & 0.79 & -- & 0.05 \\
MASt3R pairwise (one partner) & 0.21 [0.09, 0.33] & 0.12 & 0.30 & 0.82 & 46.7 [39.4, 53.5] & 0.14 \\
MASt3R, seven pairs averaged & 0.16 [0.05, 0.27] & 0.05 & 0.26 & 0.83 & 50.7 [43.7, 57.4] & 0.10 \\
MASt3R, GA initialisation & 0.14 [0.04, 0.24] & 0.05 & 0.22 & 0.83 & -- & 0.10 \\
MASt3R sparse GA & 0.43 [0.13, 0.71] & 0.01 & 0.85 & 0.20 & 60.6 [48.8, 73.2] & 0.27 \\
DUSt3R pairwise & 0.09 [0.00, 0.17] & 0.05 & 0.13 & 0.80 & 48.2 [38.5, 57.6] & 0.02 \\
DUSt3R, seven pairs averaged & 0.07 [$-$0.00, 0.14] & 0.03 & 0.11 & 0.81 & 50.9 [44.5, 57.5] & 0.02 \\
DUSt3R GA & 0.04 [$-$0.02, 0.10] & 0.02 & 0.06 & 0.81 & 54.1 [45.3, 64.2] & 0.02 \\
VGGT depth head & 0.11 [0.00, 0.27] & 0.22 & $-$0.00 & 0.81 & 56.2 [50.9, 61.3] & 0.12 \\
VGGT tracks + classical cameras & 0.71 [0.37, 1.05] & 1.05 & 0.37 & 0.49 & 37.7 [30.1, 45.2] & 0.65 \\
VGGT tracks + GT cameras & 0.48 [0.45, 0.52] & 0.77 & 0.19 & 0.09 & -- & 0.07 \\
VGGT cameras + plane sweep & 0.19 [$-$0.18, 0.54] & $-$0.07 & 0.44 & 0.26 & -- & 0.89 \\
VGGT BA path, tracks before BA & 0.17 [0.04, 0.33] & 0.23 & 0.10 & 0.69 & 58.5 [54.3, 62.7] & -- \\
VGGT official BA & 0.60 [$-$0.71, 1.81] & 1.74 & $-$0.31 & 0.36 & 42.4 [35.2, 50.2] & -- \\
Plane sweep, GT cameras & 0.99 [0.97, 1.02] & 1.01 & 0.97 & $-$0.00 & -- & 0.004 \\
SIFT + essential matrix (GT $K$) & -- & -- & -- & -- & $-$13.6 [$-$22.8, $-$5.0] & -- \\
\bottomrule
\end{tabular}
\caption{\textbf{Back-ends on the camera-set worlds} ($\Phi=10^\circ$, $N=8$, 32 photographs on posters and corrugations, textured mask $\tau=4$; photograph-cluster intervals). $w_p$, $w_m$: \cref{eq:wp}, families pooled per photograph; HI: translation error on the conflict world minus that on the matched consistent world (consistent-world errors: sparse GA $4.0^\circ$, BA $3.4^\circ$, depth head $6.5^\circ$); JPEG: mean per-world change of $w_p$ after q95 re-encoding (16 worlds). Same-input re-runs change sparse GA's $w_p$ by $0.03$ and its translation error by $0.8^\circ$ on average; the pairwise and averaged readouts are deterministic. Registered decision: GA minus the averaged pairs $+0.27$ [$-$0.03, 0.56] and GA $\ge0.6$ (0.43), tracks with classical cameras on posters $\ge0.6$ with lower bound $>0.4$ (1.05 [0.35, 1.73]): all failed.}
\label{tab:supp-be-wp}
\end{table}

\paragraph{Optimisation, not more views.}
Averaging more pairs without optimisation lowers the parallax weight slightly (MASt3R $-0.05$ [$-$0.08, $-$0.03], BH-significant; DUSt3R $-0.02$), whereas MASt3R's sparse GA, started from its own fused view, raises it on non-planar surfaces: $+0.59$ [0.05, 1.10] over the averaged pairs on corrugations, $+0.98$ [0.51, 1.37] at $\Phi=20^\circ$, and on the morph worlds of \cref{sec:picture} at every conflict size ($w_p$ $1.05$, $1.10$, $1.04$ at $\alpha=0.35$, $0.75$, $1$, inverse-variance pooled, against $0.66$, $0.40$, $0.14$ for the averaged pairs and $0.23$, $0.10$, $0.04$ for VGGT's depth head; plane sweep $1.00$). On posters GA weakens the picture without replacing it by parallax ($w_m$ $0.86\to0.37$, $w_p$ $0.01$; translation error $91^\circ$), and DUSt3R's optimiser leaves every world close to its averaged input ($-0.03$ [$-$0.06, $-$0.00]). VGGT's own tracks with classical cameras use much more parallax than its depth head ($+0.61$ [0.26, 0.95] on the same points) but are unstable (JPEG floor $0.65$ per world) and expensive on real data (\cref{tab:supp-be-eth}). The split by surface family is post hoc; the registered decision on the pooled families failed (\cref{tab:supp-be-wp}), whereas the two contrasts of averaging and of VGGT's tracks are registered and BH-significant.

\begin{table}[!tp]
\centering
\footnotesize
\setlength{\tabcolsep}{5pt}
\begin{tabular}{@{}lcccc@{}}
\toprule
 & \multicolumn{2}{c}{MonoTrap $S$ ($N=2$)} & \multicolumn{2}{c}{Painted works (relief)} \\
\cmidrule(lr){2-3}\cmidrule(lr){4-5}
Back-end & CraftedTrap & RealTrap & 3 ceilings & 12 walls \\
\midrule
MASt3R pairwise & 0.034 & 0.036 & 0.0237 & 0.0074 \\
MASt3R, seven pairs averaged & -- & -- & 0.0231 & 0.0060 \\
MASt3R sparse GA & 0.039 & 0.027 & 0.0022 & 0.0009 \\
DUSt3R pairwise & 0.082 & 0.036 & 0.0176 & 0.0117 \\
DUSt3R, seven pairs averaged & -- & -- & 0.0195 & 0.0037 \\
DUSt3R GA & 0.087 & 0.037 & 0.0199 & 0.0021 \\
VGGT depth head & 0.398 & 0.016 & 0.0179 & 0.0009 \\
VGGT tracks + classical cameras & 0.480 & 0.056 & 0.0131 & 0.0027 \\
VGGT official BA (track points) & 0.062$^\ast$ & 0.013 & 0.0016 & 0.0006 \\
VGGT cameras + plane sweep & 0.343 & 0.217 & 0.0858 & 0.0374 \\
Plane sweep, calibrated cameras & 0.316 & 0.234 & 0.0014 & 0.0061 \\
COLMAP sparse points & -- & -- & 0.0009 & 0.0006 \\
\bottomrule
\end{tabular}
\caption{\textbf{Back-ends on real pictures.} MonoTrap: illusion-region error after global scale alignment (10 CraftedTrap and 16 RealTrap scenes). Painted works: relief of the eight-view reconstruction against its own best-fitting plane on the 3 ceilings and 12 walls of the walls-and-ceilings study. $^\ast$$0.050$ for the depth head on the same sparse points. Local plane sweeps fail on MonoTrap's repetitive and weak textures (diagnosed post hoc), so they are no parallax reference there.}
\label{tab:supp-be-real}
\end{table}

\begin{table}[!tp]
\centering
\footnotesize
\setlength{\tabcolsep}{5pt}
\begin{tabular}{@{}lcccc@{}}
\toprule
Back-end & MALE & AUC@30 & $\Delta$depth (\%) [95\% CI] & $\Delta$pose (\%) [95\% CI] \\
\midrule
MASt3R pairwise & 0.0262 & 0.883 & -- & -- \\
MASt3R, seven pairs averaged & 0.0273 & 0.850 & reference & reference \\
MASt3R sparse GA & 0.0271 & 0.921 & $-$0.7 [$-$17.1, $+$16.7]$^\ast$ & $-$47.3 [$-$57.5, $-$37.8] \\
DUSt3R pairwise & 0.0368 & 0.780 & -- & -- \\
DUSt3R, seven pairs averaged & 0.0368 & 0.730 & reference & reference \\
DUSt3R GA & 0.0343 & 0.732 & $-$6.7 [$-$12.3, $-$2.2] & $-$0.9 [$-$9.6, $+$9.3] \\
VGGT depth head & 0.0243 & 0.915 & reference & reference \\
VGGT tracks + classical cameras & 0.1023 & 0.854 & $+$315.8 [$+$152.1, $+$624.0] & $+$73.7 [$+$42.8, $+$115.9] \\
VGGT official BA (track points) & 0.0111 & 0.942 & $-$24.5 [$-$36.1, $-$7.3] & $-$25.1 [$-$43.9, $-$7.6] \\
VGGT cameras + plane sweep & 0.2669 & -- & $+$997.5 [$+$581.5, $+$1825.0] & -- \\
Plane sweep, calibrated cameras & 0.2167 & -- & -- & -- \\
\bottomrule
\end{tabular}
\caption{\textbf{Back-ends on ETH3D: accuracy and cost} (100 registered reference images in 13 scenes, each with seven neighbours; MALE after scale alignment; pose AUC@30 over the seven pairs that contain the reference view, over all 28 pairs: sparse GA $0.9098$, BA $0.9235$, depth head $0.8981$). $\Delta$: relative change of the depth error and of $1-$AUC@30 against the readout marked ``reference'' of the same family (BA, and the tracks with classical cameras, against the depth head on the same points; 95\% scene-cluster intervals). $^\ast$Not shown non-inferior (registered margin $5.5\%$); the other optimised back-ends are non-inferior on both, VGGT's tracks with classical cameras and its cameras with a plane sweep are not.}
\label{tab:supp-be-eth}
\end{table}

\paragraph{Costs.}
On ETH3D (\cref{tab:supp-be-eth}) the good optimisers cost nothing: VGGT's BA is more accurate than the depth head on the same points in depth ($0.0111$ vs.\ $0.0147$) and pose, the BA step itself removing $31.5\%$ of the depth error and $41.4\%$ of the pose error of its own initialisation; MASt3R's sparse GA improves pose by $47\%$ over the averaged pairs, but its depth interval is too wide to establish non-inferiority; DUSt3R's optimiser is non-inferior on both. The costs sit in the two readouts that trust VGGT's cameras or correspondences without a joint optimisation (depth error $+316\%$ and $+998\%$). On the three painted ceilings (\cref{tab:supp-be-real}) MASt3R's sparse GA ($0.0022$) and VGGT's BA ($0.0016$) flatten the relief that the pairwise and feed-forward readouts and DUSt3R's optimiser erect ($0.018$--$0.024$), close to COLMAP's sparse points ($0.0009$); on the twelve walls VGGT's depth head is already flat ($0.0009$), the pairwise and averaged MASt3R and DUSt3R readouts show $0.004$--$0.012$, and both optimisers flatten them ($0.0009$, $0.0021$).

\paragraph{Run time.} Median seconds per eight-view set, measured while two to four processes shared one GPU (so these are upper bounds; one forward pass serves all readouts of a family): ETH3D, MASt3R family $88.5$ (sparse GA alone $87.0$), DUSt3R family $24.5$ (its optimiser alone $7.8$), VGGT feed-forward family $5.4$, VGGT BA path $68.3$ (BA path alone $60.8$); camera-set worlds, $83.1$, $27.6$, $4.3$ and $61.6$ ($59.4$).

\section{Training-data intervention}
\label{sec:app-training}
This appendix gives the recipe and the full results of the fine-tuning intervention of \cref{sec:why}, including its four-seed replication and its transfer to real pictures.

\subsection{Fine-tuning recipe}
\label{sec:supp-recipe}
Both rounds of the matched intervention (\cref{sec:why,sec:supp-diets}) use one recipe, written into the registration before any training run (only a 40-step throughput test, without any evaluation, preceded it). The second round adds the field-of-view augmentation and the smoothed-donor arm, drops the half-and-half arm and changes nothing else. \Cref{tab:supp-recipe-model,tab:supp-recipe-data} list every setting.

\begin{table}[!tp]
\centering
\footnotesize
\renewcommand{\arraystretch}{1.05}
\setlength{\tabcolsep}{3pt}
\begin{tabular}{@{}>{\raggedright\arraybackslash}p{2.0cm}>{\raggedright\arraybackslash}p{\dimexpr\linewidth-2.0cm-2\tabcolsep\relax}@{}}
\toprule
Item & Setting \\
\midrule
Model & Official VGGT implementation, initialised from the released VGGT-1B weights; point and track heads removed. \\
Trainable & All remaining parameters: the aggregator (including its patch-embedding backbone), the camera head and the depth head, 1,157,940,468 parameters; nothing is frozen. A frozen copy of the original VGGT-1B provides the anchor's pseudo ground truth. \\
Objective & One sequence from each of streams A (the arm's diet), B (shared) and C (anchor) per step; the three losses are back-propagated in turn and accumulated before one optimiser step, $L = L_A + L_B + 3\,L_C$. \\
Loss & Official multi-task loss: camera term (L1 on the pose encoding: translation, rotation, field of view) weight 5; depth term (confidence-weighted regression plus gradient term, valid range $0.98$) weight 1; no point or track term; official per-sequence normalisation of cameras, points and depths in all streams, the pseudo ground truth included. \\
Optimiser & AdamW, weight decay $0.05$ on all trainable parameters, other settings at their defaults; learning rate warmed up linearly from $10^{-8}$ to $2\cdot10^{-5}$ over the first 500 steps (5\%), then cosine-decayed to $10^{-8}$; gradient-norm clipping at $1.0$ separately for aggregator, depth head and camera head; a step with a non-finite loss or gradient would be skipped (none was). \\
Precision & bf16 autocast with TF32 matrix products; activation checkpointing as in the official implementation. \\
Steps & 10,000 per run, fixed by a registered compute-budget rule. \\
Runs, seeds & Round 1: F-R, F-PC, F-PH, F-PX (seed 1) and F-PC, F-PX (seed 2); round 2: F-R, F-PC, F-PX, F-PX-smooth (seed 1) and F-PC, F-PX (seed 2). The plan of every step (photograph, view subset and order, colour-jitter seed, B window, anchor window and, in round 2, field-of-view draws) is a deterministic function of seed and step: all arms of a seed see the same plan, and a round-2 run sees the plan of the round-1 run of the same arm and seed (verified at every logged step, one in ten). \\
Checkpoints & Snapshots after 5,000, 9,000 and 10,000 steps; every evaluation uses the 10,000-step snapshot, fixed before training; the 9,000-step snapshot gives the checkpoint noise floor, the 5,000-step snapshot the training dynamics. Within a round no checkpoint or early stop was selected on held-out data; across the fine-tuning studies, the recipe changes (anchor weight, field-of-view augmentation, smoothed donors) were motivated by earlier results on the same evaluation sets. \\
Compute & One GPU per run; median $1.57$--$1.74$\,s per step; peak memory $32.7$\,GB; $4.5$--$5.0$ GPU-hours per run; $28.1$ (round 1) and $28.9$ (round 2) GPU-hours for the six runs of a round, plus $2.5$--$2.7$ GPU-hours of evaluation per round. \\
Evaluation & Official VGGT preprocessing, bf16, cameras from the camera head; held-out exam on DIODE photographs that never entered training. \\
\bottomrule
\end{tabular}
\caption{\textbf{Fine-tuning recipe: model and optimisation.} The earlier random-dot fine-tuning studies (\cref{sec:supp-diets}) used the same model, loss, optimiser and anchor with anchor weight 1, 15,000 steps and procedural scenes in streams A and B; their head-only variant froze the aggregator and camera head, trained the depth head (32,654,562 parameters) with a peak learning rate of $5\cdot10^{-5}$ for 11,000 steps and used no camera loss.}
\label{tab:supp-recipe-model}
\end{table}

\begin{table}[!tp]
\centering
\footnotesize
\renewcommand{\arraystretch}{1.05}
\setlength{\tabcolsep}{3pt}
\begin{tabular}{@{}>{\raggedright\arraybackslash}p{2.0cm}>{\raggedright\arraybackslash}p{\dimexpr\linewidth-2.0cm-2\tabcolsep\relax}@{}}
\toprule
Item & Setting \\
\midrule
Stream A & F-PC, F-PX, F-PX-smooth: 3,697 Hypersim photographs (38 scenes), each rendered as an 8-view world, painted on its own depth (F-PC), on the depth of a photograph from another scene (F-PX; fixed derangement, donor depth scaled to the photograph's median depth) or on that donor depth smoothed in log depth (F-PX-smooth; Gaussian, $\sigma=8\%$ of the image width). Per step one world, a random subset of 2--8 of its 8 views in random order; photographs permuted anew in every pass (10,000 steps $=2.7$ passes). F-PH (round 1 only): a fixed fair coin per photograph chooses its own or the donor depth. F-R: co-visible windows from 61 further Hypersim scenes (6,018 frames). \\
Stream B & All arms: co-visible windows of 2--8 frames from 60 further Hypersim scenes (5,948 frames); a window grows from a random frame by adding frames whose co-visibility with a frame already in it is $\ge0.3$; frame order permuted. The three Hypersim pools are split by Hypersim volume and share no assets. \\
Stream C (anchor) & All arms: 146 real sequences, 3,325 images (Mip-NeRF 360~\citep{barron2022mipnerf360}, Tanks and Temples~\citep{knapitsch2017tanks} / Deep Blending~\citep{hedman2018deepblending}, ARKitScenes~\citep{baruch2021arkitscenes}, 7-Scenes~\citep{shotton2013scene}), none in any evaluation set; per step a window of 8--30 consecutive frames (by dataset) from which 1--8 are drawn; targets are the frozen original model's depth (pixels above each frame's 20th confidence percentile) and cameras (from its pose encoding); weight $3$. \\
Views & Logged means per sequence: 5.0 (A), 4.8--5.0 (B), 4.5 (C). \\
Rendering & Painted worlds: depth map of view 0 triangulated at half resolution (quads split along the diagonal with the smaller log-depth jump; stretched ``rubber-sheet'' triangles kept), colours projected from view 0, z-buffered rasterisation of the other views with $2\times2$ supersampled colour; uncovered pixels grey with invalid depth. Rigs of 8 cameras anchored at view 0 (orbit, translation or free motion; baseline-to-depth ratio log-uniform in $[0.02, 0.4]$, orbit span log-uniform in $[3^\circ, 60^\circ]$), redrawn until every view is valid; own- and donor-depth worlds share rigs. \\
Resolution & $518\times392$ for streams A and B (Hypersim frames rectified to a centred square-pixel pinhole; horizontal field of view $36.8$--$59.4^\circ$, median $59^\circ$); anchor images through the official VGGT preprocessing (width 518). \\
Augmentation & Official colour augmentation (brightness, contrast and saturation $0.5$, hue $0.1$, $p=0.9$, random grey-scale), shared by all views of a sequence with probability $0.7$; none on the anchor. Round 2 only, streams A and B: target horizontal field of view drawn uniformly in $[35^\circ, 90^\circ]$ per step and stream from a separate random stream, one transform per sequence: centred crop and bicubic resize when zooming in, bicubic reduction into a grey canvas with invalid depth when zooming out; intrinsics updated, poses unchanged. Since no source view is wider than $59.4^\circ$, the wide end is reached by padding only (58--59\% of the logged stream-A draws). \\
\bottomrule
\end{tabular}
\caption{\textbf{Fine-tuning recipe: data.} Stream A differs between arms; streams B and C are identical across arms (their first-step losses agree to all logged digits).}
\label{tab:supp-recipe-data}
\end{table}

\subsection{Matched data intervention: full results}
\label{sec:supp-diets}
\begin{table}[!tbp]
\centering\small
\setlength{\tabcolsep}{5pt}%
\caption{\textbf{Decorrelated training data move VGGT's weights from the picture toward the parallax, and every diet costs pose accuracy on ETH3D.} Second training round, with field-of-view augmentation; F-PC, F-PX: range over four seeds that share the training worlds. The diets differ in a third data stream: further realistic view sets (F-R), or photographs painted on their own depth (F-PC) or on another scene's depth (F-PX; F-PX-smooth: with smoothed donor depth). Original: released VGGT. Exam: bumps, corrugation and terrain ($\Phi=10^\circ$, $N=8$). CraftedTrap: illusion error on the ten CraftedTrap scenes of MonoTrap (five physical set-ups). ETH3D: pose AUC@30.}
\label{tab:diets}
\begin{tabular*}{\linewidth}{@{\extracolsep{\fill}}lcccccc@{}}
\toprule
 & \multicolumn{2}{c}{Exam} & \multicolumn{2}{c}{Hijack index} & CraftedTrap & ETH3D \\
\cmidrule(lr){2-3}\cmidrule(lr){4-5}\cmidrule(lr){6-6}\cmidrule(l){7-7}
Diet & $w_p$ & $w_m$ & training type & camera set & illusion error & pose AUC \\
\midrule
Original & 0.09 & 0.65 & $51^\circ$ & $56^\circ$ & 0.40 & 0.90 \\
F-R & 0.07 & 0.64 & $35^\circ$ & $33^\circ$ & 0.39 & 0.74 \\
F-PC & 0.16--0.21 & 0.60--0.62 & $28$--$33^\circ$ & $30$--$34^\circ$ & 0.31--0.37 & 0.71--0.73 \\
F-PX & 0.67--1.05 & 0.14--0.26 & $-1$ to $0^\circ$ & $23$--$32^\circ$ & 0.11--0.17 & 0.71--0.73 \\
F-PX-smooth & 0.84 & 0.12 & $3^\circ$ & $22^\circ$ & 0.08 & 0.73 \\
\bottomrule
\end{tabular*}
\end{table}
\Cref{tab:diets} summarises the second of the two training rounds.
An internal audit (\cref{sec:supp-registration}) recomputed the intervention's numbers from saved predictions and re-ran all evaluation units from the checkpoints with the official VGGT loader (per-photograph correlation $\ge 0.9996$).
It found no image, scan or scene shared between any training stream and any evaluation set (perceptual hashes; no checkpoint selection on held-out data), and it verified that F-PC and F-PX differ only in the pairing (byte-identical reference views, cameras and plans at every logged step, one in ten).
We adopt the following qualifications from the audit.
First-round effects use scan-cluster intervals ($+0.27$ [0.14, 0.42] and $+0.31$ [0.14, 0.53]) and mostly vanish after normalising by the relief gain on consistent worlds ($+0.09$ and $+0.11$).
The decorrelation-specific reduction of the hijack index on the held-out camera set is $-4.3^\circ$ [$-8.0$, $-1.2$] averaged over the two second-round seeds but not established across the four training runs ($t_3$ interval $[-13.3, 4.9]$).
F-PX also under-rotates on consistent worlds ($0.82$ vs.\ $0.95$).
The CraftedTrap gain of seeds 1 and 2 needs two views (single-view share $21\%$; all four seeds: \cref{sec:supp-jf5}) and is confined to the illusion region ($-0.03$ outside it).
The held-out exam and camera set share 11 DIODE scans, so they do not replicate each other independently.

\paragraph{Training worlds.}
The painted worlds of F-PC, F-PX and F-PX-smooth share photographs, rigs and renderer (\cref{tab:supp-recipe-data}); only the depth under the paint differs (\cref{tab:supp-dt-worlds}). Own- and donor-depth worlds have the same invalid and rubber-sheet areas, so the renderer's stretched texture cannot produce the F-PX $-$ F-PC contrast; smoothing the donor depth removes every rubber-sheet triangle and nearly all strong stretch. Indoor layouts resemble each other, so the decorrelation is partial: in view 0 the donor depth correlates with the photograph's own depth at $r=0.288$ on average (10th/50th/90th percentiles $-0.13$, $0.32$, $0.64$). Rigs: orbit $47.7\%$, translation $30.7\%$, free $21.6\%$ of the photographs (registered target 45/35/20\%); $12\%$ of the photographs needed a redraw to pass the validity checks (all passed); orbit span $4.0$/$13.3$/$41.8^\circ$ and baseline-to-depth ratio $0.026$/$0.071$/$0.209$ at the same percentiles. Registered prerequisite: a plane sweep with the true cameras recovers the painted-on surface (median slope $0.964$ on own-depth worlds, median $w_p$ $0.957$ on donor-depth worlds, median slope $0.984$ on smoothed worlds).

\begin{table}[!htbp]
\centering
\footnotesize
\setlength{\tabcolsep}{4pt}
\begin{tabular}{@{}lccccc@{}}
\toprule
World (arm) & invalid & rubber sheet & stretch $>4\times$ & $r$ & SD of $\ln d$ \\
\midrule
Own depth (F-PC) & 12.13\% & 14.43\% & 13.3\% & 1 & -- \\
Donor depth (F-PX) & 12.11\% & 14.42\% & 12.1\% & 0.288 & 0.514 \\
Smoothed donor (F-PX-smooth) & 11.94\% & 0.00\% & 0.1\% & 0.313 & 0.399 \\
\bottomrule
\end{tabular}
\caption{\textbf{Training worlds} (non-reference views; invalid and rubber-sheet areas over all 3,697 worlds, stretch over a fixed sample of 200 worlds; $0.17\%$ over all smoothed worlds). Rubber sheet: triangles whose vertex depths differ by more than $10\%$; stretch: pixels whose projected area is magnified more than fourfold; $r$: correlation in view 0 of the photograph's own log depth with that of the painted-on surface; SD: standard deviation of the donor's log depth before and after smoothing. Rigs valid in all own- and donor-depth worlds and in $98.2\%$ of the smoothed worlds (the rest kept to preserve the pairing).}
\label{tab:supp-dt-worlds}
\end{table}

\begin{table*}[!tp]
\centering
\scriptsize
\setlength{\tabcolsep}{4.5pt}
\begin{tabular}{@{}lccccccccc@{}}
\toprule
 & \multicolumn{5}{c}{$\Phi=10^\circ$, $N=8$} & \multicolumn{4}{c}{other spans and view counts ($w_p$)} \\
\cmidrule(lr){2-6}\cmidrule(lr){7-10}
Arm & $w_p$ [95\% CI] & bump & corr. & terrain & $w_m$ & $\Phi=5^\circ$ & $\Phi=20^\circ$ & $N=2$ & $N=1$ \\
\midrule
\multicolumn{10}{@{}l}{\emph{Second round (with field-of-view augmentation)}} \\
original & 0.09 [0.01, 0.16] & 0.09 & 0.14 & 0.05 & 0.65 & 0.06 & 0.09 & 0.03 & $-$0.02 \\
F-R & 0.07 [0.01, 0.13] & 0.04 & 0.13 & 0.04 & 0.64 & 0.03 & 0.13 & 0.04 & $-$0.03 \\
F-PC s1 & 0.18 [0.08, 0.26] & 0.14 & 0.19 & 0.21 & 0.60 & 0.10 & 0.26 & 0.10 & $-$0.03 \\
F-PC s2 & 0.16 [0.08, 0.24] & 0.10 & 0.20 & 0.18 & 0.62 & 0.11 & 0.21 & 0.08 & $-$0.03 \\
F-PX s1 & 0.67 [0.39, 0.97] & 0.26 & 1.00 & 0.75 & 0.19 & 0.35 & 1.09 & 0.47 & $-$0.03 \\
F-PX s2 & 1.05 [0.81, 1.30] & 0.65 & 1.26 & 1.23 & 0.14 & 0.63 & 1.35 & 0.55 & $-$0.03 \\
F-PX-smooth & 0.84 [0.44, 1.26] & 0.36 & 1.22 & 0.94 & 0.12 & 0.54 & 0.97 & 0.62 & $-$0.04 \\
\midrule
\multicolumn{10}{@{}l}{\emph{First round (same evaluation code)}} \\
F-R & 0.08 [0.01, 0.13] & 0.01 & 0.12 & 0.10 & 0.60 & 0.03 & 0.14 & 0.03 & $-$0.04 \\
F-PC s1 & 0.19 [0.10, 0.28] & 0.15 & 0.24 & 0.19 & 0.61 & 0.14 & 0.24 & 0.09 & $-$0.02 \\
F-PC s2 & 0.20 [0.10, 0.30] & 0.13 & 0.26 & 0.23 & 0.61 & 0.13 & 0.28 & 0.11 & $-$0.03 \\
F-PH & 1.09 [0.82, 1.36] & 0.76 & 1.15 & 1.35 & 0.08 & 0.65 & 1.34 & 0.67 & $-$0.04 \\
F-PX s1 & 0.46 [0.26, 0.67] & 0.41 & 0.63 & 0.33 & 0.48 & 0.15 & 0.85 & 0.23 & $-$0.03 \\
F-PX s2 & 0.51 [0.29, 0.76] & 0.37 & 0.68 & 0.49 & 0.45 & 0.24 & 0.86 & 0.27 & $-$0.04 \\
\bottomrule
\end{tabular}
\caption{\textbf{Held-out exam per family and condition.} $w_p$: mean over bump, corrugation and terrain of \cref{eq:wp} (OLS, textured mask $\tau=2$; 95\% scan-cluster intervals, 17 scans); $w_m$: mean picture weight over the three families. Other columns: three-family mean $w_p$ at the stated span or view count.}
\label{tab:supp-dt-exam}
\end{table*}

\paragraph{Held-out exam.}
\Cref{tab:supp-dt-exam,tab:supp-dt-other} give the exam (\cref{tab:sets}; 32 DIODE photographs that never entered training; held-out families) for every arm and both rounds, analysed with the second round's code (first-round point estimates agree with that round's own analysis). Decorrelation raises the held-out parallax weight most on corrugations and terrains and lowers the picture weight; the relative parallax share $\sum w_p/(\sum w_p+\sum w_m)$ is $0.23$ for F-PC and $0.78$ for F-PX (round 2, seed 1). The gain grows with the span and needs several views (\cref{tab:supp-dt-exam}). The field-of-view augmentation itself changed the readout by $+0.21$ [0.06, 0.38] and $+0.53$ [0.35, 0.70] for F-PX (same arm and seed in both rounds), by $-0.04$ to $-0.01$ for F-PC and F-R. Noise floors of the readout: seed $0.014$ (F-PC) and $0.376$ (F-PX) in round 2, $0.013$ and $0.055$ in round 1; checkpoint ($9{,}000$ vs.\ $10{,}000$ steps) $0.002$, $0.009$ and $0.021$ (F-PC, F-PX, F-PX-smooth); JPEG q95 $-0.03$. Normalised by each arm's relief gain on consistent worlds, F-PX $-$ F-PC is $+0.25$ [0.11, 0.43] and $+0.47$ [0.32, 0.63] in round 2 and $+0.09$ [0.03, 0.18] and $+0.11$ [0.02, 0.25] in round 1 (audit).
On worlds of the training type (a DIODE photograph painted on another DIODE photograph's depth) F-PX gives the picture no weight and exaggerates the parallax, exaggerates relief on the matching consistent worlds, and its hijack index there vanishes (\cref{tab:supp-dt-other}; seeds 3 and 4 of the second round in the same ranges, \cref{sec:supp-jf5}).

\begin{table}[!htbp]
\centering
\footnotesize
\setlength{\tabcolsep}{4pt}
\begin{tabular}{@{}lccccccc@{}}
\toprule
 & Posters & \multicolumn{2}{c}{Random dots ($w_p$)} & \multicolumn{4}{c}{\begin{tabular}[b]{@{}c@{}}Training-type worlds\\ (DIODE on DIODE)\end{tabular}} \\
\cmidrule(lr){3-4}\cmidrule(lr){5-8}
Arm & $w_p$ & 3 families & posters & $w_p$ & $w_m$ & consistent gain & HI (\textdegree) \\
\midrule
\multicolumn{8}{@{}l}{\emph{Second round (with field-of-view augmentation)}} \\
original & 0.15 & 0.15 & 0.35 & 0.06 & 0.63 & 0.91 & 50.8 \\
F-R & 0.22 & 0.10 & 0.09 & 0.07 & 0.62 & 0.99 & 35.4 \\
F-PC s1 & 0.29 & 0.60 & 1.05 & 0.16 & 0.60 & 1.07 & 30.5 \\
F-PC s2 & 0.28 & 0.57 & 1.00 & 0.12 & 0.66 & 1.09 & 28.1 \\
F-PX s1 & 0.68 & 0.30 & 0.01 & 1.62 & $-$0.02 & 1.62 & 0.3 \\
F-PX s2 & 0.70 & 1.15 & 1.06 & 1.67 & 0.00 & 1.69 & $-$1.3 \\
F-PX-smooth & 0.89 & 0.08 & 0.41 & 1.37 & $-$0.01 & 1.43 & 3.1 \\
\midrule
\multicolumn{8}{@{}l}{\emph{First round (same evaluation code)}} \\
F-R & 0.22 & 0.26 & 0.58 & 0.08 & 0.59 & 1.00 & 31.3 \\
F-PC s1 & 0.33 & 0.49 & 1.09 & 0.16 & 0.63 & 1.14 & 31.4 \\
F-PC s2 & 0.33 & 0.65 & 0.95 & 0.18 & 0.61 & 1.16 & 33.1 \\
F-PH & 0.89 & 1.03 & 0.95 & 1.64 & 0.01 & 1.40 & 2.7 \\
F-PX s1 & 0.34 & 1.38 & 1.77 & 1.83 & 0.00 & 1.78 & $-$3.3 \\
F-PX s2 & 0.44 & 1.05 & 0.75 & 1.80 & 0.00 & 1.79 & $-$0.2 \\
\bottomrule
\end{tabular}
\caption{\textbf{Other exam worlds} ($\Phi=10^\circ$, $N=8$). Random dots: the same worlds with 5-px dots projected from the reference view instead of the photograph (the picture is a flat plane). Training-type worlds: a DIODE photograph painted on another DIODE photograph's depth (donors by assignment, $|r|\le0.07$); consistent gain: relief gain on the same photographs painted on their own depth (1 = correct); HI: hijack index, the translation error on the former minus that on the latter. Seeds 3 and 4: \cref{tab:supp-jf5-levels}.}
\label{tab:supp-dt-other}
\end{table}

\paragraph{Picture--geometry dose and diet predictability.}
\looseness=-1 Round 1 included F-PH, with a fixed half of the photographs painted on donor depth. Its held-out weight exceeds F-PX's and its picture weight is the lowest (\cref{tab:supp-dt-exam}): the response is not monotone in the share of decorrelated pairs. F-PH also has the lowest CraftedTrap error of round 1 and a low hijack index on the held-out camera set, but the worst ETH3D depth (\cref{tab:supp-dt-real,tab:supp-dt-hijack,tab:supp-dt-acc}). As a descriptive check of the training-statistics account, \cref{tab:supp-dt-diet} relates the original model's error on 200 fixed training items of each diet to the diet's gain in held-out weight: the single-view error is rank-correlated with the gain across the six diets (Spearman $0.83$, $n=6$; $0.77$ for the full-window error), with F-PX as the outlier, the least predictable diet with a moderate gain; on it the original model gets worse with more views ($-0.023$ [$-0.045$, $-0.004$]), i.e.\ it follows the picture.

\begin{table}[!htbp]
\centering
\footnotesize
\setlength{\tabcolsep}{4pt}
\begin{tabular}{@{}lccc@{}}
\toprule
Diet of stream A & error, first view & error, window & gain in held-out $w_p$ \\
\midrule
Realistic windows (F-R) & 0.043 & 0.039 & $-$0.01 \\
Own depth (F-PC) & 0.119 & 0.116 & $+$0.10 \\
Procedural, natural textures & 0.141 & 0.102 & $+$0.26 \\
Procedural, random-dot textures & 0.224 & 0.216 & $+$0.80 \\
Half own, half donor (F-PH) & 0.322 & 0.339 & $+$1.00 \\
Donor depth (F-PX) & 0.480 & 0.502 & $+$0.37 \\
\bottomrule
\end{tabular}
\caption{\textbf{Diet predictability} (round 1, descriptive): depth error (MALE) of the original model on 200 fixed training items of each diet, from the first view only and from the whole window, against the arm's change of the held-out parallax weight. The procedural diets are those of the earlier random-dot fine-tuning studies (\cref{tab:supp-dt-rds}).}
\label{tab:supp-dt-diet}
\end{table}

\begin{table*}[!tp]
\centering
\scriptsize
\setlength{\tabcolsep}{4.5pt}
\begin{tabular}{@{}lccccccccc@{}}
\toprule
 & \multicolumn{2}{c}{Hijack index (\textdegree)} & RTE (\textdegree) & \multicolumn{2}{c}{rotation ratio} & baseline & \multicolumn{2}{c}{depth, conflict} & focal \\
\cmidrule(lr){2-3}\cmidrule(lr){5-6}\cmidrule(lr){8-9}
Arm & $\Phi=10^\circ$ [95\% CI] & $\Phi=20^\circ$ & consistent & conflict & consistent & conflict & $w_p$ & $w_m$ & conflict \\
\midrule
\multicolumn{10}{@{}l}{\emph{Second round (with field-of-view augmentation)}} \\
original & 56.1 [49.0, 62.2] & 47.3 & 6.5 & 0.31 & 0.97 & 0.36 & 0.07 & 0.89 & 0.87 \\
F-R & 33.1 [27.6, 38.9] & 28.8 & 4.9 & 0.41 & 0.94 & 0.37 & 0.09 & 0.94 & 0.68 \\
F-PC s1 & 32.9 [27.4, 38.8] & 30.1 & 4.8 & 0.47 & 0.95 & 0.45 & 0.16 & 0.93 & 0.68 \\
F-PC s2 & 30.0 [24.5, 36.3] & 27.0 & 4.4 & 0.47 & 0.94 & 0.43 & 0.13 & 0.93 & 0.69 \\
F-PX s1 & 31.6 [23.5, 39.4] & 21.9 & 4.2 & 0.50 & 0.82 & 0.41 & 0.66 & 0.46 & 0.69 \\
F-PX s2 & 22.8 [16.9, 28.7] & 20.4 & 3.9 & 0.54 & 0.80 & 0.49 & 0.69 & 0.40 & 0.69 \\
F-PX-smooth & 21.8 [15.3, 28.2] & 17.3 & 4.2 & 0.52 & 0.85 & 0.45 & 0.73 & 0.35 & 0.69 \\
\midrule
\multicolumn{10}{@{}l}{\emph{First round (same evaluation code)}} \\
F-R & 34.7 [29.6, 40.2] & 31.3 & 5.7 & 0.40 & 0.95 & 0.37 & 0.09 & 0.92 & 0.69 \\
F-PC s1 & 34.3 [28.5, 40.6] & 29.6 & 5.3 & 0.43 & 0.93 & 0.38 & 0.18 & 0.94 & 0.68 \\
F-PC s2 & 35.5 [29.7, 41.5] & 30.5 & 5.2 & 0.41 & 0.91 & 0.37 & 0.15 & 0.94 & 0.69 \\
F-PH & 26.0 [18.8, 33.0] & 19.2 & 5.5 & 0.48 & 0.85 & 0.40 & 0.77 & 0.29 & 0.69 \\
F-PX s1 & 36.5 [30.8, 41.9] & 23.7 & 5.4 & 0.38 & 0.78 & 0.29 & 0.31 & 0.85 & 0.68 \\
F-PX s2 & 25.0 [21.3, 28.4] & 20.0 & 4.9 & 0.45 & 0.78 & 0.38 & 0.38 & 0.72 & 0.69 \\
\bottomrule
\end{tabular}
\caption{\textbf{Held-out camera set} ($N=8$, posters and corrugations pooled per photograph; 95\% scan-cluster intervals, 13 scans). RTE on the conflict world = hijack index + RTE on the consistent world. Rotation and baseline-to-depth ratios: predicted over true; focal: median predicted over true focal length of view 0 on the conflict worlds (consistent worlds: $0.97$ original, $0.71$--$0.81$ fine-tuned). The exam and this test share 11 DIODE scans.}
\label{tab:supp-dt-hijack}
\end{table*}

\paragraph{Held-out camera set.}
On the 32 photographs of the camera set (\cref{sec:camera}; posters and corrugations, matched consistent worlds) every fine-tune, the realistic F-R included, cuts the hijack index from $56^\circ$ to $22$--$34^\circ$ in the second round (four seeds) and $25$--$37^\circ$ in the first (\cref{tab:supp-dt-hijack}). Decorrelation adds $-1.3^\circ$ [$-6.0$, 2.4] (seed 1, the registered test) and $-7.2^\circ$ [$-11.5$, $-3.0$] (seed 2), and $-11.2^\circ$ [$-15.9$, $-7.1$] with smoothed donors; over the four F-PX/F-PC training pairs of both rounds the contrast is not established ($t_3$ interval [$-13.3$, 4.9]; audit), whereas over the four second-round seeds it is $-5.0^\circ$ [$-9.6$, $-0.8$] (descriptive; \cref{sec:supp-jf4}). On these conflict worlds F-PX's depth follows the parallax ($0.55$--$0.78$ in the rigid-optimum analysis of \cref{sec:supp-geometry}) while its rotations stay low; F-PX also under-rotates on the consistent worlds, where its relief is exaggerated (gain $1.55$ against $1.21$ for F-PC), so part of this shrinkage is a general bias. All fine-tuned arms shorten the focal length on these narrow-field worlds (true horizontal field of view $41.9^\circ$) more than the original model does.

\paragraph{Real data, costs and field of view.}
In the runs of \cref{tab:supp-dt-real} (seeds 1 and 2 of both rounds), decorrelation lowers the illusion-region error on CraftedTrap in every decorrelated arm and on the registered pooled strong set, and over all four second-round seeds it is lower in every seed (\cref{sec:supp-jf5}). On the 3DVI strong subset alone (8 sequences) the contrast is not significant ($-0.054$ [$-0.166$, 0.035], round 2). On the weak 3DVI illusions F-PX's error is non-inferior to the original model's ($+0.0007$ [$-0.0006$, 0.0019], margin $0.0022$), but every fine-tune adds pictorial relief on printed pictures (planarity). On RealTrap the decorrelated arms stay closer to the original than F-PC and F-R; F-PX-smooth misses non-inferiority by $0.0015$.
Every fine-tune loses ETH3D accuracy in pose and depth (\cref{tab:supp-dt-acc}); on TUM RGB-D~\citep{sturm2012tum} pose is non-inferior to the original for every tested round-2 arm, depth for none. The registered prerequisite of round 2, an ETH3D focal ratio within $[0.95, 1.05]$ for F-R and F-PX, failed ($1.182$ and $1.220$ over all 454 sets; $1.18$--$1.24$ for all round-2 arms; original $1.004$); on TUM, whose field of view ($63^\circ$) is close to the training range, all arms stay near 1. The augmentation itself improved ETH3D pose for every arm ($1-$AUC $-0.030$ to $-0.068$ within arm and seed, all intervals below zero). Post hoc, on centre crops of real ETH3D images ($84.6$, $70$, $55$, $40^\circ$) the predicted field of view tracks the true one with slope $0.94$ for the original model, $0.55$--$0.64$ for the round-2 arms and $0.35$--$0.48$ for round 1 ($0.47$--$0.57$ for round 2 without the up-sampled $40^\circ$ crops; audit), whereas inside the training distribution the predicted field of view is within $0.2$--$0.5^\circ$ late in training: the synthetic diets teach a field-of-view readout that does not transfer to real images. The decorrelation-specific cost (F-PX $-$ F-PC, seed 1) is $+0.004$ [$-0.005$, 0.014] in ETH3D pose AUC in round 2 ($-0.034$ in round 1) and $+0.0050$ [0.0027, 0.0078] ($+16\%$) in ETH3D depth error.

\begin{table}[!htbp]
\centering
\footnotesize
\setlength{\tabcolsep}{4pt}
\begin{tabular}{@{}lcccccc@{}}
\toprule
 & \multicolumn{2}{c}{Strong conflicts} & \multicolumn{3}{c}{3DVI-Real} & \\
\cmidrule(lr){2-3}\cmidrule(lr){4-6}
Arm & CraftedTrap $S$ & pooled $S$ & strong $S$ & weak $S$ & weak planarity & RealTrap \\
\midrule
\multicolumn{7}{@{}l}{\emph{Second round (with field-of-view augmentation)}} \\
original & 0.397 & 0.247 & 0.060 & 0.0136 & 0.0027 & 0.0315 \\
F-R & 0.391 & 0.273 & 0.126 & 0.0196 & 0.0075 & 0.0563 \\
F-PC s1 & 0.346 & 0.238 & 0.102 & 0.0180 & 0.0070 & 0.0536 \\
F-PC s2 & 0.372 & 0.271 & 0.144 & 0.0169 & 0.0064 & 0.0466 \\
F-PX s1 & 0.124 & 0.091 & 0.048 & 0.0143 & 0.0056 & 0.0416 \\
F-PX s2 & 0.146 & 0.102 & 0.047 & 0.0121 & 0.0043 & 0.0456 \\
F-PX-smooth & 0.082 & 0.066 & 0.046 & 0.0142 & 0.0054 & 0.0354 \\
\midrule
\multicolumn{7}{@{}l}{\emph{First round (same evaluation code)}} \\
F-R & 0.403 & 0.293 & 0.156 & 0.0216 & 0.0090 & 0.0579 \\
F-PC s1 & 0.362 & 0.256 & 0.124 & 0.0166 & 0.0069 & 0.0512 \\
F-PC s2 & 0.351 & 0.256 & 0.137 & 0.0169 & 0.0064 & 0.0423 \\
F-PH & 0.129 & 0.097 & 0.058 & 0.0161 & 0.0050 & 0.0342 \\
F-PX s1 & 0.170 & 0.112 & 0.039 & 0.0124 & 0.0044 & 0.0321 \\
F-PX s2 & 0.165 & 0.112 & 0.046 & 0.0155 & 0.0046 & 0.0284 \\
\bottomrule
\end{tabular}
\caption{\textbf{Real illusions.} $S$: illusion-region error ($N=2$); pooled: CraftedTrap and the 3DVI strong subset (18 clusters, 10 CraftedTrap scenes and 8 3DVI sequences; the registered strong set); 3DVI strong: the 14 images (8 sequences) on which the original model's single-view illusion error exceeds $0.05$; weak: the other 413 images (75 sequences); planarity: mean log-depth deviation from a plane fitted inside the illusion region (ground truth $0.0025$); RealTrap: whole-image error ($N=2$). CraftedTrap for seeds 3 and 4: \cref{tab:supp-jf5-levels}.}
\label{tab:supp-dt-real}
\end{table}

\begin{table*}[!tp]
\centering
\scriptsize
\setlength{\tabcolsep}{4.5pt}
\begin{tabular}{@{}lcccccccc@{}}
\toprule
 & \multicolumn{3}{c}{ETH3D} & \multicolumn{2}{c}{TUM RGB-D} & \multicolumn{3}{c}{Field of view} \\
\cmidrule(lr){2-4}\cmidrule(lr){5-6}\cmidrule(lr){7-9}
Arm & MALE $N=8$ & MALE $N=1$ & AUC@30 & MALE & AUC@30 & focal ETH3D & focal TUM & slope \\
\midrule
\multicolumn{9}{@{}l}{\emph{Second round (with field-of-view augmentation)}} \\
original & 0.0230 & 0.0430 & 0.898 & 0.0465 & 0.862 & 1.005 & 1.014 & 0.94 \\
F-R & 0.0298 & 0.0537 & 0.738 & 0.0489 & 0.868 & 1.211 & 1.023 & 0.64 \\
F-PC s1 & 0.0312 & 0.0528 & 0.710 & 0.0490 & 0.873 & 1.218 & 1.023 & 0.63 \\
F-PC s2 & 0.0285 & 0.0506 & 0.721 & 0.0471 & 0.867 & 1.245 & 1.023 & 0.57 \\
F-PX s1 & 0.0362 & 0.0593 & 0.714 & 0.0503 & 0.874 & 1.238 & 1.025 & 0.59 \\
F-PX s2 & 0.0367 & 0.0570 & 0.711 & 0.0483 & 0.870 & 1.241 & 1.022 & 0.55 \\
F-PX-smooth & 0.0385 & 0.0617 & 0.734 & 0.0534 & 0.871 & 1.255 & 1.019 & 0.56 \\
\midrule
\multicolumn{9}{@{}l}{\emph{First round (same evaluation code)}} \\
F-R & 0.0322 & 0.0522 & 0.698 & 0.0514 & 0.865 & 1.297 & 1.018$^\ast$ & 0.48 \\
F-PC s1 & 0.0335 & 0.0529 & 0.681 & 0.0456 & 0.869 & 1.305 & 1.019$^\ast$ & -- \\
F-PC s2 & 0.0333 & 0.0495 & 0.654 & 0.0465 & 0.866 & -- & -- & -- \\
F-PH & 0.0748 & 0.0540 & 0.662 & 0.0472 & 0.870 & 1.304 & 1.013$^\ast$ & -- \\
F-PX s1 & 0.0374 & 0.0558 & 0.647 & 0.0520 & 0.866 & 1.375 & 1.014$^\ast$ & 0.35 \\
F-PX s2 & 0.0353 & 0.0530 & 0.663 & 0.0514 & 0.870 & -- & -- & -- \\
\bottomrule
\end{tabular}
\caption{\textbf{Accuracy on consistent real data and field of view.} ETH3D: 454 reference images in 13 scenes, $N=8$ (reference and seven neighbours), MALE after scale alignment, pose AUC@30 over 28 view pairs; TUM RGB-D: 120 eight-frame windows from six static sequences. Focal: median predicted over true focal length of view 0 on 65 ETH3D sets (five per scene) and on the TUM windows ($^\ast$30 windows in round 1). First-round ETH3D $N=1$, TUM and focal values come from that round's own analysis (TUM with a different depth mask); its ETH3D $N=8$ values were recomputed with the second round's mask. Slope (post hoc): slope of predicted on true field of view over centre crops of the 65 ETH3D sets.}
\label{tab:supp-dt-acc}
\end{table*}

\begin{table*}[!tp]
\centering
\scriptsize
\setlength{\tabcolsep}{4.5pt}
\begin{tabular}{@{}lcccccc@{}}
\toprule
 & & \multicolumn{3}{c}{Random-dot exam, $Q$ ($N=8$)} & \multicolumn{2}{c}{ETH3D ($N=8$)} \\
\cmidrule(lr){3-5}\cmidrule(lr){6-7}
Textures & trained & dots [95\% CI] & natural & corr., dots & MALE & AUC@30 \\
\midrule
original & -- & 0.03 [$-$0.03, 0.08] & 0.71 & 0.05 & 0.0231 & 0.897 \\
random dots & all & 0.877 [0.861, 0.890] & 0.946 & 0.77 & 0.0306 & 0.797 \\
natural (control) & all & 0.308 [0.256, 0.360] & 0.942 & 0.11 & 0.0271 & 0.818 \\
random dots & depth head & 0.170 [0.046, 0.275] & 0.745 & $-$0.27 & 0.0278 & 0.898 \\
natural (control) & depth head & $-$0.001 [$-$0.045, 0.040] & 0.775 & 0.09 & 0.0282 & 0.898 \\
random dots & head${+}$4 blocks & 0.167 [0.021, 0.287] & 0.717 & $-$0.35 & 0.0217 & 0.833 \\
\bottomrule
\end{tabular}
\caption{\textbf{Earlier random-dot fine-tuning} (seed 1; full fine-tuning seed 2: $0.871$ and $0.297$). $Q=1-\sum e/\sum e_\text{flat}$: scale-aligned depth error relative to that of a flat prediction on a held-out random-dot exam (72 scenes; 4$\times$2 parallel rig, baseline-to-depth $0.15$); dots: 5-px random dots; natural: photographic textures; corr.: random dots on corrugations, a geometry family absent from training (12 scenes). Registered gates: dots $\ge0.6$ for the random-dot model and $<0.3$ for its control (full); $\ge0.6$, with $<0.3$ a stop line (head only).}
\label{tab:supp-dt-rds}
\end{table*}

\paragraph{Random dots.}
On the random-dot versions of the exam worlds (\cref{tab:supp-dt-other}) decorrelation changes the parallax weight inconsistently (F-PX-smooth on bumps $-0.93$ [$-1.49$, $-0.35$]). The audit's paired contrasts F-PX $-$ F-PC on these worlds are $-0.29$ [$-0.64$, 0.06] and $+0.58$ [0.32, 0.79] in round 2, $-0.52$ [$-0.87$, $-0.17$] for smoothed donors, and $+0.88$ and $+0.40$ in round 1. The decorrelated models learn to discount the picture instead of seeing better in stereo.

\emph{Earlier fine-tuning on random dots (registered; outside the main text).} Before the matched intervention, two studies fine-tuned VGGT on procedural scenes (slanted planes, Gaussian height fields and 1--7 primitive objects; 8 views; no sinusoidal surface, so corrugations stay held out) textured with semantics-free patterns (random dots, one-octave band-pass noise, image-space and attached $1/f$ noise) or, as an equal-budget control, with natural photographic textures, using the model, loss, optimiser and anchor of \cref{tab:supp-recipe-model} with anchor weight 1 and 15,000 steps (\cref{tab:supp-dt-rds}). Full fine-tuning taught random-dot stereo on every held-out synthetic stimulus but made ETH3D worse, also against the control; its registered decision failed on all three criteria (the control reached $0.308$ against a bound of $0.3$; ETH3D depth $+0.0075$ beyond the $0.0032$ noise floor; all four real-benchmark contrasts reversed). On the exam (\cref{tab:main}) the random-dot model reached a held-out parallax weight of $0.89$ (control $0.35$) but exaggerated relief on random-dot posters ($w_p$ $3.50$). Retraining only the depth head on frozen tokens recovered the order of random-dot depth (log-depth correlation $0.25\to0.77$) but not calibrated depth, also with the last four aggregator blocks trainable; its three registered criteria failed as well (ETH3D depth $+0.00478$ beyond a margin of $0.00069$; held-out corrugations $-0.319$ and $-0.355$ instead of $\ge+0.2$).

\subsection{Fine-tuning: four seeds and shifted tests}
\label{sec:supp-jf4}
\emph{Design (registered).} Seeds 3 and 4 of F-PC and F-PX were trained with the second round's recipe unchanged (\cref{sec:supp-recipe}; field-of-view augmentation, 10,000 steps). The plan of every step is a deterministic function of seed and step: at all 1,000 logged steps per run the paired arms saw the same photographs, views, field-of-view draws, B windows and anchor windows, and their first-step losses on the shared streams agree bit for bit. All eight runs and the original model were evaluated with one code path, which reproduced the earlier exam readouts of the original model and the second round's runs within $0.0003$. Before any model output, the 32 held-out photographs of the exam (17 scans, 6 scenes; $\Phi=10^\circ$, $N=8$) were rendered in three further conditions.
\emph{Lit paint}: the exam's surfaces, cameras and ray caster, with the paint multiplied by $0.35+0.65\max(0,\mathbf{n}\cdot\mathbf{l})$, $\mathbf{n}$ the true surface's normal and one light per photograph $30$--$60^\circ$ from the view axis (the reference view is lit as well).
\emph{25\% coverage}: the photograph on its own depth except a centred rectangle covering a quarter of the frame, where the exam's surface is kept, blended in log depth over $38.4$\,px and rendered with the mesh renderer of the training worlds; $w_p$ is measured in the pure core ($17\%$ of the frame).
\emph{Cylinders}: three parallel half-cylinders on a back plane (radius $0.5$--$0.8$ at $Z_0=4$), a surface family used in neither training nor the exam, selected, rendered and evaluated like the exam's families with unlit paint.
A plane sweep with the true cameras recovers the surface in all three (median $w_p$ $0.93$, $0.97$ and $0.94$; exam $0.93$). The readout is the held-out $w_p$ of the exam (the mean over the surface families, one family for cylinders); $d_s$ is F-PX$_s$ minus F-PC$_s$ for seed $s$, and $D$ the mean of $d_s$ over the four seeds, with a 95\% interval from a hierarchical bootstrap that resamples seeds and, crossed with them, scans ($10{,}000$ replicates).

\emph{Decision rule.} The study's hypothesis counts as confirmed if F1 and F2 hold. F1, cross-seed replication: on the exam $D>0.2$, CI$_\text{lo}>0$ and all four $d_s>0$. F2, shifted tests: $D>0.1$ with CI$_\text{lo}>0$ in at least two of the three conditions.

\begin{table}[!htbp]
\centering
\footnotesize
\setlength{\tabcolsep}{5pt}
\begin{tabular}{@{}lcccc@{}}
\toprule
 & exam & lit paint & 25\% cov. & cylinders \\
\midrule
original & 0.090 & 0.056 & 0.192 & 0.034 \\
F-PC s1 & 0.178 & 0.182 & 0.430 & 0.048 \\
F-PC s2 & 0.164 & 0.148 & 0.349 & $-$0.001 \\
F-PC s3 & 0.206 & 0.214 & 0.451 & 0.088 \\
F-PC s4 & 0.195 & 0.201 & 0.438 & 0.137 \\
F-PX s1 & 0.671 & 0.689 & 1.488 & 0.339 \\
F-PX s2 & 1.047 & 1.006 & 1.516 & 1.083 \\
F-PX s3 & 0.695 & 0.781 & 1.499 & 0.864 \\
F-PX s4 & 0.752 & 0.755 & 1.506 & 0.946 \\
\midrule
$D$ & \textbf{0.61} & \textbf{0.62} & \textbf{1.09} & \textbf{0.74} \\
\quad 95\% interval & [0.34, 0.92] & [0.28, 0.99] & [0.82, 1.28] & [$-$0.03, 1.33] \\
\quad registered criterion & \cmark & \cmark & \cmark & \xmark \\
\quad $t_3$ interval & [0.31, 0.90] & [0.37, 0.88] & [1.00, 1.17] & [0.22, 1.26] \\
seeds with $d_s>0$ & 4/4 & 4/4 & 4/4 & 4/4 \\
seed SD of $d_s$ & 0.19 & 0.16 & 0.06 & 0.33 \\
JPEG shift of $D$ & $-$0.045 & $-$0.056 & $-$0.055 & $-$0.009 \\
$\Delta w_m$ & $-$0.395 & $-$0.445 & $-$0.529 & $-$0.471 \\
relief-normalised $D$ & 0.30 & 0.31 & 0.52 & 0.42 \\
plane sweep $w_p$ & 0.93 & 0.93 & 0.97 & 0.94 \\
\bottomrule
\end{tabular}
\caption{\textbf{Four seeds and shifted tests} (32 held-out DIODE photographs from 17 scans; for 25\% coverage (cov.)\ the 30 photographs from 16 scans with enough core pixels; $\Phi=10^\circ$, $N=8$). Upper block: held-out parallax weight of every model (s1, s2: second round; s3, s4: new). $D$: mean over the seeds of F-PX $-$ F-PC with a 95\% interval from a hierarchical bootstrap over seeds and scans; registered criterion: $D>0.2$ and every $d_s>0$ on the exam (F1), $D>0.1$ on the shifted tests (F2, two of three), each with the interval above zero. $t_3$: interval over the four seed-level differences (descriptive). $\Delta w_m$: the same difference for the picture weight. JPEG: JPEG q95 re-encoding. Relief-normalised: each model's readout divided by its relief gain on consistent worlds. Plane sweep: true cameras, median over worlds.}
\label{tab:seeds-shift}
\end{table}

\begin{table}[!htbp]
\centering
\footnotesize
\setlength{\tabcolsep}{5pt}
\begin{tabular}{@{}lccccc@{}}
\toprule
 & exam & consistent & held-out & \multicolumn{2}{c}{ETH3D ($N=8$)} \\
\cmidrule(lr){5-6}
Model & $w_m$ & relief gain & HI (\textdegree) & AUC@30 & MALE \\
\midrule
original & 0.65 & 0.91 & 56.2 & 0.897 & 0.0231 \\
F-PC s1 & 0.60 & 1.07 & 32.9 & 0.711 & 0.0312 \\
F-PC s2 & 0.62 & 1.09 & 30.0 & 0.721 & 0.0285 \\
F-PC s3 & 0.61 & 1.10 & 33.9 & 0.722 & 0.0291 \\
F-PC s4 & 0.60 & 1.08 & 33.1 & 0.733 & 0.0291 \\
F-PX s1 & 0.19 & 1.62 & 31.6 & 0.714 & 0.0362 \\
F-PX s2 & 0.14 & 1.69 & 22.9 & 0.711 & 0.0366 \\
F-PX s3 & 0.26 & 1.67 & 26.6 & 0.730 & 0.0351 \\
F-PX s4 & 0.25 & 1.67 & 29.0 & 0.726 & 0.0359 \\
\bottomrule
\end{tabular}
\caption{\textbf{Four seeds: per-model descriptives.} Exam $w_m$: picture weight of \cref{eq:wp}; consistent relief gain: slope of the predicted on the true log depth on the exam photographs painted on their own depth (1 = correct relief); held-out HI: hijack index on the held-out camera set (13 scan clusters); ETH3D: 454 eight-view sets in 13 scenes. All nine models in this study's evaluation (ETH3D depth on the mask shared by the nine), so values can differ from \cref{tab:supp-dt-acc,tab:supp-dt-hijack} in the last digit.}
\label{tab:seeds-models}
\end{table}

\emph{Results.} The rule held (\cref{tab:seeds-shift}). F1: every seed's difference on the exam is positive ($d_s=0.49$, $0.88$, $0.49$ and $0.56$), each with a scan-cluster interval above zero (scene clusters for $D$: $[0.28, 1.21]$). The seed standard deviation of the readout is $0.17$ for F-PX and $0.02$ for F-PC; the second round's seed floor for F-PX ($0.376$, \cref{sec:supp-diets}) was the difference between seeds 1 and 2, and the new seeds give $0.70$ and $0.75$ against $0.67$ for seed 1. F2: lit paint and 25\% coverage pass; cylinders fail the registered interval (seed 1 alone $0.29$ [$-$0.62, 1.12], smallest leave-one-scan-out lower bound $-0.18$) although every seed is positive. On cylinders F-PX gives extreme weights ($|w_p|>2$) in 4 to 10 of the 32 photographs (F-PC in 0 or 1, the original model in none), mostly where the cylinders' log-depth spread is small (Spearman correlation of the seed-averaged difference's magnitude with that spread $-0.56$; post hoc). The registered median over photographs is $1.23$ [0.79, 1.62], and the seed-averaged difference is positive in 27 of the 32 photographs (post hoc). JPEG q95 re-encoding shifts $D$ by $-0.06$ to $-0.01$, and with one view every model gives $-0.03$ to $-0.02$ on the exam.

Under 25\% coverage every fine-tuned model uses more parallax than on the full-frame exam (post hoc; F-PC $+0.17$ to $+0.24$, F-PX $+0.38$ to $+0.75$; the original model $+0.09$ [$-$0.03, 0.18]), and F-PX overshoots the true relief ($w_p\approx1.5$).

\emph{About half of the difference is relief exaggeration.} F-PX exaggerates relief on consistent worlds (\cref{tab:seeds-models}); dividing each model's readout by its gain halves $D$ on the exam to $0.30$ [0.15, 0.49] ($[0.14, 0.50]$ with the gain re-estimated in each resample; audit); the re-weighted difference also holds on lit paint and coverage, whereas its interval for cylinders includes zero (\cref{tab:seeds-shift}). The picture weight falls in every condition ($\Delta w_m=-0.395$ [$-$0.499, $-$0.309] on the exam, $-0.45$ to $-0.53$ on the shifted tests), and the parallax's share of the two weights, $\sum w_p/(\sum w_p+\sum w_m)$, is $0.72$--$0.88$ for F-PX against $0.21$--$0.25$ for F-PC (difference $0.55$ [0.43, 0.66]; audit).

\emph{Hijack index and costs (descriptive).} On the held-out camera set decorrelation lowers the hijack index beyond F-PC's by $-4.95^\circ$ [$-$9.61, $-$0.75] averaged over the four seeds ($t_3$ interval [$-$9.39, $-$0.51]; seed 1 alone $-1.3^\circ$, not significant; seeds 2--4 $-7.0^\circ$, $-7.3^\circ$ and $-4.2^\circ$). This contrast was not registered in this study, and its registered test in the second round, on seed 1, failed (\cref{sec:supp-diets}). Decorrelation leaves ETH3D pose accuracy unchanged ($-0.001$ [$-$0.012, 0.010] in AUC@30; all fine-tuned runs lose it, \cref{tab:seeds-models}) and raises ETH3D depth error by $0.0065$ [0.0035, 0.0103] ($+22\%$; every seed's interval above zero).

\emph{Internal audit.} An internal audit (\cref{sec:supp-registration}) recomputed F1 and F2 with separately written code (point estimates within $0.0005$; cylinders $0.74$ [$-$0.04, 1.34]), re-ran a random quarter of the photographs on another GPU type (the subset's $D$ changed by at most $0.003$), re-rendered 28 worlds bit for bit, verified that the new runs followed the registered recipe and plan at every logged step, and found no exam photograph in any training stream. Its qualifications, which we adopt:
(i) The seeds vary only the training randomness (step order, view subsets, field-of-view and colour draws, B and anchor windows). All four use the same 3,697 training worlds, donor pairing and cameras and start from the same weights, so they are not independent data sets; between seeds the effect varies 1.8-fold.
(ii) All three conditions keep projective painting from the reference view. The 25\% coverage condition is rendered by the training renderer, and over the whole frame its uncovered, stretched and non-covisible areas lie within the range of the training worlds: it is a partial conflict in a consistent scene rather than a renderer shift. No condition used another way of generating the texture, so the objection that the models learn to detect the painting generator is narrowed but not excluded.
(iii) The four conditions share the same 32 photographs (17 scans, 6 scenes), so passing two of three shifted tests is not two independent replications; the exam itself was used in earlier rounds to develop the recipe.
(iv) Lit paint shows insensitivity to added shading: its shading is strong (log-luminance standard deviation $0.28$, against $0.35$ for the photographs themselves), yet no model's weight changes much.
(v) Cylinders, the only new surface family, failed the registered interval; their positive median was not the decision statistic.
(vi) The study used one architecture (VGGT).

\subsection{Fine-tuning: transfer to real pictures}
\label{sec:supp-jf5}
\begin{table*}[!tp]
\centering
\scriptsize
\setlength{\tabcolsep}{4.5pt}
\begin{tabular}{@{}lccccccc@{}}
\toprule
 & & & \multicolumn{4}{c}{seed} & \\
\cmidrule(lr){4-7}
Contrast & mean & 95\% interval & s1 & s2 & s3 & s4 & \\
\midrule
T1: CraftedTrap $S$ & 0.20 & [0.10, 0.32] & 0.22 & 0.23 & 0.23 & 0.14 & \cmark \\
\quad five physical set-ups as clusters & 0.20 & [0.06, 0.37] & & & & & \\
T2: rotation ratio & 0.13 & [$-$0.39, 1.02] & $-$0.50 & 0.52 & $-$0.11 & 0.60 & \xmark \\
\quad median over works & $-$0.01 & [$-$0.15, 0.16] & & & & & \\
T3: ln baseline ratio & 0.03 & [$-$0.26, 0.35] & $-$0.31 & 0.02 & 0.24 & 0.17 & \xmark \\
T4: picture-specific shrinkage & 0.02 & [$-$0.12, 0.15] & $-$0.08 & $-$0.02 & 0.15 & 0.02 & \xmark \\
\midrule
Fake domes: rotation ratio (post hoc) & $-$0.01 & [$-$0.16, 0.10] & $-$0.14 & 0.05 & 0.03 & 0.00 & \\
Fake domes: $I_\text{pic}$ ($\times10^{3}$; post hoc) & $-$6.0 & [$-$13.9, $-$0.2] & $-$5.0 & $-$6.9 & $-$8.8 & $-$3.3 & \\
\bottomrule
\end{tabular}
\caption{\textbf{Transfer to real pictures: tests} (F-PC and F-PX, four seeds paired by index; hierarchical bootstrap over seeds and scenes or works, $B=10{,}000$). T1: $S$(F-PC) $-$ $S$(F-PX), CraftedTrap illusion error with two views, 10 scene clusters. T2, T3: F-PX $-$ F-PC on the 12 painted fake domes minus that on the 12 open-sky ceilings (raw photographs, 5--8 views per work); rotation ratio: per work the median over view pairs of the predicted over COLMAP's optical-axis angle; baseline ratio: predicted over true baseline-to-depth ratio. T4: $|\bar H|$ of F-PC minus that of F-PX, with $\bar H$ the rotation ratio on the re-rendered painting minus that on its phase-randomised copy, averaged over the fake domes. Last two rows: F-PX $-$ F-PC on the fake domes alone; $I_\text{pic}$: picture-specific relief (\cref{sec:supp-ceilings}). Indented: registered robust variants. \cmark/\xmark: registered criterion met or not (T1 and T2 decide; T3 and T4 were registered outside the rule).}
\label{tab:supp-jf5}
\end{table*}

\emph{Design (registered; evaluation only).} The original model and all eight second-round runs of the intervention (F-PC and F-PX, seeds 1--4, paired by index; seeds 3 and 4 from \cref{sec:supp-jf4}) were evaluated with one code path (official VGGT loader, bf16, 10,000-step snapshots); F-R and F-PX-smooth (one seed each) were evaluated as descriptive references. The registration preceded every job of the study, when no fine-tuned model had been run on the ceilings and no output of seeds 3 and 4 on CraftedTrap existed; it drew on saved values of the earlier rounds and on ground-truth geometry of the ceilings only.
\emph{Real posters}: the 10 CraftedTrap scenes of MonoTrap~\citep{bartolomei2025stereoanywhere} (recorded in five physical set-ups), scored by the illusion error $S$ of \cref{sec:supp-realillusions} with two views (and, descriptively, with one) on the pixel set of the earlier rounds.
\emph{Real painted ceilings}: the 28 works of the real-camera study (\cref{sec:supp-realcam}; 12 fake domes from 12 buildings, 12 open-sky ceilings from 11 buildings, 4 others descriptive), each with its frozen set of 5--8 views (view 0 the reference), as raw photographs (REAL), with the painting re-rendered onto the fitted surface (REALr) and as its phase-randomised copy (PR0; a second seed, PR1, and JPEG q95 re-encoding of the raw photographs serve as noise floors). The rotation ratio of a work is the median over the view pairs $(0,i)$ of the predicted over COLMAP's angle between the optical axes (the real-camera study's ratio of sums is a registered variant), the baseline ratio the median over pairs of the predicted over the true baseline-to-depth ratio, and relief and the picture-specific relief $I_\text{pic}$ (REALr minus PR0) are those of \cref{sec:supp-ceilings}.
\emph{Training-type worlds}: the conflicting and consistent worlds of \cref{tab:supp-dt-other} (descriptive).
\emph{Pipeline check} (registered; before any new output was read): the code path reproduced the saved CraftedTrap errors within $0.0001$, ceiling rotation ratios within $0.004$ and train-type hijack index within $0.015^\circ$.

\emph{Decision rule.} The study's hypothesis counts as confirmed if T1 and T2 hold (contrasts defined in \cref{tab:supp-jf5}; hierarchical bootstrap over the four seeds crossed with scenes or works, $10{,}000$ replicates, works resampled within class): T1, $D>0.05$ with CI$_\text{lo}>0$ and at least three of four seed-level differences positive (10 scene clusters); T2, the rotation-ratio contrast on the raw photographs $>0$ with CI$_\text{lo}>0$ and at least three of the four seeds positive. T3 and T4 were registered outside the rule (CI$_\text{lo}>0$). The registration also fixed robust variants, noise floors (seed, JPEG q95, GPU type, PR seed), BH families and four alternative outcomes; the one observed, transfer to real posters but not to the cameras on real painted domes, with both diets shrinking those cameras alike, was among them.

\begin{table}[!htbp]
\centering
\footnotesize
\setlength{\tabcolsep}{4pt}
\begin{tabular}{@{}lccccccc@{}}
\toprule
 & \multicolumn{2}{c}{CraftedTrap $S$} & train-type & \multicolumn{2}{c}{rotation ratio} & \multicolumn{2}{c}{fake domes} \\
\cmidrule(lr){2-3}\cmidrule(lr){5-6}\cmidrule(lr){7-8}
Model & 2 views & 1 view & HI (\textdegree) & fake domes & sky & $H$ & $I_\text{pic}$ \\
\midrule
original & 0.397 & 0.406 & 50.81 & 0.551 & 1.067 & $-$0.299 & 0.0180 \\
F-PC s1 & 0.346 & 0.425 & 30.51 & 0.882 & 1.511 & $-$0.202 & 0.0132 \\
F-PC s2 & 0.372 & 0.417 & 28.09 & 0.749 & 1.532 & $-$0.192 & 0.0134 \\
F-PC s3 & 0.333 & 0.407 & 32.86 & 0.738 & 0.930 & $-$0.301 & 0.0176 \\
F-PC s4 & 0.311 & 0.386 & 30.69 & 0.810 & 1.540 & $-$0.230 & 0.0151 \\
F-PX s1 & 0.125 & 0.377 & 0.25 & 0.745 & 1.872 & $-$0.285 & 0.0082 \\
F-PX s2 & 0.146 & 0.379 & $-$1.27 & 0.798 & 1.058 & $-$0.216 & 0.0066 \\
F-PX s3 & 0.108 & 0.353 & $-$0.03 & 0.769 & 1.072 & $-$0.149 & 0.0089 \\
F-PX s4 & 0.174 & 0.367 & 0.34 & 0.814 & 0.945 & $-$0.210 & 0.0118 \\
F-R & 0.392 & 0.411 & 35.41 & 0.733 & 0.978 & $-$0.194 & 0.0181 \\
F-PX-smooth & 0.082 & 0.340 & 3.08 & 0.751 & 0.945 & $-$0.167 & 0.0066 \\
\bottomrule
\end{tabular}
\caption{\textbf{Transfer to real pictures: per-model values} (one code path for all eleven models; s1, s2: second round; s3, s4: \cref{sec:supp-jf4}; F-R and F-PX-smooth: one seed). CraftedTrap $S$: illusion error over the 10 scenes with two views and with one. Train-type HI: hijack index, the translation error on the conflicting minus that on the consistent training-type worlds of \cref{tab:supp-dt-other} ($\Phi=10^\circ$, $N=8$). Rotation ratio: raw photographs, mean over the 12 fake domes or the 12 sky ceilings. $H$: rotation ratio on the re-rendered painting minus that on its phase-randomised copy; $I_\text{pic}$: the same difference of relief; both averaged over the fake domes. Re-evaluated values can differ in the last digit from \cref{tab:supp-dt-real,tab:supp-dt-other}.}
\label{tab:supp-jf5-levels}
\end{table}

\emph{Results.} The rule did not hold: T1 passed and T2 failed (\cref{tab:supp-jf5}). T1 ($t_3$ interval [0.13, 0.27]): every seed's difference has a scene-cluster interval above zero (the lowest [0.07, 0.21], seed 4). With the five physical set-ups as clusters instead of the ten registered scene clusters (a registered variant), the interval widens to [0.06, 0.37]; the smallest leave-one-scene-out lower bound is $0.078$, the seed-averaged reduction is positive in all ten scenes ($0.004$--$0.423$), and the median and the 20\%-trimmed mean over scenes are $0.14$ [0.03, 0.41] and $0.19$ [0.06, 0.36]. With one view the two diets barely differ (\cref{tab:supp-jf5-levels}): F-PX's gain comes with the second view.
T2 is positive in two of the four seeds ($t_3$ interval [$-$0.71, 0.96]). Those of its registered variants that one outlying ceiling (below) does not dominate are centred on zero: the median over works $-0.01$ [$-$0.15, 0.16], the real-camera study's ratio of sums $-0.02$ [$-$0.37, 0.36] and the re-rendered painting instead of the raw photographs $-0.02$ [$-$0.21, 0.15]. The seed variance (standard deviation $0.53$) comes from one sky ceiling, the Jordan Staircase of the Hermitage (post hoc): on its raw photographs four of the eight runs give rotation ratios of $7.4$--$12.0$ (original model $0.83$; COLMAP's optical-axis angles there are $4$--$39^\circ$). Without this work the seed-level contrasts are $-0.11$, $0.06$, $-0.02$ and $0.06$, and without all seven works on which some fine-tuned run's ratio exceeds $1.5$ or falls below $0.5$ the contrast is $-0.05$ [$-$0.19, 0.07] (both post hoc).
T3 and T4 failed as well (\cref{tab:supp-jf5}). BH ($q=0.05$) rejects all five tests of the T1 family ($q=0.0002$), none of the five of the T2 family ($q\ge0.25$) and neither secondary test ($q=0.43$).

\emph{Cameras and depth on the fake domes (descriptive and post hoc).} Every fine-tuned run shrinks the cameras on the raw fake-dome photographs less than the original model (\cref{tab:supp-jf5-levels}), by $+0.24$ [0.08, 0.41] for F-PC and $+0.23$ [0.09, 0.38] for F-PX (post hoc). Between the diets the fake domes alone show no difference (raw photographs: \cref{tab:supp-jf5}; re-rendered painting $+0.01$ [$-$0.11, 0.11], post hoc), and the re-rendered painting still shrinks every run's cameras relative to its phase-randomised copy ($H<0$ throughout). The depth, by contrast, discounts the domes: F-PX reconstructs less picture-specific relief than F-PC in all four seeds. The registered descriptive difference in differences against the sky ceilings is $-0.0075$ [$-$0.0161, $-$0.0012]. On the fake domes alone F-PX has $40\%$ [1, 68]\% less (post hoc: $-0.0060$ [$-$0.0139, $-$0.0002]; with the raw photographs, REAL minus PR0, $-0.0064$ [$-$0.0140, $-$0.0001]), whereas on the phase-randomised copies it has more relief than F-PC ($0.0057$--$0.0077$ against $0.0046$--$0.0055$). The reduction is therefore specific to the picture instead of a general flattening. Its noise floors (post hoc) are a tenth of it or less (JPEG q95 $+0.0004$, GPU type $+0.0002$, PR seed $+0.0006$), but with JPEG q95 or the second PR seed the intervals reach zero ($-0.0059$ [$-$0.0134, 0.0003] and $-0.0054$ [$-$0.0137, 0.0006]; post hoc), so the reduction is a post hoc direction. As on the held-out camera set (\cref{sec:supp-jf4}), the cameras on real fake domes improve with fine-tuning itself but not detectably with decorrelation, whereas the depth responds to decorrelation.

\emph{Noise floors (registered).} The seed standard deviations of the seed-level statistics are $0.044$ (T1), $0.525$ (T2), $0.247$ (T3) and $0.100$ (T4). JPEG q95 changes $D$ of T1 by $-0.002$ [$-$0.008, 0.005] and the T2 contrast by $+0.035$ [$-$0.008, 0.118]; another GPU type changes them by $-0.0005$ [$-$0.0012, 0.0003] and $-0.001$ [$-$0.008, 0.003] (T3 $-0.0004$, T4 $-0.0015$); the second PR seed changes single works' rotation ratios by $0.03$--$0.06$ on average.

\emph{Training-type hijack index (descriptive).} On the training-type worlds F-PX's hijack index vanishes in every seed (\cref{tab:supp-jf5-levels}); seeds 3 and 4 agree with the four-seed study's own rows within $0.1^\circ$. With the CraftedTrap errors these values give the four-seed ranges of \cref{tab:diets}.

\emph{Limits.} T1 replicates the second round's CraftedTrap result across seeds on the same ten scenes from five physical set-ups, a set itself chosen post hoc (\cref{sec:wild}), and not on new scenes, and the four seeds share the training worlds (\cref{sec:supp-jf4}). T2's failure shows no detectable transfer to the cameras, not the absence of any: every estimate that the outlying ceiling does not drive is centred on zero, and the median variant, the re-rendered painting and the fake domes alone (post hoc) bound a decorrelation-specific gain by $0.16$, $0.15$ and $0.10$, below the gain from fine-tuning itself. The relief reduction is post hoc; a claim would need a registered test on new fake domes. No audit was run.

\section{Comparison with human data}
\label{sec:app-human}
This appendix compares the models with human observers on a classic cue conflict between texture and disparity in the perception of slant~\citep{knill2003texture}.

\subsection{Slant cue conflict with human data}
\label{sec:supp-slant}
We matched the viewing geometry and the texture of \citet{knill2003texture}: a plane through the fixation point at $60$\,cm slanted about the horizontal axis, a $15^\circ$ field (theirs a circular aperture, ours the vertical extent of the image), their shrunk-Voronoi texture ($0.25$ texels/cm$^2$, periodic) and their base slants of $0$, $30$, $50$ and $70^\circ$.
The conflicts follow our own design: they are built from the cyclopean point (texture rendered on the plane at $S_t$ and projected onto the true plane at $S_d$), with $S_t, S_d \in S_0 + \{-10, 0, +10\}^\circ$.
Knill and Saunders instead set one cue to the test slant and the other to $\pm D$ or $\pm 2D$, with $D$ chosen per observer.
Sixteen texture samples are the clusters. The readout fits a plane (Huber) to view-0 depth back-projected with the true intrinsics (own intrinsics give the same conclusions) and regresses the estimated slant on $S_t$ and $S_d$; NW $= w_d/(w_t+w_d)$; human values are the means of the seven observers (\citealp{knill2003texture}, Fig.~10; individual ranges from their Fig.~8; \cref{tab:supp-slant}).

\begin{table}[!htbp]\centering\footnotesize\setlength{\tabcolsep}{5pt}%
\begin{tabular}{@{}lccccc@{}}\toprule
NW at slant & 0\textdegree & 30\textdegree & 50\textdegree & 70\textdegree & mean [95\% CI] \\ \midrule
Humans (mean) & 0.89 & 0.67 & 0.53 & 0.31 & 0.60 \\
Humans (range of 7) & 0.62--0.98 & 0.18--0.96 & 0.00--1.00 & 0.00--0.54 & \\
Plane sweep, GT cameras & 1.00 & 1.00 & 1.00 & 1.00 & 1.00 \\ \midrule
\multicolumn{6}{@{}l}{\emph{Binocular, $6.4$\,cm (registered)}} \\
$\pi^3$ & 0.59 & 0.62 & 0.39 & $-$0.11 & 0.38 [0.33, 0.42] \\
MapAnything & 0.04 & 0.09 & 0.06 & $-$0.00 & 0.05 [0.03, 0.06] \\
VGGT & 0.43 & 0.73 & $-$0.03 & 0.04 & 0.29 [0.14, 0.72] \\
Pi3X & 0.79 & 0.52 & 0.14 & $-$0.27 & 0.30 [0.26, 0.33] \\
CUT3R & 0.35 & 0.40 & 0.26 & $-$0.25 & 0.19 [0.17, 0.21] \\
DA3-L & 0.15 & 0.17 & 0.01 & $-$0.00 & 0.08 [0.04, 0.14] \\
MASt3R (pairwise) & 0.76 & 0.22 & $-$0.16 & 0.05 & 0.22 [0.19, 0.26] \\ \midrule
\multicolumn{6}{@{}l}{\emph{Eight views, $\Phi=10^\circ$}} \\
$\pi^3$ & 0.65 & 0.59 & 0.46 & 0.09 & 0.45 [0.41, 0.50] \\
MapAnything & 0.06 & 0.08 & $-$0.07 & 0.00 & 0.02 [$-$0.01, 0.03] \\
MASt3R sparse GA$^\ast$ & 0.85 & 0.62 & 0.49 & 0.34 & 0.58 [0.53, 0.66] \\ \bottomrule
\end{tabular}
\caption{\textbf{Slant cue conflict with human data.} NW $= w_d/(w_t+w_d)$ at each base slant; humans: mean and range of the seven observers of \citet{knill2003texture}. $^\ast$Three textures, post hoc.}
\label{tab:supp-slant}
\end{table}

From one eye, the slope of estimated slant on texture slant is $1.01$ [0.79, 1.19] (VGGT), $1.01$ [0.91, 1.10] ($\pi^3$) and $0.89$ [0.76, 1.02] (MapAnything).
VGGT's response is strongly non-linear ($17^\circ$ at $30^\circ$, $9^\circ$ at $40^\circ$, $38^\circ$ at $50^\circ$), and with two eyes its predicted baseline is $1\%$ of the truth.
The decision rule (\cref{tab:ledger-b}) passed with $\pi^3$ and MapAnything.
$\pi^3$ passes only with the $70^\circ$ slant included (mean $0.54$ without it) and lies inside the individual range at $30^\circ$ and $50^\circ$, and our $\pm10^\circ$ conflicts exceed the human ones at steep slants (Knill and Saunders used $1$--$12^\circ$, set per observer; noted by the internal audit).
With $\pm2.5^\circ$ conflicts (four textures, post hoc) $\pi^3$'s weight at $70^\circ$ is $0.24$.
Doubling or quadrupling the baseline raises $\pi^3$'s disparity weight only for frontal planes and lowers it at $30$--$70^\circ$ (post hoc).
MapAnything's camera head recovers about a third of the true vergence although its depth barely responds to disparity, and COLMAP cameras (a reference) fail at $70^\circ$ and with two views.

\subsection{Disparity-gradient limit}\label{sec:supp-gradient}
No claim of the main text rests on this study; we report it because its tests were registered.
On the same geometry with interocular distances of $3.2$, $6.4$, $12.8$ and $25.6$\,cm, texture slants $0$--$70^\circ$ and conflicts of $\pm2.5$--$20^\circ$ (24 new textures, 9504 worlds), $\rho$ is the fraction of the conflict resolved toward disparity in each cell. The registered law that $\rho$ falls with the \emph{residual} disparity gradient $(b/D)|\tan S_d-\tan S_t|$ passed its monotonicity test ($\pi^3$: Spearman $-0.35$ [$-0.39$, $-0.28$]) but failed its prediction test: the \emph{absolute} gradient $(b/D)\tan S_d$ predicts held-out baselines at least as well, and given it the residual adds nothing (partial correlation $+0.03$ [$-0.03$, $0.10$]). Post hoc, and replicated on 12 new textures in a registered test, use of disparity follows the absolute gradient in two regimes, in all seven models: below about $0.15$--$0.4$, $\rho$ rises with baseline ($\pi^3$ at gentle slants: $0.28$, $0.58$, $0.84$, $0.93$ for the four baselines); above it disparity is ignored or inverted (replication: $-0.30$, $+0.91$, $-0.68$ for the three registered contrasts; Pi3X likewise). A plane-homography search with the true cameras resolves every cell ($\rho = 1.000$), a window-based plane sweep up to gradients of about $0.6$. With Knill and Saunders' conflicts (their Table~1: $D$ = $5.5$, $4$, $4$, $2^\circ$), $\pi^3$'s weights ($0.58$, $0.64$, $0.40$, $0.03$) equal those at $\pm10^\circ$; the test that they lie below the human mean at three of four slants failed (two of four).

\section{Reproducibility, compute and licences}
\label{sec:app-repro}

\subsection{Using the released exam}
\label{sec:app-repro-use}
The supplementary material holds the code that builds the exam and scores a model on it (\cref{sec:app-zip}).
\emph{Inputs.} The builders take DIODE photographs with their depth and validity masks, obtained from DIODE's official release, and generate the surfaces, cameras and paints of each stimulus set with fixed seeds (\cref{sec:supp-impl}).
A model is run from its official repository and weights (\cref{sec:app-versions}) through a thin wrapper that applies its official preprocessing (\cref{tab:supp-models}).
\emph{Outputs.} For every world and model the evaluation gives the weights $w_m$ and $w_p$ of \cref{eq:wp} with the fit's $R^2$, the relief gain, the translation error, the rotation ratio and, on the camera set, the hijack index.
The statistics scripts average the worlds of each photograph, compute scan-cluster intervals and apply the registered decision rules.
\emph{Cost.} A CPU smoke test builds one synthetic conflict world and checks every measure in about 15--30\,s, without data or a GPU.
Running a model needs a GPU.
The exam study, which evaluated the released models on the exam with its references and noise floors, used 11.8 GPU hours and 153 CPU hours over 34 jobs (\cref{sec:app-compute}).

\emph{Reading the weights.} A model whose depth follows the parallax has $w_p$ near 1 and $w_m$ near 0, as the plane sweep with the true cameras does ($0.97$ in \cref{tab:main}).
A model whose depth follows the picture has $w_p$ near 0 and $w_m$ near 1.
The weights are slopes in log depth and fall as the relief grows, even without a conflict (\cref{sec:supp-impl}), so we compare models on the same stimulus set and report the set with every weight.
Re-encoding all views as JPEG at quality 95 gives each model a noise floor.
Where a study reports this floor (\cref{sec:app-depth,sec:app-cameras,sec:app-partial}), a difference between two models is interpretable only where it exceeds it.
\emph{Reading the hijack index.} The hijack index is the translation error on a conflict world minus that on its matched consistent world, in degrees.
A value of 0 means that the conflict leaves the cameras as accurate as they are without it; the seven feed-forward models give $33$--$56^\circ$ on the camera set (\cref{tab:cameras}).
We report the rotation ratio next to it, because under conflict the cameras of these models rotate too little rather than in a wrong direction (\cref{sec:supp-validity,sec:supp-std}).

\subsection{Contents of the supplementary material}
\label{sec:app-zip}
The supplementary material is one ZIP file with three parts.
\begin{itemize}[leftmargin=*,itemsep=1pt,parsep=0pt,topsep=2pt]
\item \texttt{anamorphic\_cue\_conflict/}, the exam code (MIT licence): the stimulus builders of every rendered set, the model wrappers with each model's official preprocessing, the cue-weight regression, the camera measures, the plane-sweep reference, the cluster bootstrap with the Benjamini--Hochberg correction, and the registered decision rules; a CPU smoke test and a configuration check.
Its \texttt{data/attribution.csv} lists the author, licence and source page of the 419 photographs of the real-picture studies, with a script that downloads them; the photographs themselves are not included.
\item \texttt{physical\_exam/}: the 35 A4 print pages of the printed exam, the capture protocol in English with its figures, the photograph selection and print layout data, and the code of the print side (rig geometry, photograph selection, print generator, digital-twin renderer) and of the capture side (fiducial detection, bundle adjustment, measured surface, model inputs and pictured depth, digital twins, model runner, the registered analysis and the post hoc controls).
\item A README, DIODE's MIT licence notice and SHA-256 checksums of all files.
\end{itemize}
The ZIP file does not contain model weights or the fine-tuned VGGT snapshots; the rendered stimulus sets, which the builders regenerate from DIODE and which we will release with the exam; the fine-tuning code and training data of the intervention; third-party photographs, the images of 3D Visual Illusion and of the CraftedTrap scenes, and any data derived from ETH3D; the phone photographs of the printed exam and data derived from them; plotting and table scripts; and job scripts.

\subsection{Compute}
\label{sec:app-compute}
Model inference, stimulus rendering and fine-tuning ran as batch jobs on a shared GPU cluster, in one container image (PyTorch 2.7.1, CUDA 12.8, Python 3.11).
Every GPU job used one GPU except two, which used two.
The scheduler recorded 273 GPU hours and 4{,}607 CPU hours over 914 jobs, including failed and cancelled ones (\cref{tab:app-compute}).
The training-data intervention is the largest item (111.4 GPU hours), and 45.3 GPU hours belong to preliminary studies that the paper does not use.
Statistics, figures and some small runs ran on a local computer and are not counted.

\begin{table}[!htbp]
\centering\footnotesize
\caption{\textbf{Compute by group of studies}, as recorded by the job scheduler (failed and cancelled jobs included). Each audit is counted with the study it audited. The second row is one early study folder that holds the conflict-magnitude sweep, the panel studies and the conversion of the Hypersim training data, among other runs.}
\label{tab:app-compute}
\begin{tabular}{@{}llrrr@{}}
\toprule
Studies & Appendix & GPU hours & CPU hours & Jobs \\
\midrule
Exam, measurement and depth studies & \ref{sec:app-measurement}, \ref{sec:app-depth} & 47.6 & 1{,}307 & 237 \\
Conflict magnitude, panels; Hypersim preparation & \ref{sec:supp-pa}, \ref{sec:supp-jy}, \ref{sec:app-training} & 5.8 & 56 & 43 \\
Camera studies & \ref{sec:app-cameras} & 24.3 & 333 & 92 \\
Partial pictures & \ref{sec:app-partial} & 9.7 & 211 & 14 \\
Printed exam (model runs) & \ref{sec:app-physical} & 1.8 & 7 & 12 \\
Real pictures & \ref{sec:app-real} & 11.7 & 137 & 98 \\
Optimisation back-ends & \ref{sec:app-backends} & 8.4 & 83 & 29 \\
Training-data intervention (fine-tuning and tests) & \ref{sec:app-training} & 111.4 & 1{,}422 & 172 \\
Comparison with human data & \ref{sec:app-human} & 7.0 & 565 & 40 \\
Preliminary studies not used for the claims & -- & 45.3 & 486 & 177 \\
\midrule
Total & & 273.0 & 4{,}607 & 914 \\
\bottomrule
\end{tabular}
\end{table}

\subsection{Licences and attribution}
\label{sec:app-licences}
\Cref{tab:app-licences} lists the data, photographs and models we use, their licences and how we use them.
Two appendix figures are adapted from CC BY-SA photographs and keep those licences, as their captions state: \cref{fig:dome} (CC BY-SA 4.0) and \cref{fig:supp-stoettwang} (CC BY-SA 3.0).

\begin{table}[!htbp]
\centering\footnotesize
\renewcommand{\arraystretch}{1.06}
\caption{\textbf{Licences of the data, photographs and models}, and their use in this work.}
\label{tab:app-licences}
\begin{tabular}{@{}>{\raggedright\arraybackslash}p{1.55in}>{\raggedright\arraybackslash}p{1.6in}>{\raggedright\arraybackslash}p{2.9in}@{}}
\toprule
Item & Licence & Use \\
\midrule
DIODE~\citep{vasiljevic2019diode} & MIT & photographs and depth of every rendered and printed stimulus; shown in figures; the print file and the supplementary material carry its licence notice \\
Hypersim~\citep{roberts2021hypersim} & CC BY-SA 3.0 & training worlds of the intervention only; no training image is shown or released \\
ETH3D~\citep{schops2017eth3d} & CC BY-NC-SA 4.0 & depth and pose metrics only; no image or derived data is shown or released \\
TUM RGB-D~\citep{sturm2012tum} & CC BY 4.0 & metrics only \\
Middlebury 2014~\citep{scharstein2014middlebury} & none stated on the dataset page & only through the RAFT-Stereo weights trained on it \\
3D Visual Illusion~\citep{yao2025illusion}; the CraftedTrap scenes of MonoTrap~\citep{bartolomei2025stereoanywhere} & terms of their public releases & evaluation only; no image is shown or released \\
Wikimedia Commons photographs (painted walls, ceilings, fake domes; 419 photographs) & each its own: CC0, public domain, CC BY 2.0--4.0 or CC BY-SA 1.0--4.0 & evaluation; author, licence and source page of each in \texttt{attribution.csv} (supplementary material); two figures adapted (see text) \\
Human slant data~\citep{knill2003texture} & -- & values read from the published figures; no figure reproduced \\
Photographs of the printed sheets \ifnophotos\else(\cref{fig:teaser,fig:supp-phys-sheet})\fi & taken for this study; CC BY 4.0 with the paper & \ifnophotos\else shown cropped, or re-projected into the virtual reference camera as model inputs; no other processing\fi; not in the supplementary material \\
Model weights (\cref{sec:app-versions}) & each its own, several non-commercial: VGGT-1B, MapAnything, Pi3X, StreamVGGT CC BY-NC 4.0; MASt3R CC BY-NC-SA 4.0; $\pi^3$ BSD-2-Clause & evaluation; VGGT-1B also fine-tuned; no weights or fine-tuned snapshots are released \\
Our code; print files, capture protocol and documentation & MIT; CC BY 4.0 & supplementary material (\cref{sec:app-zip}) \\
\bottomrule
\end{tabular}
\end{table}

\subsection{Model versions}
\label{sec:app-versions}
\Cref{tab:app-versions} gives the weights and code of every evaluated model and reference network.
Each model ran from its official repository at the listed commit, with its official preprocessing and call (\cref{tab:supp-models}).
The fine-tuned models start from the VGGT-1B weights of the table and use the training code of the same VGGT commit (\cref{sec:supp-recipe}).

\begin{table}[!htbp]
\centering\scriptsize
\setlength{\tabcolsep}{4pt}
\renewcommand{\arraystretch}{1.05}
\caption{\textbf{Weights and code of the evaluated models and reference networks.} Weights from Hugging Face unless noted; revisions and commits abbreviated to nine hexadecimal digits (MonSter's code commit to the seven recorded); --: none or not recorded.}
\label{tab:app-versions}
\begin{tabular}{@{}>{\raggedright\arraybackslash}p{1.5in}>{\raggedright\arraybackslash}p{2.0in}l>{\raggedright\arraybackslash}p{1.95in}@{}}
\toprule
Model & Weights & Revision & Code @ commit \\
\midrule
\multicolumn{4}{@{}l}{\textcolor{cREF}{\emph{Feed-forward and pairwise models}}} \\
VGGT~\citep{wang2025vggt} & \texttt{facebook/VGGT-1B} & \texttt{860abec79} & \texttt{facebookresearch/vggt} @ \texttt{a288dd0f1} \\
VGGT-$\Omega$ 416, 512~\citep{wang2026vggtomega} & \texttt{facebook/VGGT-Omega} (416 reproduction; 512) & \texttt{1041e80fc} & official release @ \texttt{48b23c8ce} \\
StreamVGGT~\citep{zhuo2026streamvggt} & \texttt{lch01/StreamVGGT} & \texttt{f9ba55b19} & \texttt{wzzheng/StreamVGGT} @ \texttt{05682bcb0} \\
$\pi^3$~\citep{wang2025pi3} & \texttt{yyfz233/Pi3} & \texttt{ae722e703} & \texttt{yyfz/Pi3} @ \texttt{9fa3ddb3f} \\
Pi3X & \texttt{yyfz233/Pi3X} & \texttt{bb1deea4d} & \texttt{yyfz/Pi3} @ \texttt{9fa3ddb3f} \\
MapAnything~\citep{keetha2025mapanything} & \texttt{facebook/map-anything} & \texttt{a1d87e908} & \texttt{facebookresearch/\allowbreak map-anything} @ \texttt{3d10cf7a3} \\
DA3-L~\citep{lin2025da3} & \texttt{depth-anything/DA3-LARGE} & \texttt{c54c26b16} & \texttt{ByteDance-Seed/\allowbreak Depth-Anything-3} @ \texttt{3d835ec1a} \\
DA3-G & \texttt{depth-anything/DA3-GIANT} & \texttt{7cd62ae93} & as DA3-L \\
CUT3R~\citep{wang2025cut3r} & \texttt{cut3r\_512\_dpt\_4\_64.pth} from \texttt{blanchon/CUT3R} & \texttt{bdd24091f} & \texttt{CUT3R/CUT3R} @ \texttt{8bc15dc92} \\
MASt3R~\citep{leroy2024mast3r} & \texttt{naver/MASt3R\_\allowbreak ViTLarge\_\allowbreak BaseDecoder\_\allowbreak 512\_\allowbreak catmlpdpt\_\allowbreak metric} & \texttt{06e7259f3} & \texttt{naver/mast3r} @ \texttt{f5209afc3}; \texttt{naver/dust3r} @ \texttt{3cc8c88c4} \\
DUSt3R~\citep{wang2024dust3r} & \texttt{naver/DUSt3R\_\allowbreak ViTLarge\_\allowbreak BaseDecoder\_\allowbreak 512\_\allowbreak dpt} & \texttt{61c57447d} & \texttt{naver/dust3r} @ \texttt{3cc8c88c4} \\
\multicolumn{4}{@{}l}{\textcolor{cREF}{\emph{Stereo, MVS and single-view references}}} \\
RAFT-Stereo~\citep{lipson2021raft} & official SceneFlow and Middlebury checkpoints & -- & \texttt{princeton-vl/RAFT-Stereo} @ \texttt{6e93ed216} \\
FoundationStereo~\citep{wen2025foundationstereo} & official ViT-L checkpoint & -- & \texttt{NVlabs/FoundationStereo} @ \texttt{6e8806816} \\
MonSter~\citep{cheng2025monster} & \texttt{cjd24/MonSter} (mix\_all) & \texttt{e6821d996} & \texttt{Junda24/MonSter} @ \texttt{49016c9} \\
DEFOM-Stereo~\citep{jiang2025defom} & official ViT-L SceneFlow checkpoint & -- & \texttt{antigravity-tech/DEFOM-Stereo} @ \texttt{5b27591d8} \\
Stereo Anywhere~\citep{bartolomei2025stereoanywhere} & official SceneFlow checkpoint & -- & \texttt{bartn8/stereoanywhere} @ \texttt{c4aa114bb} \\
MVSAnywhere~\citep{izquierdo2025mvsanywhere} & official checkpoint & -- & \texttt{nianticlabs/mvsanywhere} @ \texttt{5bd49bba0} \\
Depth Anything V2-L~\citep{yang2024dav2} & \texttt{depth-anything/\allowbreak Depth-Anything-V2-Large} & \texttt{cbbb86a30} & -- \\
MoGe-2~\citep{wang2025moge2} & official weights & -- & -- \\
COLMAP~\citep{schoenberger2016sfm} & -- & -- & pycolmap 3.10.0 \\
\bottomrule
\end{tabular}
\end{table}


\begin{thebibliography}{93}
\providecommand{\natexlab}[1]{#1}
\providecommand{\url}[1]{\texttt{#1}}
\expandafter\ifx\csname urlstyle\endcsname\relax
  \providecommand{\doi}[1]{doi: #1}\else
  \providecommand{\doi}{doi: \begingroup \urlstyle{rm}\Url}\fi

\bibitem[Adiv(1989)]{adiv1989ambiguities}
Gilad Adiv.
\newblock Inherent ambiguities in recovering {3-D} motion and structure from a
  noisy flow field.
\newblock \emph{IEEE Transactions on Pattern Analysis and Machine
  Intelligence}, 11\penalty0 (5):\penalty0 477--489, 1989.
\newblock \doi{10.1109/34.24780}.

\bibitem[Ahmedt-Aristizabal et~al.(2027)Ahmedt-Aristizabal, Armin, Tsuchida,
  and Petersson]{ahmedt2026geocond}
David Ahmedt-Aristizabal, Mohammad~Ali Armin, Russell Tsuchida, and Lars
  Petersson.
\newblock {GeoCond}: A conditioning-aware reliability adapter for feed-forward
  {3D} reconstruction.
\newblock In \emph{Proceedings of the IEEE/CVF Winter Conference on
  Applications of Computer Vision (WACV)}, 2027.
\newblock To appear; arXiv:2609.18465.

\bibitem[Anonymous(2026)]{anonymous2026absorbs}
Anonymous.
\newblock Which output absorbs the conflict? {Gauge-aware} attribution for
  feed-forward {3D} reconstruction.
\newblock Submitted to ICLR 2027, OpenReview UvJohl2KA0, 2026.
\newblock URL \url{https://openreview.net/forum?id=UvJohl2KA0}.

\bibitem[Barron et~al.(2022)Barron, Mildenhall, Verbin, Srinivasan, and
  Hedman]{barron2022mipnerf360}
Jonathan~T. Barron, Ben Mildenhall, Dor Verbin, Pratul~P. Srinivasan, and Peter
  Hedman.
\newblock {Mip-NeRF 360}: Unbounded anti-aliased neural radiance fields.
\newblock In \emph{Proceedings of the IEEE/CVF Conference on Computer Vision
  and Pattern Recognition (CVPR)}, pp.\  5460--5469, 2022.
\newblock \doi{10.1109/CVPR52688.2022.00539}.

\bibitem[Bartolomei et~al.(2025)Bartolomei, Tosi, Poggi, and
  Mattoccia]{bartolomei2025stereoanywhere}
Luca Bartolomei, Fabio Tosi, Matteo Poggi, and Stefano Mattoccia.
\newblock {Stereo Anywhere}: Robust zero-shot deep stereo matching even where
  either stereo or mono fail.
\newblock In \emph{Proceedings of the IEEE/CVF Conference on Computer Vision
  and Pattern Recognition (CVPR)}, pp.\  1013--1027, 2025.
\newblock \doi{10.1109/CVPR52734.2025.00103}.

\bibitem[Barua et~al.(2026)Barua, Mahowald, and Rudman]{vlmcue2026b}
Josh Barua, Kyle Mahowald, and William Rudman.
\newblock Vision-language models integrate conflicting evidence like biased
  {B}ayesian observers.
\newblock \emph{arXiv preprint arXiv:2610.19407}, 2026.

\bibitem[Baruch et~al.(2021)Baruch, Chen, Dehghan, Dimry, Feigin, Fu, Gebauer,
  Joffe, Kurz, Schwartz, and Shulman]{baruch2021arkitscenes}
Gilad Baruch, Zhuoyuan Chen, Afshin Dehghan, Tal Dimry, Yuri Feigin, Peter Fu,
  Thomas Gebauer, Brandon Joffe, Daniel Kurz, Arik Schwartz, and Elad Shulman.
\newblock {ARKitScenes}: A diverse real-world dataset for {3D} indoor scene
  understanding using mobile {RGB-D} data.
\newblock In \emph{Proceedings of the Neural Information Processing Systems
  Track on Datasets and Benchmarks}, volume~1, 2021.
\newblock URL
  \url{https://datasets-benchmarks-proceedings.neurips.cc/paper_files/paper/2021/hash/66f041e16a60928b05a7e228a89c3799-Abstract-round1.html}.

\bibitem[Belhumeur et~al.(1999)Belhumeur, Kriegman, and
  Yuille]{belhumeur1999basrelief}
Peter~N. Belhumeur, David~J. Kriegman, and Alan~L. Yuille.
\newblock The bas-relief ambiguity.
\newblock \emph{International Journal of Computer Vision}, 35\penalty0
  (1):\penalty0 33--44, 1999.
\newblock \doi{10.1023/A:1008154927611}.

\bibitem[Benjamini \& Hochberg(1995)Benjamini and Hochberg]{benjamini1995fdr}
Yoav Benjamini and Yosef Hochberg.
\newblock Controlling the false discovery rate: A practical and powerful
  approach to multiple testing.
\newblock \emph{Journal of the Royal Statistical Society: Series B
  (Methodological)}, 57\penalty0 (1):\penalty0 289--300, 1995.
\newblock \doi{10.1111/j.2517-6161.1995.tb02031.x}.

\bibitem[Bonnen et~al.(2024)Bonnen, Fu, Bai, O'Connell, Friedman, Kanwisher,
  Tenenbaum, and Efros]{bonnen2024mochi}
Tyler Bonnen, Stephanie Fu, Yutong Bai, Thomas O'Connell, Yoni Friedman, Nancy
  Kanwisher, Joshua~B. Tenenbaum, and Alexei~A. Efros.
\newblock Evaluating multiview object consistency in humans and image models.
\newblock In \emph{Advances in Neural Information Processing Systems
  (NeurIPS)}, pp.\  43533--43548, 2024.
\newblock \doi{10.52202/079017-1379}.

\bibitem[Bonnen et~al.(2026)Bonnen, Malik, and Kanazawa]{bonnen2026human}
Tyler Bonnen, Jitendra Malik, and Angjoo Kanazawa.
\newblock Human-level {3D} shape perception emerges from multi-view learning.
\newblock \emph{arXiv preprint arXiv:2602.17650}, 2026.

\bibitem[Bratuli{\'c} et~al.(2026)Bratuli{\'c}, Mittal, Brox, and
  Rupprecht]{probe2025geometric}
Jelena Bratuli{\'c}, Sudhanshu Mittal, Thomas Brox, and Christian Rupprecht.
\newblock On geometric understanding and learned priors in feed-forward {3D}
  reconstruction models.
\newblock In \emph{Proceedings of the European Conference on Computer Vision
  (ECCV)}, pp.\  24--41, 2026.
\newblock \doi{10.1007/978-3-032-37419-6_2}.

\bibitem[Burgert et~al.(2025)Burgert, Stoll, Rota, and
  Demir]{burgert2025texture}
Tom Burgert, Oliver Stoll, Paolo Rota, and Beg{\"u}m Demir.
\newblock {ImageNet}-trained {CNN}s are not biased towards texture: Revisiting
  feature reliance through controlled suppression.
\newblock In \emph{Advances in Neural Information Processing Systems
  (NeurIPS)}, pp.\  67668--67689, 2025.
\newblock \doi{10.52202/085713-2033}.

\bibitem[Cheng et~al.(2025)Cheng, Liu, Xu, Wang, Zhang, Deng, Zang, Chen, Cai,
  and Yang]{cheng2025monster}
Junda Cheng, Longliang Liu, Gangwei Xu, Xianqi Wang, Zhaoxing Zhang, Yong Deng,
  Jinliang Zang, Yurui Chen, Zhipeng Cai, and Xin Yang.
\newblock {MonSter}: Marry monodepth to stereo unleashes power.
\newblock In \emph{Proceedings of the IEEE/CVF Conference on Computer Vision
  and Pattern Recognition (CVPR)}, pp.\  6273--6282, 2025.
\newblock \doi{10.1109/CVPR52734.2025.00588}.

\bibitem[Cheng et~al.(2022)Cheng, Liang, Choi, Tao, Cao, Liu, and
  Zhang]{cheng2022physical}
Zhiyuan Cheng, James Liang, Hongjun Choi, Guanhong Tao, Zhiwen Cao, Dongfang
  Liu, and Xiangyu Zhang.
\newblock Physical attack on monocular depth estimation with optimal
  adversarial patches.
\newblock In \emph{Proceedings of the European Conference on Computer Vision
  (ECCV)}, pp.\  514--532, 2022.
\newblock \doi{10.1007/978-3-031-19839-7_30}.

\bibitem[Cheong et~al.(1998)Cheong, Ferm{\"u}ller, and
  Aloimonos]{cheong1998errors}
LoongFah Cheong, Cornelia Ferm{\"u}ller, and Yiannis Aloimonos.
\newblock Effects of errors in the viewing geometry on shape estimation.
\newblock \emph{Computer Vision and Image Understanding}, 71\penalty0
  (3):\penalty0 356--372, 1998.
\newblock \doi{10.1006/cviu.1997.0649}.

\bibitem[D'Amour et~al.(2022)]{damour2022underspecification}
Alexander D'Amour et~al.
\newblock Underspecification presents challenges for credibility in modern
  machine learning.
\newblock \emph{Journal of Machine Learning Research}, 23\penalty0
  (226):\penalty0 1--61, 2022.
\newblock URL \url{https://jmlr.org/papers/v23/20-1335.html}.

\bibitem[Danier et~al.(2025)Danier, Ayg{\"u}n, Li, Bilen, and
  Mac~Aodha]{danier2025depthcues}
Duolikun Danier, Mehmet Ayg{\"u}n, Changjian Li, Hakan Bilen, and Oisin
  Mac~Aodha.
\newblock {DepthCues}: Evaluating monocular depth perception in large vision
  models.
\newblock In \emph{Proceedings of the IEEE/CVF Conference on Computer Vision
  and Pattern Recognition (CVPR)}, pp.\  20049--20059, 2025.
\newblock \doi{10.1109/CVPR52734.2025.01867}.

\bibitem[Ding et~al.(2025)Ding, Yu, Li, Li, Shang, Zou, Ma, and Chen]{kba2025}
Xinlong Ding, Hongwei Yu, Jiawei Li, Feifan Li, Yu~Shang, Bochao Zou, Huimin
  Ma, and Jiansheng Chen.
\newblock {Kaleidoscopic Background Attack}: Disrupting pose estimation with
  multi-fold radial symmetry textures.
\newblock In \emph{Proceedings of the IEEE/CVF International Conference on
  Computer Vision (ICCV)}, pp.\  28483--28492, 2025.
\newblock \doi{10.1109/ICCV51701.2025.02645}.

\bibitem[Duisterhof et~al.(2025)Duisterhof, {\v{Z}}ust, Weinzaepfel, Leroy,
  Cabon, and Revaud]{duisterhof2025mast3rsfm}
Bardienus~P. Duisterhof, Lojze {\v{Z}}ust, Philippe Weinzaepfel, Vincent Leroy,
  Yohann Cabon, and J{\'e}r{\^o}me Revaud.
\newblock {MASt3R-SfM}: A fully-integrated solution for unconstrained
  structure-from-motion.
\newblock In \emph{International Conference on {3D} Vision (3DV)}, pp.\  1--10,
  2025.
\newblock \doi{10.1109/3DV66043.2025.00008}.

\bibitem[{EasternJournalist}(2024)]{diodefovissue2024}
{EasternJournalist}.
\newblock {Incorrect FoV 60$^\circ$ x 45$^\circ$, maybe 42.3$^\circ$ x
  32.4$^\circ$?}
\newblock GitHub issue \#20, \texttt{diode-dataset/diode-devkit}, 2024.
\newblock URL \url{https://github.com/diode-dataset/diode-devkit/issues/20}.
\newblock Opened 11 July 2024.

\bibitem[Eby \& Braunstein(1995)Eby and Braunstein]{eby1995flattening}
David~W. Eby and Myron~L. Braunstein.
\newblock The perceptual flattening of three-dimensional scenes enclosed by a
  frame.
\newblock \emph{Perception}, 24\penalty0 (9):\penalty0 981--993, 1995.
\newblock \doi{10.1068/p240981}.

\bibitem[El~Banani et~al.(2024)El~Banani, Raj, Maninis, Kar, Li, Rubinstein,
  Sun, Guibas, Johnson, and Jampani]{elbanani2024probing}
Mohamed El~Banani, Amit Raj, Kevis-Kokitsi Maninis, Abhishek Kar, Yuanzhen Li,
  Michael Rubinstein, Deqing Sun, Leonidas Guibas, Justin Johnson, and Varun
  Jampani.
\newblock Probing the {3D} awareness of visual foundation models.
\newblock In \emph{Proceedings of the IEEE/CVF Conference on Computer Vision
  and Pattern Recognition (CVPR)}, pp.\  21795--21806, 2024.
\newblock \doi{10.1109/CVPR52733.2024.02059}.

\bibitem[Ernst \& Banks(2002)Ernst and Banks]{ernst2002humans}
Marc~O. Ernst and Martin~S. Banks.
\newblock Humans integrate visual and haptic information in a statistically
  optimal fashion.
\newblock \emph{Nature}, 415\penalty0 (6870):\penalty0 429--433, 2002.
\newblock \doi{10.1038/415429a}.

\bibitem[Gaubil et~al.(2026)Gaubil, Stary, Martinez, Geiger, Ovsjanikov,
  Tewari, and Sitzmann]{stary2025understanding}
Julien Gaubil, Michal Stary, Louis Martinez, Andreas Geiger, Maks Ovsjanikov,
  Ayush Tewari, and Vincent Sitzmann.
\newblock Understanding multi-view transformers.
\newblock In \emph{Advances in Neural Information Processing Systems
  (NeurIPS)}, 2026.
\newblock URL \url{https://openreview.net/forum?id=SPQmifceIS}.

\bibitem[Geirhos et~al.(2019)Geirhos, Rubisch, Michaelis, Bethge, Wichmann, and
  Brendel]{geirhos2019imagenet}
Robert Geirhos, Patricia Rubisch, Claudio Michaelis, Matthias Bethge, Felix~A.
  Wichmann, and Wieland Brendel.
\newblock {ImageNet}-trained {CNN}s are biased towards texture; increasing
  shape bias improves accuracy and robustness.
\newblock In \emph{International Conference on Learning Representations
  (ICLR)}, 2019.
\newblock URL \url{https://openreview.net/forum?id=Bygh9j09KX}.

\bibitem[Geirhos et~al.(2020)Geirhos, Jacobsen, Michaelis, Zemel, Brendel,
  Bethge, and Wichmann]{geirhos2020shortcut}
Robert Geirhos, J{\"o}rn-Henrik Jacobsen, Claudio Michaelis, Richard Zemel,
  Wieland Brendel, Matthias Bethge, and Felix~A. Wichmann.
\newblock Shortcut learning in deep neural networks.
\newblock \emph{Nature Machine Intelligence}, 2\penalty0 (11):\penalty0
  665--673, 2020.
\newblock \doi{10.1038/s42256-020-00257-z}.

\bibitem[Girshick \& Banks(2009)Girshick and Banks]{girshick2009probabilistic}
Ahna~R. Girshick and Martin~S. Banks.
\newblock Probabilistic combination of slant information: Weighted averaging
  and robustness as optimal percepts.
\newblock \emph{Journal of Vision}, 9\penalty0 (9):\penalty0 8, 2009.
\newblock \doi{10.1167/9.9.8}.

\bibitem[Han et~al.(2025)Han, Hong, Jung, Jang, An, Wang, Kim, and
  Feng]{han2025outlier}
Jisang Han, Sunghwan Hong, Jaewoo Jung, Wooseok Jang, Honggyu An, Qianqian
  Wang, Seungryong Kim, and Chen Feng.
\newblock Emergent outlier view rejection in {Visual Geometry Grounded
  Transformers}.
\newblock \emph{arXiv preprint arXiv:2512.04012}, 2025.

\bibitem[Hedman et~al.(2018)Hedman, Philip, Price, Frahm, Drettakis, and
  Brostow]{hedman2018deepblending}
Peter Hedman, Julien Philip, True Price, Jan-Michael Frahm, George Drettakis,
  and Gabriel Brostow.
\newblock Deep blending for free-viewpoint image-based rendering.
\newblock \emph{ACM Transactions on Graphics}, 37\penalty0 (6), 2018.
\newblock \doi{10.1145/3272127.3275084}.

\bibitem[Hermann et~al.(2020)Hermann, Chen, and Kornblith]{hermann2020origins}
Katherine~L. Hermann, Ting Chen, and Simon Kornblith.
\newblock The origins and prevalence of texture bias in convolutional neural
  networks.
\newblock In \emph{Advances in Neural Information Processing Systems
  (NeurIPS)}, pp.\  19000--19015, 2020.

\bibitem[Hillis et~al.(2004)Hillis, Watt, Landy, and Banks]{hillis2004slant}
James~M. Hillis, Simon~J. Watt, Michael~S. Landy, and Martin~S. Banks.
\newblock Slant from texture and disparity cues: Optimal cue combination.
\newblock \emph{Journal of Vision}, 4\penalty0 (12):\penalty0 967--992, 2004.
\newblock \doi{10.1167/4.12.1}.

\bibitem[Izquierdo et~al.(2025)Izquierdo, Sayed, Firman, Garcia-Hernando,
  Turmukhambetov, Civera, Mac~Aodha, Brostow, and
  Watson]{izquierdo2025mvsanywhere}
Sergio Izquierdo, Mohamed Sayed, Michael Firman, Guillermo Garcia-Hernando,
  Daniyar Turmukhambetov, Javier Civera, Oisin Mac~Aodha, Gabriel Brostow, and
  Jamie Watson.
\newblock {MVSAnywhere}: Zero-shot multi-view stereo.
\newblock In \emph{Proceedings of the IEEE/CVF Conference on Computer Vision
  and Pattern Recognition (CVPR)}, pp.\  11493--11504, 2025.
\newblock \doi{10.1109/CVPR52734.2025.01073}.

\bibitem[Jacobs(1999)]{jacobs1999optimal}
Robert~A. Jacobs.
\newblock Optimal integration of texture and motion cues to depth.
\newblock \emph{Vision Research}, 39\penalty0 (21):\penalty0 3621--3629, 1999.
\newblock \doi{10.1016/S0042-6989(99)00088-7}.

\bibitem[Jiang et~al.(2025)Jiang, Lou, Ding, Xu, Tan, Jiang, and
  Huang]{jiang2025defom}
Hualie Jiang, Zhiqiang Lou, Laiyan Ding, Rui Xu, Minglang Tan, Wenjie Jiang,
  and Rui Huang.
\newblock {DEFOM-Stereo}: Depth foundation model based stereo matching.
\newblock In \emph{Proceedings of the IEEE/CVF Conference on Computer Vision
  and Pattern Recognition (CVPR)}, pp.\  21857--21867, 2025.
\newblock \doi{10.1109/CVPR52734.2025.02036}.

\bibitem[Johnston et~al.(1994)Johnston, Cumming, and
  Landy]{johnston1994integration}
Elizabeth~B. Johnston, Bruce~G. Cumming, and Michael~S. Landy.
\newblock Integration of stereopsis and motion shape cues.
\newblock \emph{Vision Research}, 34\penalty0 (17):\penalty0 2259--2275, 1994.
\newblock \doi{10.1016/0042-6989(94)90106-6}.

\bibitem[Julesz(1960)]{julesz1960binocular}
B{\'e}la Julesz.
\newblock Binocular depth perception of computer-generated patterns.
\newblock \emph{Bell System Technical Journal}, 39\penalty0 (5):\penalty0
  1125--1162, 1960.
\newblock \doi{10.1002/j.1538-7305.1960.tb03954.x}.

\bibitem[Keetha et~al.(2026)Keetha, M{\"u}ller, Sch{\"o}nberger, Porzi, Zhang,
  Fischer, Knapitsch, Zauss, Weber, Antunes, Luiten, Lopez-Antequera,
  Rota~Bul{\`o}, Richardt, Ramanan, Scherer, and
  Kontschieder]{keetha2025mapanything}
Nikhil Keetha, Norman M{\"u}ller, Johannes~L. Sch{\"o}nberger, Lorenzo Porzi,
  Yuchen Zhang, Tobias Fischer, Arno Knapitsch, Duncan Zauss, Ethan Weber,
  Nelson Antunes, Jonathon Luiten, Manuel Lopez-Antequera, Samuel
  Rota~Bul{\`o}, Christian Richardt, Deva Ramanan, Sebastian Scherer, and Peter
  Kontschieder.
\newblock {MapAnything}: Universal feed-forward metric {3D} reconstruction.
\newblock In \emph{International Conference on {3D} Vision (3DV)}, pp.\
  499--509, 2026.
\newblock \doi{10.1109/3DV69130.2026.00054}.

\bibitem[Kim et~al.(2026)Kim, Lee, Park, Han, and Yoo]{kim2026cueconflict}
Pum~Jun Kim, Seung-Ah Lee, Seongho Park, Dongyoon Han, and Jaejun Yoo.
\newblock On the reliability of cue conflict and beyond.
\newblock In \emph{Proceedings of the European Conference on Computer Vision
  (ECCV)}, pp.\  525--543, 2026.
\newblock \doi{10.1007/978-3-032-37372-4_29}.

\bibitem[Knapitsch et~al.(2017)Knapitsch, Park, Zhou, and
  Koltun]{knapitsch2017tanks}
Arno Knapitsch, Jaesik Park, Qian-Yi Zhou, and Vladlen Koltun.
\newblock {Tanks and Temples}: Benchmarking large-scale scene reconstruction.
\newblock \emph{ACM Transactions on Graphics}, 36\penalty0 (4), 2017.
\newblock \doi{10.1145/3072959.3073599}.

\bibitem[Knill(2007)]{knill2007robust}
David~C. Knill.
\newblock Robust cue integration: A {B}ayesian model and evidence from
  cue-conflict studies with stereoscopic and figure cues to slant.
\newblock \emph{Journal of Vision}, 7\penalty0 (7):\penalty0 5, 2007.
\newblock \doi{10.1167/7.7.5}.

\bibitem[Knill \& Saunders(2003)Knill and Saunders]{knill2003texture}
David~C. Knill and Jeffrey~A. Saunders.
\newblock Do humans optimally integrate stereo and texture information for
  judgments of surface slant?
\newblock \emph{Vision Research}, 43\penalty0 (24):\penalty0 2539--2558, 2003.
\newblock \doi{10.1016/S0042-6989(03)00458-9}.

\bibitem[Koenderink \& van Doorn(1991)Koenderink and van
  Doorn]{koenderink1991affine}
Jan~J. Koenderink and Andrea~J. van Doorn.
\newblock Affine structure from motion.
\newblock \emph{Journal of the Optical Society of America A}, 8\penalty0
  (2):\penalty0 377--385, 1991.
\newblock \doi{10.1364/JOSAA.8.000377}.

\bibitem[Koenderink et~al.(1992)Koenderink, van Doorn, and
  Kappers]{koenderink1992surface}
Jan~J. Koenderink, Andrea~J. van Doorn, and Astrid M.~L. Kappers.
\newblock Surface perception in pictures.
\newblock \emph{Perception \& Psychophysics}, 52\penalty0 (5):\penalty0
  487--496, 1992.
\newblock \doi{10.3758/BF03206710}.

\bibitem[Koenderink et~al.(1994)Koenderink, van Doorn, and
  Kappers]{koenderink1994paradoxical}
Jan~J. Koenderink, Andrea~J. van Doorn, and Astrid M.~L. Kappers.
\newblock On so-called paradoxical monocular stereoscopy.
\newblock \emph{Perception}, 23\penalty0 (5):\penalty0 583--594, 1994.
\newblock \doi{10.1068/p230583}.

\bibitem[Landy et~al.(1995)Landy, Maloney, Johnston, and
  Young]{landy1995measurement}
Michael~S. Landy, Laurence~T. Maloney, Elizabeth~B. Johnston, and Mark Young.
\newblock Measurement and modeling of depth cue combination: In defense of weak
  fusion.
\newblock \emph{Vision Research}, 35\penalty0 (3):\penalty0 389--412, 1995.
\newblock \doi{10.1016/0042-6989(94)00176-M}.

\bibitem[Leroy et~al.(2024)Leroy, Cabon, and Revaud]{leroy2024mast3r}
Vincent Leroy, Yohann Cabon, and J{\'e}r{\^o}me Revaud.
\newblock Grounding image matching in {3D} with {MASt3R}.
\newblock In \emph{Proceedings of the European Conference on Computer Vision
  (ECCV)}, pp.\  71--91, 2024.
\newblock \doi{10.1007/978-3-031-73220-1_5}.

\bibitem[Li et~al.(2026)Li, Gao, Wu, Chomko, Zelek, and Li]{li2026widerviews}
Daisy Li, Kyle Gao, Quanyun Wu, Hanna Chomko, John~S. Zelek, and Jonathan Li.
\newblock When wider views fail: Stress-testing feed-forward {3D}
  reconstruction.
\newblock \emph{arXiv preprint arXiv:2609.24839}, 2026.

\bibitem[Li et~al.(2025{\natexlab{a}})Li, Liu, Qiao, and Dou]{li2025mono3r}
Wenyu Li, Sidun Liu, Peng Qiao, and Yong Dou.
\newblock {Mono3R}: Exploiting monocular cues for geometric {3D}
  reconstruction.
\newblock In \emph{Proceedings of the ACM International Conference on
  Multimedia (ACM MM)}, pp.\  11081--11090, 2025{\natexlab{a}}.
\newblock \doi{10.1145/3746027.3755722}.

\bibitem[Li et~al.(2025{\natexlab{b}})Li, Wang, Huang, and Rehg]{li2025cue3d}
Xiang Li, Zirui Wang, Zixuan Huang, and James~M. Rehg.
\newblock {Cue3D}: Quantifying the role of image cues in single-image {3D}
  generation.
\newblock In \emph{Advances in Neural Information Processing Systems
  (NeurIPS)}, pp.\  116532--116565, 2025{\natexlab{b}}.
\newblock \doi{10.52202/085713-3514}.

\bibitem[Lin et~al.(2026)Lin, Chen, Liew, Chen, Li, Zhao, Peng, Guo, Zhou, Shi,
  Feng, and Kang]{lin2025da3}
Haotong Lin, Sili Chen, Jun~Hao Liew, Donny~Y. Chen, Zhenyu Li, Yang Zhao, Sida
  Peng, Hengkai Guo, Xiaowei Zhou, Guang Shi, Jiashi Feng, and Bingyi Kang.
\newblock {Depth Anything 3}: Recovering the visual space from any views.
\newblock In \emph{International Conference on Learning Representations
  (ICLR)}, 2026.
\newblock URL \url{https://openreview.net/forum?id=yirunib8l8}.

\bibitem[Lipson et~al.(2021)Lipson, Teed, and Deng]{lipson2021raft}
Lahav Lipson, Zachary Teed, and Jia Deng.
\newblock {RAFT-Stereo}: Multilevel recurrent field transforms for stereo
  matching.
\newblock In \emph{International Conference on {3D} Vision (3DV)}, pp.\
  218--227, 2021.
\newblock \doi{10.1109/3DV53792.2021.00032}.

\bibitem[Lowe(2004)]{lowe2004sift}
David~G. Lowe.
\newblock Distinctive image features from scale-invariant keypoints.
\newblock \emph{International Journal of Computer Vision}, 60\penalty0
  (2):\penalty0 91--110, 2004.
\newblock \doi{10.1023/B:VISI.0000029664.99615.94}.

\bibitem[Nguyen et~al.(2026)Nguyen, Xu, and Huang]{mirage2026}
Hoang Nguyen, Xiaohao Xu, and Xiaonan Huang.
\newblock The {3D Mirage}: Probing and taming {3D} hallucinations.
\newblock In \emph{Proceedings of the European Conference on Computer Vision
  (ECCV)}, pp.\  430--450, 2026.
\newblock \doi{10.1007/978-3-032-37135-5_24}.

\bibitem[Nist{\'e}r(2004)]{nister2004fivepoint}
David Nist{\'e}r.
\newblock An efficient solution to the five-point relative pose problem.
\newblock \emph{IEEE Transactions on Pattern Analysis and Machine
  Intelligence}, 26\penalty0 (6):\penalty0 756--770, 2004.
\newblock \doi{10.1109/TPAMI.2004.17}.

\bibitem[Nordstr{\"o}m et~al.(2026)Nordstr{\"o}m, Zhang, Loiseau, Lepetit, and
  Kahl]{romaomega2026}
David Nordstr{\"o}m, Xinyue Zhang, Thibaut Loiseau, Vincent Lepetit, and
  Fredrik Kahl.
\newblock {RoMa-$\Omega$}: What feed-forward {3D} models know about image
  matching.
\newblock \emph{arXiv preprint arXiv:2609.09507}, 2026.
\newblock ECCV 2026 Workshop on Structure-from-Motion in the Age of Deep
  Learning.

\bibitem[Olson(2011)]{olson2011apriltag}
Edwin Olson.
\newblock {AprilTag}: A robust and flexible visual fiducial system.
\newblock In \emph{IEEE International Conference on Robotics and Automation
  (ICRA)}, pp.\  3400--3407, 2011.
\newblock \doi{10.1109/ICRA.2011.5979561}.

\bibitem[Papathomas(2008)]{papathomas2008artpieces}
Thomas~V. Papathomas.
\newblock Art pieces that `move' in our minds---an explanation of illusory
  motion based on depth reversal.
\newblock \emph{Spatial Vision}, 21\penalty0 (1--2):\penalty0 79--95, 2008.
\newblock \doi{10.1163/156856807782753958}.

\bibitem[Paul et~al.(2026)Paul, Kaushik, and Yuille]{paul2026onescene}
Soumava Paul, Prakhar Kaushik, and Alan Yuille.
\newblock Can these views be one scene? {E}valuating multiview {3D} consistency
  when {3D} foundation models hallucinate.
\newblock \emph{arXiv preprint arXiv:2605.18754}, 2026.

\bibitem[Roberts et~al.(2021)Roberts, Ramapuram, Ranjan, Kumar, Bautista,
  Paczan, Webb, and Susskind]{roberts2021hypersim}
Mike Roberts, Jason Ramapuram, Anurag Ranjan, Atulit Kumar, Miguel~Angel
  Bautista, Nathan Paczan, Russ Webb, and Joshua~M. Susskind.
\newblock {Hypersim}: A photorealistic synthetic dataset for holistic indoor
  scene understanding.
\newblock In \emph{Proceedings of the IEEE/CVF International Conference on
  Computer Vision (ICCV)}, pp.\  10892--10902, 2021.
\newblock \doi{10.1109/ICCV48922.2021.01073}.

\bibitem[Rogers \& Gyani(2010)Rogers and Gyani]{rogers2010reverspectives}
Brian Rogers and Alex Gyani.
\newblock Binocular disparities, motion parallax, and geometric perspective in
  {P}atrick {H}ughes's `reverspectives': Theoretical analysis and empirical
  findings.
\newblock \emph{Perception}, 39\penalty0 (3):\penalty0 330--348, 2010.
\newblock \doi{10.1068/p6583}.

\bibitem[Scharstein et~al.(2014)Scharstein, Hirschm{\"u}ller, Kitajima,
  Krathwohl, Ne{\v{s}}i{\'c}, Wang, and Westling]{scharstein2014middlebury}
Daniel Scharstein, Heiko Hirschm{\"u}ller, York Kitajima, Greg Krathwohl, Nera
  Ne{\v{s}}i{\'c}, Xi~Wang, and Porter Westling.
\newblock High-resolution stereo datasets with subpixel-accurate ground truth.
\newblock In \emph{German Conference on Pattern Recognition (GCPR)}, pp.\
  31--42, 2014.
\newblock \doi{10.1007/978-3-319-11752-2_3}.

\bibitem[Sch{\"o}nberger \& Frahm(2016)Sch{\"o}nberger and
  Frahm]{schoenberger2016sfm}
Johannes~L. Sch{\"o}nberger and Jan-Michael Frahm.
\newblock Structure-from-motion revisited.
\newblock In \emph{Proceedings of the IEEE Conference on Computer Vision and
  Pattern Recognition (CVPR)}, pp.\  4104--4113, 2016.
\newblock \doi{10.1109/CVPR.2016.445}.

\bibitem[Sch{\"o}ps et~al.(2017)Sch{\"o}ps, Sch{\"o}nberger, Galliani, Sattler,
  Schindler, Pollefeys, and Geiger]{schops2017eth3d}
Thomas Sch{\"o}ps, Johannes~L. Sch{\"o}nberger, Silvano Galliani, Torsten
  Sattler, Konrad Schindler, Marc Pollefeys, and Andreas Geiger.
\newblock A multi-view stereo benchmark with high-resolution images and
  multi-camera videos.
\newblock In \emph{Proceedings of the IEEE Conference on Computer Vision and
  Pattern Recognition (CVPR)}, pp.\  2538--2547, 2017.
\newblock \doi{10.1109/CVPR.2017.272}.

\bibitem[Shotton et~al.(2013)Shotton, Glocker, Zach, Izadi, Criminisi, and
  Fitzgibbon]{shotton2013scene}
Jamie Shotton, Ben Glocker, Christopher Zach, Shahram Izadi, Antonio Criminisi,
  and Andrew Fitzgibbon.
\newblock Scene coordinate regression forests for camera relocalization in
  {RGB-D} images.
\newblock In \emph{Proceedings of the IEEE Conference on Computer Vision and
  Pattern Recognition (CVPR)}, pp.\  2930--2937, 2013.
\newblock \doi{10.1109/CVPR.2013.377}.

\bibitem[Shuvo \& Hossain(2026)Shuvo and Hossain]{shuvo2026phantom}
Md~Nahid~Hasan Shuvo and Moinul Hossain.
\newblock {PHANTOM}: {PH}ysical {AN}amorphic threats obstructing connected
  vehicle mobility.
\newblock In \emph{IEEE International Conference on Communications (ICC)}, pp.\
   1--6, 2026.
\newblock \doi{10.1109/ICC59461.2026.11588238}.

\bibitem[Song et~al.(2026)Song, Luo, Han, and Wan]{song2026mvapg}
Qi~Song, Ziyuan Luo, Haoliang Han, and Renjie Wan.
\newblock Generating multi-view adversarial examples for {Visual Geometry
  Grounded Transformer}.
\newblock In \emph{Proceedings of the European Conference on Computer Vision
  (ECCV)}, pp.\  414--431, 2026.
\newblock \doi{10.1007/978-3-032-37350-2_23}.

\bibitem[Sturm et~al.(2012)Sturm, Engelhard, Endres, Burgard, and
  Cremers]{sturm2012tum}
J{\"u}rgen Sturm, Nikolas Engelhard, Felix Endres, Wolfram Burgard, and Daniel
  Cremers.
\newblock A benchmark for the evaluation of {RGB-D} {SLAM} systems.
\newblock In \emph{IEEE/RSJ International Conference on Intelligent Robots and
  Systems (IROS)}, pp.\  573--580, 2012.
\newblock \doi{10.1109/IROS.2012.6385773}.

\bibitem[Szeliski \& Kang(1997)Szeliski and Kang]{szeliski1997shape}
Richard Szeliski and Sing~Bing Kang.
\newblock Shape ambiguities in structure from motion.
\newblock \emph{IEEE Transactions on Pattern Analysis and Machine
  Intelligence}, 19\penalty0 (5):\penalty0 506--512, 1997.
\newblock \doi{10.1109/34.589211}.

\bibitem[Tatarchenko et~al.(2019)Tatarchenko, Richter, Ranftl, Li, Koltun, and
  Brox]{tatarchenko2019singleview}
Maxim Tatarchenko, Stephan~R. Richter, Ren{\'e} Ranftl, Zhuwen Li, Vladlen
  Koltun, and Thomas Brox.
\newblock What do single-view {3D} reconstruction networks learn?
\newblock In \emph{Proceedings of the IEEE/CVF Conference on Computer Vision
  and Pattern Recognition (CVPR)}, pp.\  3400--3409, 2019.
\newblock \doi{10.1109/CVPR.2019.00352}.

\bibitem[van Dijk \& de~Croon(2019)van Dijk and de~Croon]{vandijk2019neural}
Tom van Dijk and Guido de~Croon.
\newblock How do neural networks see depth in single images?
\newblock In \emph{Proceedings of the IEEE/CVF International Conference on
  Computer Vision (ICCV)}, pp.\  2183--2191, 2019.
\newblock \doi{10.1109/ICCV.2019.00227}.

\bibitem[Vasiljevic et~al.(2019)Vasiljevic, Kolkin, Zhang, Luo, Wang, Dai,
  Daniele, Mostajabi, Basart, Walter, and Shakhnarovich]{vasiljevic2019diode}
Igor Vasiljevic, Nick Kolkin, Shanyi Zhang, Ruotian Luo, Haochen Wang,
  Falcon~Z. Dai, Andrea~F. Daniele, Mohammadreza Mostajabi, Steven Basart,
  Matthew~R. Walter, and Gregory Shakhnarovich.
\newblock {DIODE}: A dense indoor and outdoor {DE}pth dataset.
\newblock \emph{arXiv preprint arXiv:1908.00463}, 2019.

\bibitem[Vishwanath \& Hibbard(2013)Vishwanath and
  Hibbard]{vishwanath2013seeing}
Dhanraj Vishwanath and Paul~B. Hibbard.
\newblock Seeing in {3-D} with just one eye: Stereopsis without binocular
  vision.
\newblock \emph{Psychological Science}, 24\penalty0 (9):\penalty0 1673--1685,
  2013.
\newblock \doi{10.1177/0956797613477867}.

\bibitem[Vishwanath et~al.(2005)Vishwanath, Girshick, and
  Banks]{vishwanath2005pictures}
Dhanraj Vishwanath, Ahna~R. Girshick, and Martin~S. Banks.
\newblock Why pictures look right when viewed from the wrong place.
\newblock \emph{Nature Neuroscience}, 8\penalty0 (10):\penalty0 1401--1410,
  2005.
\newblock \doi{10.1038/nn1553}.

\bibitem[Wadekar et~al.(2026)Wadekar, Bachina, Bhosikar, Gangwal, and
  Sharma]{patchpoison2026}
Prajas Wadekar, Venkata Sai~Pranav Bachina, Kunal Bhosikar, Ankit Gangwal, and
  Charu Sharma.
\newblock {PatchPoison}: Poisoning multi-view datasets to degrade {3D}
  reconstruction.
\newblock \emph{arXiv preprint arXiv:2604.13153}, 2026.
\newblock CVPR 2026 Workshop on Security, Privacy, and Adversarial Robustness
  in {3D} Generative Vision Models (SPAR-3D).

\bibitem[Wang et~al.(2025{\natexlab{a}})Wang, Chen, Karaev, Vedaldi, Rupprecht,
  and Novotny]{wang2025vggt}
Jianyuan Wang, Minghao Chen, Nikita Karaev, Andrea Vedaldi, Christian
  Rupprecht, and David Novotny.
\newblock {VGGT}: Visual geometry grounded transformer.
\newblock In \emph{Proceedings of the IEEE/CVF Conference on Computer Vision
  and Pattern Recognition (CVPR)}, pp.\  5294--5306, 2025{\natexlab{a}}.
\newblock \doi{10.1109/CVPR52734.2025.00499}.

\bibitem[Wang et~al.(2026{\natexlab{a}})Wang, Chen, Zhang, Karaev,
  Sch{\"o}nberger, Labatut, Bojanowski, Novotny, Vedaldi, and
  Rupprecht]{wang2026vggtomega}
Jianyuan Wang, Minghao Chen, Shangzhan Zhang, Nikita Karaev, Johannes~L.
  Sch{\"o}nberger, Patrick Labatut, Piotr Bojanowski, David Novotny, Andrea
  Vedaldi, and Christian Rupprecht.
\newblock {VGGT-$\Omega$}.
\newblock In \emph{Proceedings of the IEEE/CVF Conference on Computer Vision
  and Pattern Recognition (CVPR)}, pp.\  21486--21499, 2026{\natexlab{a}}.

\bibitem[Wang \& Olson(2016)Wang and Olson]{wang2016apriltag2}
John Wang and Edwin Olson.
\newblock {AprilTag 2}: Efficient and robust fiducial detection.
\newblock In \emph{IEEE/RSJ International Conference on Intelligent Robots and
  Systems (IROS)}, pp.\  4193--4198, 2016.
\newblock \doi{10.1109/IROS.2016.7759617}.

\bibitem[Wang et~al.(2025{\natexlab{b}})Wang, Zhang, Holynski, Efros, and
  Kanazawa]{wang2025cut3r}
Qianqian Wang, Yifei Zhang, Aleksander Holynski, Alexei~A. Efros, and Angjoo
  Kanazawa.
\newblock Continuous {3D} perception model with persistent state.
\newblock In \emph{Proceedings of the IEEE/CVF Conference on Computer Vision
  and Pattern Recognition (CVPR)}, pp.\  10510--10522, 2025{\natexlab{b}}.
\newblock \doi{10.1109/CVPR52734.2025.00983}.

\bibitem[Wang et~al.(2025{\natexlab{c}})Wang, Xu, Dong, Deng, Xiang, Lv, Sun,
  Tong, and Yang]{wang2025moge2}
Ruicheng Wang, Sicheng Xu, Yue Dong, Yu~Deng, Jianfeng Xiang, Zelong Lv,
  Guangzhong Sun, Xin Tong, and Jiaolong Yang.
\newblock {MoGe-2}: Accurate monocular geometry with metric scale and sharp
  details.
\newblock In \emph{Advances in Neural Information Processing Systems
  (NeurIPS)}, pp.\  40377--40408, 2025{\natexlab{c}}.
\newblock \doi{10.52202/085713-1207}.

\bibitem[Wang et~al.(2024)Wang, Leroy, Cabon, Chidlovskii, and
  Revaud]{wang2024dust3r}
Shuzhe Wang, Vincent Leroy, Yohann Cabon, Boris Chidlovskii, and J{\'e}r{\^o}me
  Revaud.
\newblock {DUSt3R}: Geometric {3D} vision made easy.
\newblock In \emph{Proceedings of the IEEE/CVF Conference on Computer Vision
  and Pattern Recognition (CVPR)}, pp.\  20697--20709, 2024.
\newblock \doi{10.1109/CVPR52733.2024.01956}.

\bibitem[Wang et~al.(2026{\natexlab{b}})Wang, Zhou, Zhu, Chang, Zhou, Li, Chen,
  Pang, Shen, and He]{wang2025pi3}
Yifan Wang, Jianjun Zhou, Haoyi Zhu, Wenzheng Chang, Yang Zhou, Zizun Li, Junyi
  Chen, Jiangmiao Pang, Chunhua Shen, and Tong He.
\newblock {$\pi^3$}: Permutation-equivariant visual geometry learning.
\newblock In \emph{International Conference on Learning Representations
  (ICLR)}, 2026{\natexlab{b}}.
\newblock URL \url{https://openreview.net/forum?id=DTQIjngDta}.

\bibitem[Watson et~al.(2021)Watson, Mac~Aodha, Prisacariu, Brostow, and
  Firman]{watson2021manydepth}
Jamie Watson, Oisin Mac~Aodha, Victor Prisacariu, Gabriel Brostow, and Michael
  Firman.
\newblock The temporal opportunist: Self-supervised multi-frame monocular
  depth.
\newblock In \emph{Proceedings of the IEEE/CVF Conference on Computer Vision
  and Pattern Recognition (CVPR)}, pp.\  1164--1174, 2021.
\newblock \doi{10.1109/CVPR46437.2021.00122}.

\bibitem[Wen et~al.(2025)Wen, Trepte, Aribido, Kautz, Gallo, and
  Birchfield]{wen2025foundationstereo}
Bowen Wen, Matthew Trepte, Joseph Aribido, Jan Kautz, Orazio Gallo, and Stan
  Birchfield.
\newblock {FoundationStereo}: Zero-shot stereo matching.
\newblock In \emph{Proceedings of the IEEE/CVF Conference on Computer Vision
  and Pattern Recognition (CVPR)}, pp.\  5249--5260, 2025.
\newblock \doi{10.1109/CVPR52734.2025.00495}.

\bibitem[Wong et~al.(2020)Wong, Cicek, and Soatto]{wong2020targeted}
Alex Wong, Safa Cicek, and Stefano Soatto.
\newblock Targeted adversarial perturbations for monocular depth prediction.
\newblock In \emph{Advances in Neural Information Processing Systems
  (NeurIPS)}, pp.\  8486--8497, 2020.

\bibitem[Wong et~al.(2021)Wong, Mundhra, and Soatto]{wong2021stereopagnosia}
Alex Wong, Mukund Mundhra, and Stefano Soatto.
\newblock {Stereopagnosia}: Fooling stereo networks with adversarial
  perturbations.
\newblock In \emph{Proceedings of the AAAI Conference on Artificial
  Intelligence (AAAI)}, volume~35, pp.\  2879--2888, 2021.
\newblock \doi{10.1609/aaai.v35i4.16394}.

\bibitem[Yang et~al.(2024)Yang, Kang, Huang, Zhao, Xu, Feng, and
  Zhao]{yang2024dav2}
Lihe Yang, Bingyi Kang, Zilong Huang, Zhen Zhao, Xiaogang Xu, Jiashi Feng, and
  Hengshuang Zhao.
\newblock {Depth Anything V2}.
\newblock In \emph{Advances in Neural Information Processing Systems
  (NeurIPS)}, pp.\  21875--21911, 2024.
\newblock \doi{10.52202/079017-0688}.

\bibitem[Yao et~al.(2025{\natexlab{a}})Yao, Liu, Zeng, Yu, Wu, and
  Jia]{yao2025illusion}
Chengtang Yao, Zhidan Liu, Jiaxi Zeng, Lidong Yu, Yuwei Wu, and Yunde Jia.
\newblock {3D} visual illusion depth estimation.
\newblock In \emph{Advances in Neural Information Processing Systems
  (NeurIPS)}, pp.\  86985--87017, 2025{\natexlab{a}}.
\newblock \doi{10.52202/085713-2622}.

\bibitem[Yao et~al.(2025{\natexlab{b}})Yao, Yu, Liu, Zeng, Wu, and
  Jia]{yao2025diving}
Chengtang Yao, Lidong Yu, Zhidan Liu, Jiaxi Zeng, Yuwei Wu, and Yunde Jia.
\newblock Diving into the fusion of monocular priors for generalized stereo
  matching.
\newblock In \emph{Proceedings of the IEEE/CVF International Conference on
  Computer Vision (ICCV)}, pp.\  14887--14897, 2025{\natexlab{b}}.
\newblock \doi{10.1109/ICCV51701.2025.01381}.

\bibitem[Young et~al.(1993)Young, Landy, and Maloney]{young1993perturbation}
Mark~J. Young, Michael~S. Landy, and Laurence~T. Maloney.
\newblock A perturbation analysis of depth perception from combinations of
  texture and motion cues.
\newblock \emph{Vision Research}, 33\penalty0 (18):\penalty0 2685--2696, 1993.
\newblock \doi{10.1016/0042-6989(93)90228-O}.

\bibitem[Zhuo et~al.(2026)Zhuo, Zheng, Guo, Wu, Zhou, and
  Lu]{zhuo2026streamvggt}
Dong Zhuo, Wenzhao Zheng, Jiahe Guo, Yuqi Wu, Jie Zhou, and Jiwen Lu.
\newblock Streaming visual geometry transformer.
\newblock In \emph{International Conference on Learning Representations
  (ICLR)}, 2026.
\newblock URL \url{https://openreview.net/forum?id=5APgTKsnx8}.

\bibitem[Ziliotto et~al.(2026)Ziliotto, Serafini, Ballan, and
  Campari]{covggt2026}
Filippo Ziliotto, Luciano Serafini, Lamberto Ballan, and Tommaso Campari.
\newblock What {VGGT} knows about overlap: Probing geometric foundation models
  for co-visibility.
\newblock In \emph{Proceedings of the European Conference on Computer Vision
  (ECCV)}, pp.\  131--148, 2026.
\newblock \doi{10.1007/978-3-032-37350-2_8}.

\bibitem[Zou \& Marttinen(2026)Zou and Marttinen]{vlmcue2026a}
Zhengtao Zou and Pekka Marttinen.
\newblock Seeing depth but choosing cues in vision-language models.
\newblock \emph{arXiv preprint arXiv:2610.17976}, 2026.

\end{thebibliography}
\end{document}